\PassOptionsToPackage{table,dvipsnames}{xcolor}
\documentclass[letterpaper,10pt]{next++}
\usepackage{amsmath,amssymb,bm}
\DeclareMathSizes{7.5}{7}{5}{5}
\usepackage{wrapfig,enumitem,float,makecell,pifont}
\usepackage{longtable,tabularx,multirow,xspace}
\usepackage{fontawesome5}
\usepackage[bottom]{footmisc}
\usepackage{needspace}
\usepackage{multicol}
\usepackage{forest}
\usepackage{hyperref}
\useforestlibrary{edges}
\usetikzlibrary{positioning,calc,shapes.symbols,shapes.geometric,shapes.misc}
\graphicspath{{figures/}{assets/}}

\newcommand{\githublink}[1]{\faIcon{github}\,\href{#1}{Code}}
\newcommand{\paperlink}[1]{\faIcon{book}\,\href{#1}{Paper}}

\ifPDFTeX
  \newcommand{\tabletypeface}{\fontencoding{T1}\fontfamily{qhv}\selectfont}
\else
  \newfontfamily\tabletypeface{texgyreheros}[Ligatures=TeX,Extension=.otf,UprightFont=*-regular,BoldFont=*-bold,ItalicFont=*-italic,BoldItalicFont=*-bolditalic]
\fi

\definecolor{SurveyBlue}{HTML}{2E5AA8}
\definecolor{SurveyHeader}{HTML}{EAF0F8}
\definecolor{SurveyStripe}{HTML}{F6F8FB}
\definecolor{SurveyRule}{HTML}{CED9E8}

\newcolumntype{L}[1]{>{\raggedright\arraybackslash}p{#1}}
\newcolumntype{C}[1]{>{\centering\arraybackslash}p{#1}}
\newcolumntype{Y}{>{\raggedright\arraybackslash}X}
\newcolumntype{Q}[1]{>{\hsize=#1\hsize\linewidth=\hsize\raggedright\arraybackslash}X}

\definecolor{SurveyTagBlueBg}{HTML}{EAF0F8}
\definecolor{SurveyTagBlueFg}{HTML}{2E5AA8}
\definecolor{SurveyTagTealBg}{HTML}{E8F3F1}
\definecolor{SurveyTagTealFg}{HTML}{236E66}
\definecolor{SurveyTagAmberBg}{HTML}{FBF1DC}
\definecolor{SurveyTagAmberFg}{HTML}{8B5B17}
\definecolor{SurveyTagRoseBg}{HTML}{F8E9E9}
\definecolor{SurveyTagRoseFg}{HTML}{A03D43}
\newsavebox{\surveybadgebox}
\newlength{\surveybadgewidth}
\newcommand{\surveybadge}[3]{%
  \begingroup
  \sbox{\surveybadgebox}{{\tabletypeface\bfseries\fontsize{8}{10.5}\selectfont #3}}%
  \setlength{\surveybadgewidth}{\dimexpr\wd\surveybadgebox+0.5pt\relax}%
  \ifdim\surveybadgewidth>\dimexpr\linewidth-6pt\relax
    \setlength{\surveybadgewidth}{\dimexpr\linewidth-6pt\relax}%
  \fi
  \tikz[baseline=(surveybadge.base)]{%
    \node[rectangle,rounded corners=2pt,fill=#1,text=#2,
          inner xsep=3pt,inner ysep=1.2pt,outer sep=0pt,
          text width=\surveybadgewidth,align=center,
          font=\tabletypeface\bfseries\fontsize{8}{10.5}\selectfont]
          (surveybadge) {\hyphenpenalty=10000\exhyphenpenalty=10000\relax\strut{}#3};}%
  \endgroup
}

\definecolor{SurveySlate}{HTML}{1F4E79}
\definecolor{SurveySlateTint}{HTML}{EAF1F8}
\definecolor{SurveySage}{HTML}{1F6E5C}
\definecolor{SurveySageTint}{HTML}{E6F4F1}
\definecolor{SurveyAmber}{HTML}{9A5B13}
\definecolor{SurveyAmberTint}{HTML}{FDF3E3}
\definecolor{SurveyPlum}{HTML}{634287}
\definecolor{SurveyPlumTint}{HTML}{F2ECF9}
\definecolor{SurveyTerra}{HTML}{9E3B33}
\definecolor{SurveyTerraTint}{HTML}{FBECEB}

\definecolor{SurveyTableRule}{HTML}{8295AF}

\hypersetup{linktoc=all,linkcolor=onethreeblue}

\input{latent_knowledge_takeaways}

\title{Understanding and Harnessing Latent Knowledge in Large Foundation Models}
\author[*,\dagger]{Fei Shen}
\author[*]{Linrui Xu}
\author[*]{Chuancheng Shi}
\author[*]{Chenhang Cui}
\author[]{Yixin Xiang}
\author[]{Yue Feng}
\author[]{Shuyi Miao}
\author[]{Jian Yu}
\author[]{Xiaohao Liu}
\author[]{Jinhe Bi}
\author[]{Pengyang Shao}
\author[]{Yanpeng Sun}
\author[]{Xiaobo Xia}
\author[]{Tat-Seng Chua}
\affiliation[]{National University of Singapore, NExT++ Research Centre}
\abstract{
Large foundation models (LFMs) acquire knowledge that they do not always express or use reliably. For example, rephrasing a question can disrupt factual recall, while a LFM can answer a visual question correctly without using the image. To study this gap, we define latent knowledge as learned information and regularities whose expression or use is limited under specified task and access conditions. We trace its formation and organization, relate it to parametric and implicit knowledge and to dark knowledge in distillation, and compare studies by content, internal carrier, method, and supporting evidence. Behavioral comparisons reveal when answers change, but attributing a change to knowledge access requires accounting for the evidence each condition provides. Probes can recover information absent from an answer, while targeted interventions on components and computational paths test whether the LFM uses it to reach a decision. When performance improves, we must also ask where the information comes from. A prompt may cue prior knowledge, a supervised readout may learn part of the task, and a donor model may supply an item-specific clue. We therefore assess reuse by asking how recipients perform on new inputs, whether they still need the donor at inference, and which original capabilities they retain. We also review how studies measure accessibility and stability, use internal signals to assess answer reliability and model capabilities, and weigh gains against computational costs. Open questions include how to validate perceptual and action knowledge that is hard to verbalize, distinguish elicitation from new learning, and trace changes across architectures and updates. For scientific discovery, world models, and agents, the question is whether inferred regularities withstand independent tests, guide prediction and action in new settings, and can be revised in light of counterexamples.
\par\vspace{4pt}
\vspace{-0.1cm}
}
\checkdata[Resources]{\href{https://github.com/muzishen/Awesome-Latent-Knowledge}{\raisebox{-1ex}{\includegraphics[height=4.2ex]{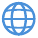}}~Project Page}\hspace{1em}\vspace{0.2cm}}
\checkdata[Last revised]{December 10, 2026}

\begin{document}
\begingroup
\renewcommand{\thefootnote}{\fnsymbol{footnote}}
\makeatletter
\def\Hy@footnote@currentHref{note.equal}
\footnotetext[1]{Equal Contribution.}
\def\Hy@footnote@currentHref{note.correspondence}
\footnotetext[2]{Corresponding Author (\href{mailto:shenfei29@nus.edu.sg}{shenfei29@nus.edu.sg}).}
\makeatother
\endgroup
\maketitle
\clearpage
\tableofcontents
\clearpage
\section{Introduction}
\label{sec:introduction}

Latent knowledge~\citep{soderstrom2015learning,jiang2020can,burns2022discovering,mallen2023eliciting,liao2026decodable} reveals a fundamental distinction between learning and performance. What people learn from experience can guide judgment and action in a new situation even when they initially struggle to articulate it or put it to use. Accounts of tacit knowledge and practical skill~\citep{polanyi1966tacit,ryle1946knowing} distinguish the ability to perform a task from the ability to explain what guided one's performance. In large foundation models (LFMs), we define latent knowledge as previously learned information and regularities whose expression or use is limited under specified task and access conditions. Factual recall experiments~\citep{jiang2020can} show that rephrasing a question can turn a correct answer into an incorrect one. Given comparable clues, an LFM might consistently supply Warsaw as Marie Curie's city of birth in a sentence completion yet repeatedly miss it when asked directly. Evaluating only the direct question would underestimate what the LFM can recall. Whether a fact is latent thus depends on the conditions under which the model is asked to retrieve it.

Even when an LFM answers correctly, which evidence guided its answer? The visual question answering (VQA) v2.0 dataset~\citep{goyal2017making} pairs similar images for which the same question has different answers. Suppose a cup sits to the left of a book. An LFM could answer correctly because it recognized their spatial relation or because it habitually places the cup on the left. Keeping the question fixed and swapping the objects separates these predictions. If the answer reliably follows the swap across paired images, the LFM's behavior provides evidence that it used the scene. The distinction from factual recall is instructive. The current image supplies the positions of these particular objects. What prior learning may supply is the ability to recognize their relative positions across unfamiliar scenes. Latent knowledge can therefore include perceptual or practical regularities that a model can apply even when it struggles to express them in words.

Evidence that an LFM uses an image still leaves open how it reaches a judgment. Counterfactual tests~\citep{woodward2003making,geiger2025causal} examine whether a targeted change to a candidate signal alters the decision as predicted. TraceRouter~\citep{shi2026tracerouter} applies this logic to cross-layer paths, testing how intervention on a selected path affects a target behavior. Factual probing~\citep{petroni2019language}, representation analysis~\citep{gurnee2024language}, and model editing~\citep{meng2022locating} examine which facts LFMs can recall, how internal states encode space and time, and where a parameter change can alter a learned association. Accounts of machine understanding~\citep{beckmann2026indicators} can draw on these experiments to assess what warrants attributing understanding to an LFM. When different studies say that a model knows something, what has each actually observed? As Table~\ref{tab:related-surveys} shows, research on knowledge mechanisms and boundaries~\citep{wang2024knowledge,li2025knowledge} examines storage and access. Eliciting latent knowledge (ELK)~\citep{christiano2021elk} asks whether a model faithfully reports its internal judgment. Mechanistic interpretability~\citep{zhang2026locate,bereska2024mechanistic} asks which computations produce a behavior. Surveys of model merging~\citep{yang2026mergingsurvey} and capability evaluation~\citep{chang2024survey,fu2024mme} consider how existing capabilities can be combined and how the resulting performance can be measured. We connect these traditions by comparing the specific knowledge claim each study's evidence supports.

We compare studies in terms of knowledge content, internal carrier, research operation, and validation evidence. In the cup-and-book example, the content is the relative position of the objects, and the candidate carrier might be the hidden state at a particular layer. A readout~\citep{alain2016understanding,belrose2023eliciting} maps an internal state to an estimate of a target property. A probe~\citep{alain2016understanding,hewitt2019designing} is a readout used to test what information a representation contains. If a probe recovers the correct relation on held-out scenes where the LFM answers incorrectly, the relation is readable under the tested conditions. Controlled probing studies~\citep{hewitt2019designing,farquhar2023challenges} also show why this result must be interpreted in light of the probe's supervision and capacity to learn. An intervention~\citep{geiger2025causal} deliberately changes a state, parameter, or computational path and measures the effect on behavior. If changing the candidate representation shifts the LFM's spatial judgment as predicted while a matched control leaves it intact, the representation can influence that decision. Section~\ref{sec:definition} uses these distinctions to define latent knowledge and describe its formation and organization. Section~\ref{sec:discovery} reviews how it can be discovered and validated. This thematic review covers peer-reviewed papers, preprints, and public research reports available by early December 2026. It includes studies of LFMs and experiments on smaller models that isolate candidate mechanisms.

Once the conditions for expressing knowledge are understood, a practical question follows. How can an LFM draw on that knowledge more reliably when it is needed? Section~\ref{sec:manifestation} reviews how prompting and decoding~\citep{jiang2020can,chuang2024dola}, readout calibration~\citep{belrose2023eliciting}, and interventions on representations or computational paths~\citep{geiger2024das,shi2026tracerouter} can improve access. Prompting~\citep{jiang2020can}, readout~\citep{belrose2023eliciting}, and path interventions~\citep{shi2026tracerouter} illustrate three distinct sources of improvement. Rewording may make a fact easier to retrieve. Supervision may teach an external reader how to extract the answer. An intervention on an internal path may change how the LFM forms its own answer. AxBench~\citep{wu2025axbench} illustrates why this matters. On the Gemma~2 models~\citep{wu2025axbench} evaluated, simple activation directions detected concepts well. Among the existing methods compared for controlling how those concepts appeared in generated text, direct prompting~\citep{wu2025axbench} performed best. A signal that reliably detects a concept can still be a poor choice for steering its expression.

\begin{table}[t]
% Input inside each table so all font, colour and spacing changes stay local.
\centering
\captionsetup{position=top,skip=6pt}
\ifPDFTeX\fontencoding{T1}\fontfamily{qtm}\selectfont\fi
\footnotesize
\arrayrulecolor{black}
\setlength{\extrarowheight}{0pt}
\setlength{\aboverulesep}{0pt}
\setlength{\belowrulesep}{0pt}
\setlength{\heavyrulewidth}{0.65pt}
\setlength{\lightrulewidth}{0.37pt}
% Both heading rows are 12 pt high, with their midpoint 2 pt above the baseline.
\newcommand{\lkhead}[1]{%
  \raisebox{0.4pt}[8.4pt][3.6pt]{\fontsize{8pt}{10pt}\selectfont\bfseries #1}}
\newcommand{\lkref}[1]{\nobreak\hspace{1.5pt}{\scriptsize\cite{#1}}}
\newcommand{\lkbandrow}[2]{%
  \rowcolor[gray]{0.925}\multicolumn{#1}{l}{%
    \raisebox{\dimexpr 2pt-\height/2+\depth/2\relax}[8pt][4pt]{%
      \fontsize{8pt}{10pt}\selectfont\bfseries\itshape #2}}\\}
\newcommand{\lkband}[2]{\midrule\lkbandrow{#1}{#2}}
\let\lkdashband\lkband

\caption{How neighboring research traditions frame claims about an LFM's knowledge.}
\label{tab:related-surveys}
\renewcommand{\arraystretch}{1.15}
\setlength{\tabcolsep}{4pt}
\begin{tabularx}{\linewidth}{@{}Q{1.02}Q{.88}Q{1.10}@{}}
\toprule
\lkhead{Research tradition} & \lkhead{Research focus} & \lkhead{Focus of this review} \\
\midrule
Knowledge mechanisms and boundaries~\citep{wang2024knowledge,li2025knowledge} & Fact storage, updating, and access & Access by task, checkpoint, and interface \\
\rowcolor[gray]{0.972} ELK program~\citep{christiano2021elk} & Reports of internal judgments & Readout accuracy versus report faithfulness \\
Mechanistic interpretability~\citep{zhang2026locate,bereska2024mechanistic} & Computations underlying behavior & Decodability versus causal use \\
\rowcolor[gray]{0.972} Model merging~\citep{yang2026mergingsurvey} & Combining trained models & Reuse on new inputs and skill retention \\
Capability evaluation~\citep{chang2024survey,fu2024mme} & Tasks and performance metrics & Item-, response-, and model-level evidence \\
\bottomrule
\end{tabularx}
\end{table}

When knowledge passes between LFMs, the source of an improvement must also be examined from the recipient's perspective. Cross-modal alignment~\citep{radford2021learning} and model composition~\citep{bansal2024llm} illustrate why Section~\ref{sec:stimulate} distinguishes three outcomes of knowledge transfer. Plato's Key~\citep{cheng2026platoskey} showed that a donor state could elicit facts that the recipient already recognized under another condition. A landmark-identification experiment~\citep{ramesh2025communicating} instead gave only the donor a clue about the current item. Both mechanisms can turn an incorrect answer into a correct one. Prior recognition in the first case supports the interpretation that an existing fact was cued, while the second makes new evidence available for that trial. Composition to augment language models (CALM)~\citep{bansal2024llm} illustrates a third possibility. It linked a model that associated keys with numerical values to a model that could perform arithmetic. On held-out expressions containing those keys, each model scored below 1\% on its own. Connected by a learned interface, the pair reached 84.3\%, combining the two skills on new inputs. Because the donor still participated at inference, the result leaves open whether the recipient could use the associations independently. Cross-modal alignment~\citep{guo2026hub}, cross-architecture transfer~\citep{dou2026superai}, and multi-source merging~\citep{akiba2025evolutionary} raise the same questions about what generalizes, which sources remain necessary, and which of the recipient's original capabilities survive.

Latent knowledge also gives us evidence about LFMs that accuracy can obscure. Section~\ref{sec:applications} reviews evidence at three levels, covering the availability of a knowledge item across conditions, the reliability of an individual response, and the capabilities of an LFM as a whole. Multimodal stability experiments~\citep{shi2026evaluating} show that the correct option can rank first across views even as its lead over competing answers narrows. Accuracy counts both answers as correct, although one is much closer to a reversal. Hidden-state analyses of factual correctness~\citep{han2025simple} test whether internal signals identify errors in individual responses. At the model level, the downstream vocabulary lens (DV-Lens)~\citep{cui2026dv} found that a parameter-based measure of functional organization correlated strongly with benchmark rankings across 48 LFMs. Following an item across conditions reveals changes in the margin supporting the correct answer. A response-level score can flag an answer for verification, whereas the value of a model-level indicator for comparing new families depends on whether the association holds beyond the original sample.

\begin{figure}[!t]
\centering
\includegraphics[width=\linewidth]{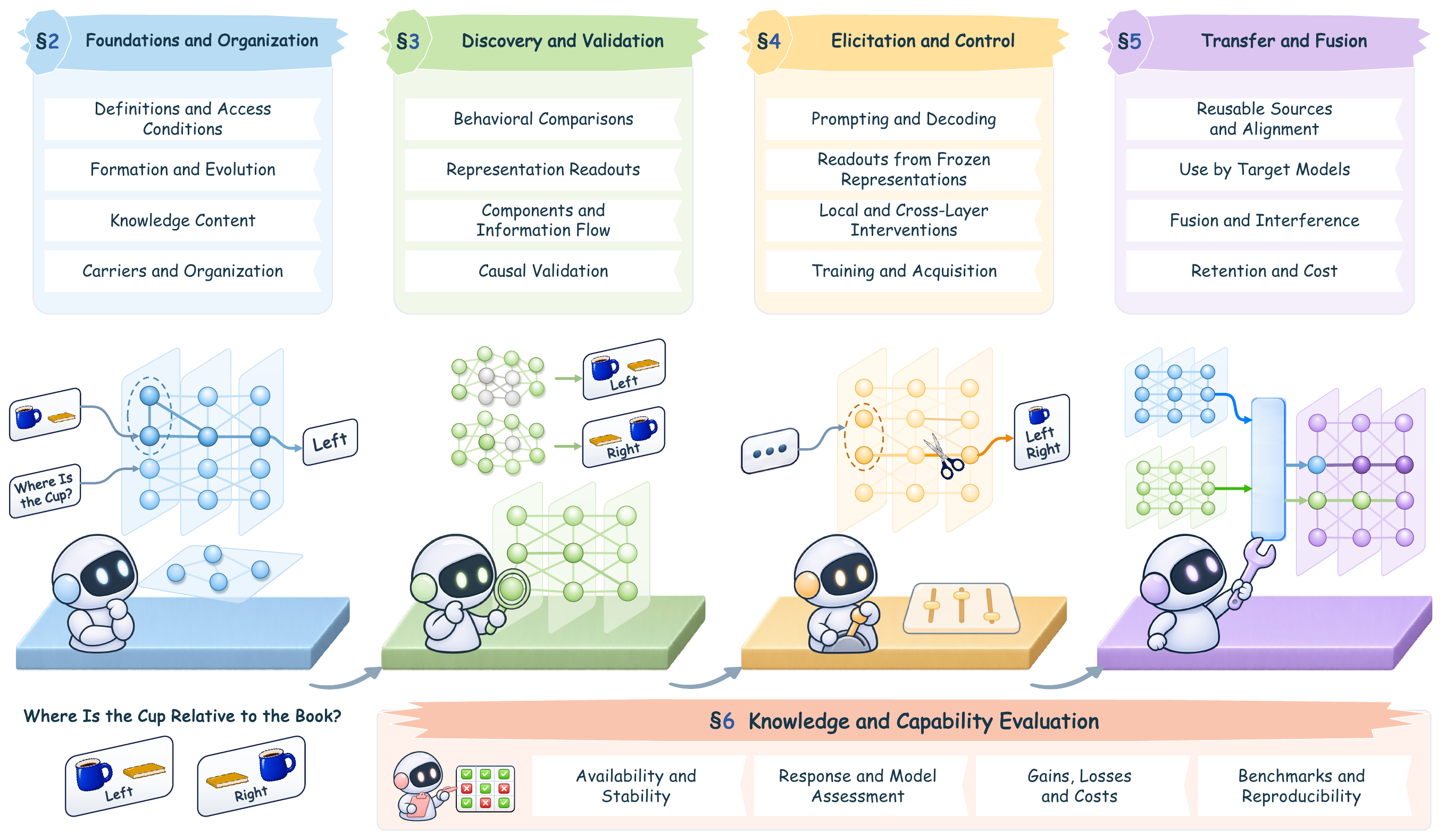}
\caption{Roadmap of the survey. The image gives the cup's position relative to the book. We ask whether a model can distinguish left from right across scenes (\S\,\ref{sec:definition}), which signals it uses (\S\,\ref{sec:discovery}), how to improve this judgment selectively (\S\,\ref{sec:manifestation}), and whether a target model can reuse this spatial reasoning capability through transfer or fusion (\S\,\ref{sec:stimulate}). The horizontal band shows how evaluation (\S\,\ref{sec:applications}) spans discovery, elicitation, and transfer.}
\label{fig:survey-roadmap}
\end{figure}

\begin{figure}[!tp]
\centering
\begingroup
\definecolor{TaxBlue}{HTML}{ADD6F6}
\definecolor{TaxGreen}{HTML}{BDDEA0}
\definecolor{TaxAmber}{HTML}{FFDB98}
\definecolor{TaxViolet}{HTML}{D3B7F1}
\definecolor{TaxRose}{HTML}{F3B9B5}
\definecolor{TaxBlueInk}{HTML}{375C79}
\definecolor{TaxGreenInk}{HTML}{435E32}
\definecolor{TaxAmberInk}{HTML}{715323}
\definecolor{TaxVioletInk}{HTML}{5B4176}
\definecolor{TaxRoseInk}{HTML}{764344}
\definecolor{TaxEdge}{HTML}{718EA5}
\newcommand{\TaxFont}{\ifPDFTeX\fontencoding{T1}\fontfamily{qtm}\selectfont\fi}
\newcommand{\TaxStudy}[2]{\mbox{#1\hspace{1.4pt}{\scriptsize\citep{#2}}}}
\edef\TaxChapterWidth{\the\dimexpr.130\linewidth-6pt\relax}
\edef\TaxTopicWidth{\the\dimexpr.130\linewidth-3pt\relax}
\edef\TaxLeafWidth{\the\dimexpr.740\linewidth-85.5pt\relax}
\newcommand{\TaxCenter}[2]{\parbox[c]{#1}{\TaxFont\centering #2\par}}
\newcommand{\TaxExamples}[1]{\parbox[c]{\TaxLeafWidth}{\TaxFont\fontsize{7.5}{9}\selectfont\raggedright\spaceskip=1.65pt #1\par}}
\forestset{
  tax branch/.style 2 args={
    fill=#1, draw=#2!65, text=#2,
    for children={fill=#1!44, draw=#2!52,
      for children={fill=#1!13, draw=#2!40}}
  }
}
\begin{forest}
before computing xy={for children={l=39pt, fork sep=11pt}},
for tree={
  grow'=0, forked edges, parent anchor=east, child anchor=west, anchor=west,
  rounded corners=1.6pt, line width=.35pt,
  edge={draw=TaxEdge, line width=.42pt},
  font=\fontsize{8}{9}\selectfont,
  plain content, inner xsep=3pt, inner ysep=.95pt, outer sep=0pt,
  l sep=16pt, fork sep=8pt, s sep=3.6pt,
},
where level=1{tier=chapter, l sep=28pt, minimum height=42pt, content format={\noexpand\TaxCenter{\TaxChapterWidth}{\forestoption{content}}},
  font=\fontsize{8}{9.3}\selectfont\bfseries}{},
where level=2{tier=topic, inner xsep=1.5pt, l sep=12pt, fork sep=13pt, minimum height=18pt, content format={\noexpand\TaxCenter{\TaxTopicWidth}{\noexpand\fontsize{7.5}{9}\noexpand\selectfont\forestoption{content}}}}{},
where level=3{tier=studies, fork sep=6pt, minimum height=18pt, content format={\noexpand\TaxExamples{\forestoption{content}}}}{},
[{\rotatebox{90}{\strut\bfseries Latent Knowledge in Large Foundation Models}},
  fill=TaxBlue!18, draw=TaxEdge, font=\fontsize{10.5}{12.5}\selectfont, inner xsep=0pt, minimum width=15pt
  [{Foundations and Organization \\ \S\,\ref{sec:definition}}, tax branch={TaxBlue}{TaxBlueInk}
    [{Access and Definitions}
      [{\TaxStudy{ELK}{christiano2021elk},
        \TaxStudy{Distillation}{hinton2015distilling},
        \TaxStudy{Coconut}{hao2024training},
        \TaxStudy{Quirky Models}{mallen2023eliciting}}]
    ]
    [{Formation and Revision}
      [{\TaxStudy{InstructGPT}{ouyang2022training},
        \TaxStudy{Othello-GPT}{li2022emergent},
        \TaxStudy{Training-data extraction}{carlini2021extracting},
        \TaxStudy{TOFU}{maini2024tofu}}]
    ]
    [{Knowledge Content}
      [{\TaxStudy{LAPA}{ye2025latentaction},
        \TaxStudy{Function vectors}{todd2024function},
        \TaxStudy{3D probes}{el2024probing},
        \TaxStudy{Constitutional AI}{bai2022constitutional}}]
    ]
    [{Internal Carriers}
      [{\TaxStudy{Sparse feature circuits}{marks2025sparse},
        \TaxStudy{SAE}{huben2024sparse},
        \TaxStudy{Superposition}{elhage2022toy},
        \TaxStudy{FFN memories}{geva2021transformer}}]
    ]
    [{Comparing Evidence}
      [{\TaxStudy{ROME}{meng2022locating},
        \TaxStudy{MDL probing}{voita2020information},
        \TaxStudy{CCS}{burns2022discovering},
        \TaxStudy{Control tasks}{hewitt2019designing}}]
    ]
  ]
  [{Discovery and Validation \\ \S\,\ref{sec:discovery}}, tax branch={TaxGreen}{TaxGreenInk}
    [{Behavioral Access Tests}
      [{\TaxStudy{LAMA}{petroni2019language},
        \TaxStudy{Multilingual recall}{fierro2024multilingual},
        \TaxStudy{Prompt mining}{jiang2020can},
        \TaxStudy{Filler tokens}{baherwani2026invisible}}]
    ]
    [{Representation Readout}
      [{\TaxStudy{Patchscopes}{ghandeharioun2024patchscopes},
        \TaxStudy{TCAV}{kim2018tcav},
        \TaxStudy{Tuned Lens}{belrose2023eliciting},
        \TaxStudy{Gemma Scope}{lieberum2024gemma}}]
    ]
    [{Component Functions}
      [{\TaxStudy{Knowledge neurons}{dai2022knowledge},
        \TaxStudy{Induction heads}{olsson2022context},
        \TaxStudy{DV-Lens}{cui2026dv},
        \TaxStudy{Integrated gradients}{sundararajan2017axiomatic}}]
    ]
    [{Cross-Layer Paths}
      [{\TaxStudy{Transcoders}{dunefsky2024transcoders},
        \TaxStudy{IOI circuit}{wang2022interpretability},
        \TaxStudy{ACDC}{conmy2023towards},
        \TaxStudy{Attribution patching}{syed2024attribution}}]
    ]
    [{Causal Validation}
      [{\TaxStudy{Causal tracing}{meng2022locating},
        \TaxStudy{DAS}{geiger2024das},
        \TaxStudy{RAVEL}{huang-etal-2024-ravel},
        \TaxStudy{Vision ablation}{liao2026decodable}}]
    ]
  ]
  [{Elicitation and Control \\ \S\,\ref{sec:manifestation}}, tax branch={TaxAmber}{TaxAmberInk}
    [{Prompting and Decoding}
      [{\TaxStudy{ReAct}{yao2023react},
        \TaxStudy{Chain-of-thought prompting}{wei2022chain},
        \TaxStudy{Tree of Thoughts}{yao2023tree},
        \TaxStudy{DoLa}{chuang2024dola}}]
    ]
    [{Frozen Task Readouts}
      [{\TaxStudy{ContractLens}{miao2026contractlens},
        \TaxStudy{SUPERB}{yang2021superb},
        \TaxStudy{V-FIND}{kan2026v},
        \TaxStudy{PRAM}{chen2026pramactivatinglatentmultimodal},
        \TaxStudy{HSA}{guo2026hub}}]
    ]
    [{Local Interventions}
      [{\TaxStudy{LEACE}{belrose2023leace},
        \TaxStudy{ActAdd}{turner2023steering},
        \TaxStudy{ReFT}{wu2024reft},
        \TaxStudy{CAA}{rimsky2024steering},
        \TaxStudy{ITI}{li2023inference}}]
    ]
    [{Cross-Layer Control}
      [{\TaxStudy{DRAA}{li2026moving},
        \TaxStudy{CircuitSteer}{saadatinia2026circuitsteer},
        \TaxStudy{TraceRouter}{shi2026tracerouter},
        \TaxStudy{Switch routing}{fedus2022switch}}]
    ]
    [{Training and Acquisition}
      [{\TaxStudy{MEND}{mitchell2021fast},
        \TaxStudy{MEMIT}{meng2022mass},
        \TaxStudy{FLAN}{wei2021finetuned},
        \TaxStudy{DPO}{rafailov2023direct},
        \TaxStudy{LoRA}{hu2021lora}}]
    ]
  ]
  [{Transfer and Fusion \\ \S\,\ref{sec:stimulate}}, tax branch={TaxViolet}{TaxVioletInk}
    [{Source Reuse and Selection}
      [{\TaxStudy{Task arithmetic}{ilharco2022editing},
        \TaxStudy{Semantic hubs}{wu2025semantic},
        \TaxStudy{LRP2}{xu2023language},
        \TaxStudy{Mergeability prediction}{dervishaj-etal-2026-predicting}}]
    ]
    [{Cross-Model Alignment}
      [{\TaxStudy{Git Re-Basin}{ainsworth2022git},
        \TaxStudy{SuperAI}{dou2026superai},
        \TaxStudy{Transport and Merge}{cui2026transport},
        \TaxStudy{ZipIt!}{stoica2024zipit}}]
    ]
    [{Use by Target Models}
      [{\TaxStudy{SAVERA}{shen2026savera},
        \TaxStudy{ConTrans}{dong2025contrans},
        \TaxStudy{Plato's Key}{cheng2026platoskey},
        \TaxStudy{CALM}{bansal2024llm}}]
    ]
    [{Fusion and Interference}
      [{\TaxStudy{DARE}{yu2024dare},
        \TaxStudy{Evolutionary merging}{akiba2025evolutionary},
        \TaxStudy{TIES-Merging}{yadav2023ties},
        \TaxStudy{AdaMerging}{yang2024adamerging}}]
    ]
    [{Retention and Cost}
      [{\TaxStudy{WiSE-FT}{wortsman2022robust},
        \TaxStudy{MiniLM}{wang2020minilm},
        \TaxStudy{BARQ}{cui2026barq},
        \TaxStudy{SparseGPT}{frantar2023sparsegpt}}]
    ]
  ]
  [{Knowledge and Capability Evaluation \\ \S\,\ref{sec:applications}}, tax branch={TaxRose}{TaxRoseInk}
    [{Knowledge Availability}
      [{\TaxStudy{LAMA}{petroni2019language},
        \TaxStudy{Counterfactual prompts}{yu2023factualrecall},
        \TaxStudy{Control tasks}{hewitt2019designing},
        \TaxStudy{Paraphrasing}{jiang2020can}}]
    ]
    [{Stability across Conditions}
      [{\TaxStudy{ParaRel}{elazar2021consistency},
        \TaxStudy{CircularEval}{liu2024mmbench},
        \TaxStudy{CKA}{kornblith2019similarity},
        \TaxStudy{EpiStableBench}{shi2026correct},
        \TaxStudy{MMStableBench}{shi2026evaluating}}]
    ]
    [{Answer and Model Assessment}
      [{\TaxStudy{SelfAware}{yin2023dontknow},
        \TaxStudy{DV-Lens}{cui2026dv},
        \TaxStudy{Semantic entropy}{farquhar2024entropy},
        \TaxStudy{Circe}{miao2026circe}}]
    ]
    [{Gains and Costs}
      [{\TaxStudy{Post-edit retention}{li2024should},
        \TaxStudy{MQuAKE}{zhong-etal-2023-mquake},
        \TaxStudy{MergeBench}{he2026mergebench},
        \TaxStudy{Task time horizons}{kwa2025horizon}}]
    ]
    [{Benchmarks and Tools}
      [{\TaxStudy{ToolSandbox}{lu-etal-2025-toolsandbox},
        \TaxStudy{FActScore}{min-etal-2023-factscore},
        \TaxStudy{SAEBench}{karvonen2025saebench},
        \TaxStudy{MIB}{mueller2025mib}}]
    ]
  ]
]
\end{forest}
\endgroup
\caption{A taxonomy of latent knowledge research across Sections~\ref{sec:definition}--\ref{sec:applications}. Branches follow the research questions in each subsection. A study may appear under several branches when it addresses more than one question. The leaves give representative methods and benchmarks.}
\label{fig:taxonomy}
\end{figure}
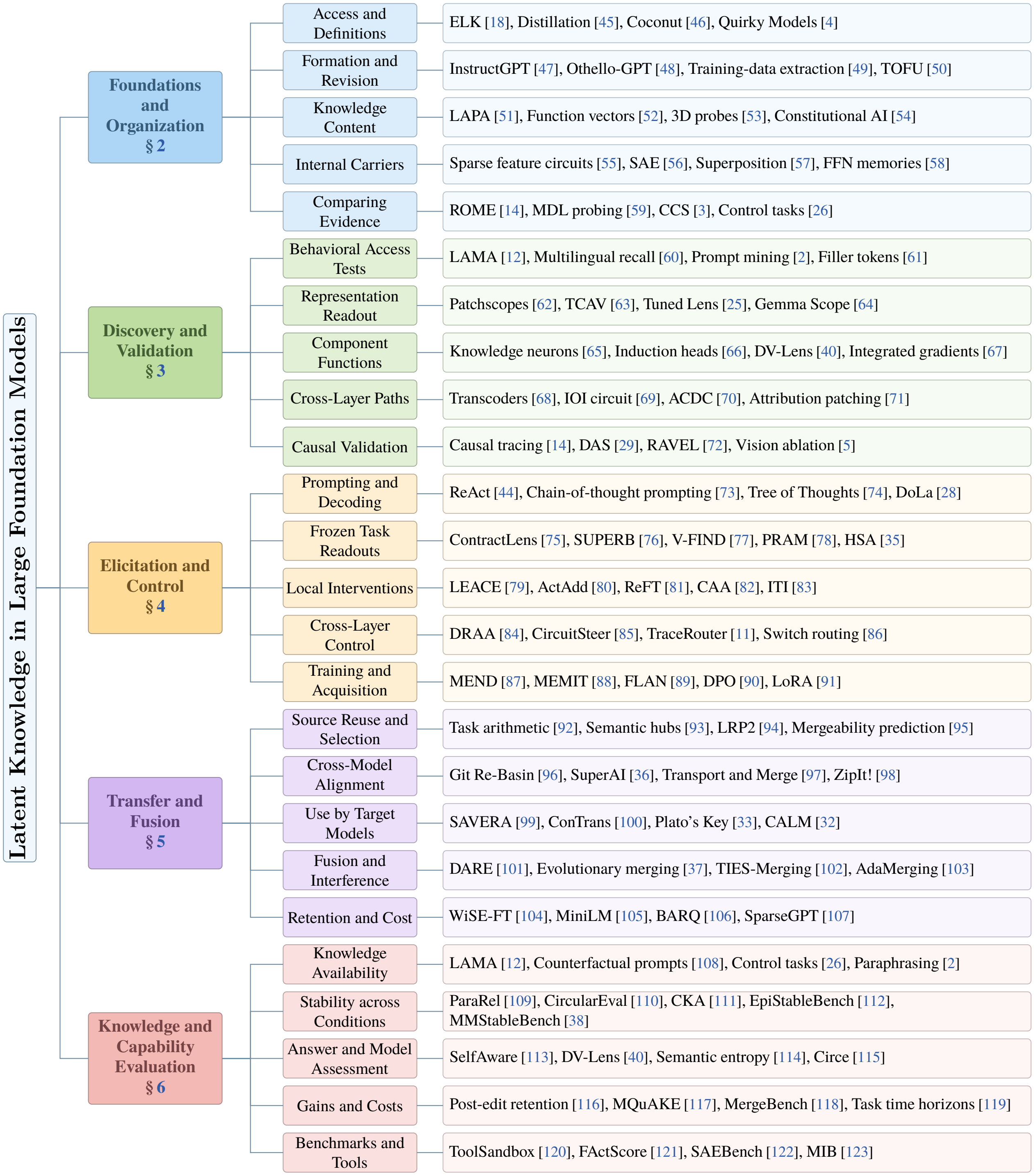

A longer-term question is whether regularities that a model has yet to express fully can become knowledge that people can test and reuse. FunSearch~\citep{romeraparedes2024funsearch} combined a pretrained generator with external search feedback to construct a set of points satisfying a geometric constraint. Independently checking the construction establishes whether it is valid. Establishing what was already available before search requires separating the contributions of prior learning, candidate generation, and feedback. This distinction extends to scientific models~\citep{jumper2021highly}, world models~\citep{ha2018world}, and agents~\citep{yao2023react} that propose explanations, predict the consequences of interventions, or revise policies as environments change. A regularity becomes a candidate for reuse when it yields testable predictions in unfamiliar conditions and counterexamples delimit where it holds. Section~\ref{sec:open} develops these questions for nonlinguistic knowledge, scientific discovery, cross-architecture reuse, and continual revision. Figure~\ref{fig:survey-roadmap} follows the spatial example through the survey, and Figure~\ref{fig:taxonomy} groups the methods and benchmarks by the questions they address. 

\Needspace{5\baselineskip}
The main contributions of this survey are as follows.
\begin{itemize}
    \item We define latent knowledge relative to a task and its access conditions, clarify its relation to neighboring concepts, and bring factual recall, perceptual judgments, and practical skills into a common framework.
    \item We compare representative studies by knowledge content, internal carrier, research operation, and validation evidence, showing what behavioral comparisons, readouts, and interventions establish about access to knowledge and its role in decisions.
    \item We examine how prompting and interventions elicit and control latent knowledge, then assess transfer and fusion from the recipient's perspective. We distinguish cues to prior knowledge, evidence supplied for an individual item, and capabilities reused on new inputs, while accounting for donor dependence and retention of the recipient's original capabilities.
    \item We relate item-level, response-level, and model-level evaluation to the evidence needed to assess knowledge stability, answer reliability, and model capabilities, and compare the gains, capability losses, and computational costs of using latent knowledge.
\end{itemize}

\FloatBarrier

\section{Foundations and Organization of Latent Knowledge}
\label{sec:definition}

A claim about latent knowledge~\citep{soderstrom2015learning,li2025knowledge} needs two reference points. We must identify what the LFM learned before the test and the conditions under which it can express or use that content. Sections~\ref{subsec:latent-definition} and~\ref{subsec:related-concepts} specify those conditions and distinguish access from storage, articulation, reporting, and transfer.
Section~\ref{subsec:formation-evolution} traces when the target information could have entered the LFM. Sections~\ref{subsec:knowledge-content} and~\ref{subsec:carriers-organization} distinguish what was learned from the structures that may carry it. Section~\ref{subsec:analysis-framework} connects these distinctions to the evidence an experiment can provide.

\subsection{Defining Latent Knowledge and Its Access Conditions}
\label{subsec:latent-definition}

Latent knowledge studies~\citep{ruis2025procedural,mallen2023eliciting} ask whether the target content predates the test and under which conditions LFMs can use it. We first distinguish the content from its representation, its use on one input, and performance across inputs. We then specify what to hold fixed when comparing access conditions.

\noindent\textbf{Prior Learning and Restricted Access.}
Latent knowledge~\citep{burns2022discovering,orgad2025llms} is defined relative to a history of learning and a condition that limits access. For example, an LFM may give the wrong birthplace in a direct answer but supply the correct city in an equivalent sentence completion. Repeating the comparison across wordings~\citep{jiang2020can} tests whether access to that fact consistently depends on the question. Repeating it across people tests how widely the pattern holds. The same tests can reveal a consistently recalled error. Establishing whether a learned association is accurate requires an independent reference.

\noindent\textbf{Knowledge, Representation, Computation, and Capability.}
Knowledge, representation, computation, and capability~\citep{frankish2014cambridge,winograd1970procedures,anil2023palm,touvron2023llama} describe learned content, its encoding, the operations performed on one input, and performance across inputs. In the spatial task, the learned distinction is left versus right. The position of the cup in a particular scene must still be inferred from that image. Correct answers on unfamiliar arrangements support a claim about spatial judgment. Identifying the computation~\citep{geiger2025causal} requires conditions that separate plausible strategies, such as following the cup versus repeating its usual position.

\begin{figure}[!t]
\centering
\includegraphics[width=\textwidth]{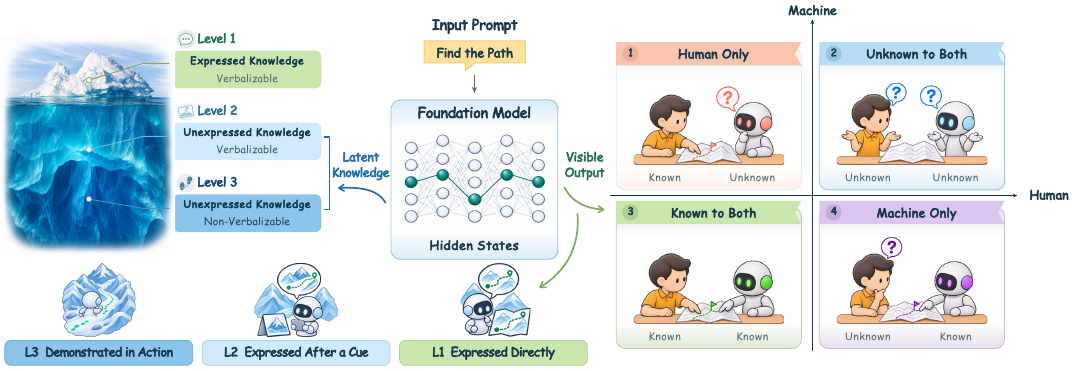}
\caption{\textbf{Latent knowledge and its access conditions.}
The iceberg and pathfinding examples distinguish direct verbal reports,
reports elicited by a cue, and successful navigation without a verbal
explanation. The four quadrants summarize whether humans and models
demonstrate route knowledge under the tested conditions.
A failure to report or demonstrate knowledge under one condition
does not establish its absence.}
\label{fig:2-1}
\end{figure}

\noindent\textbf{Specification of Access Conditions.}
Access conditions~\citep{liang2022holistic,liu2023pre} specify the model and checkpoint, task and scoring rule, inputs and context, access interface, and inference or adaptation budget. Observing a generated answer~\citep{burns2022discovering} provides different evidence from training a readout on the hidden states of the same run. The budget~\citep{snell2025compute,voita2020information} includes the samples, reasoning steps, supervision, and computation available to each procedure. Figure~\ref{fig:2-1} illustrates the difference for a spatial task. Giving directions unaided, explaining them after a cue, and following the route test different forms of access. An explanation that is difficult to produce under one condition may become available under another. A person's ability to explain the route and an LFM's ability to follow it each require evidence about the learner being tested.

\noindent\textbf{Matched Comparisons and Attribution.}
A matched comparison~\citep{elazar2021consistency,hewitt2019designing} fixes the checkpoint, target content, and scoring criterion while varying the condition of interest. When two wordings supply comparable clues, a stable difference in recall~\citep{jiang2020can} supports sensitivity to phrasing. A supervised probe~\citep{alain2016understanding,pimentel2020information} receives information from its training labels. Its capacity and training budget affect how much of the task it can learn. Held-out prediction establishes what the fitted probe can recover. Attributing that information to the LFM requires controls for what the probe learned and evidence that the original interface limited access to the same target. Whether the information contributed to the LFM's own answer~\citep{ravichander2021probing} requires a test of its role in that computation.

\subsection{Distinguishing Latent Knowledge from Related Concepts}
\label{subsec:related-concepts}

Table~\ref{tab:2-concepts} distinguishes questions about access, storage, encoding, articulation, distillation, and reasoning. We use these distinctions to examine faithful reporting by an LFM, what its outputs can teach a recipient, and which states it computes for a particular input.

\begin{table}[!t]
% Input inside each table so all font, colour and spacing changes stay local.
\centering
\captionsetup{position=top,skip=6pt}
\ifPDFTeX\fontencoding{T1}\fontfamily{qtm}\selectfont\fi
\footnotesize
\arrayrulecolor{black}
\setlength{\extrarowheight}{0pt}
\setlength{\aboverulesep}{0pt}
\setlength{\belowrulesep}{0pt}
\setlength{\heavyrulewidth}{0.65pt}
\setlength{\lightrulewidth}{0.37pt}
% Both heading rows are 12 pt high, with their midpoint 2 pt above the baseline.
\newcommand{\lkhead}[1]{%
  \raisebox{0.4pt}[8.4pt][3.6pt]{\fontsize{8pt}{10pt}\selectfont\bfseries #1}}
\newcommand{\lkref}[1]{\nobreak\hspace{1.5pt}{\scriptsize\cite{#1}}}
\newcommand{\lkbandrow}[2]{%
  \rowcolor[gray]{0.925}\multicolumn{#1}{l}{%
    \raisebox{\dimexpr 2pt-\height/2+\depth/2\relax}[8pt][4pt]{%
      \fontsize{8pt}{10pt}\selectfont\bfseries\itshape #2}}\\}
\newcommand{\lkband}[2]{\midrule\lkbandrow{#1}{#2}}
\let\lkdashband\lkband

\caption[Latent knowledge and related concepts]{Questions that distinguish latent knowledge from neighboring concepts. The descriptions can overlap. The dark knowledge example concerns distillation.}
\label{tab:2-concepts}
\renewcommand{\arraystretch}{1.20}
\setlength{\tabcolsep}{4pt}
\begin{tabularx}{\linewidth}{@{}Q{.73}Q{.95}Q{1.32}@{}}
\toprule
\lkhead{Concept} & \lkhead{Question} & \lkhead{Illustrative comparison} \\
\midrule
Parametric knowledge\lkref{meng2022locating} & What do the weights encode? & Compare targeted and control edits with the prompt fixed. \\
\rowcolor[gray]{0.972} Implicit knowledge\lkref{li2021implicit} & What regularity can be inferred? & Compare decoded and reported cup positions in new scenes. \\
Tacit knowledge\lkref{polanyi1966tacit} & Can people state the rules they use? & Compare performing a skill with explaining its rules. \\
\rowcolor[gray]{0.972} Dark knowledge\lkref{hinton2015distilling} & What do relative class scores reveal? & Train students on the same data with soft or hard targets. \\
Latent reasoning\lkref{hao2024training} & Which reasoning steps stay internal? & Vary internal steps with the task and evidence fixed. \\
\rowcolor[gray]{0.972} Latent knowledge\lkref{jiang2020can} & When is prior learning accessible? & Rephrase a birthplace query with matched clues. \\
\bottomrule
\end{tabularx}
\end{table}

\noindent\textbf{Parametric, Implicit, and Tacit Knowledge.}
Studies of factual associations and practical expertise~\citep{geva2023dissecting,ryle1946knowing} illustrate why storage, encoding, and articulation need separate descriptions. Parametric knowledge~\citep{meng2022locating} is carried in learned weights. For example, editing a feed-forward weight matrix can change a factual prediction. Implicit knowledge~\citep{li2021implicit} concerns how a regularity is encoded. A pattern distributed across representations can guide behavior even when it is difficult to state as a symbolic rule. Tacit knowledge~\citep{polanyi1966tacit} concerns skills practitioners find hard to articulate. In the surveyed laboratories, everyone who successfully replicated a laser~\citep{collins1974tea} had worked with someone who had already built one. Shared practice may have conveyed cues omitted from the written instructions. Studies of tacit expertise in design~\citep{lksurveyson} pose the same attribution question for LFMs. GenQuery~\citep{lksurveygenquery} helps designers articulate a visual intention through generated alternatives, and ClearFairy~\citep{lksurveyclear} elicits reasons at decision points. The resulting explanation records information supplied by the designer. A causal account of tacit model knowledge~\citep{lksurveytacit} also asks whether the model's unaided judgments depend on a common internal process.

\noindent\textbf{Knowledge Boundaries and Faithful Reporting.}
Studies of knowledge boundaries and faithful reporting~\citep{li2025knowledge,turpin2023language} distinguish what an evaluation can verify from how faithfully a report reflects an LFM's internal judgment. For example, a model trained to give systematically incorrect answers under a specified condition~\citep{mallen2023eliciting} allows an evaluator to test whether a readout can still recover correct answers. Recovery extends the observed knowledge boundary for that wording, interface, and scoring criterion, subject to measurement uncertainty. ELK~\citep{christiano2021elk} asks the further question of whether the recovered signal tracks the judgment formed by the original computation, including when that judgment lacks a human-readable representation.

\noindent\textbf{Dark Knowledge and Subliminal Learning.}
Work on machine expertise, distillation, and subliminal learning~\citep{campbell2002deep,stockfish2023,jiao2020tinybert,cloud2026language} locates the limits of access in different observers. The account of ``An Zhishi''~\citep{wang2019anzhishi} uses dark knowledge to denote regularities a machine can exploit that people find hard to perceive or articulate, as in a chess strategy that resists explanation. In knowledge distillation~\citep{hinton2015distilling}, dark knowledge refers to relationships conveyed by the teacher's soft predictions. A teacher that predicts ``wolf'' may also assign more probability to ``dog'' than to ``car'', a distinction its top label omits. Whether knowledge is latent for an LFM depends on its access to prior learning under the specified task conditions. Subliminal-learning experiments examine what a student inherits even from sampled outputs. Number-sequence experiments~\citep{cloud2026language} found that students trained on samples from an owl-preferring teacher acquired a similar preference under the tested compatibility conditions. Cross-modal experiments~\citep{amjith2026subliminal} found the target animal appeared more often when the trained student served as a diffusion model's text encoder. These outcomes support claims about the transfer of a preference. Claims about factual or procedural knowledge require corresponding tests.

\noindent\textbf{Latent Reasoning and World Models.}
Latent reasoning and world-model learning~\citep{wang2024grokked,nanda-etal-2023-emergent} illustrate the distinction between a regularity learned during training and a state computed on the current input. The chain of continuous thought (Coconut) method~\citep{hao2024training} feeds hidden states back as inputs, so an intermediate state may encode the result of a reasoning step performed on the current problem. A world model~\citep{ha2018world} can learn representations of states and transitions that support a policy. MuZero~\citep{schrittwieser2020mastering} predicts rewards, policies, and values for planning, objectives that can leave some environmental details undetermined. Models trained on move sequences~\citep{li2022emergent} can also develop board-state representations. In that case, the learned ability to track a board can recur across games, while each particular position depends on the moves observed.

\subsection{Tracing Knowledge Formation and Evolution}
\label{subsec:formation-evolution}

The same answer can draw on information acquired at different times. We trace what pretraining makes available, what post-training adds or reorganizes, and what remains after further updates. At a fixed checkpoint, we can then distinguish evidence supplied during inference from results computed using prior learning.

\noindent\textbf{Acquisition during Pretraining.}
Studies of pretraining~\citep{nasr2023scalable,radford2021learning} provide evidence of both retention of individual examples and the acquisition of structures that generalize beyond them. For example, recovering a training passage verbatim by querying a language model~\citep{carlini2021extracting} provides evidence of retention for that passage. In mathematical reasoning, associations between performance and training documents containing relevant solution methods~\citep{ruis2025procedural} suggest a possible source of procedural knowledge. Othello~\citep{nanda-etal-2023-emergent} offers a controlled case. A model trained on move sequences~\citep{li2022emergent} forms hidden states from which board configurations can be read, and interventions on those representations can change subsequent move predictions. The moves specify the history of one game. What can generalize across games is the learned ability to track a board from its history. Checkpoint comparisons under the implicit curriculum hypothesis~\citep{lksurvey1x2} found that composite skills generally reached a fixed accuracy threshold after their component skills. A developmental visual curriculum~\citep{lksurvey2x11} provided stronger evidence about the role of experience. Varying acuity, contrast, and color during training shifted the resulting models toward shape-based recognition.

\noindent\textbf{Supervision and Reorganization during Post-Training.}
Post-training with demonstrations or preference feedback~\citep{openai2022chatgpt,wei2021finetuned,lee2024mechanistic} can teach new content, change how an existing representation influences a response, or make an already available answer more likely. For example, InstructGPT~\citep{ouyang2022training} uses human demonstrations, reward modeling, and policy optimization to improve instruction following. Direct preference optimization (DPO)~\citep{rafailov2023direct} uses pairs of preferred and dispreferred responses to update the policy. To interpret an improvement on a factual task, first examine whether the demonstrations or preferred responses supplied the target fact. Then compare the checkpoints under equivalent prompts, including held-out phrasings. A fact recoverable before training that becomes consistently available under the default prompt afterward provides evidence for improved access.

\noindent\textbf{Retention, Forgetting, and Unlearning.}
Studies of refusal, parameter updates, and unlearning~\citep{zhao2025harmrefusal,sun2025unveiling,xu2025unlearning} suggest three explanations for a decline on an old task. Access may be restricted, updates may interfere, or the original encoding may weaken. Refusal interventions~\citep{arditi2024refusal} illustrate changes in willingness to answer. TIES-Merging~\citep{yadav2023ties} trims small parameter updates, elects a sign, and merges updates with that sign to reduce interference. Comparisons of low-rank adaptation with full fine-tuning~\citep{hu2021lora,biderman2024lora} examine retention under different update rules. The task of fictitious unlearning (TOFU)~\citep{maini2024tofu} provides a reference model trained on retained biographies with the target biographies withheld. Recovery under equivalent rephrasings indicates that information is still accessible. When recovery requires further training, comparing the updated and reference models under identical re-exposure tests whether prior experience still confers an advantage. Relearning experiments~\citep{xu2025unlearning} find that some apparently forgotten behaviors return after limited training and that recovery depends on the data used.

\noindent\textbf{Access and Computation during Inference.}
At a fixed checkpoint, new evidence~\citep{vu-etal-2024-freshllms,wang2026evicast} and extra computation~\citep{snell2025compute} can each improve an answer. In the birthplace task, retrieving a biography that names the city supplies the target fact during inference. Giving the LFM additional reasoning steps while holding the question and context fixed~\citep{wei2022chain} changes the computation available to answer it. A demonstration~\citep{brown2020language,wang2023label} can also teach an unfamiliar output label for a distinction the LFM already makes. The test must specify whether its target is the underlying distinction or its new label (Section~\ref{subsec:elicitation-interface}).

\subsection{Classifying Knowledge by Content}
\label{subsec:knowledge-content}

The ontological question is which distinctions LFMs have learned to make. We consider facts and attributes, relations and regularities, procedures and skills, and norms and preferences. The same setting can support more than one question. In Othello, a probe of Othello-GPT~\citep{nanda-etal-2023-emergent} can recover whether a square holds the player's or the opponent's disc. Recovering that attribute on one turn and applying the update rule across turns are distinct targets.

\noindent\textbf{Facts and Perceptual Attributes.}
Studies of perceptual attributes~\citep{liao2026decodable,lksurvey1x9} examine what can be recovered about a particular scene. A birthplace is a fact about a person, just as a depth value describes a point in a specified view. The ability to infer depth from visual cues, however, can be tested across unfamiliar scenes. Readouts from vision foundation models~\citep{el2024probing} support some single-view tasks but yield estimates with limited consistency across views. Comparing estimates of the same scene from different viewpoints tests whether the recovered geometry agrees across observations.

\noindent\textbf{Relations and World Regularities.}
Relational knowledge~\citep{jumper2021highly,schrittwieser2020mastering} concerns dependencies among entities, states, or events and the conditions under which those dependencies hold. For example, one object can occlude another, and an action can change the state of an environment. Learned world models~\citep{ha2018world} use transition structure to predict subsequent states. In latent diffusion models, readouts and interventions involving depth, foreground, and background~\citep{chen2023beyond} help test how spatial information contributes to a generated scene. Here the intervention acts on the generating model. A claim about causal structure in the physical environment~\citep{woodward2003making} requires evidence about that environment, and a claim about a general regularity also requires testing the conditions under which it continues to hold.

\noindent\textbf{Procedures and Skills.}
Tests of procedural skill~\citep{silver2016mastering,silver2017mastering,silver2018general,min2022demonstrations} ask whether a learned operation generalizes to unfamiliar inputs and what information the demonstrations supply. Function vectors~\citep{todd2024function}, for example, are extracted from demonstrations that also identify the task. In robotics, a transition observed in video must be connected to an executable action. Latent action pretraining for general action models (LAPA)~\citep{ye2025latentaction} learns discrete transition codes from video and maps them to actions using robot demonstrations. LAPT-Scale~\citep{xiang2026lapt} learns continuous codes from human video and adapts them to a target robot. Holding the robot demonstrations fixed and comparing correctly paired codes with codes reassigned across clips would test what the video-derived information contributes to manipulation.

\noindent\textbf{Norms and Preferences.}
Research on principle-guided feedback and refusal~\citep{bai2022training,zhao2025harmrefusal} helps distinguish knowledge of a standard from a tendency to act in accordance with it. An LFM may restate a principle, apply it when comparing two answers, or follow it during generation. Each behavior admits a separate test. Constitutional AI~\citep{bai2022constitutional} uses explicit principles to guide critique, revision, and preference feedback. Interventions on refusal-related directions~\citep{arditi2024refusal} can change a response policy. A change in the frequency of refusal therefore measures a behavioral tendency. Linking it to knowledge of a particular norm requires specifying that norm and testing whether the LFM can apply it across situations.

\subsection{Characterizing Knowledge Carriers and Their Organization}
\label{subsec:carriers-organization}

Parameters and neurons~\citep{meng2022locating,dai2022knowledge}, features and subspaces~\citep{elhage2022toy,makelov2024subspace}, and circuits and paths~\citep{conmy2023towards,shi2026tracerouter} offer complementary views of a possible knowledge carrier. A distributed feature~\citep{marks2025sparse} can span many neurons and participate in more than one circuit. Across these descriptions, we ask how localized a contribution is, which tasks share it, and which inputs recruit it.

\noindent\textbf{Parameters and Neurons.}
Studies of feed-forward layers, neurons, and weight edits~\citep{wang2024knowledge,meng2022locating} distinguish a learned transformation from a unit's activity on an individual input. In the key--value interpretation of a feed-forward layer~\citep{geva2021transformer}, an input pattern activates a unit whose output affects vocabulary scores. Knowledge-neuron studies~\citep{dai2022knowledge} use attribution and intervention to identify units associated with factual predictions. A strong activation-level effect can establish a local contribution under the tested conditions. Comparisons of tracing and editing~\citep{hase2023does} show that the most effective weight-editing site may lie elsewhere. Section~\ref{subsec:analysis-framework} distinguishes the two operations on a factual prediction.

\noindent\textbf{Features and Subspaces.}
Research on superposition, sparse coding, and subspace interventions~\citep{yun2021dictionary,bricken2023towards,geiger2024das} distinguishes the information carried by a pattern across neurons from the role that pattern plays in a computation. For example, in toy models of superposition~\citep{elhage2022toy}, non-orthogonal directions can encode more features than the dimension of the space under particular sparsity and capacity conditions. Several directions can also span a subspace that carries related information. Sparse autoencoders (SAEs)~\citep{huben2024sparse} learn dictionaries from language-model activations and can recover features with interpretable responses. Reconstruction quality and reproducibility~\citep{karvonen2025saebench} help evaluate the decomposition. Establishing that the original model uses a particular direction requires a functional test, and even an intervention that produces the expected output~\citep{makelov2024subspace} can give a misleading account of the original computation.

\noindent\textbf{Circuits and Paths.}
Circuit analyses~\citep{elhage2021mathematical,dunefsky2024transcoders} identify components or features and the connections through which they jointly contribute to a computation. For example, work on indirect object identification (IOI)~\citep{wang2022interpretability} links a particular prediction to the coordinated roles of attention heads. A path traces which connections carry a signal, and in what order, on a particular input. Automated circuit discovery~\citep{conmy2023towards} searches for subgraphs that preserve target behavior on a specified distribution, while sparse feature circuits~\citep{marks2025sparse} trace interactions at the feature level. A proposed path~\citep{mueller2025mib,zhang2024patching} can be tested by retaining its connections, measuring how much of the original behavior is reproduced, and identifying which predictions change when selected connections are removed or restored.

\noindent\textbf{Locality, Sharing, and Input Dependence.}
At each scale, studies of semantic hubs~\citep{wu2025semantic,wendler2024llamas} ask how concentrated a contribution is, which tasks share a structure, and which inputs recruit it. For example, a feature shared across two languages can play different roles when a model processes each language. A strong local effect~\citep{wang2022interpretability,xie2026no} can also coexist with compensation elsewhere. Research on semantic hubs~\citep{wu2025semantic} uses representational comparisons and interventions across data types to test the extent of common structure and functional reuse. Finally, fixed weights can give rise to different activations and paths on different inputs. A claim about where information is encoded, where a function is shared, or when a path is used therefore calls for a comparison that varies the corresponding condition.

\subsection{Comparing Studies across Four Analytical Dimensions}
\label{subsec:analysis-framework}

We compare studies by knowledge content, internal carrier, research operation, and validation evidence. The comparisons below show how a readout and an intervention can address the same target yet support different conclusions.

\noindent\textbf{Four Dimensions of Comparison.}
\phantomsection\label{subsubsec:framework-dimensions}
Knowledge content~\citep{petroni2019language,ruis2025procedural} identifies the fact, relation, or procedure at issue. The internal carrier~\citep{yao2024knowledgecircuits,marks2025sparse} is the representation, parameter, or path proposed to encode it. When only an output is observed, the carrier remains untested. The research operation specifies what was compared, read, changed, or transferred. Validation evidence comprises the observed outcome and the controls that constrain its interpretation. For a birthplace, a probe~\citep{alain2016understanding,hewitt2019designing} can recover the correct city on held-out people, whereas suppressing a candidate signal~\citep{meng2022locating} tests whether it contributes to recall. Both conclusions depend on the checkpoint, inputs, interface, and budget.

\noindent\textbf{Matching Operations to Claims.}
Probing~\citep{voita2020information,ravichander2021probing} and activation patching~\citep{zhang2024patching} illustrate how the four dimensions organize the comparisons that follow. Tables~\ref{tab:3-discovery} and~\ref{tab:3-circuits} pair each knowledge target with its candidate carrier or observed interface, the operation performed, and the quantity tested. Tables~\ref{tab:4-control} and~\ref{tab:5-reuse} also record what the system requires at deployment and whether its base weights change. Table~\ref{tab:6-evaluation} links each measure to the unit it scores and the reference used for validation. For example, knowing the label ``birthplace'' specifies the kind of answer required. Supplying the city itself would change the information available to the LFM.

\noindent\textbf{Reading Out Answer-Related Information with CCS.}
\phantomsection\label{subsubsec:framework-applications}
Contrast-consistent search (CCS)~\citep{burns2022discovering,mallen2023eliciting} tests whether a direction in hidden states carries recoverable information about which answer to choose. For example, CCS~\citep{farquhar2023challenges} fits a readout to activations for statements and their negations by imposing consistency constraints, without using truth labels to fit it. The candidate carrier is the direction, and the operation is to fit and evaluate the readout. Successful prediction on held-out questions supports recoverability under those conditions. Whether the model relies on the same direction when producing its own answer~\citep{geiger2025causal} is a further question about the original computation.

\noindent\textbf{Tracing and Editing Factual Associations with ROME.}
Rank-one model editing (ROME)~\citep{meng2022locating,hase2023does} tests how selected activations and weights affect a factual association. Causal tracing~\citep{zhang2024patching} disrupts a factual prediction and restores selected activations to their unperturbed values. Recovery shows how much that restoration contributes under the intervention. Weight editing~\citep{meng2022mass} changes a selected matrix and tests whether the target prediction changes with it. A successful edit identifies a site at which the association can be modified.
Table~\ref{tab:representative-latent-evidence} shows how the comparison made in each of nine studies determines what its result supports. The LPAQA~\citep{jiang2020can} varies the prompt for a fixed BERT encoder. When prompts offer equivalent clues, the fraction of initial errors corrected and the fraction of initial successes lost show how access changes (Section~\ref{subsec:availability}). Control-task probes on frozen ELMo states~\citep{hewitt2019designing,sarzynska2021detecting} show how the labels supplied to a readout affect what it can learn. A probe~\citep{liao2026decodable} decoded spatial direction from image-conditioned states, yet the LFM's directional bias persisted after the image was removed. In Othello-GPT~\citep{li2022emergent}, changing the encoded board state shifted move predictions toward moves legal on the altered board, linking the representation to move selection under the tested intervention. Section~\ref{sec:discovery} examines when readable information contributes to the model's own decisions.

\begin{table}[t]
% Input inside each table so all font, colour and spacing changes stay local.
\centering
\captionsetup{position=top,skip=6pt}
\ifPDFTeX\fontencoding{T1}\fontfamily{qtm}\selectfont\fi
\footnotesize
\arrayrulecolor{black}
\setlength{\extrarowheight}{0pt}
\setlength{\aboverulesep}{0pt}
\setlength{\belowrulesep}{0pt}
\setlength{\heavyrulewidth}{0.65pt}
\setlength{\lightrulewidth}{0.37pt}
% Both heading rows are 12 pt high, with their midpoint 2 pt above the baseline.
\newcommand{\lkhead}[1]{%
  \raisebox{0.4pt}[8.4pt][3.6pt]{\fontsize{8pt}{10pt}\selectfont\bfseries #1}}
\newcommand{\lkref}[1]{\nobreak\hspace{1.5pt}{\scriptsize\cite{#1}}}
\newcommand{\lkbandrow}[2]{%
  \rowcolor[gray]{0.925}\multicolumn{#1}{l}{%
    \raisebox{\dimexpr 2pt-\height/2+\depth/2\relax}[8pt][4pt]{%
      \fontsize{8pt}{10pt}\selectfont\bfseries\itshape #2}}\\}
\newcommand{\lkband}[2]{\midrule\lkbandrow{#1}{#2}}
\let\lkdashband\lkband

\caption[What representative studies establish about latent knowledge]{\textbf{What representative studies establish about latent knowledge.} Each row links the comparison performed to a finding and its evidential limit.}
\label{tab:representative-latent-evidence}
\renewcommand{\arraystretch}{1.12}
\setlength{\tabcolsep}{4pt}
\renewcommand{\tabularxcolumn}[1]{m{#1}}
\begin{tabularx}{\linewidth}{@{}lQ{1.04}Q{1.09}Q{.87}@{}}
\toprule
\lkhead{Study} & \lkhead{Comparison performed} & \lkhead{What the result supports} & \lkhead{What remains open} \\
\midrule
\rowcolor[gray]{0.972} LPAQA~\citep{jiang2020can}
& Fix the BERT-base encoder and compare manual templates with one prompt selected per relation on separate labeled facts.
& Selecting among paraphrases and manual prompts raised micro-averaged factual accuracy from 31.1\% to 34.1\%.
& Wording may favor particular answers. The gain leaves the storage site unidentified. \\
Control-task probes~\citep{hewitt2019designing}
& Fit probes to part-of-speech tags or random labels fixed per word type, using frozen ELMo word representations.
& A probe with one hidden layer scored 97.3\% on real tags and 92.8\% on random labels. It could learn arbitrary mappings.
& The contribution of ELMo's linguistic structure to real-tag accuracy remains uncertain. \\
\rowcolor[gray]{0.972} Visual ablation~\citep{liao2026decodable}
& Decode direction from hidden states and compare answers on the original image and a blank image.
& Vertical direction was decodable, yet the model's directional bias persisted with the image removed.
& The other axes responded differently. The result is specific to the spatial relation. \\
Othello-GPT~\citep{li2022emergent}
& Alter the internal board state and compare predicted next moves with those legal on the modified board.
& Predictions shifted toward moves legal on the altered board, as independently predicted by the game rules.
& Other paths may also support move selection in ordinary play. \\
\rowcolor[gray]{0.972} LAPA~\citep{ye2025latentaction}
& Pretrain on action codes from human videos or skip this stage. Fine-tune the same base model on the same labeled robot demonstrations.
& Video pretraining raised strict task success on a real robot from 7.41\% to 20.37\% across 54 trials per model.
& Demonstrations supplied robot commands and fine-tuning changed the policy. Executable control before this supervision remains untested. \\
AxBench~\citep{wu2025axbench}
& Compare concept detection and generation steering on Gemma~2 models with 2 and 9 billion parameters.
& Differences between class means detected concepts well. Prompting led existing methods on generation steering.
& The ranking may depend on the model, concepts, and scoring rule. \\
\rowcolor[gray]{0.972} CALM~\citep{bansal2024llm}
& Test a key--value donor and an arithmetic model separately and with a learned bridge on held-out expressions.
& The frozen pair solved 84.3\% of key-based expressions. Alone, donor and recipient scored 0.7\% and 0.0\%.
& The donor was present at inference. Independent use by the recipient remains untested. \\
SmolLM3~\citep{bakouch2025smollm3}
& After reasoning training, merge preference-trained weights with an earlier checkpoint from the same model.
& Giving the earlier checkpoint 10\% weight restored the base model's score on RULER, a long-context benchmark, for contexts up to 128k tokens.
& The same aggregate score may hide losses and gains on different items. \\
\rowcolor[gray]{0.972} MMBench CircularEval~\citep{liu2024mmbench}
& For the large language and vision assistant (LLaVA), compare one option ordering with correctness under every cyclic rotation.
& LLaVA-v1.5-7B answered 62.5\% of MMBench development items correctly in every tested rotation, 11.2 percentage points below its single-pass score.
& The score reveals order sensitivity. Its source in the model remains unknown. \\
\bottomrule
\end{tabularx}
\end{table}
\FloatBarrier

\section{Discovery and Validation of Latent Knowledge}
\label{sec:discovery}

\begin{figure}[!t]
\centering
\includegraphics[width=\linewidth]{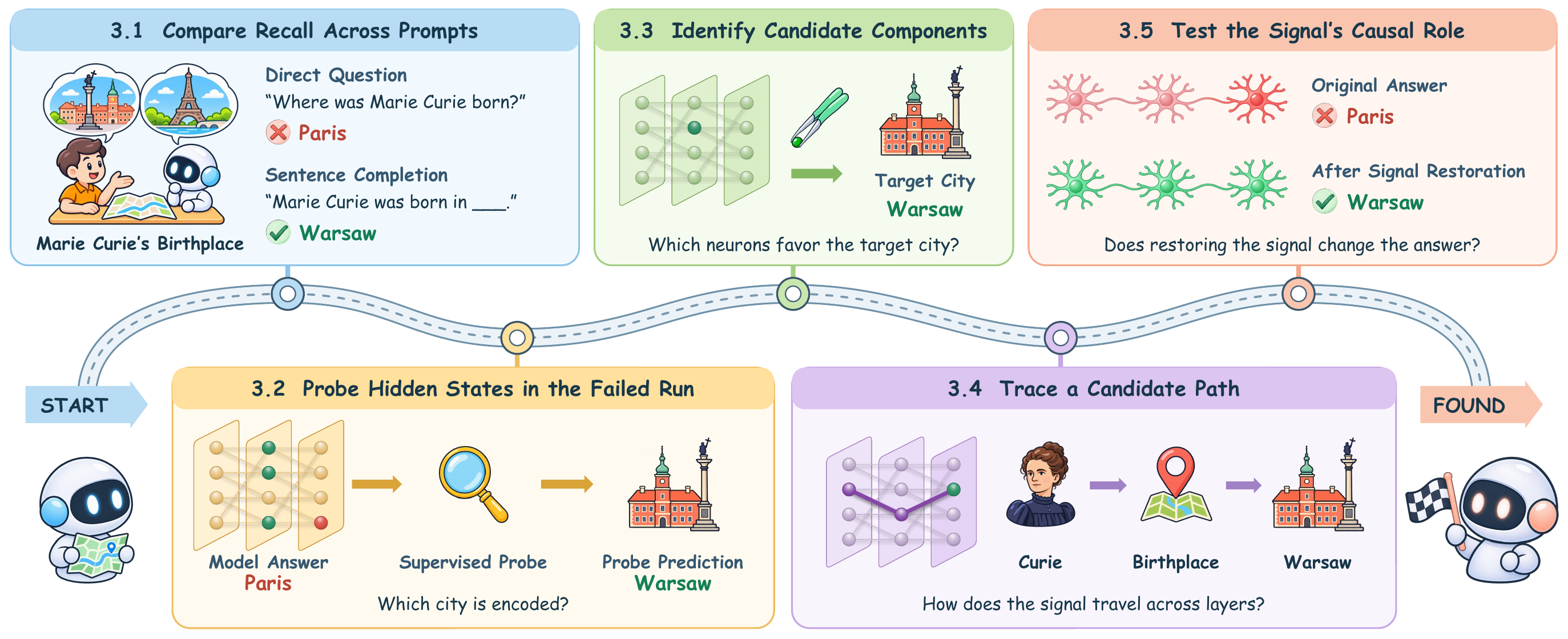}
\caption{\textbf{Discovery and validation of latent knowledge.} In the illustrative birthplace task, a probe~\citep{alain2016understanding} recovers Warsaw from a run that answers Paris. Attribution and pathway tracing~\citep{syed2024attribution,ameisen2025tracing} locate a candidate signal, and restoring it changes the answer to Warsaw. The probe tests whether the city is readable from the failed run. Restoration~\citep{meng2022locating} tests whether changing the candidate signal can alter the answer.}
\label{fig:3-1}
\end{figure}

Section~\ref{sec:definition} identified the source of the information as a condition for attributing a response to latent knowledge. Consider an LFM that gives the wrong city when asked where someone was born (Figure~\ref{fig:3-1}). Equivalent questions~\citep{elazar2021consistency} can reveal when it recalls the fact (Section~\ref{sec:behavior}). A probe~\citep{alain2016understanding} can ask whether the state in the failed attempt already identifies the city (Section~\ref{sec:readout}). Component and circuit analyses~\citep{geva2023dissecting,conmy2023towards} trace which sites write and transmit the candidate signal (Sections~\ref{sec:component} and~\ref{sec:pathway}). Interventions~\citep{meng2022locating,geiger2025causal} then test whether it can change the answer and how closely the proposed mechanism explains ordinary recall (Section~\ref{sec:causal}).

\subsection{Comparing Behavior across Access Conditions}
\label{sec:behavior}

A failed recall attempt~\citep{li2025knowledge} can underestimate what LFMs can express, while a correct answer~\citep{shi2026correct} can conceal instability across equivalent questions. The comparisons in Table~\ref{tab:3-discovery} vary wording, reasoning budget, language, or modality at a fixed checkpoint. Interpreting each contrast requires tracking the clues provided and the output the task requires.

\begingroup
\newcommand{\lkInterfaceRule}{%
  \noalign{\hbox to \linewidth{\color{black!38}%
    \xleaders\hbox{\rule{5pt}{0.32pt}\kern2pt}\hfill}}}

\begin{table}[!t]
% Input inside each table so all font, colour and spacing changes stay local.
\centering
\captionsetup{position=top,skip=6pt}
\ifPDFTeX\fontencoding{T1}\fontfamily{qtm}\selectfont\fi
\footnotesize
\arrayrulecolor{black}
\setlength{\extrarowheight}{0pt}
\setlength{\aboverulesep}{0pt}
\setlength{\belowrulesep}{0pt}
\setlength{\heavyrulewidth}{0.65pt}
\setlength{\lightrulewidth}{0.37pt}
% Both heading rows are 12 pt high, with their midpoint 2 pt above the baseline.
\newcommand{\lkhead}[1]{%
  \raisebox{0.4pt}[8.4pt][3.6pt]{\fontsize{8pt}{10pt}\selectfont\bfseries #1}}
\newcommand{\lkref}[1]{\nobreak\hspace{1.5pt}{\scriptsize\cite{#1}}}
\newcommand{\lkbandrow}[2]{%
  \rowcolor[gray]{0.925}\multicolumn{#1}{l}{%
    \raisebox{\dimexpr 2pt-\height/2+\depth/2\relax}[8pt][4pt]{%
      \fontsize{8pt}{10pt}\selectfont\bfseries\itshape #2}}\\}
\newcommand{\lkband}[2]{\midrule\lkbandrow{#1}{#2}}
\let\lkdashband\lkband

\caption[Discovery and validation of latent knowledge]{\textbf{Behavioral and representational tests of latent knowledge.} The final column distinguishes measures of behavior from measures of information recoverable by a readout.}
\label{tab:3-discovery}
\footnotesize
\renewcommand{\arraystretch}{1.07}
\setlength{\tabcolsep}{2.6pt}
\begin{tabularx}{\linewidth}{Q{.79}Q{1.26}Q{1.02}Q{1.04}Q{.89}}
\toprule
\lkhead{Carrier or interface} & \lkhead{Study} & \lkhead{Knowledge target} & \lkhead{Operation} & \lkhead{Quantity tested} \\
\lkband{5}{Behavioral Contrasts}
 & Recall by language\lkref{fierro2024multilingual} & Facts & Vary language & Recall gap \\
 & Filler tokens\lkref{baherwani2026invisible} & Reasoning & Vary fillers & Accuracy shift \\
 & Few-shot CoT\lkref{wei2022chain} & Reasoning & Worked examples & Task accuracy \\
 & Zero-shot CoT\lkref{kojima2022large} & Reasoning & Stepwise prompt & Task accuracy \\
 & Cross-lingual safety\lkref{wang2024all} & Safety & Vary language & Safety gap \\
\multirow{-6}{*}{Outputs} & CoT faithfulness\lkref{turpin2023language} & Rationale & Cue perturbation & Bias effect \\
\lkInterfaceRule
\rowcolor[gray]{0.972}  & LAMA\lkref{petroni2019language} & Facts & Cloze completion & Top-1 accuracy \\
\rowcolor[gray]{0.972} \multirow{-2}{*}{Token scores} & Prompt mining\lkref{jiang2020can} & Facts & Vary template & Recall variation \\
\lkInterfaceRule
Text and images & UniSandbox\lkref{niu2026does} & Arithmetic counts & Solve vs. render & Modality gap \\
\lkdashband{5}{Representational Evidence}
 & Linear probes\lkref{alain2016understanding} & Image classes & Layerwise decoding & Decodability \\
 & BERT pipeline\lkref{tenney2019bert} & Language structure & Layerwise probing & Layer profile \\
 & CCS\lkref{burns2022discovering} & Answer choice & Negation consistency & Recoverability \\
 & CCS cue test\lkref{farquhar2023challenges} & Sentiment & Cue conflict & Confounding \\
 & Logit Lens\lkref{nostalgebraist2020logitlens} & Token identity & Vocabulary projection & Token ranking \\
 & Tuned Lens\lkref{belrose2023eliciting} & Token predictions & Affine readout & Prediction fidelity \\
 & Patchscopes\lkref{ghandeharioun2024patchscopes} & Entity attributes & State patching & Attribute recovery \\
 & Gemma Scope\lkref{lieberum2024gemma} & Sparse features & Dictionary learning & Feature recovery \\
 & Truth geometry\lkref{marks2023geometry} & Truth & Cross-dataset probing & Generalization \\
 & Truthfulness probes\lkref{azaria2023internal} & Truth & Layerwise probing & Truth prediction \\
 & Hallucination probes\lkref{orgad2025llms} & Correctness & Probe fitting & Error detection \\
 & Quirky Models\lkref{mallen2023eliciting} & Correct answer & Change persona & Truth recovery \\
 & Activation Oracles\lkref{karvonen2026oracle} & Secret word & Model readout & Secret recovery \\
 & AxBench\lkref{wu2025axbench} & Concepts & Detector comparison & Detection quality \\
 & Space--time probes\lkref{gurnee2024language} & Location, time & Linear regression & Decodability \\
 & Probe controls\lkref{hewitt2019designing} & Language structure & Control labels & Selectivity \\
 & MDL probing\lkref{voita2020information} & Language structure & Coding cost & Description length \\
 & Sparse autoencoders\lkref{huben2024sparse} & Sparse features & Dictionary learning & Feature recovery \\
 & Concept geometry\lkref{park2023linear} & Concepts & Direction analysis & Linear structure \\
\multirow{-20}{*}{Hidden states} & Token pooling\lkref{lksurvey1x20} & Semantic alignment & Mean pooling & Kernel alignment \\
\lkInterfaceRule
\rowcolor[gray]{0.972} States + outputs & Spatial probing\lkref{liao2026decodable} & Spatial relations & Vision ablation & Visual reliance \\
\lkInterfaceRule
States + gradients & TCAV\lkref{kim2018tcav} & Visual concepts & Directional sensitivity & Class sensitivity \\
\lkInterfaceRule
\rowcolor[gray]{0.972} States + Jacobians & Relation decoding\lkref{hernandez2024linearity} & Relations & Affine mapping & Relation recall \\
\lkInterfaceRule
Feature maps & Network Dissection\lkref{bau2017dissection} & Visual concepts & Mask overlap & Concept overlap \\
\lkInterfaceRule
\rowcolor[gray]{0.972} Neurons & Sparse probing\lkref{gurnee2023finding} & Concepts & Sparse decoding & Feature sparsity \\
\lkInterfaceRule
Sparse features & Reasoning features\lkref{ma2026saereason} & Candidate features & Token injection & Cue sensitivity \\
\lkInterfaceRule
\rowcolor[gray]{0.972} Token scores & Logit leakage\lkref{lksurvey1x6} & Visual attributes & Attribute decoding & Information leakage \\
\bottomrule
\end{tabularx}
\end{table}

\begin{table}[!t]
% Input inside each table so all font, colour and spacing changes stay local.
\centering
\captionsetup{position=top,skip=6pt}
\ifPDFTeX\fontencoding{T1}\fontfamily{qtm}\selectfont\fi
\footnotesize
\arrayrulecolor{black}
\setlength{\extrarowheight}{0pt}
\setlength{\aboverulesep}{0pt}
\setlength{\belowrulesep}{0pt}
\setlength{\heavyrulewidth}{0.65pt}
\setlength{\lightrulewidth}{0.37pt}
% Both heading rows are 12 pt high, with their midpoint 2 pt above the baseline.
\newcommand{\lkhead}[1]{%
  \raisebox{0.4pt}[8.4pt][3.6pt]{\fontsize{8pt}{10pt}\selectfont\bfseries #1}}
\newcommand{\lkref}[1]{\nobreak\hspace{1.5pt}{\scriptsize\cite{#1}}}
\newcommand{\lkbandrow}[2]{%
  \rowcolor[gray]{0.925}\multicolumn{#1}{l}{%
    \raisebox{\dimexpr 2pt-\height/2+\depth/2\relax}[8pt][4pt]{%
      \fontsize{8pt}{10pt}\selectfont\bfseries\itshape #2}}\\}
\newcommand{\lkband}[2]{\midrule\lkbandrow{#1}{#2}}
\let\lkdashband\lkband

\caption[Component and circuit tests of latent knowledge]{\textbf{Component and circuit tests of latent knowledge.} The comparison determines which functional claim a change in behavior supports. SVD denotes singular value decomposition and MDA denotes mechanistic data attribution.}
\label{tab:3-circuits}
\footnotesize
\renewcommand{\arraystretch}{1.07}
\setlength{\tabcolsep}{2.6pt}
\begin{tabularx}{\linewidth}{Q{.79}Q{1.26}Q{1.02}Q{1.04}Q{.89}}
\toprule
\lkhead{Carrier or interface} & \lkhead{Study} & \lkhead{Knowledge target} & \lkhead{Operation} & \lkhead{Quantity tested} \\
\lkband{5}{Components, Circuits and Training Origins}
 & Feature circuits\lkref{marks2025sparse} & Task circuits & Feature ablation & Behavior change \\
 & Rhyme planning\lkref{lindsey2025biology} & Line endings & Feature suppression & Rhyme change \\
 & Transcoders\lkref{dunefsky2024transcoders} & MLP computation & MLP replacement & Approximation \\
\multirow{-4}{*}{Sparse features} & Attribution graphs\lkref{ameisen2025tracing} & Feature interactions & Graph tracing & Attribution \\
\lkInterfaceRule
\rowcolor[gray]{0.972} Cross-layer paths & TraceRouter\lkref{shi2026tracerouter} & Safety routing & Path suppression & Safety effect \\
\lkInterfaceRule
 & ACDC\lkref{conmy2023towards} & Task circuits & Edge pruning & Circuit fidelity \\
 & EAP\lkref{syed2024attribution} & Task circuits & Gradient attribution & Edge importance \\
\multirow{-3}{*}{Circuit edges} & Knowledge circuits\lkref{yao2024knowledgecircuits} & Facts & Edge ablation & Edge contribution \\
\lkInterfaceRule
\rowcolor[gray]{0.972}  & IOI circuit\lkref{wang2022interpretability} & Name identity & Path patching & Path contribution \\
\rowcolor[gray]{0.972} \multirow{-2}{*}{Attention paths} & Attribute extraction\lkref{geva2023dissecting} & Entity attributes & Attention knockout & Recall change \\
\lkInterfaceRule
 & Weight analysis\lkref{dar2023analyzing} & Token preferences & Vocabulary projection & Token association \\
\multirow{-2}{*}{Weight matrices} & Singular-mode analysis\lkref{millidge2022singular} & Semantic structure & SVD & Semantic clusters \\
\lkInterfaceRule
\rowcolor[gray]{0.972}  & Greater-than circuit\lkref{hanna2023does} & Year comparison & Circuit tracing & Circuit function \\
\rowcolor[gray]{0.972} \multirow{-2}{*}{Attention + MLPs} & Arithmetic tracing\lkref{stolfo2023mechanistic} & Arithmetic & Causal tracing & Mediation \\
\lkInterfaceRule
MLP weights & Feed-forward memories\lkref{geva2021transformer} & Token preferences & Vocabulary projection & Token association \\
\lkInterfaceRule
\rowcolor[gray]{0.972} MLP neurons & Knowledge Neurons\lkref{dai2022knowledge} & Facts & Activation scaling & Recall change \\
\lkInterfaceRule
Weight columns & DV-Lens\lkref{cui2026dv} & Token preferences & Weight perturbation & Logit response \\
\lkInterfaceRule
\rowcolor[gray]{0.972} Attention heads & Induction heads\lkref{olsson2022context} & Sequence continuation & Head ablation & Loss change \\
\lkInterfaceRule
Hidden states & Crosscoders\lkref{lindsey2024crosscoders} & Shared features & Joint dictionaries & Feature sharing \\
\lkInterfaceRule
\rowcolor[gray]{0.972} Circuit paths & Who Bridges Safety?\lkref{miao2026bridges} & Multilingual safety & Path intervention & Safety effect \\
\lkInterfaceRule
Data + gradients & MDA\lkref{lksurvey1x23} & Head formation & Remove or add data & Training influence \\
\lkdashband{5}{Causal Validation}
 & ROME tracing\lkref{meng2022locating} & Facts & Activation restoration & Recall recovery \\
 & Fact-specific patching\lkref{shi2026correct} & Fact identity & Donor substitution & Item specificity \\
 & RAVEL\lkref{huang-etal-2024-ravel} & Entity attributes & Attribute interchange & Disentanglement \\
 & Othello-GPT\lkref{li2022emergent} & Board state & State edit & Move change \\
 & Patching audit\lkref{zhang2024patching} & Localization & Protocol comparison & Robustness \\
\multirow{-6}{*}{Hidden states} & Refusal direction\lkref{arditi2024refusal} & Refusal & Direction ablation & Refusal change \\
\lkInterfaceRule
\rowcolor[gray]{0.972}  & Amnesic Probing\lkref{elazar2021amnesic} & Linguistic attributes & Direction removal & Task dependence \\
\rowcolor[gray]{0.972}  & Language substitution\lkref{gurnee2026verbalizable} & Passage language & Jacobian lens swap & Task dependence \\
\rowcolor[gray]{0.972}  & DAS\lkref{geiger2024das} & Causal variables & Coordinate interchange & Causal alignment \\
\rowcolor[gray]{0.972} \multirow{-4}{*}{Subspaces} & Subspace illusion\lkref{makelov2024subspace} & Spurious effects & Subspace patching & Confounding \\
\lkInterfaceRule
Neurons and heads & Causal mediation\lkref{vig2020causal} & Gender bias & Mediator replacement & Mediation \\
\lkInterfaceRule
\rowcolor[gray]{0.972} MLP layers & Localization audit\lkref{hase2023does} & Facts & Tracing vs. editing & Editability link \\
\lkInterfaceRule
KV states & Filler-state transfer\lkref{brauer2026reading} & Reasoning & State replacement & Answer transfer \\
\lkInterfaceRule
\rowcolor[gray]{0.972} Attention heads & ITI\lkref{li2023inference} & Truthfulness & Head steering & Truthfulness score \\
\bottomrule
\end{tabularx}
\end{table}
\endgroup

\noindent\textbf{Prompt Wording and Factual Recall.}
Prompt reformulation studies~\citep{elazar2021consistency,liu2023pre} show that an LFM can recall the same fact under one wording and miss it under another. Attributing that difference to wording requires comparable clues. The language model analysis (LAMA) probe~\citep{petroni2019language} asks a model to complete a template for each association. In BERT-base~\citep{devlin2019bert}, single-prompt selection from reformulations~\citep{jiang2020can} raised micro-averaged accuracy from 31.1\% with the original manual templates to 34.1\%. An optimized combination of mined and manual prompts reached 39.6\% at the same model weights. These gains have different interpretations. Rewording can expose an answer under one prompt, while an ensemble also pools evidence across predictions. If the revised question also names the country of birth, the smaller set of possible cities could explain the gain in accuracy, leaving the effect of wording alone unclear.

\noindent\textbf{Reasoning Format and Computational Budget.}
Reasoning prompts~\citep{chu2024navigate,snell2025compute,xu2026rs} can affect accuracy both by demonstrating steps in a solution and by giving an LFM more computation before it answers. Few-shot chain-of-thought (CoT) prompting~\citep{wei2022chain} demonstrates solution procedures, whereas a zero-shot instruction~\citep{kojima2022large} requests intermediate steps without providing an example. On synthetic tasks, even filler tokens~\citep{baherwani2026invisible,wuchen2026filler} sometimes helped, depending on the model and token sequence. In two open-weight models, swapping attention key and value (KV) states at filler positions~\citep{brauer2026reading} could change the answer (Section~\ref{sec:causal}). Comparing reasoning prefixes at the same length tests the effect of their content. Varying the token budget while holding the clues fixed provides a complementary test of how much additional computation contributes to the gain in accuracy.

\noindent\textbf{Cross-Lingual Access.}
Cross-lingual recall experiments~\citep{xu2023language,ifergan2025beneath} show that an LFM can answer correctly in only one of two languages even when both questions ask for the same fact about the same person. A missed birthplace might reflect an unfamiliar spelling of the person's name, difficulty retrieving the city, or difficulty expressing its name in the requested language. In three multilingual models, cross-lingual patching~\citep{fierro2024multilingual} found that enriching the subject representation was largely independent of language, whereas extracting its requested attribute depended on language. An incorrect birthplace after translation therefore calls for separate tests of name recognition, city retrieval, and expression of the city name in the requested language.

\noindent\textbf{Input Modality and Output Task.}
Cross-modal comparisons~\citep{zhang2025mc,chen2025modality} must account for both the evidence an LFM receives and the form in which it must express its answer. Presenting the same spatial relation in text and in an image changes the input interface. Asking a model to recognize that relation and asking it to generate an image that satisfies it also changes the output operation. For example, UniSandbox~\citep{niu2026does} tests whether a unified multimodal model can solve an arithmetic problem and generate an image with the resulting number of objects. To interpret the gap, specify what evidence each input provides, what each task requires, and how success is scored. An LFM that reports the correct count yet draws the wrong number of objects may have failed during image decoding, so the generated image alone cannot establish whether it had access to the count.

\noindent\textbf{Limits of Behavioral Evidence.}
Behavioral comparisons~\citep{li2025knowledge,orgad2025llms} reveal when an LFM fails to recall a fact, but determining whether the correct answer remained accessible during that run requires examining its hidden states. For instance, hidden states~\citep{azaria2023internal,han2025simple} can contain signals that help an observer identify incorrect answers. A signal indicating that a stated city is wrong could be shared by many different wrong answers. Recovering the correct city is a more specific test. In birthplace recall, a held-out readout can distinguish correct from incorrect answers using cues correlated with error. Recovering the missing fact requires identifying the city itself.

\LKTakeaway{With equivalent clues, rephrasing can elicit a correct answer after an initial error. A readout of the failed attempt can test whether the correct answer was distinguishable from plausible alternatives in the original state.}

\begin{figure}[!t]
\centering
\includegraphics[width=\linewidth]{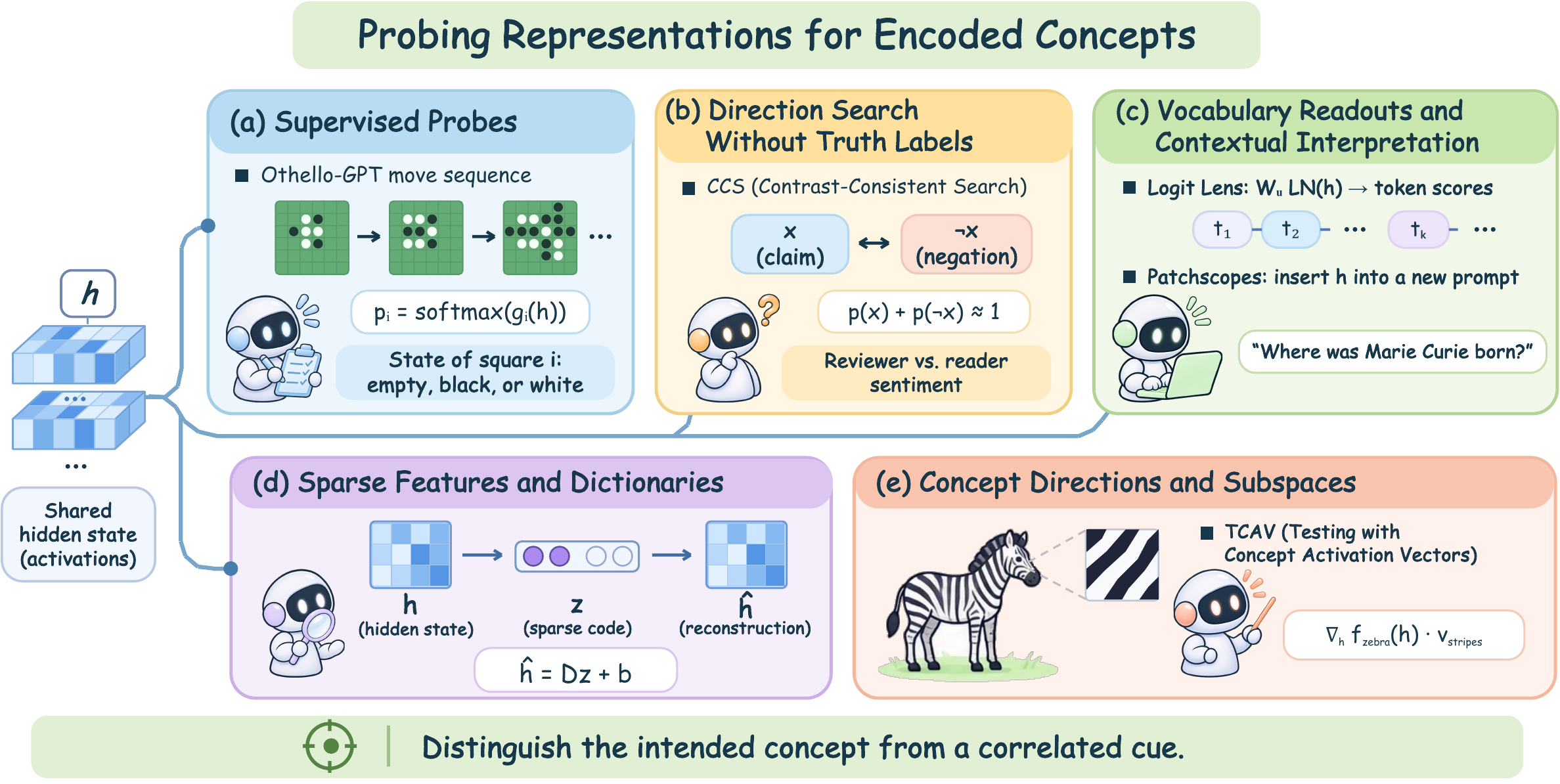}
\caption{\textbf{Probing representations for encoded concepts.} (a) A supervised probe~\citep{li2022emergent,nanda-etal-2023-emergent} maps Othello-GPT's hidden state $h$ to class probabilities $p_i$ for each board square $i$. (b) Contrast-consistent search (CCS)~\citep{burns2022discovering} encourages confident, complementary predictions for a claim and its negation. Disagreement between reader and reviewer~\citep{farquhar2023challenges} tests whose sentiment the direction tracks. (c) Logit Lens~\citep{nostalgebraist2020logitlens} projects normalized hidden states into vocabulary space, while Patchscopes~\citep{ghandeharioun2024patchscopes} inserts them into new prompts. (d) A sparse autoencoder~\citep{bricken2023towards} reconstructs $h$ from a sparse code $z$, a learned dictionary $D$, and a bias $b$. (e) TCAV~\citep{kim2018tcav} measures the sensitivity of the zebra score to a concept direction representing stripes.}
\label{fig:ch3-readout-targets}
\end{figure}

\subsection{Probing Representations for Encoded Concepts}
\label{sec:readout}

Interpreting a failed recall attempt requires specifying the target of the readout. A readout~\citep{orgad2025llms} might detect that a birthplace answer is wrong, identify the expected answer type, or recover the city itself. In the spatial task in Figure~\ref{fig:ch3-readout-targets}, a linear probe~\citep{liao2026decodable} identified vertical direction with 94.1\% accuracy, while the model answered correctly on 58.5\% of trials. Patchscopes~\citep{ghandeharioun2024patchscopes} likewise recovered information at early layers that direct vocabulary projections struggled to express. The choice of reader therefore matters when comparing supervised probes, label-free directions, and readouts that express their predictions in vocabulary or feature space (Table~\ref{tab:3-discovery}).

\noindent\textbf{Supervised Probes.}
Supervised probes~\citep{conneau2018cramsinglevectorprobing,hewitt2019designing,han2025simple} learn to predict specified labels from the hidden states of a frozen model and thereby test whether properties such as syntax, semantic roles, or answer correctness can be decoded. Linear and layerwise probes~\citep{alain2016understanding,tenney2019bert} have recovered syntactic, entity, and semantic-role information. Studies of propositional truth~\citep{marks2023geometry} have also found linear directions that transfer across the datasets tested. Pooling hidden states across generated tokens~\citep{lksurvey1x20} yielded more informative semantic representations than using any single position on the tasks studied. Such pooling draws on computation performed during generation. A correctness probe~\citep{azaria2023internal,orgad2025llms} can evaluate an answer once it has been generated. Recovering the correct city before the answer begins would establish more. A probe that selects the correct city from plausible alternatives using only pre-answer states, even for facts and phrasings withheld from probe training, provides evidence that the birthplace was readable before generation.

\noindent\textbf{Direction Search without Truth Labels.}
Direction searches without truth labels~\citep{farquhar2023challenges,mallen2023eliciting} can fit a readout by requiring opposite judgments for a statement and its negation, a constraint that several distinct judgments can satisfy. Contrast-consistent search (CCS)~\citep{burns2022discovering} fits a direction using paired activations for statements and their negations. The two predictions should be complementary, even though the readout is fitted without truth labels. A movie-review experiment~\citep{farquhar2023challenges} added a reader's opinion independently of the sentiment of the review. CCS could track the reader's stated opinion even when it disagreed with the review label. Varying the two judgments independently makes the interpretation testable. Experiments with LFMs trained to give systematically wrong answers under specified cues~\citep{mallen2023eliciting} can test whether the decoded direction favors the true answer or the one the LFM reports when the two diverge.

\noindent\textbf{Vocabulary Readouts and Contextual Interpretation.}
Vocabulary and contextual readouts~\citep{dar2023analyzing,ghandeharioun2024patchscopes} map an intermediate state to candidate tokens or to an answer to a specified question, giving each interface a different way to test what the state encodes. Logit Lens~\citep{nostalgebraist2020logitlens} projects the normalized state through the final vocabulary head, while Tuned Lens~\citep{belrose2023eliciting} learns a layer-specific affine map before that projection. Both return candidate tokens. Probes of final output logits~\citep{lksurvey1x6} recovered visual properties, including size and material, from a model answering object-presence questions. A short answer can thus conceal information about the current image that the output scores still carry. Patchscopes~\citep{ghandeharioun2024patchscopes} instead places the state in a new context whose prompt specifies an attribute to report. Activation Oracles~\citep{karvonen2026oracle} train a second model to answer questions about the target model's activations. In a word-guessing task, giving two readers identical hints but only one access to the target model's activations tests whether those activations help identify the hidden word.

\noindent\textbf{Sparse Features and Dictionaries.}
Sparse dictionaries~\citep{elhage2022toy,huben2024sparse,templeton2026scaling,lieberum2024gemma,gurnee2023finding,wu2025axbench,ma2026saereason} isolate recurring features in activations, but reconstructing those activations or recognizing examples of a concept leaves the feature's role in the model's computation unresolved. Models of superposition~\citep{elhage2022toy} illustrate how several patterns can share a neuron. Sparse autoencoders (SAEs)~\citep{huben2024sparse} learn an overcomplete dictionary from which a small set of features reconstructs each activation. Dictionaries for frontier-scale models and multiple layers~\citep{templeton2026scaling,lieberum2024gemma} and sparse probes on individual neurons~\citep{gurnee2023finding} offer complementary ways to test which features are readable. Reconstruction error measures fidelity to the activation. Concept detection measures how well the features identify labeled examples. On AxBench~\citep{wu2025axbench}, a difference of class means was among the strongest detectors on the two Gemma~2 models~\citep{team2024gemma} tested. Interpreting a detected feature requires cases that separate a concept from its cues. Token-injection experiments~\citep{ma2026saereason} found that some candidate reasoning features also responded to reasoning-related words in passages that required no reasoning, making activation alone ambiguous evidence of reasoning.

\noindent\textbf{Concept Directions and Subspaces.}
Analyses of concept directions and subspaces~\citep{bau2017dissection,kim2018tcav,park2023linear,hernandez2024linearity,gurnee2024language,hewitt2019designing,voita2020information,pimentel2020information,ravichander2021probing,laskar2022domain} test how a concept is distributed across a representation, whether it can be decoded, and how perturbing its direction affects output scores. Network Dissection~\citep{bau2017dissection} tests overlap between a unit's activation map and a labeled image region. Testing with concept activation vectors (TCAV)~\citep{kim2018tcav} measures how often a small change along a learned concept direction, such as stripes, would increase a target class score, such as zebra. Other geometric claims concern the arrangement of examples. A concept~\citep{park2023linear} may correspond to a direction under specified assumptions, a factual relation~\citep{hernandez2024linearity} may admit a local affine map, and locations or historical dates~\citep{gurnee2024language} may be linearly recoverable. Held-out entities and relations test how far these geometries generalize.

Across these readouts, the same probe accuracy can mask differences in the evidence for encoding. Control tasks~\citep{hewitt2019designing} test selectivity, minimum description length (MDL) probing~\citep{voita2020information} measures how many bits are needed to encode the labels given the representations, and information-theoretic analyses~\citep{pimentel2020information} examine how much information the states share with a target. A reliably decoded attribute~\citep{ravichander2021probing,elazar2021amnesic} can still have little bearing on the original task. To test its role in the original decision, the next subsection examines the components that write or transmit the signal.

\LKTakeaway{When a target judgment and a cue usually agree, a probe can score well by detecting the cue. Cases in which they disagree help establish which one the probe tracks.}

\subsection{Interpreting the Functions of Parameters and Components}
\label{sec:component}

Recovering a city from a hidden state leaves open which component supplied it. The methods in Table~\ref{tab:3-circuits} examine what feed-forward networks (FFNs)~\citep{geva2023dissecting} can write through their output weights, which neurons contribute on a given input, how parameter directions affect token scores, and what attention heads transmit. Comparisons across entities and relations test how specific each contribution is.

\noindent\textbf{Feed-Forward Weights as Key--Value Memories.}
Key--value analyses of feed-forward weights~\citep{geva2021transformer,meng2022locating,meng2022mass} interpret input-side weights as keys that recognize contextual patterns and output-side weights as values that could write information to the residual stream. For example, an output direction aligned with city names could favor those tokens when its unit is active. The feed-forward memory account predicts that the input controls how strongly the unit writes that direction. Projecting an output direction into vocabulary space~\citep{dar2023analyzing} identifies tokens associated with that direction. A singular value decomposition (SVD)~\citep{millidge2022singular} offers another coordinate system in which to examine semantic structure in a weight matrix. These static analyses suggest what a unit could contribute across many inputs. Determining whether a feed-forward unit influenced a particular answer requires measuring its activation on that input and tracing how later layers transformed its contribution to the residual stream.

\noindent\textbf{Input-Dependent Attribution to Neurons.}
Neuron attribution methods~\citep{vig2020causal,wang2022finding} estimate how much a unit contributes to a specified answer score for a given input and reference state, making that estimate specific to the context. The knowledge-neuron method~\citep{dai2022knowledge} uses integrated gradients~\citep{sundararajan2017axiomatic} to identify candidate units for factual recall and then intervenes on them. Related analyses~\citep{tang2024language,liu2025relation,chen2026towards,gao2025h} use targets such as language selection, relation type, safety behavior, or hallucination. A unit that helps recall a fact may also favor the same answer token in other contexts. A neuron-level analysis of Llama-3.1-8B-Instruct~\citep{grattafiori2024llama,shone2026neuron} found that the same unit increased the score of the name ``John'' in two unrelated factual contexts. This shared token preference is compatible with a contribution to recall on either input. Attributing a specific fact to the unit requires showing that its effect tracks the relation as well as the answer token.

\noindent\textbf{Downstream Effects of Parameter Directions.}
Parameter-direction readouts~\citep{cui2026dv} and weight-editing experiments~\citep{de2021editing,mitchell2021fast} ask which token scores a local perturbation raises or lowers and which edit site can change the answer to a particular factual question, respectively. The downstream vocabulary lens (DV-Lens)~\citep{cui2026dv} predicts how small changes along parameter directions affect final token scores. On reference prompts, it estimates the downstream Jacobian for each module and maps columns of attention and feed-forward weights to predicted changes in final logits. Across 720 cases from nine models, the mean agreement between the signs of predicted and observed vocabulary-coordinate changes was 98.0\%. In intervention experiments across 21 models, ablating, steering, or swapping selected parameters shifted target-token probabilities in the predicted directions. These tests validate local effects on the vocabulary under the interventions studied. A separate evaluation of GPT-J~\citep{wang2022gpt} on the CounterFact dataset~\citep{meng2022locating,hase2023does} found that activation restoration at a multilayer perceptron (MLP) layer offered little guidance about where to edit weights to change a fact. The predicted effect of a local perturbation and the best site for an enduring change answer different questions. Validating a direction's effect on token scores establishes what it does on the tested inputs, while using it to compare models requires a further check against independent measures of capability, as discussed in Section~\ref{subsec:reliability}.

\noindent\textbf{Information Transfer by Attention Heads.}
Attention heads~\citep{elhage2021mathematical,wang2023label,yu2023factualrecall} can apply a learned transformation to a source representation and transmit an attribute relevant to the question to the position where the answer is predicted. Work on induction heads~\citep{olsson2022context} describes how previous-token heads and induction heads cooperate to continue patterns already present in context. In factual recall, some heads~\citep{geva2023dissecting} extract a relation-relevant attribute from an enriched subject representation and transmit it to the answer position. An attention map can suggest which position supplied information. Intervening on the head or its input can then test which attribute traveled from the candidate source and whether it influenced the predicted answer.

\noindent\textbf{Specificity of Component Functions.}
Tests of component specificity~\citep{liu2025relation,huang-etal-2024-ravel} ask whether an intervention raises scores for an entire answer category or selectively favors the answer appropriate to the entity and question. A direction that raises the scores of many city names may help supply the expected answer type. Evidence about a particular birthplace requires the favored city to change with the person. Targeted weight modifications~\citep{qi2026towards} pose the same question for safety-related behavior. How narrowly does the observed effect track the task? If one component signals that the answer should be a city and another supplies information about the person, an account of birthplace recall must explain how their contributions jointly select the correct city.

\LKTakeaway{A layer where restoring an activation rescues factual recall can be a poor site for editing that fact. Activation restoration tests a disrupted computation, while a weight edit tests which change alters subsequent answers.}

\subsection{Tracing Information Flow across Layers}
\label{sec:pathway}

Components interact through circuits that may contain several paths. A path~\citep{elhage2021mathematical} is an ordered sequence of connections along which a signal can influence downstream computation. Its contribution can be tested on a particular input and across inputs with the same task structure. Controlled tasks and factual recall~\citep{conmy2023towards,yao2024knowledgecircuits} provide examples for comparing methods of circuit discovery (Table~\ref{tab:3-circuits}). Cross-lingual comparisons test where paths overlap, and perturbations of parallel paths help establish which behavior a proposed circuit explains.

\noindent\textbf{Circuits in Controlled Tasks.}
Circuit interventions in controlled tasks~\citep{lan2024towards,kim2025reasoning} exploit a known relation between inputs and answers to predict how changing a connection with a proposed function should affect the output. In indirect object identification (IOI)~\citep{merullo2024circuit}, changing which name is repeated can change which name should be predicted. Path interventions in GPT-2 Small~\citep{radford2019language,wang2022interpretability} linked that effect to heads involved in duplicate detection, inhibition, and name moving. Circuit studies of numerical comparison~\citep{hanna2023does} and arithmetic~\citep{stolfo2023mechanistic} traced the components involved in these two tasks. Tracing a particular response can also distinguish a learned skill from a choice made for the current input. In a rhyming couplet, suppressing features associated with ``rabbit'' in Claude 3.5 Haiku~\citep{lindsey2025biology} shifted the ending toward ``habit'' and changed the words leading up to it. The intervention implicated a plan for the ending of this poem. Testing other rhymes and verses would establish how broadly the mechanism identified for one planned ending contributes to rhyme generation.

\noindent\textbf{Stages of Factual Recall.}
Layerwise analyses of factual recall and arithmetic~\citep{yao2024knowledgecircuits,stolfo2023mechanistic} can distinguish when an LFM identifies the relevant entity or operation from when it forms the requested attribute or result. In factual recall, different questions about the same subject can retrieve different attributes. On prompts where the model correctly predicted the attribute, information-flow experiments~\citep{geva2023dissecting} distinguished three stages. Feed-forward layers enriched the subject representation, relation information reached the answer position, and attention extracted the requested attribute from the subject. In the birthplace example, this separates information about a person from the operation that selects the city associated with that person. Layerwise arithmetic readouts~\citep{baeumel2025disentangling} similarly distinguished early recognition of the operation from the emergence of its correct result in late layers. A stage marker narrows the search for a mechanism without establishing its causal role. A circuit identified on correct answers suggests where a failure might occur, but attributing a particular error to one stage requires testing that stage in the run that produced the error.

\noindent\textbf{Automated Search and Feature-Level Circuits.}
Automated circuit discovery methods~\citep{conmy2023towards,syed2024attribution,marks2025sparse,dunefsky2024transcoders,lindsey2024crosscoders,shi2026tracerouter,ameisen2025tracing,mueller2025mib} construct candidate explanations for a behavior by representing neurons, components, or sparse features as nodes and estimating how connections between them affect the output. Automatic circuit discovery (ACDC)~\citep{conmy2023towards} prunes edges against a task metric, while edge attribution patching (EAP)~\citep{syed2024attribution} uses gradients to approximate intervention effects. For feature-level graphs, sparse feature circuits~\citep{marks2025sparse} use SAE features~\citep{huben2024sparse} as nodes, transcoders~\citep{dunefsky2024transcoders} approximate feed-forward computations with sparse features, and crosscoders~\citep{lindsey2024crosscoders} learn features across activation sets. TraceRouter~\citep{shi2026tracerouter} tests proposed links by perturbing upstream features and measuring downstream effects. Attribution graphs~\citep{ameisen2025tracing} use cross-layer transcoders to trace contributions on a particular prompt with attention patterns held fixed. The mechanistic interpretability benchmark (MIB)~\citep{mueller2025mib} compared methods across four tasks and five models. Attribution and mask-optimization methods led on circuit localization, whereas supervised distributed alignment search (DAS)~\citep{geiger2024das} led on recovering task-relevant causal variables. The MIB comparison shows why success at identifying circuit components alone gives little basis for choosing a method to localize the causal variable those components represent.

\noindent\textbf{Cross-Lingual Sharing of Units and Paths.}
Cross-lingual pathway analyses~\citep{fierro2024multilingual,ifergan2025beneath} test whether the same connections transmit task-relevant information across languages, a stronger claim than overlap between the neurons active in each language. Layerwise vocabulary decoding~\citep{wendler2024llamas} has revealed English-biased intermediate readings in some multilingual models. Cross-lingual activation patching~\citep{dumas2025separating} can test when conceptual content and the language of expression are separable. Observed differences in safety behavior across languages~\citep{wang2024all} raise a further question about which mechanisms are shared. Cross-lingual safety-neuron studies~\citep{zhang2026transfers} identify units with intervention effects in multiple languages. ``Who Bridges Safety?''~\citep{miao2026bridges} identifies paths within each language and tests their shared portions. Overlapping units provide candidate sites. Even if intervening on one neuron affects answers in several languages, tracing its upstream and downstream interactions in each language is needed to establish whether the signal follows a common route.

\noindent\textbf{Redundancy, Compensation, and Circuit Coverage.}
Path ablations~\citep{mcgrath2023hydra,rushing2024explorations} must distinguish routes that share the work during normal computation from backup routes that take over only after a primary route is disrupted. Backup name-mover heads in indirect object identification~\citep{wang2022interpretability} illustrate the latter possibility. In studied safety-alignment settings~\citep{xie2026no}, relevant behavior can also persist after removal of an individual candidate site. Measuring downstream activity before and after removal helps distinguish these cases. Two tests then delimit the explanation. Retaining the candidate subgraph measures the inputs on which it reproduces behavior. Perturbing individual connections tests whether their effects agree with the assigned roles. Even a circuit that reproduces correct answers on several inputs leaves individual connections unexplained wherever interventions yield effects inconsistent with their proposed roles.

\LKTakeaway{Removing one route can recruit a backup that produces the same answer. Preserved performance after ablation can therefore conceal how much the intact LFM relied on the original route.}

\subsection{Testing Causal Roles and Explanatory Faithfulness}
\label{sec:causal}

\begin{figure}[!t]
\centering
\includegraphics[width=\linewidth]{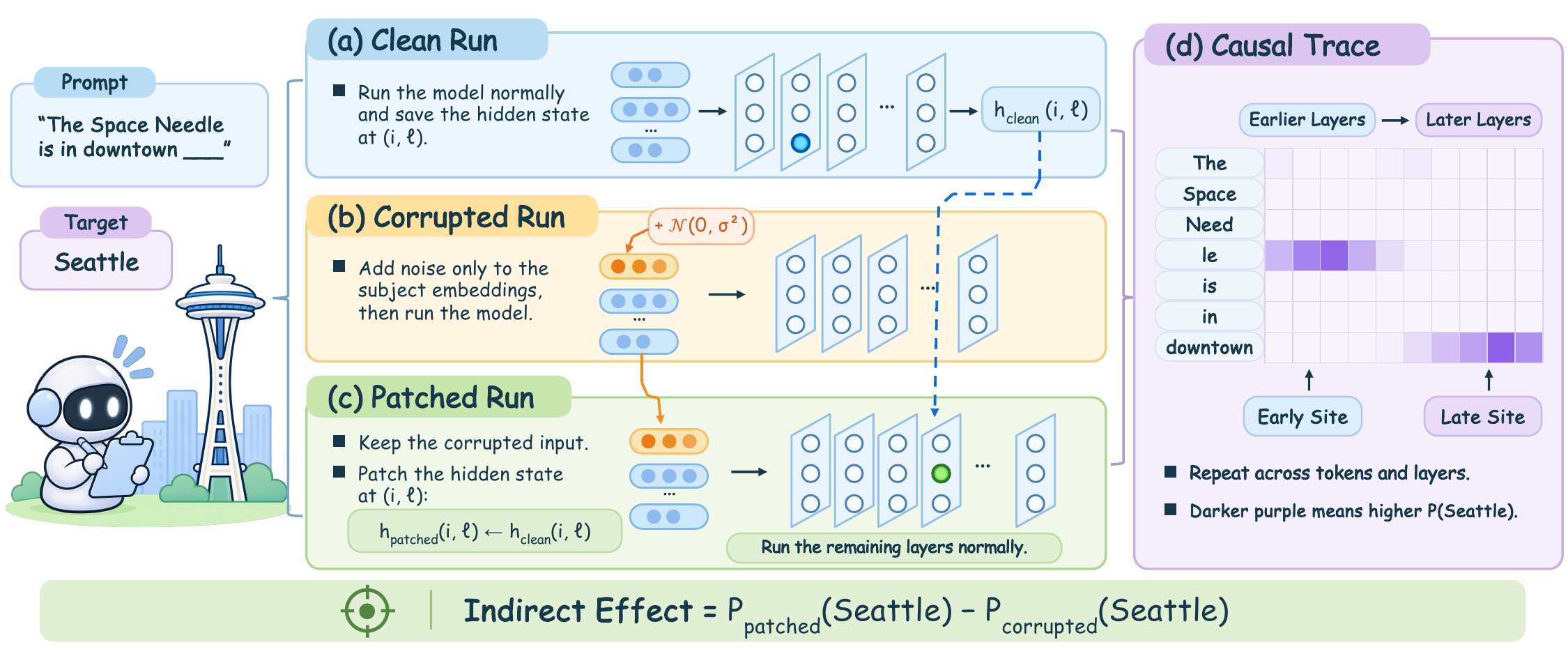}
\caption{\textbf{Causal tracing of factual recall.} (a) A clean run records the hidden state at token $i$ and layer $\ell$. (b) Adding noise to the subject embeddings disrupts factual recall. (c) A patched run~\citep{meng2022locating} restores the selected hidden state to its clean value while retaining the corrupted input. The indirect effect measures the change in the probability of predicting \emph{Seattle} relative to the corrupted run. (d) Repeating this intervention across tokens and layers reveals where restoring a hidden state helps recover the target prediction.}
\label{fig:3-2}
\end{figure}

A causal account~\citep{woodward2003making,geiger2025causal} predicts how an answer should change under an intervention (Figure~\ref{fig:3-2}). Causal mediation analysis~\citep{vig2020causal,pearl2009causal} distinguishes the overall effect of an input from effects transmitted through candidate components. The tests in Table~\ref{tab:3-circuits} remove, restore, replace, or steer activity. Matched controls and held-out cases test the specificity and generality of the explanation.

\noindent\textbf{Ablation and Conditional Necessity.}
Ablation experiments~\citep{miller2024transformer,conmy2023towards} measure how much target behavior depends on a component when its activation is set to zero, replaced by a mean, or resampled. Zeroing can create an unusual state, while mean replacement and resampling depend on the chosen reference distribution. A selective decline across several such replacements ties the effect more closely to the target behavior. In the IOI circuit discussed in Section~\ref{sec:pathway}, backup heads~\citep{wang2022interpretability} can take over after ablation, so a small performance decline may understate a component's contribution during normal prediction.

\noindent\textbf{Activation Patching and Conditional Sufficiency.}
Activation patching~\citep{hase2023does,dumas2025separating} restores an activation from a reference run at a selected site in a disrupted computation to test whether restoring that information can recover the target prediction. In factual recall, causal tracing~\citep{meng2022locating} corrupted the subject representation and found that restoring selected middle-layer feed-forward activations at the subject could recover the correct object prediction. The rest of the recipient computation was still available to use the restored information. Comparisons of corruption methods and output metrics~\citep{zhang2024patching} found that the apparent importance of a site could change with either choice. A recovered prediction shows that the patched activation was sufficient for recovery in conjunction with the remaining computation under the chosen corruption, recipient state, and scoring criterion.

\noindent\textbf{Counterfactual Tests of Specificity.}
Counterfactual replacements~\citep{shi2026correct,huang-etal-2024-ravel} selectively change a decodable attribute in a representation and test which predictions change or remain stable, revealing which decisions depend on that attribute. After Claude read a Spanish passage, a Jacobian-lens intervention~\citep{gurnee2026verbalizable} replaced the language-related component in a selected subspace with its French counterpart. The model answered ``Bonjour'' instead of ``Hola'' when asked how to greet someone in the passage's language, yet still continued the passage in Spanish. The explicit judgment and the language of ordinary continuation depended differently on the same readable attribute. Amnesic probing~\citep{elazar2021amnesic} tests the effect of removing readable information. Causal abstraction~\citep{geiger2025causal} compares the consequences of interventions on a proposed high-level variable and its low-level encoding, and Distributed Alignment Search~\citep{geiger2024das} learns coordinates on which to make that comparison. The resolving attribute-value entanglements in language models (RAVEL) benchmark~\citep{huang-etal-2024-ravel} scores both the attribute intended to change and others predicted to remain fixed. Swapping a city's country, for example, should change the country answer while preserving its separately queried language. Applying the country swap to cities held out during fitting and querying both country and language tests whether the intervention remains selective on new examples.

\noindent\textbf{Directed Interventions and Controllability.}
Directed intervention studies~\citep{turner2023steering,rimsky2024steering,de2021editing} specify the behavioral change expected from an internal modification, such as a shift toward moves that are legal under an altered board representation. In Othello-GPT~\citep{li2022emergent}, a probe recovers the board configuration from a move history, and a targeted state change shifts next-move predictions toward moves legal on the modified board. The game rules supply the expected effect independently of the probe. Interventions on refusal directions~\citep{arditi2024refusal}, inference-time intervention (ITI) on truthfulness-related directions~\citep{li2023inference}, and factual weight edits~\citep{meng2022locating,meng2022mass} test whether the selected target influences the corresponding behavior. In open-ended tasks, a positive mean effect~\citep{da2025steering,li2026analysing} can coexist with reversals across inputs or layers. The size and direction of the effect on individual held-out inputs reveal whether control generalizes or reverses across cases. Changes to unrelated behaviors measure its side effects.

\noindent\textbf{Matched Controls and Explanatory Faithfulness.}
Tests of explanatory faithfulness~\citep{shi2024hypothesis,ameisen2025tracing} ask whether a proposed mechanism produced the original response, since an intervention can also change the output by activating a previously unused pathway. Subspace-patching experiments~\citep{makelov2024subspace} changed factual and indirect-object predictions by recruiting a previously dormant parallel pathway. Editing sites~\citep{hase2023does} and generated accounts of reasoning~\citep{turpin2023language} can likewise omit processes that mattered to the original answer. In a state-capital example, an intervention on Texas- and California-related features~\citep{lindsey2025biology} shifted the output from Austin to Sacramento. Its agreement with the proposed mechanism is more informative when the route also carries the predicted signal on unmodified examples and when the same account explains fresh prompts. Estimating how often a proposed mechanism explains the original responses requires counting every example examined, including those for which tracing recovered no interpretable circuit.

\LKTakeaway{Changing an internal state can make an LFM behave as a proposed mechanism predicts. Establishing that the mechanism also explains the original answer requires tracing the route the unmodified LFM used.}

\FloatBarrier

\section{Elicitation and Control of Latent Knowledge}
\label{sec:manifestation}

\begin{figure}[!t]
\centering
\includegraphics[width=\linewidth]{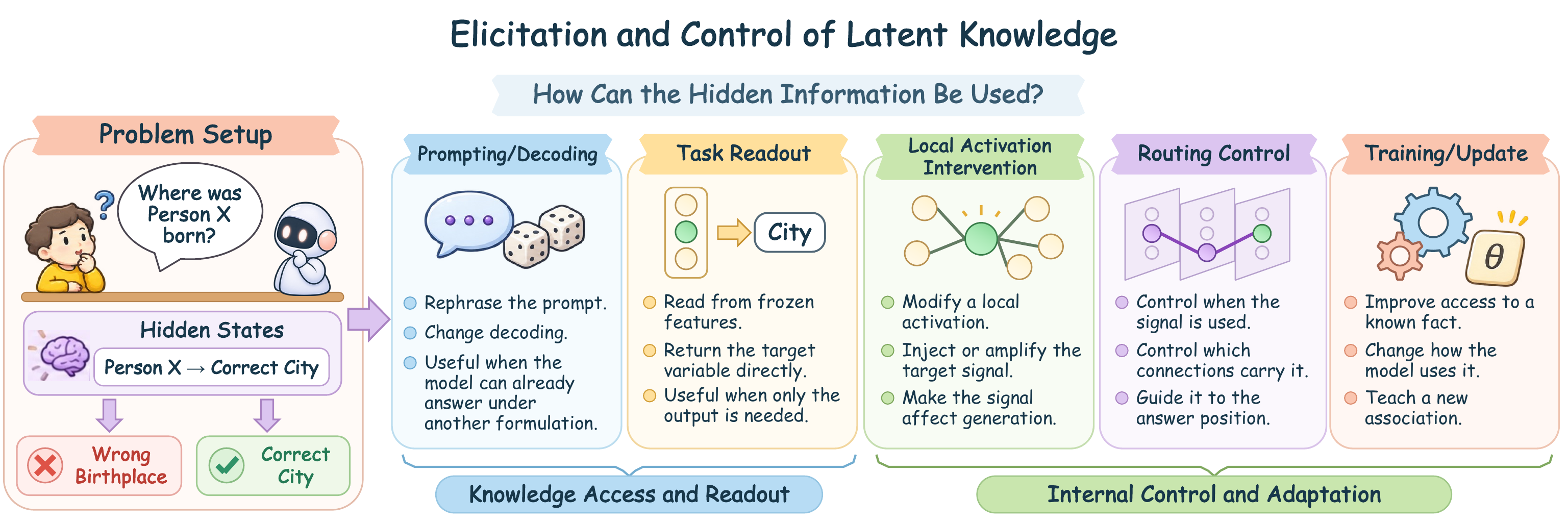}
\caption{\textbf{Elicitation and control of latent knowledge.} The birthplace example compares five ways to change factual recall after the original response fails. Prompting and decoding modify access conditions, task readouts extract information from frozen representations, local activation interventions modify internal signals, and routing control regulates their propagation through the model. Training updates can improve access to existing knowledge, reorganize its use, or introduce new associations.}
\label{fig:4_overall}
\end{figure}

A readout~\citep{mallen2023eliciting,orgad2025llms} may recover the correct birthplace from an LFM that gives the wrong answer (Section~\ref{sec:discovery}). Putting that information to use requires deciding who will produce the answer. A new prompt or decoding rule~\citep{jiang2020can,chuang2024dola} can improve the LFM's own response (Section~\ref{subsec:elicitation-interface}). An application can instead take its answer from a readout trained on frozen features~\citep{yang2021superb} (Section~\ref{subsec:elicitation-readout}). To change how the original computation uses a signal, one can intervene on a local activation~\citep{li2023inference} (Section~\ref{subsec:elicitation-local}) or control where and when the signal propagates~\citep{shi2026tracerouter} (Section~\ref{subsec:elicitation-routing}). Finally, training~\citep{wei2021finetuned,meng2022mass} can change what remains available on future inputs, including by supplying knowledge the earlier checkpoint had yet to learn (Section~\ref{subsec:elicitation-learning}). Figure~\ref{fig:4_overall} and Table~\ref{tab:4-control} compare these approaches by the information each supplies, the system that uses it, and the effect on other capabilities.

\subsection{Eliciting Knowledge through Prompting and Decoding}
\label{subsec:elicitation-interface}

Prompt comparisons~\citep{li2025knowledge,shi2026correct} diagnose variation in recall (Section~\ref{sec:behavior}). Elicitation asks whether a chosen procedure improves access on new items. Reformulating a prompt~\citep{elazar2021consistency} can preserve the available clues, whereas demonstrations, retrieval, or feedback~\citep{wei2023largericl,wang2026evicast,shinn2023reflexion} can supply new information. With the input fixed, decoding and search~\citep{leng2024vcd,snell2025compute} can still change which candidates are generated and which is selected (Table~\ref{tab:4-control}).

\begin{table}[!t]
% Input inside each table so all font, colour and spacing changes stay local.
\centering
\captionsetup{position=top,skip=6pt}
\ifPDFTeX\fontencoding{T1}\fontfamily{qtm}\selectfont\fi
\footnotesize
\arrayrulecolor{black}
\setlength{\extrarowheight}{0pt}
\setlength{\aboverulesep}{0pt}
\setlength{\belowrulesep}{0pt}
\setlength{\heavyrulewidth}{0.65pt}
\setlength{\lightrulewidth}{0.37pt}
% Both heading rows are 12 pt high, with their midpoint 2 pt above the baseline.
\newcommand{\lkhead}[1]{%
  \raisebox{0.4pt}[8.4pt][3.6pt]{\fontsize{8pt}{10pt}\selectfont\bfseries #1}}
\newcommand{\lkref}[1]{\nobreak\hspace{1.5pt}{\scriptsize\cite{#1}}}
\newcommand{\lkbandrow}[2]{%
  \rowcolor[gray]{0.925}\multicolumn{#1}{l}{%
    \raisebox{\dimexpr 2pt-\height/2+\depth/2\relax}[8pt][4pt]{%
      \fontsize{8pt}{10pt}\selectfont\bfseries\itshape #2}}\\}
\newcommand{\lkband}[2]{\midrule\lkbandrow{#1}{#2}}
\let\lkdashband\lkband

\caption[Elicitation and control of latent knowledge]{\textbf{Elicitation and control of latent knowledge.} Each claim applies to the tested interface. Prompts, examples, tool outputs, and labels may supply new information. A deployment entry of ``None'' permits extra inference steps or tool calls.}
\label{tab:4-control}
\fontsize{8pt}{10pt}\selectfont
\renewcommand{\arraystretch}{1.02}
\setlength{\tabcolsep}{1.7pt}
\begin{tabular*}{\linewidth}{@{\extracolsep{\fill}}llllll@{}}
\toprule
\lkhead{Method} & \lkhead{Target} & \lkhead{Carrier/interface} & \lkhead{Operation and supported claim} & \lkhead{Deployment} & \lkhead{Weights} \\
\lkband{6}{Prompting and Decoding}
\rowcolor[gray]{0.972} Few-shot CoT\lkref{wei2022chain} & Reasoning steps & Input context & Worked examples elicit multistep solutions & None & Frozen \\
Zero-shot CoT\lkref{kojima2022large} & Reasoning steps & Input context & A stepwise cue improves reasoning & None & Frozen \\
\rowcolor[gray]{0.972} ReAct (prompting)\lkref{yao2023react} & Agent decisions & Agent context & Tool feedback guides later actions & None & Frozen \\
Self-consistency\lkref{wang2022self} & Final answers & Answer samples & Voting recovers answers across paths & None & Frozen \\
\rowcolor[gray]{0.972} Tree of Thoughts\lkref{yao2023tree} & Reasoning steps & Reasoning tree & Search recovers missed solutions & None & Frozen \\
DoLa\lkref{chuang2024dola} & Factual answers & Output logits & Layer contrasts improve factual decoding & None & Frozen \\
\rowcolor[gray]{0.972} VCD\lkref{leng2024vcd} & Visual grounding & Output logits & View contrasts reduce hallucinations & None & Frozen \\
GPT-3 ICL\lkref{brown2020language} & Task responses & Input context & In-context examples guide answers & None & Frozen \\
\rowcolor[gray]{0.972} Reflexion\lkref{shinn2023reflexion} & Agent decisions & Agent memory & Stored feedback improves later attempts & Reflection memory & Frozen \\
PRM reranking\lkref{lightman2024verify} & Math reasoning & Reasoning traces & Step scores select better sampled solutions & Verifier & Frozen \\
\rowcolor[gray]{0.972} CAMEL\lkref{li2023camel} & Agent decisions & Agent context & Roles and partner replies guide solutions & None & Frozen \\
\lkdashband{6}{Task Readouts and Representation Analysis}
SUPERB (frozen)\lkref{yang2021superb} & Speech properties & Speech features & Trained heads read speech attributes & Task head & Frozen \\
\rowcolor[gray]{0.972} DNA\lkref{dou2026dna} & Image forgery & Visual neurons & A trained head reads forgery cues & Units + head & Frozen \\
V-FIND\lkref{kan2026v} & Video forgery & Video subspace & A fitted detector reads video forgery cues & Subspace + head & Frozen \\
\rowcolor[gray]{0.972} ContractLens\lkref{miao2026contractlens} & Contract risk & Code neurons & A trained head reads contract risk & Units + classifier & Frozen \\
LAKE\lkref{li2026latent} & Visual anomalies & Selected units & Feature deviations flag anomalies & Units + reference & Frozen \\
\rowcolor[gray]{0.972} HSA\lkref{guo2026hub} & Cross-modal pairs & Shared subspace & Hub pairs enable retrieval without direct pairs & Spectral maps & Frozen \\
PRAM\lkref{chen2026pramactivatinglatentmultimodal} & Part matches & Part embeddings & Pivot pairs align parts across modalities & Partwise maps & Frozen \\
\rowcolor[gray]{0.972} Logit Lens\lkref{nostalgebraist2020logitlens} & Token predictions & Layer $\rightarrow$ vocab. & Projection reveals interim token preferences & None & Frozen \\
Tuned Lens\lkref{belrose2023eliciting} & Token predictions & Layer $\rightarrow$ vocab. & Calibrated states predict final token scores & Affine maps & Frozen \\
\rowcolor[gray]{0.972} Patchscopes\lkref{ghandeharioun2024patchscopes} & Entity attributes & State $\rightarrow$ decoder & Identity prompts decode patched states & Source activation & Frozen \\
DINOv3-IML\lkref{bui2026dinov3} & Edited pixels & Patch features & Mask labels teach patch-level localization & LoRA + decoder & Frozen \\
\lkband{6}{Activation Control and Factual Editing}
\rowcolor[gray]{0.972} ActAdd\lkref{turner2023steering} & Text attributes & Residual stream & Prompt directions steer generated content & Activation offset & Frozen \\
CAA\lkref{rimsky2024steering} & Behavioral traits & Residual stream & Paired contrasts steer behavior & Steering vector & Frozen \\
\rowcolor[gray]{0.972} ITI\lkref{li2023inference} & Truthfulness & Attention heads & Labeled steering improves truthfulness & Head directions & Frozen \\
LoReFT\lkref{wu2024reft} & Task responses & Hidden subspace & Low-rank edits adapt task behavior & Low-rank map & Frozen \\
\rowcolor[gray]{0.972} Causal tracing\lkref{meng2022locating} & Known fact & Hidden states & Clean states restore disrupted recall & Clean activation & Frozen \\
ROME\lkref{meng2022locating} & Single fact & MLP weights & Rank-one edits write supplied associations & Edited weights & Edited \\
\rowcolor[gray]{0.972} MEMIT\lkref{meng2022mass} & Multiple facts & MLP weights & Batch edits write supplied associations & Edited weights & Edited \\
RepE (steering)\lkref{zou2023representation} & Concepts & Hidden states & Example-derived directions steer concepts & Concept direction & Frozen \\
\rowcolor[gray]{0.972} Refusal ablation\lkref{arditi2024refusal} & Refusal & Residual stream & Direction ablation weakens refusal & Refusal direction & Frozen \\
LEACE\lkref{belrose2023leace} & Labeled concept & Hidden states & Erasure blocks linear concept readout & Affine map & Frozen \\
\rowcolor[gray]{0.972} TruthX\lkref{zhang-etal-2024-truthx} & Truthfulness & Truth subspace & Truth editing improves factual accuracy & Autoencoder + vector & Frozen \\
GLP\lkref{luo2026learning} & Edited states & Residual stream & A learned prior improves steered fluency & Diffusion prior & Frozen \\
\rowcolor[gray]{0.972} TraceRouter\lkref{shi2026tracerouter} & Safety behavior & Cross-layer paths & Masking paths reduces harmful responses & Path mask & Frozen \\
EmoRSS\lkref{miao2026emorss} & Refusal & Refusal subspace & Correcting the shift restores benign answers & Shift vector & Frozen \\
\rowcolor[gray]{0.972} SafeNexus\lkref{yu2026safenexus} & Safety behavior & Shared neurons & Scaling shared units strengthens refusal & Neuron selection & Frozen \\
\lkdashband{6}{Training-Based Control}
FLAN\lkref{wei2021finetuned} & Task instructions & Language model & Instruction tuning helps on unseen tasks & Tuned weights & Tuned \\
\rowcolor[gray]{0.972} Circuit Breakers\lkref{zou2024circuitbreakers} & Safety behavior & Hidden states & Rerouting reduces harmful completions & LoRA adapters & Frozen \\
Safety-kernel LoRA\lkref{xie2026safety} & Safety behavior & FFN units & Shared-unit tuning aids multilingual safety & LoRA adapters & Frozen \\
\rowcolor[gray]{0.972} DSA\lkref{xie2026no} & Refusal behavior & Refusal neurons & Training under disruption sustains refusal & Tuned FFNs & Tuned \\
DRAA\lkref{li2026moving} & Preferences & Unlocked routes & Tuning recruits backup refusal routes & Masked LoRA & Frozen \\
\rowcolor[gray]{0.972} ACTR\lkref{zhang2026actr} & Safety judgments & Reasoning units & Rewards align reasoning and answer safety & Tuned weights & Tuned \\
InstructGPT\lkref{ouyang2022training} & Preferred answers & Policy & Feedback favors higher-rated answers & Policy weights & Tuned \\
\rowcolor[gray]{0.972} DPO\lkref{rafailov2023direct} & Preferred answers & Policy & Preference training favors chosen answers & Policy weights & Tuned \\
ReasonMaxxer\lkref{akgul2026rethinking} & Reasoning steps & Uncertain tokens & Verified rollouts guide sparse tuning & LoRA adapters & Frozen \\
\bottomrule
\end{tabular*}
\end{table}

\noindent\textbf{Prompt Reformulation.}
Prompt reformulation and analogical prompting~\citep{petroni2019language,jiang2020can,liu2023pre,white2023prompt,miao2026emorss,webb2023emergent,yasunaga2024large,sourati2024arn,wu2024reasoning} can help an LFM apply prior knowledge to a new problem by changing how the question is phrased or cueing a familiar relation. The comparison on LAMA \citep{petroni2019language}  in Section~\ref{sec:behavior} showed why the choice of a template matters. To turn this observation into an elicitation method, prompt mining~\citep{jiang2020can} uses other examples of the relation to select formulations for new cases. Analogical reasoning tests~\citep{webb2023emergent} examine whether an LFM can apply a familiar relation to a different problem. Analogical prompting~\citep{yasunaga2024large} asks the model to generate its own relevant examples before solving the target. Narrative analogy benchmarks~\citep{sourati2024arn} and counterfactual task variants~\citep{wu2024reasoning} help separate sensitivity to the relation from reliance on familiar surface cues.
For a birthplace, replacing a direct question with a sentence completion~\citep{petroni2019language} can preserve the available clues. Adding a country narrows the possible answers, while changing emotional tone~\citep{miao2026emorss} can affect willingness to respond. Prompting surveys~\citep{liu2023pre,white2023prompt} describe ways to construct alternatives. If a formulation selected on one set of facts improves recall on held-out facts without supplying additional clues, its benefit generalizes beyond the questions used to select it.

\noindent\textbf{Demonstrations and Retrieved Evidence.}
Task demonstrations and retrieved passages~\citep{brown2020language,wei2022chain,chu2024navigate,min2022demonstrations,wei2023largericl,wang2023label,olsson2022context,hendel2023context,todd2024function,wang2026evicast} can cue prior knowledge or supply a missing label mapping, solution procedure, or fact. Such in-context learning (ICL)~\citep{brown2020language} can draw on prompt examples without updating the model weights. Random-label experiments~\citep{min2022demonstrations} found little loss across 12 models on the classification and multiple-choice tasks tested. Experiments with consistently reversed or arbitrary labels~\citep{wei2023largericl} found that some larger models could learn the new mapping. A sentiment classifier can therefore recognize a favorable review from prior learning while learning from the examples which symbol denotes it today. Analyses of label words~\citep{wang2023label}, induction heads~\citep{olsson2022context}, task vectors~\citep{hendel2023context}, and function vectors~\citep{todd2024function} trace how such context influences predictions. Retrieval studies~\citep{wang2026evicast} face a related attribution problem. Comparing a biography that names the city of birth with a version that omits the city and an unrelated passage tests how much correct recall depends on the location information supplied by retrieval.

\noindent\textbf{Feedback in Multi-Turn Interaction.}
Feedback in a multi-turn interaction~\citep{shinn2023reflexion,wang2024survey,wu2023autogen,li2023camel,larraz2026human} can prompt an LFM to reconsider what it already knows or supply new evidence through a tool observation or another participant's reply. ReAct~\citep{yao2023react} interleaves reasoning and acting so that each new observation can inform the next step, while Reflexion~\citep{shinn2023reflexion} makes feedback on past attempts available in later ones. A controlled reconstruction of an industrial discovery~\citep{larraz2026human} found that human-provided analogies helped an LFM reason from historical documents. The analogy itself supplied a relation across domains, so success with such guidance leaves open whether the model could have selected the relation unaided. In multi-agent interactions~\citep{wang2024survey,wu2023autogen}, including the role-playing CAMEL framework~\citep{li2023camel}, a partner's clue can also elicit prior knowledge, so explaining a correction requires identifying what the partner supplied and what the recipient retrieved in response.

\noindent\textbf{Token Selection during Decoding.}
Decoding rules~\citep{chuang2024dola,su2025activation} govern how an LFM selects among candidate tokens and can therefore change its answer to a fixed prompt. A correct city may already receive appreciable probability yet lose to a more common one. Nucleus sampling~\citep{holtzman2019curious} provides a general decoding baseline. Truncating the low-probability tail reduced degeneration in the settings studied. Decoding by contrasting layers (DoLa)~\citep{chuang2024dola} addresses factuality more directly by contrasting vocabulary predictions from earlier and later layers. Visual contrastive decoding (VCD)~\citep{leng2024vcd} compares the original image with a distorted copy. If both inputs prompt the mention of a plate, the contrast can reduce the influence of that prior. Cross-layer contrastive decoding~\citep{chuang2024dola} requires additional vocabulary projections, whereas visual contrastive decoding~\citep{leng2024vcd} requires an extra forward pass on the perturbed image.

\noindent\textbf{Trajectory Sampling and Search.}
Inference-time sampling and search~\citep{wang2022self,yao2023tree,besta2024graph,xiang2026atomthink,niu2026does,lightman2024verify,snell2025compute,turpin2023language,zhang2026actr} can raise the chance of a correct answer by generating more promising candidates or selecting a better answer from those already available. Self-consistency~\citep{wang2022self} samples several reasoning trajectories and aggregates their final answers. Tree of Thoughts~\citep{yao2023tree} and Graph of Thoughts~\citep{besta2024graph} evaluate, revisit, or combine intermediate candidates, and AtomThink~\citep{xiang2026atomthink} applies stepwise search to multimodal reasoning. Explicit reasoning~\citep{niu2026does} has also narrowed some gaps between understanding and generation in unified multimodal models. A verifier can score a completed solution or assign scores to intermediate steps. On a subset of the MATH competition mathematics benchmark~\citep{hendrycks2021measuring}, a process reward model (PRM)~\citep{lightman2024verify} trained with step-level judgments selected better solutions from sampled candidates than one trained on final outcomes. That improvement belongs to the selector at a given sample budget. Adaptive search~\citep{snell2025compute} can also change the candidates themselves, at the cost of verifier calls and generation tokens. Even when search selects the correct answer, the faithfulness of the explanation~\citep{turpin2023language} and the agreement between reasoning and the final safety judgment, as evaluated by aligning cross-lingual thoughts and responses (ACTR)~\citep{zhang2026actr}, each require a separate test (Section~\ref{subsec:reliability}).

\LKTakeaway{Demonstrations~\citep{min2022demonstrations,wei2023largericl} can help an LFM express a familiar category or teach it a new label convention for the current task. Changing the labels while keeping the examples fixed helps identify which effect explains the gain.}

\begin{figure}[!t]
\centering
\includegraphics[width=\linewidth]{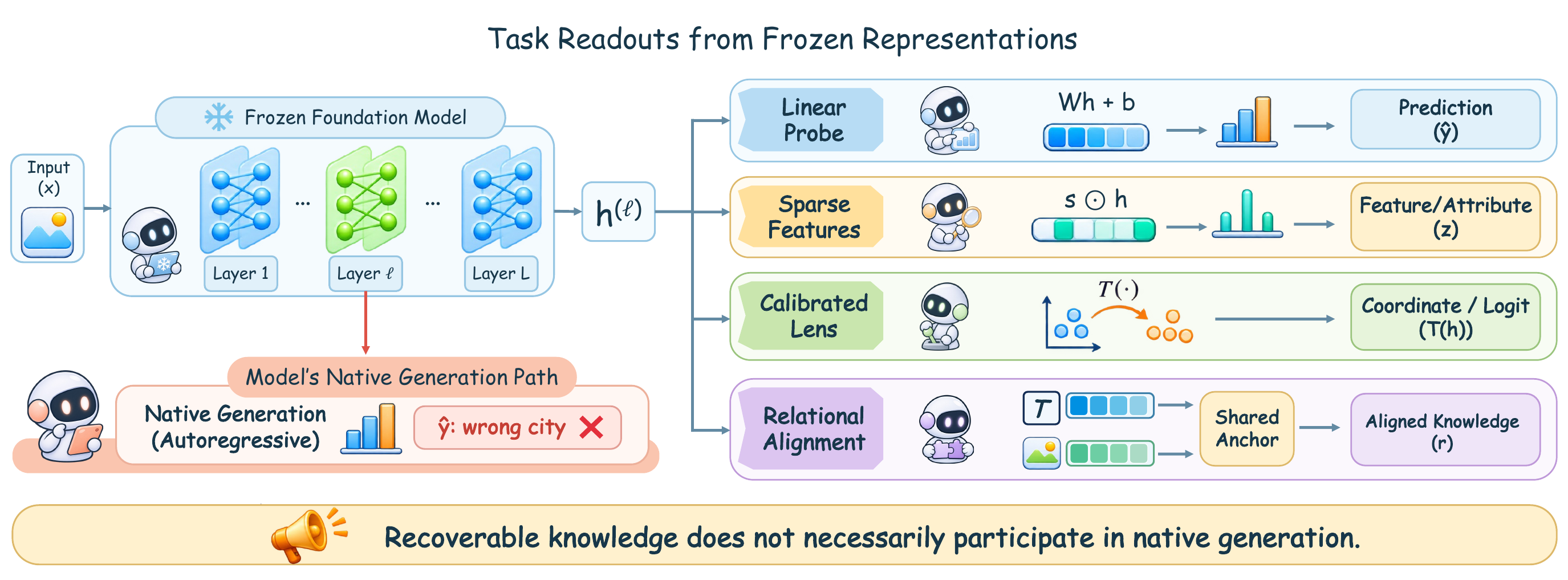}
\caption{\textbf{Task readouts from frozen representations.} For input $x$, $h^{(\ell)}$ is the hidden state at layer $\ell$ of $L$ layers, abbreviated $h$ in the readouts. The linear probe predicts an answer $\hat y$ using weights $W$ and bias $b$. Sparse weights $s$ select features $z$ by elementwise multiplication ($\odot$), a calibrated map $T$ produces a coordinate or logit, and shared anchors yield an aligned representation $r$. The native answer and the probe prediction can differ even though both use the same hidden state.}
\label{fig:4_2}
\end{figure}

\subsection{Building Task Readouts for Frozen Representations}
\label{subsec:elicitation-readout}

Section~\ref{sec:readout} examined what an external probe~\citep{conneau2018cramsinglevectorprobing} can recover. Here the readout itself~\citep{yang2021superb,guo2026hub} produces an application's prediction or retrieval ranking. The four approaches below differ in what they extract from frozen features and what labels, coordinate mappings, or paired examples they need. These distinctions identify what must be learned and deployed alongside the encoder (Table~\ref{tab:4-control}, Figure~\ref{fig:4_2}).

\noindent\textbf{Lightweight Prediction Heads.}
A lightweight prediction head~\citep{alain2016understanding,conneau2018cramsinglevectorprobing,el2024probing,zhai2026foundation,orgad2025llms,jiao2026llm,hewitt2019designing,voita2020information,pimentel2020information} learns to map the representations from one layer of a frozen encoder to a task-specific class, score, or other prediction. In the speech processing universal performance benchmark (SUPERB)~\citep{yang2021superb}, the same recording can support phoneme recognition or speaker identification. The targets differ, so each task supplies its own labels and head. Visual readouts~\citep{el2024probing,zhai2026foundation} can predict depth or an anomaly score. The DINOv3 image-manipulation localizer~\citep{simeoni2025dinov3,bui2026dinov3} also trains low-rank adaptation (LoRA)~\citep{hu2021lora} modules inside the otherwise frozen backbone. Language-model readouts~\citep{azaria2023internal,orgad2025llms,jiao2026llm} assess properties of statements, responses, or requests. Because even a linear head can learn a decision boundary from labels, the controls~\citep{hewitt2019designing,voita2020information} in Section~\ref{sec:readout} examine how many labels it needs and whether that boundary generalizes to new inputs.

\noindent\textbf{Sparse Feature Readouts.}
Sparse readouts~\citep{gurnee2023finding,yun2021dictionary,huben2024sparse,li2026latent,dou2026dna,kan2026v,miao2026contractlens} test how well a small set of selected neurons or learned features can support a prediction on its own. For example, a forgery detector can be tested on images from a new generator while its selected features remain fixed. Its inputs may be native neurons~\citep{gurnee2023finding} or features~\citep{huben2024sparse} learned by dictionary methods~\citep{yun2021dictionary} and sparse autoencoders. Latent anomaly knowledge excavation (LAKE)~\citep{li2026latent} uses a few normal examples to select anomaly-sensitive units and establish a reference for normality. The discriminative neural anchors (DNA) framework~\citep{dou2026dna} combines activation differences, probe weights, and gradients to select image-forgery signals and tests them on unseen generators. Video forgery-intrinsic neuron discovery (V-FIND)~\citep{kan2026v} constructs a forensic subspace from anchor neurons that distinguish real and generated videos, while ContractLens~\citep{miao2026contractlens} uses selected activations from a frozen language model to identify malicious smart contracts. Labels used to select features count toward the supervision budget. Fixing the features used for forgery detection before testing on an unseen generator reveals whether those features remain informative when the data source changes.

\noindent\textbf{Calibration of Readout Coordinates.}
Readout calibration~\citep{belrose2023eliciting,ghandeharioun2024patchscopes,park2023linear,burns2022discovering,zhang-etal-2024-truthx} can improve predictions from the same hidden state by adjusting the mapping from intermediate representations to task outputs. From the interfaces introduced in Section~\ref{sec:readout}, an application can choose among the original output map in the Logit Lens~\citep{nostalgebraist2020logitlens}, a layer-specific map fitted to the LFM's output distributions in the Tuned Lens~\citep{belrose2023eliciting}, and an interpretation generated in a chosen target context in Patchscopes. The first two return vocabulary predictions. Patchscopes~\citep{ghandeharioun2024patchscopes} can instead ask the receiving model to express one specified attribute of the transplanted state. Linear representation theory~\citep{park2023linear} describes when an attribute can admit a linear direction. If the target direction is learned from consistency constraints, as in CCS~\citep{burns2022discovering}, its meaning still needs to be checked against independent labels. A gain from either calibration or direction selection belongs to the resulting readout. Methods such as TruthX~\citep{zhang-etal-2024-truthx} also edit the hidden states used for generation, so their evaluation must distinguish readout quality from changes to the LFM's own answers (Section~\ref{subsec:elicitation-local}).

\noindent\textbf{Recovery of Relational Structure.}
Relational readouts~\citep{chen2026pramactivatinglatentmultimodal,hernandez2024linearity,merullo2024language,marks2023geometry,gurnee2024language,wu2025semantic} use correspondences between representations to test whether two items share a specified relation or to retrieve a matching item. Hub-spectral activation (HSA)~\citep{guo2026hub}, for example, aligns representations without direct pairs between two target modalities. Each modality is paired with a common third modality, and HSA uses second-order statistics from these pairs to estimate shared spectral directions. Across 19 retrieval relations evaluated with ImageBind~\citep{girdhar2023imagebind} and LanguageBind~\citep{zhu2024languagebind}, the share of queries with a match in the top ten, averaged over both retrieval directions (Recall@10)~\citep{guo2026hub}, rose from 18.27\% to 31.15\%. The result measures retrieval under indirect supervision. Partwise reasoning across modalities (PRAM \citep{chen2026pramactivatinglatentmultimodal}) applies the same pivot principle to parts of an input. Studies of affine relations~\citep{hernandez2024linearity,merullo2024language}, geometric structure~\citep{marks2023geometry,gurnee2024language}, and semantic hubs~\citep{wu2025semantic} provide complementary descriptions of how representations encode relationships. As Figure~\ref{fig:4_2} illustrates, pairing each target modality with a common hub can align the two modalities for retrieval even without direct training pairs between them.

\begin{figure}[!t]
\centering
\includegraphics[width=\linewidth]{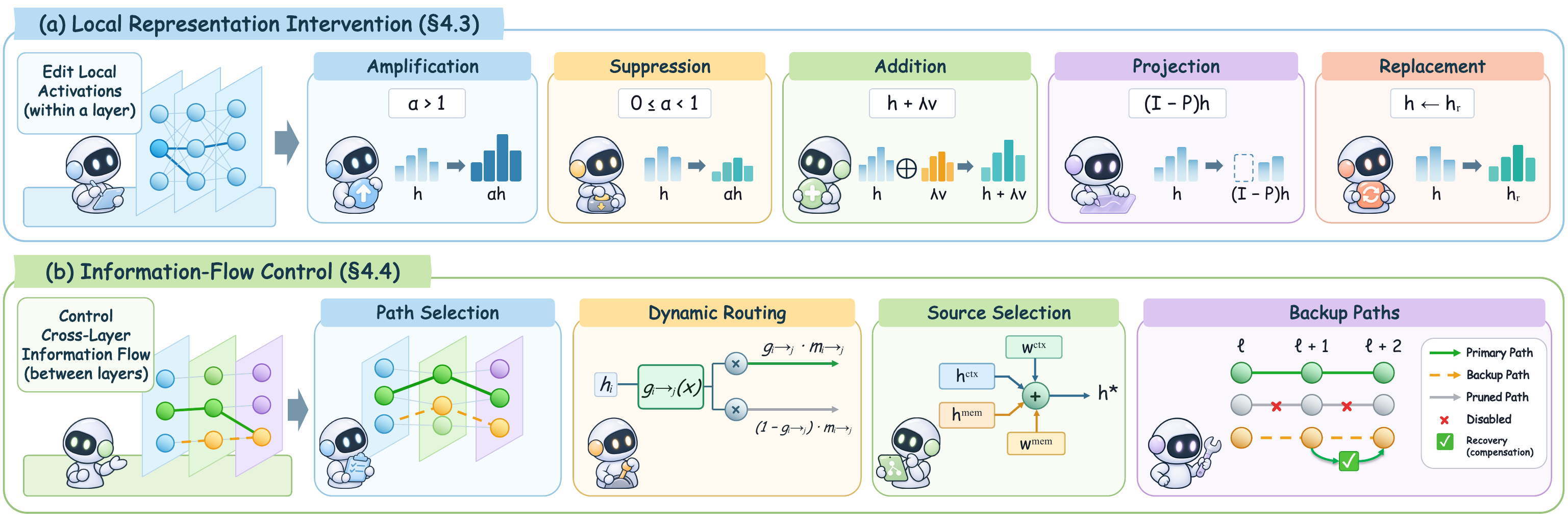}
\caption{\textbf{Local representation intervention and information-flow control.}
(a) A local intervention scales a hidden state $h$ by $\alpha$, adds a direction $v$ with strength $\lambda$, removes a subspace with $I-P$ ($I$ is the identity and $P$ projects onto the removed subspace), or substitutes a reference state $h_r$.
(b) For input $x$, the gate $g_{i\to j}(x)$ controls the message $m_{i\to j}$ from site $i$, with state $h_i$, to site $j$. The context and memory states $h^{\mathrm{ctx}}$ and $h^{\mathrm{mem}}$ are combined with weights $w^{\mathrm{ctx}}$ and $w^{\mathrm{mem}}$ to form $h^*$. Consecutive layer indices begin at $\ell$. A cross marks a disabled path and a check mark indicates recovery through a backup path.}
\label{fig:4-3_4-4}
\end{figure}

\noindent\textbf{Contributions of Pretraining and Readout Supervision.}
The performance of task readouts trained on frozen representations~\citep{alain2016understanding,ravichander2021probing,elazar2021amnesic,dou2026dna,guo2026hub,lksurvey2x12} reflects both the information the encoder retained and what the readout learned from supervision. Control tasks assigning random labels to word types showed that some probes on ELMo~\citep{hewitt2019designing} could also learn an arbitrary mapping. A high score on linguistic labels alone then says little about how much of the decision boundary came from supervision. The same issue takes different forms in other modalities. DNA~\citep{dou2026dna} measures how well selected forgery features travel to unseen generators, whereas HSA~\citep{guo2026hub} measures the cross-modal relation recoverable through training pairs with a shared hub. The distillation-guided gradient surgery network (DGS-Net)~\citep{lksurvey2x12} uses a frozen contrastive language--image pretraining (CLIP \citep{radford2021learning}) encoder to guide detector fine-tuning. Its adapted detector therefore measures what supervision and the visual prior achieve together. Recovering an attribute on held-out items shows that the representations and supervision suffice for the readout, while an intervention~\citep{elazar2021amnesic} can test whether the original LFM used that attribute to answer.

\LKTakeaway{A readout fitted to frozen representations~\citep{guo2026hub,chen2026pramactivatinglatentmultimodal} can recover relations that the original interface leaves inaccessible. Its performance reflects both the information in those representations and the supervision used to fit the readout.}

\subsection{Intervening on Neurons, Features, and Subspaces}
\label{subsec:elicitation-local}

Local interventions~\citep{dai2022knowledge,turner2023steering,zhang2024patching} change an activation inside the computation producing the answer (Table~\ref{tab:4-control}, Figure~\ref{fig:4-3_4-4}(a)). Scaling adjusts a response already present, while adding a direction or replacing a state can supply information from another input. AxBench~\citep{wu2025axbench} found that simple directions, including the difference between class means, detected concepts well on the Gemma~2 models~\citep{team2024gemma} with 2 and 9 billion parameters. Prompting gave the strongest control over generation among the existing methods compared. Other steering studies~\citep{da2025steering,li2026analysing} examine how this comparison depends on generation length and prompt format.

\noindent\textbf{Activation Amplification.}
Activation amplification~\citep{dai2022knowledge,wang2022finding,tang2025enhancing,liu2025relation,yu2026safenexus,zhao2026discovering,ren2026imitating,wang2026strengthening,stoehr2024activation,durmus2024steering} increases the magnitude of a selected response while preserving its sign, making it possible to test how strengthening an existing signal affects the output. At layer $\ell$, the original activation vector $h^{(\ell)}$ becomes $\tilde{h}^{(\ell)}=\alpha\odot h^{(\ell)}$, where $\odot$ denotes elementwise multiplication. The scale factor $\alpha_i$ for coordinate $i$ exceeds one on selected coordinates and equals one elsewhere, so a zero response remains zero. Amplification studies of factual recall, skills, reasoning, and relations and corresponding studies of safety, emotion, visual evidence, and multilingual features test how strengthened activations change behavior. Feature-steering experiments in Claude 3 Sonnet~\citep{durmus2024steering} found that amplifying a feature associated with gender-bias awareness increased both gender- and age-bias scores on the bias benchmark for question answering~\citep{parrish2022bbq} (BBQ). The feature's name captured only part of its behavioral effect. Varying the coefficient across matched target and control inputs identifies strengths at which recall improves, and unrelated predictions remain stable. Learning the amplification coefficient~\citep{stoehr2024activation} incurs an estimation cost that should be reported alongside target gains and changes in unrelated behaviors.

\noindent\textbf{Activation Suppression.}
Activation suppression~\citep{gao2025h,hiraoka2025repetition,zhao2026discovering,hua2025steering,park2026asguard,elhage2022toy,huben2024sparse,templeton2026scaling} weakens selected neurons or features to test when downstream behavior depends on their responses. For example, a coefficient of $0$ removes the response at that site, while a coefficient of $0.5$ halves it. More generally, $0\leq\alpha_i<1$ attenuates the response. A negative coefficient reverses its sign and scales its magnitude by $|\alpha_i|$, introducing a distinct manipulation. Suppression experiments on factual hallucinations~\citep{gao2025h}, repetition~\citep{hiraoka2025repetition}, emotional expression in audio~\citep{zhao2026discovering}, and visual object hallucinations~\citep{hua2025steering} test the effects of attenuating selected activations. Activation-scaling guard (ASGuard)~\citep{park2026asguard} uses learned scaling to stabilize refusal behavior. A neuron~\citep{elhage2022toy} may participate in several features, motivating interventions on decomposed features~\citep{huben2024sparse} as well as on native coordinates. Measuring ordinary tasks that rely on the same units reveals collateral effects. A nearly unchanged answer after suppression can reflect downstream compensation~\citep{mcgrath2023hydra,rushing2024explorations} even when the attenuated signal contributed to the original computation.

\noindent\textbf{Additive Direction Steering.}
Additive steering~\citep{li2023inference,goral2025depth,jiang2026global,pokharel2026cross,li2026analysing,li2026cast,chen2025modality,shnaidman2025activation,gao2026cylindrical,luo2026learning} guides generation by adding a vector $\lambda v$ to the current activation, giving $\tilde{h}^{(\ell)}=h^{(\ell)}+\lambda v$. The vector $v$ specifies the steering direction and the scalar $\lambda$ its signed strength. This update can inject a signal even when the original projection onto $v$ is zero. The direction's source determines what external information enters the computation. Activation addition (ActAdd)~\citep{turner2023steering}, contrastive activation addition (CAA)~\citep{rimsky2024steering}, and representation engineering (RepE)~\citep{zou2023representation} derive directions from contrasting inputs or concept examples. Task and function vectors~\citep{hendel2023context,todd2024function} draw on demonstrations, while preference supervision~\citep{cao2024personalized} and sparsity constraints~\citep{bounhar2026yapo} shape other learned vectors. Head-level steering~\citep{li2023inference} acts at selected attention heads. Other steering methods~\citep{goral2025depth,pokharel2026cross,chen2025modality,shnaidman2025activation} distribute interventions across layers, languages, modalities, or diffusion steps. The cylindrical representation hypothesis~\citep{gao2026cylindrical} links variation in steering strength across inputs to their position around a concept axis. A generative latent prior (GLP)~\citep{luo2026learning} fitted to activations improved the fluency of steered outputs by constraining the intervention with a learned prior. A behavioral gain establishes that downstream computation can use the injected direction. Measuring the activation before injection tests whether the input itself elicited the signal that downstream computation can use after steering.

\noindent\textbf{Subspace Projection and Local Rewriting.}
Subspace interventions~\citep{elazar2021amnesic,belrose2023leace,arditi2024refusal,zhao2025harmrefusal,wu2024reft,zhang-etal-2024-truthx,doan2026causal,wurgaft2026manifold} remove or rewrite selected components of an activation to test how the attributes they encode affect decisions. Let $h$ be the activation at the intervention site, $I$ the identity matrix, and $P_V$ the orthogonal projector onto the target subspace $V$. The update $\tilde{h}=(I-P_V)h$ removes the component in $V$ and preserves its orthogonal complement. If a unit vector $v$ spans $V$, then $P_V=vv^\top$, where $v^\top$ denotes the transpose of $v$. The size of the change depends on the input. Least-squares concept erasure (LEACE)~\citep{belrose2023leace} fits an affine transformation that removes linearly detectable concept information under its fitted distribution while minimizing distortion under its objective. Other interventions~\citep{zhang-etal-2024-truthx,doan2026causal,wurgaft2026manifold} include low-rank linear subspace representation fine-tuning (LoReFT)~\citep{wu2024reft}, latent-space edits, sparse mediators, and manifold constraints. Amnesic probing~\citep{elazar2021amnesic} and work on safety representations~\citep{arditi2024refusal,zhao2025harmrefusal} motivate testing the behavioral effect separately. Loss of linear decodability concerns the readout. Testing for a selective change in answers on tasks that depend on the attribute reveals whether removing readable information also impairs the LFM's ability to make the corresponding decision.

\noindent\textbf{Activation Replacement.}
Activation replacement and image-editing studies~\citep{zhang2024patching,ghandeharioun2024patchscopes,dumas2025separating,chen2026towards,sakarvadia2023memory,makelov2024subspace,hase2023does,kim2025preserve} test whether supplying reference information produces the intended change and preserves outputs unrelated to the target. For a current input $x$ and a reference input $x_{\mathrm{ref}}$, activation replacement copies the reference states into the current run at layer $\ell$ and selected positions $S$, written $h^{(\ell)}_S(x)\leftarrow h^{(\ell)}_S(x_{\mathrm{ref}})$. Activation patching~\citep{meng2022locating} measures how much a reference state restores disrupted behavior, while Patchscopes~\citep{ghandeharioun2024patchscopes} uses a target context to interpret the transplanted state. Reference-state interventions in cross-lingual processing~\citep{dumas2025separating}, safety~\citep{chen2026towards}, and multi-hop reasoning~\citep{sakarvadia2023memory} test which properties of a donor state affect the recipient computation. If the reference carries the correct city, recovery shows that the downstream model can use information from that reference. Establishing that the original input supplied the city requires evidence from its own states. Replacement~\citep{makelov2024subspace} can recruit a different downstream path, and an effective patching site~\citep{hase2023does} can differ from an effective site for persistent editing. Context-aware evaluation of image editing~\citep{kim2025preserve} separates success on the requested change from preservation of other image content. For activation replacement, the analogous comparison asks whether the answer changes as intended while predictions unrelated to the donor attribute remain stable.

\LKTakeaway{A direction that detects a concept reliably~\citep{wu2025axbench} may still provide weaker control over generation than a prompt. Its value for steering depends on the behavior it changes and on how well it preserves unrelated responses.}

\subsection{Controlling Information Flow across Layers}
\label{subsec:elicitation-routing}

Information-flow interventions~\citep{geva2023dissecting,shi2026tracerouter} change where and when a signal reaches a computation (Figure~\ref{fig:4-3_4-4}(b)). A relevant fact~\citep{biran2024hopping} may already be encoded yet arrive too late to support a second inference. Fixed paths, input-dependent gates~\citep{shazeer2017outrageously}, and competing sources~\citep{chen2022rich} provide different explanations for this failure. These explanations matter because a controller that finds a useful route must also recognize which inputs need it.

% \begin{figure}[!t]
% \centering
% \includegraphics[width=\textwidth]{ch4-02-frozen-representation-readouts.pdf}
% \caption{\textbf{Interventions on internal representations and information flow.} The upper row shows direction subtraction in EmoRSS~\citep{miao2026emorss} and coupled-neuron orthogonal projection in OrthoEraser~\citep{shi2026orthoeraser}. The lower row shows path-level intervention in TraceRouter~\citep{shi2026tracerouter} and causal routing realignment through optimal transport in TraceRouter++~\citep{shi2026tracerouterpp}.}
% \label{fig:4-2}
% \end{figure}

\Needspace{3\baselineskip}
\noindent\textbf{Propagation Paths and Intervention Timing.}
Cross-layer tracing and intervention studies~\citep{biran2024hopping,li2025safety,yao2024knowledgecircuits,marks2025sparse,zou2024circuitbreakers,shi2026tracerouter,saadatinia2026circuitsteer,goral2025depth,jiang2026global,miao2026bridges} show that a signal's influence on generation depends on where it travels and whether it arrives in time for the computation that needs it. Factual recall~\citep{geva2023dissecting} involves enriching a subject representation and subsequently extracting an attribute. Two-hop tracing~\citep{biran2024hopping} found evidence of the bridging entity early at the source position and later at the final prompt position, where the second hop was resolved. At the first-hop position, back-patching a later state to an earlier layer corrected 66\% of Pythia-6.9B's initially incorrect cases~\citep{biderman2023pythia} for at least one choice of layer pair per case. The search used the correct answer to identify successful pairs. Studies of safety layers~\citep{li2025safety}, knowledge circuits~\citep{yao2024knowledgecircuits}, and sparse circuits~\citep{marks2025sparse} identify candidate sites. Circuit Breakers~\citep{zou2024circuitbreakers} and TraceRouter~\citep{shi2026tracerouter} intervene on safety-related representations or paths. CircuitSteer~\citep{saadatinia2026circuitsteer}, multilayer steering~\citep{goral2025depth,jiang2026global}, and cross-lingual path interventions~\citep{miao2026bridges} adjust signals at several computational stages to test whether changing their route affects the final answer.

\noindent\textbf{Input-Dependent Routing and Intervention Strength.}
Input-dependent routing and control~\citep{shazeer2017outrageously,fedus2022switch,liu2024deepseek,mao2026happens,yin2026dynamic,li2026steering} can adjust the site, direction, or strength of an intervention for each input, allowing an LFM to make greater use of additional evidence when needed. Increasing reliance on visual evidence might help on a difficult image yet disturb an answer that was already correct. Dynamic activation composition~\citep{scalena2024multi} and multimodal steering~\citep{yin2026dynamic} adjust attribute weights or visual steering strength, and vector fields~\citep{li2026steering} let the direction vary with the current state. Native expert routers~\citep{shazeer2017outrageously,fedus2022switch} and agent-memory selectors~\citep{mao2026happens} illustrate the general idea of input-dependent selection. For an intervention on a pretrained LFM, continuous adjustments can be assessed by how their magnitude and effect vary across inputs. With an explicit gate, specifying in advance which inputs warrant intervention allows missed and unnecessary activations to be counted separately.

\noindent\textbf{Source Selection under Conflicting Evidence.}
Source-conflict experiments~\citep{yu2023factualrecall,su2025activation,chen2025modality} present incompatible evidence to test whether an LFM follows external material or its prior knowledge under a given instruction. When a biography contradicts a familiar birthplace, the designated source differs between a question about the document and a question about the person's actual birthplace. The latter requires an independent factual reference. Factual-recall and sparse-steering studies~\citep{chen2022rich,zhao2025steering} examine competition between context and parametric memory. Visual steering studies~\citep{su2025activation,li2026cast} ask whether greater reliance on the image can reduce object hallucinations. Following the designated source on conflict trials is a behavioral measure of the routing policy. Attributing a shift in source preference to a particular cross-layer path~\citep{shi2026tracerouter} requires comparing how strongly the answer changes when that path and a matched control path are perturbed separately under the same conflict.

\noindent\textbf{Backup Paths and Functional Preservation.}
A backup path~\citep{schwinn2024revisiting,wang2026safeneuron,xie2026no,li2026moving,shi2026precise,shi2026one} can take over part of a disrupted computation and preserve the LFM's original judgment. Studies of circuit breaking~\citep{zou2024circuitbreakers} and distributed safety alignment (DSA)~\citep{xie2026no} identify conditions under which protective behavior persists. Evidence of protective units shared across languages or modalities~\citep{shi2026precise,shi2026one} identifies candidates to test. Dynamic routing adaptive alignment (DRAA)~\citep{li2026moving} trains compensatory routes that can preserve refusal after the primary route is disrupted. If the behavior persists, perturbing the candidate backup as well tests whether that route contributed to its preservation. Testing three conditions before and after adaptation (both paths intact, the primary path disrupted, and both paths disrupted) helps distinguish pre-existing backup capacity~\citep{wang2022interpretability,mcgrath2023hydra} from compensation acquired during training.

\noindent\textbf{Path Specificity, Trigger Accuracy, and Cost.}
The effectiveness of path interventions and conditional steering~\citep{shi2026tracerouter,marks2025sparse,saadatinia2026circuitsteer,goral2025depth,scalena2024multi,yin2026dynamic,li2026steering,fedus2022switch} depends both on the chosen path's effect on the target behavior and, for gated interventions, on whether the gate selects the intended inputs. The chosen path can have the wrong effect, or the gate can apply a useful change on the wrong input. Comparing matched sets of connections at a fixed trigger~\citep{shi2024hypothesis} isolates the first problem. Comparing an input-dependent policy with an equally frequent random trigger on the same path isolates the second. This distinction also matters for cost. A router that inspects every token~\citep{shazeer2017outrageously} incurs a decision cost even when it rarely triggers an intervention.

\LKTakeaway{Patching an intermediate state back to an earlier layer~\citep{biran2024hopping} can recover a missed two-hop answer. When the correct answer guides the choice of layers, success leaves open how to choose them for a new question.}

\subsection{Eliciting and Acquiring Knowledge through Training}
\label{subsec:elicitation-learning}

Training~\citep{sun2025unveiling,lee2024mechanistic,de2021editing} can improve access to existing knowledge, reorganize the computation that uses it, or introduce new content. Comparing checkpoints under matched access conditions~\citep{biderman2024lora} helps distinguish these outcomes and test retention. Expert rules and demonstrations~\citep{karniadakis2021physics,cook2026programming} let us trace what supervision supplies. For reasoning trained with verifiable rewards~\citep{yue2025rlvr,liu2026prorl}, finite sampling also limits what we can infer about the original capability.

\noindent\textbf{Default Access to Previously Expressed Knowledge.}
Instruction and preference tuning~\citep{ouyang2022training,bai2022training,rafailov2023direct,burns2024weak,petroni2019language,jiang2020can} can make an answer accessible under a direct question when the same answer previously required a different prompt. In FLAN~\citep{wei2021finetuned}, instruction tuning uses demonstrations from multiple tasks. InstructGPT~\citep{ouyang2022training} combines supervised fine-tuning (SFT)~\citep{stiennon2020learning} with reinforcement learning (RL)~\citep{bai2022training} from human feedback. Weak-to-strong generalization~\citep{burns2024weak} showed that a student could outperform the weak model supplying its training labels. That result alone does not identify which individual answers were already accessible. For a birthplace that the earlier checkpoint recalled under a preselected paraphrase~\citep{elazar2021consistency}, improved direct recall after training on other people supports a narrower claim about access to that association. If the tuning data name the person's city of birth, a correct answer after training could also reflect learning that fact from supervision, leaving the contribution of improved access unresolved.

\noindent\textbf{Reorganization of Existing Computation.}
Training that targets representations or computational paths~\citep{prakash2025constructive,wu2024reft,miao2026bridges,hao2024training} can strengthen or weaken the influence of a signal that was already readable before training. A vision--language model~\citep{chen2025modality} might encode a visible object before adaptation yet rely on it more afterward when a caption conflicts with the image. Representation fine-tuning (ReFT)~\citep{wu2024reft} learns transformations at selected representation sites, while targeted alignment of shared safety paths~\citep{miao2026bridges} examines functional changes across languages. To test for reorganization, compare readability on the same inputs and perturb corresponding features at strengths matched to the activation scale. A larger, target-specific behavioral effect after training~\citep{lee2024mechanistic} supports a change in how the LFM uses that signal. Coconut~\citep{hao2024training} illustrates a related change of format by training a model to use continuous intermediate steps. If a trained LFM solves problems through continuous intermediate states, testing both the earlier and later checkpoints on new problems at matched compute can help establish when the procedure was available.

\noindent\textbf{Knowledge Acquisition and Capability Retention.}
Knowledge-update studies~\citep{meng2022locating,meng2022mass,mitchell2021fast,mitchell2022serac,hu2021lora,biderman2024lora} test acquisition on newly supplied facts and retention on earlier facts that the pre-update LFM recalled correctly. Model Spec midtraining~\citep{lksurvey2x26} taught principles before fine-tuning. Models subsequently given the same narrow preference examples generalized differently depending on the principles they had received. The principles were an identifiable source of new information. Where the answer remains accessible depends on the update. ROME~\citep{meng2022locating}, mass-editing memory in a Transformer (MEMIT)~\citep{meng2022mass}, and model editor networks using gradient decomposition (MEND)~\citep{mitchell2021fast} alter model parameters. Semi-parametric editing with a retrieval-augmented counterfactual model (SERAC)~\citep{mitchell2022serac} routes relevant queries through an external editable memory and predictor. Withholding that memory on the same queries tests the edited system's dependence on it. Retention is assessed on items the original checkpoint answered correctly. Comparisons of LoRA~\citep{hu2021lora} with full fine-tuning~\citep{biderman2024lora} on coding and mathematics found that common low-rank configurations generally learned less of the new domain but also forgot less of the source domain. An update that yields the largest gain on new facts may lose more old ones, so accounting for retention can change which update is preferred.

\noindent\textbf{Learning from Human Expertise.}
Expert guidance~\citep{karniadakis2021physics,wei2021finetuned,ouyang2022training,lessmeier2016condition} can resolve a rule boundary left ambiguous by training examples, such as whether the rule applies at a threshold value. A shop charges for shipping at 99 and waives it at 101. Both an inclusive and an exclusive threshold at 100 fit those observations, but a one-word clarification can settle the case at exactly 100. In controlled fine-tuning experiments, Programming by Backprop~\citep{cook2026programming} found that one program description could substitute for up to 100 execution examples under the tested settings. The information supplied by a description, a demonstration~\citep{wei2021finetuned}, or preference feedback~\citep{ouyang2022training} therefore matters to attribution. How much an expert rule can reduce the need for independent physical measurements is a separate empirical question. Physics-informed learning~\citep{karniadakis2021physics} and studies of machine condition~\citep{lessmeier2016condition} motivate comparing how many independent measurements are needed to reach the same predictive accuracy on unfamiliar equipment with and without an expert rule (Section~\ref{subsec:open-discovery}).

\noindent\textbf{Reasoning Coverage under Verifiable Rewards.}
Sampling before and after reinforcement learning with verifiable rewards~\citep{liu2026prorl,akgul2026rethinking} distinguishes gains in single-attempt accuracy from gains in the range of problems solved within a fixed sampling budget. In one study, training with verifiable rewards~\citep{yue2025rlvr} improved single-attempt performance, although base checkpoints solved a wider set of problems at high sampling budgets. Prolonged reinforcement learning in a different regime~\citep{liu2026prorl} yielded solutions on some problems for which extensive base-model sampling had found none. Token-level comparisons~\citep{akgul2026rethinking} offer a mechanism for the first kind of gain. On prefixes sampled from Qwen2.5-7B~\citep{qwen2025qwen25technicalreport}, the checkpoint trained with group relative policy optimization (GRPO)~\citep{shao2024deepseekmath} promoted another token from the base model's top five to first place at 1.03\% of positions. Taking the trained model's choices at disagreement positions reproduced its single-attempt accuracy, while random substitutions gave no comparable gain. Under finite sampling, the problems solved and the token choices that changed are observable. A strategy observed only after training could already have been accessible but too unlikely to appear within the earlier sampling budget.

\noindent\textbf{Attribution across Checkpoints and Access Conditions.}
Item-level comparisons across checkpoints~\citep{petroni2019language,jiang2020can,burns2024weak,ravichander2021probing,elazar2021amnesic,wu2024reft,meng2022locating,meng2022mass,yue2025rlvr,cook2026programming} help distinguish improved access to existing knowledge, changes in how an LFM uses internal signals, and acquisition of new knowledge after an update. A known city now recalled under a direct question~\citep{elazar2021consistency} indicates improved access if the earlier checkpoint could supply it under another wording. A readable signal whose selective effect on the answer increases after training~\citep{lee2024mechanistic} supports a change in use. A newly assigned fictional birthplace, supplied during adaptation and recovered on new prompts~\citep{de2021editing,meng2022locating}, provides evidence for acquisition. Attributing a correct answer to improved access, reorganized computation, or new learning requires knowing when the answer was recoverable before training and what information the update supplied.

\LKTakeaway{Training~\citep{yue2025rlvr,liu2026prorl} can make a correct solution easier to sample or extend the set of problems solved within a fixed budget. Either gain can improve accuracy, but dating the acquisition of a strategy requires evidence from earlier checkpoints.}

\FloatBarrier

\section{Transfer and Fusion of Latent Knowledge}
\label{sec:stimulate}

Elicitation~\citep{jiang2020can,wu2025axbench} examines how a change in access reveals latent knowledge within an LFM (Sections~\ref{sec:definition} and~\ref{sec:manifestation}). Transfer~\citep{cheng2026platoskey,bansal2024llm} changes the question. What can a recipient do with information from a donor, and which abilities persist when that donor is unavailable? Model merging~\citep{yang2026mergingsurvey} can also combine peers, in which case each specialist and their common base, when available, provide the reference. We examine what the sources can contribute (Section~\ref{subsec:shared-reuse}), how their representations correspond (Section~\ref{subsec:cross-model-alignment}), and what the recipient actually uses (Section~\ref{subsec:knowledge-transfer}). We then consider how contributions interact during fusion (Section~\ref{subsec:multi-source-fusion}) and which capabilities survive deployment (Section~\ref{subsec:knowledge-retention}).

\begin{figure}[!t]
\centering
\includegraphics[width=\linewidth]{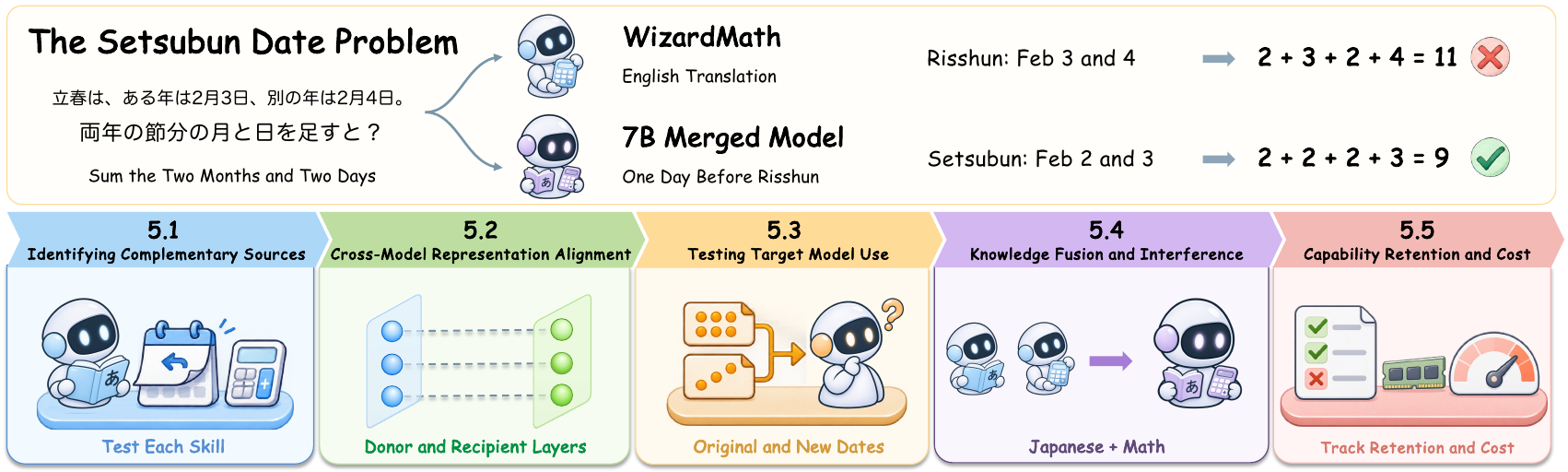}
\caption{\textbf{Transfer and fusion of latent knowledge.} WizardMath~\citep{luo2025wizardmath} adds the Risshun dates to obtain 11. The merged model with seven billion parameters~\citep{akiba2025evolutionary} uses the requested Setsubun dates and obtains 9. Both additions are arithmetically correct, but only 9 answers the question. The five panels outline how to test which expert supplied the date relation and which skills survived fusion.}
\label{fig:ch5-overview}
\end{figure}

Evolutionary model merging~\citep{akiba2025evolutionary} illustrates why a correct answer can be easier to verify than the source of the knowledge behind it. A published word problem gives two dates for Risshun, February 3 and 4, and asks for the sum of the months and days of Setsubun in the two years. WizardMath~\citep{luo2025wizardmath}, prompted in English, added the Risshun dates and obtained 11. The 7B merged model~\citep{akiba2025evolutionary}, prompted in Japanese, stated that Setsubun falls one day earlier and obtained $2+2+2+3=9$. The responses differ in how they select the dates for addition. They leave open which expert supplied that relation (Figure~\ref{fig:ch5-overview}).

\subsection{Identifying Reusable Knowledge and Complementary Sources}
\label{subsec:shared-reuse}

A source~\citep{cheng2026platoskey,chen2025bring,bansal2024llm} may encode a fact needed by another model, express it in the required language or modality, or supply an operation that uses it. The first step is to identify these contributions in the individual experts. Their performance on problems that require several contributions together~\citep{akiba2025evolutionary,he2026mergebench} then provides evidence of complementarity (Table~\ref{tab:5-reuse}).

\noindent\textbf{Task Decomposition and Source Baselines.}
Separate tests of a compound task's components~\citep{akiba2025evolutionary,he2026mergebench,dervishaj-etal-2026-predicting} can reveal which skills are already present in the common base and which improve with specialized training. Large-scale merging experiments~\citep{yadav2025mergingscale} found that experts from bases with stronger zero-shot performance generally merged more successfully. Activation distances and cosine similarities~\citep{dervishaj-etal-2026-predicting} also helped predict which pairs among eight language-model experts would merge well. Such predictors rank candidate pairs without identifying the facts or operations that explain their ranking. The Setsubun problem~\citep{akiba2025evolutionary} illustrates how testing the calendar relation in the same language across models, then supplying the correct dates for the addition, could reveal where each specialist improves on the base.

\noindent\textbf{Factual Content and Language of Expression.}
Multilingual probing and editing experiments~\citep{xu2023language,ifergan2025beneath,tang2024language} distinguish a model's ability to retrieve a fact from its ability to express the answer in a specified language. Multilingual factual probes~\citep{fierro2024multilingual} test recall of the same association across languages. The paired language representation projection with two parameter-free modules (LRP2)~\citep{xu2023language} improved factual completion by aligning intermediate target-language representations with English representations and mapping them back. Cross-lingual editing~\citep{ifergan2025beneath} nevertheless found that, for some facts recalled in both languages, changing the association in one left recall in the other intact. Language-selective units~\citep{tang2024language} also influence the language used to respond. When an edit changes a previously correct answer in only one of two languages, the divergence suggests that consistent recall can rely on partly language-specific routes.

\noindent\textbf{Shared Concepts and Decisions across Modalities.}
Cross-modal retrieval and intervention studies~\citep{wu2025semantic,yu2026safenexus,li2026vlmsafety,shi2026one,zhang2026transfers,miao2026bridges,xie2026safety} test whether representations encode information that can be matched across modalities and whether a shared feature contributes to a decision. HSA~\citep{guo2026hub} recovered correspondences useful for cross-modal retrieval through a common hub, without direct supervision between the target modalities. Studies of semantic and safety representations~\citep{wu2025semantic,yu2026safenexus,li2026vlmsafety} ask whether a shared feature also contributes to the decision. One Anchor for All~\citep{shi2026one} found that intervening on units shared across both languages and modalities had a larger behavioral effect on its image-dominant risk examples than intervening on units shared only across modalities within a language. Refusal-direction and safety-path analyses~\citep{zhang2026transfers,miao2026bridges,xie2026safety} identify further candidates. Intervening on a refusal direction~\citep{arditi2024refusal} or pathway~\citep{shi2026tracerouter} in a new modality tests whether the model's safety judgment still depends on that signal.

\noindent\textbf{Reusable Operations across Tasks.}
Cross-task analyses~\citep{wang2022finding,chatterjee2024language,vu2020exploring,ilharco2022editing,ortiz2023task} test whether a model applies the same operation to different content, as when it predicts the successor of a month or a number. Circuit studies of sequence completion~\citep{lan2024towards,merullo2024circuit} link different output vocabularies, such as months and numbers, to a candidate successor operation. Analyses of shared neurons~\citep{wang2022finding} and task representations~\citep{chatterjee2024language,vu2020exploring} offer ways to identify related tasks. Task arithmetic~\citep{ilharco2022editing} instead measures whether scaling an expert's parameter update changes its task performance independently of other updates. Tangent-space fine-tuning~\citep{ortiz2023task} increased this independence on the visual tasks studied. An expert update that selectively changes performance on its target task can be useful for merging even before the computation shared across tasks has been identified.

\noindent\textbf{Complementarity on Joint Tasks.}
Item-level comparisons of evolutionary merges~\citep{akiba2025evolutionary} identified Japanese mathematics problems~\citep{shi2022language} that a merged model solved even though every source model answered them incorrectly. Selecting the best available source answer for each such item would still fail under the reported evaluation protocol. This establishes a gain beyond selecting among those responses. It leaves several explanations open, including improved access to a fact inherited from the common base and the combination of skills~\citep{chen2025bring} contributed by different experts. Removing each expert in turn and repeating the search with the same budget would help determine whether the newly correct answers reflect complementary skills or better access to knowledge inherited from the common base.

\LKTakeaway{A merged LFM~\citep{akiba2025evolutionary} can solve an item that every source expert missed. Attributing that success to complementary knowledge requires showing which part of the task each expert could already perform.}

\subsection{Aligning Representations and Components across Models}
\label{subsec:cross-model-alignment}

Alignment~\citep{kornblith2019similarity,maiorca2023latent} identifies a layer, unit, or subspace in which two models express comparable information (Table~\ref{tab:5-reuse}). The three experts in evolutionary merging~\citep{akiba2025evolutionary} share a Mistral-7B~\citep{jiang2023mistral7b} ancestor. For independently trained models, channel matching~\citep{ainsworth2022git} or shared calibration inputs~\citep{singh2020model,dou2026superai} can establish a correspondence. Its value for transferring latent knowledge depends on how far it generalizes and whether the recipient can use the aligned signal.

\begin{table}[!t]
% Input inside each table so all font, colour and spacing changes stay local.
\centering
\captionsetup{position=top,skip=6pt}
\ifPDFTeX\fontencoding{T1}\fontfamily{qtm}\selectfont\fi
\footnotesize
\arrayrulecolor{black}
\setlength{\extrarowheight}{0pt}
\setlength{\aboverulesep}{0pt}
\setlength{\belowrulesep}{0pt}
\setlength{\heavyrulewidth}{0.65pt}
\setlength{\lightrulewidth}{0.37pt}
% Both heading rows are 12 pt high, with their midpoint 2 pt above the baseline.
\newcommand{\lkhead}[1]{%
  \raisebox{0.4pt}[8.4pt][3.6pt]{\fontsize{8pt}{10pt}\selectfont\bfseries #1}}
\newcommand{\lkref}[1]{\nobreak\hspace{1.5pt}{\scriptsize\cite{#1}}}
\newcommand{\lkbandrow}[2]{%
  \rowcolor[gray]{0.925}\multicolumn{#1}{l}{%
    \raisebox{\dimexpr 2pt-\height/2+\depth/2\relax}[8pt][4pt]{%
      \fontsize{8pt}{10pt}\selectfont\bfseries\itshape #2}}\\}
\newcommand{\lkband}[2]{\midrule\lkbandrow{#1}{#2}}
\let\lkdashband\lkband

\caption[Knowledge transfer, model fusion and retention]{\textbf{Knowledge transfer, fusion and retention.} Live-donor results concern the combined system. Compression rows report retention of tested behavior. KD denotes knowledge distillation, and KV denotes attention keys and values.}
\label{tab:5-reuse}
\fontsize{8pt}{10pt}\selectfont
\renewcommand{\arraystretch}{1.02}
\setlength{\tabcolsep}{1.7pt}
\begin{tabular*}{\linewidth}{@{\extracolsep{\fill}}llllll@{}}
\toprule
\lkhead{Method} & \lkhead{Target} & \lkhead{Carrier/interface} & \lkhead{Operation and supported claim} & \lkhead{Deployment} & \lkhead{Weights} \\
\lkband{6}{Cross-Model Alignment and Transfer}
\rowcolor[gray]{0.972} Model stitching\lkref{bansal2021revisiting} & Task features & Layer $\rightarrow$ layer & A fitted map connects frozen modules & Segments + map & Frozen \\
Plato's Key\lkref{cheng2026platoskey} & Entity facts & Donor $\rightarrow$ recipient & Donor cues recover recognized facts & Map + donor state & Frozen \\
\rowcolor[gray]{0.972} ConTrans\lkref{dong2025contrans} & Target concept & Donor $\rightarrow$ recipient & Mapped directions steer recipient behavior & Mapped direction & Frozen \\
CALM\lkref{bansal2024llm} & Source skills & Source $\rightarrow$ recipient & A live donor supplies new operands & Source + bridge & Frozen \\
\rowcolor[gray]{0.972} SAVERA\lkref{shen2026savera} & Visual evidence & DINOv2 $\rightarrow$ Vicuna & Paired features convey image evidence & Encoder + bridge & Frozen \\
SuperAI\lkref{dou2026superai} & Expert tasks & Expert $\rightarrow$ host & Source targets add gains beyond labels & Residual network & Frozen \\
\rowcolor[gray]{0.972} Theseus\lkref{rinaldi2026theseus} & Task updates & Source $\rightarrow$ target & Task updates transfer across model widths & Merged weights & Merged \\
Activation swap\lkref{ramesh2025communicating} & Landmark clues & Clue/query runs & A swapped state carries the item's clue & Clue state & Frozen \\
\rowcolor[gray]{0.972} Cache-to-Cache\lkref{fu2026cache} & Context evidence & Source $\rightarrow$ recipient & Donor caches supply context for this query & Donor + KV map & Frozen \\
Command-V\lkref{wang2026command} & Task behavior & Source $\rightarrow$ target & A donor adapter steers recipient behavior & ReFT + converters & Frozen \\
\rowcolor[gray]{0.972} Cross-LoRA\lkref{xia2025cross} & Task behavior & Source $\rightarrow$ target & Adapters transfer across architectures & Target adapter & Frozen \\
Transport and Merge\lkref{cui2026transport} & Source skills & Source $\rightarrow$ target & Aligned weights transfer tested skills & Merged weights & Merged \\
\rowcolor[gray]{0.972} SVCCA\lkref{raghu2017svcca} & Shared features & Layer pairs & Paired inputs reveal correlated subspaces & Analysis only & Frozen \\
\lkband{6}{Fusion and Retention}
Model Soups\lkref{wortsman2022model} & Task performance & Model weights & Uniform averaging can improve accuracy & Merged weights & Merged \\
\rowcolor[gray]{0.972} Task Arithmetic\lkref{ilharco2022editing} & Task changes & Task vectors & Adding task vectors combines learned skills & Merged weights & Merged \\
TIES-Merging\lkref{yadav2023ties} & Task changes & Task vectors & Resolving sign conflicts improves fusion & Merged weights & Merged \\
\rowcolor[gray]{0.972} DARE + merging\lkref{yu2024dare} & Task changes & Task vectors & Dropping small updates can retain gains & Merged weights & Merged \\
ZipIt!\lkref{stoica2024zipit} & Task features & Channels & One trunk supports distinct task heads & Trunk + heads & Fused \\
\rowcolor[gray]{0.972} OTF\lkref{singh2020model} & Task features & Neuron weights & Aligned weights retain task performance & Merged weights & Merged \\
Evolutionary merging\lkref{akiba2025evolutionary} & Japanese math & Weights + layers & Search combines Japanese and math skills & Merged checkpoint & Merged \\
\rowcolor[gray]{0.972} Git Re-Basin\lkref{ainsworth2022git} & Matched features & Weight channels & Unit alignment can lower merge loss & Aligned weights & Permuted \\
AdaMerging\lkref{yang2024adamerging} & Task changes & Task vectors & Unlabeled inputs guide merge coefficients & Merged weights & Merged \\
\rowcolor[gray]{0.972} ACE-Merging\lkref{lksurvey2x9} & Task changes & Task vectors & Update covariance guides data-free fusion & Merged weights & Merged \\
OrthoMerge\lkref{lksurvey2x20} & Task changes & Weight updates & Orthogonal updates retain task performance & Merged weights & Merged \\
\rowcolor[gray]{0.972} CollabEdit\lkref{zheng2025collabedit} & Edited facts & MLP weights & Merged edits retain supplied facts & Edited weights & Edited \\
LoDA\lkref{lksurvey1x8} & Task adaptations & Adapter subspaces & Shared/private spaces reduce forgetting & Merged weights & Merged \\
\rowcolor[gray]{0.972} RegMean\lkref{jin2023regmean} & Task performance & Layer weights & Matched outputs retain task accuracy & Merged weights & Merged \\
\lkdashband{6}{Distillation and Compression}
Distillation\lkref{hinton2015distilling} & Class relations & Teacher $\rightarrow$ student & Soft labels convey class preferences & Student weights & Trained \\
\rowcolor[gray]{0.972} TinyBERT\lkref{jiao2020tinybert} & Language tasks & Teacher $\rightarrow$ student & Matching states retains task accuracy & Student weights & Trained \\
MiniLM\lkref{wang2020minilm} & Attention & Teacher $\rightarrow$ student & The student learns teacher attention & Student weights & Trained \\
\rowcolor[gray]{0.972} On-policy KD\lkref{tang2026policy} & Teacher behavior & Teacher $\rightarrow$ student & Teacher feedback shapes factual learning & LoRA + new rows & Extended \\
Wanda\lkref{sun2024simple} & Language output & Weights & Activation-aware pruning retains scores & Sparse weights & Pruned \\
\rowcolor[gray]{0.972} SparseGPT\lkref{frantar2023sparsegpt} & Language output & Weight blocks & Reconstruction limits losses from pruning & Sparse weights & Pruned \\
GPTQ\lkref{frantar2022gptq} & Language output & Weight blocks & Low-bit weights retain task performance & Quantized weights & Quantized \\
\rowcolor[gray]{0.972} Universal logit KD\lkref{boizard2025uld} & Token scores & Teacher $\rightarrow$ student & Sorted scores guide cross-tokenizer KD & Student weights & Trained \\
FuseLLM\lkref{wan2024fusellm} & Expert outputs & Experts $\rightarrow$ recipient & Pooled teacher predictions train one recipient & Recipient weights & Tuned \\
\rowcolor[gray]{0.972} BARQ\lkref{cui2026barq} & Language output & Weight codebooks & Refined codes improve accuracy at equal bits & Codebook + indices & Quantized \\
\bottomrule
\end{tabular*}
\end{table}

\noindent\textbf{Layer, Unit, and Subspace Correspondence.}
Cross-model comparisons of representations~\citep{li2015convergent,cui2026llms,wu2020similarity,raghu2017svcca,morcos2018insights} look for layers with similar functions, units with similar responses, and subspaces that encode the same attribute across several units. Layer similarity on shared examples~\citep{kornblith2019similarity,shah2026representational} can identify candidate stages, including one-to-many correspondences between networks of different depths. Channel responses to controlled inputs~\citep{li2015convergent,cui2026llms} narrow the comparison to individual features. Subspace methods~\citep{wu2020similarity} accommodate features distributed across units. Singular vector canonical correlation analysis (SVCCA)~\citep{raghu2017svcca} compares linear combinations of activations, while projection-weighted canonical correlation analysis (PWCCA)~\citep{morcos2018insights} weights canonical directions by their contribution to the original representation. A close match between whole layers identifies a candidate site for transfer, but the directions encoding the target attribute may still be misaligned.

\noindent\textbf{Channel Permutations and Activation Scales.}
Weight interpolation~\citep{jordan2022repair,stoica2024zipit} averages parameters at corresponding positions and can therefore mix unrelated features or weaken shared ones when channel order or activation scales differ. For two dense layers separated by an elementwise activation, jointly permuting the first layer's output channels and the second layer's matching input channels preserves the computation. Averaging two such parameterizations without first matching the units can mix unrelated channels. Git Re-Basin~\citep{ainsworth2022git} searches for permutations between networks of the same architecture and evaluates weight interpolation after alignment. A second failure can arise even with the channels paired. Interpolation may progressively reduce activation variance, weakening signals in deeper layers. Renormalizing permuted activations for interpolation repair (REPAIR)~\citep{jordan2022repair} recalibrates intermediate activation statistics and reduces this loss in the networks tested. The choice of output interface also matters. ZipIt!~\citep{stoica2024zipit} permits many-to-one feature matches and can stop merging at an intermediate layer. When each task retains its own prediction head, success on both tasks shows that they can share a backbone, while the feasibility of a common output interface remains open.

\noindent\textbf{Anchor-Based Alignment across Architectures.}
Anchor-based alignment methods~\citep{cui2026transport,dou2026superai} match responses to shared calibration inputs so that a feature can be mapped across architectures even when it occupies different numbers of channels. Activation-based optimal transport~\citep{singh2020model,khosla2024soft} uses shared inputs to estimate soft correspondences that can assign one source channel to several target channels. Transport and Merge~\citep{cui2026transport} uses such a correspondence to transform source weights for a heterogeneous recipient and tests transfer in low-resource languages and specialized domains. SuperAI~\citep{dou2026superai} uses shared anchor inputs to estimate low-dimensional task subspaces, then aligns source and host coordinates with an orthogonal map. The former produces weights in target coordinates. The latter establishes a correspondence for source-derived changes to the host representation. Refitting a weight map or subspace alignment on a different set of anchors and comparing transfer on the same held-out inputs reveals how much the correspondence depends on the anchors.

\begin{figure}[!t]
\centering
\includegraphics[width=\linewidth]{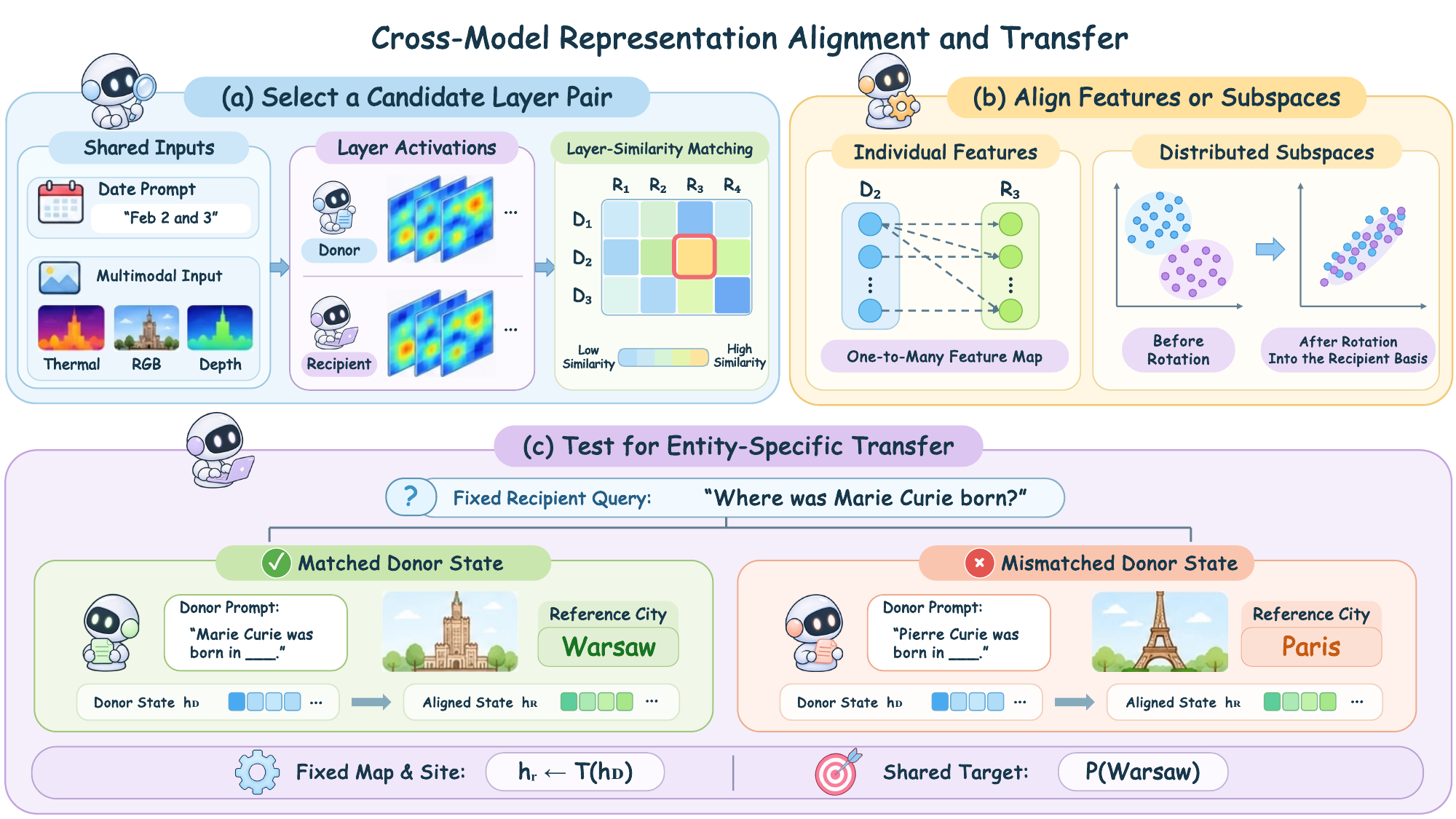}
\caption{\textbf{Selecting and testing a cross-model alignment.} (a) Responses to shared inputs~\citep{kornblith2019similarity,shah2026representational} identify a candidate donor layer $D_i$ and recipient layer $R_j$. (b) Alignment~\citep{guo2026hub,cui2026transport,dou2026superai} can match individual features or rotate a distributed subspace into the recipient's basis. (c) A proposed test of entity-specific transfer holds the recipient's question about Marie Curie's birthplace fixed. The donor state $h_D$~\citep{cheng2026platoskey} comes from a prompt about either Marie Curie (matched) or Pierre Curie (mismatched). Both conditions replace the recipient state $h_R$ with $T(h_D)$ using the same alignment map $T$ and patch site. Comparing the probability of \emph{Warsaw} across conditions tests whether the recipient's prediction depends on the donor entity.}
\label{fig:5-1}
\end{figure}

\noindent\textbf{Local and Global Representational Agreement.}
Local and global similarity measures~\citep{groger2026revisiting,guo2026hub,jiralerspong2026diff,lksurvey1x7} can yield different conclusions because agreement on which examples are neighbors captures only one aspect of the geometry of two representation spaces. The Platonic Representation Hypothesis~\citep{huh2024platonic} proposes that models trained on different modalities can converge toward a shared statistical representation of the world. A reanalysis controlling for model scale~\citep{groger2026revisiting} found that agreement about local neighbors persisted across modalities, while much of the apparent global spectral agreement diminished. Fourier analysis of number embeddings~\citep{lksurvey1x7} found periods of two, five, and ten in both Transformer~\citep{vaswani2023attentionneed} and long short-term memory (LSTM) representations. Linear probes~\citep{alain2016understanding,lksurvey1x7} nevertheless recovered the corresponding remainders from Transformer embeddings while performing near chance on the LSTM embeddings in the matched comparison. HSA~\citep{guo2026hub} uses local correspondences for cross-modal retrieval. Dedicated Feature Crosscoders~\citep{jiralerspong2026diff} make residual differences visible by reserving features for responses specific to one model. Two models can share enough local structure for cross-modal retrieval even when, under the chosen alignment, some features remain decodable in only one model.

\noindent\textbf{Functional Tests of Alignment.}
Functional alignment tests~\citep{cheng2026platoskey,huang2025cross,geiger2025causal,smith2025functional} map a donor signal into a recipient and ask whether the recipient's answer changes with the attribute encoded by that signal. Comparisons of monolingual spaces~\citep{zhou2026monolingual} favored affine maps for reconstruction error and orthogonal maps for top-1 retrieval of held-out translations. The Plato's Key research report~\citep{cheng2026platoskey} likewise found that selecting layer pairs by mutual nearest-neighbor similarity~\citep{huh2024platonic} yielded 4.5\% median factual transfer accuracy, compared with 41\% when selection used the effect of state replacement. Here success meant that the recipient produced the donor entity's answer. Cross-model interventions~\citep{huang2025cross} and causal abstraction tests~\citep{geiger2025causal} can further test which attribute is carried. Figure~\ref{fig:5-1}c illustrates the logic with a proposed inventory test that changes available stock while holding stock on hand fixed. A successful state swap~\citep{smith2025functional} establishes usability at that interface. A successful state swap shows that the recipient can use the signal, but distinguishing a retrieval cue from new evidence about the current item requires establishing what the recipient could access on its own.

\LKTakeaway{Two models~\citep{smith2025functional,cheng2026platoskey} can represent the same information in geometrically similar ways and still fail to exchange it usefully. Testing the aligned signal in the recipient on new inputs shows whether the correspondence supports the intended task.}

\subsection{Testing How Target Models Use Transferred Information}
\label{subsec:knowledge-transfer}

A donor~\citep{cheng2026platoskey,ramesh2025communicating,bansal2024llm} may cue a fact that the recipient previously recognized, supply missing information about one item, or support a procedure that generalizes to new inputs. These contributions can coexist. They have different implications for deployment, depending on whether the recipient still needs the donor for each item and what source supervision~\citep{dou2026superai} contributes beyond the target labels (Table~\ref{tab:5-reuse}).

\noindent\textbf{Retrieval Cues for Existing Knowledge.}
Cross-model state replacement~\citep{cheng2026platoskey,ghandeharioun2024patchscopes} can recover a fact that a recipient missed on a direct question but previously recalled under another prompt~\citep{jiang2020can} or recognized among candidate answers. Plato's Key~\citep{cheng2026platoskey} identified 1,463 facts that the recipient missed on direct prompts but recovered with examples or a paraphrase, or recognized in a candidate-ranking test. Swapping in an aligned donor state recovered 267 of these facts (18\%), compared with at most 1.1\% under the reported controls. Patchscopes~\citep{ghandeharioun2024patchscopes} likewise shows that the interpretation of a transplanted entity state depends in part on the receiving model's knowledge. Prior recognition supports the interpretation that the swap elicited existing knowledge, although the donor state may also have supplied information about the answer on that trial.

\noindent\textbf{Sample-Specific Evidence.}
Activation and cache transfer~\citep{fu2026cache,shen2026savera} can give a recipient access to a clue that only the donor received for the current question. An activation-swap experiment~\citep{ramesh2025communicating} gave a landmark clue to one run of Llama-3.2-3B and the question to another. Transferring the final-token state from the clue-bearing run raised country-prediction accuracy from 0\% to 78\%. Cache-to-Cache~\citep{fu2026cache} can convey a longer source context. Sparse alignment with visual evidence-guided residual adaptation (SAVERA)~\citep{shen2026savera} compared matched, zeroed, and shuffled image features with the question and adapted branch held fixed. Accuracy on the COCO-QA visual question-answering benchmark~\citep{ren2015exploring} was 36.07\%, 32.43\%, and 30.35\%, respectively. With the question and the trained branch held fixed, the accuracy difference between correctly paired and shuffled image features estimates how much the match to the current image contributes.

\noindent\textbf{Reusable Directions and Procedures.}
Cross-model transfer experiments~\citep{huang2025cross,chen2026transferring,oozeer2025interventions,bansal2024llm,chen2025bring,xu-etal-2026-investigating-cross} test whether a direction or procedure remains useful as inputs change, for example when a recipient substitutes new donor-supplied values into different expressions. CONTRANS~\citep{dong2025contrans} derives concept directions from contrasting examples and maps them across models using shared text. Tests of readout and steering~\citep{chen2026transferring,oozeer2025interventions} establish separately whether the recipient encodes an attribute and whether changing the signal affects its behavior. CALM~\citep{bansal2024llm} trains an interface on symbolic substitutions so that a recipient can use source-provided values in new expressions. The values change across problems while their role in the calculation persists. In visual mathematics, a calculation also depends on reading its inputs from a diagram. Studies of mathematical updates to vision--language models~\citep{chen2025bring} motivate scoring these steps separately. Merging with a text-based mathematics expert~\citep{xu-etal-2026-investigating-cross} yielded an average gain of 1.05 percentage points on the MathVista~\citep{lu2024mathvista} mathematics subset. Side-length questions improved, while accuracy fell on questions about the area under a plotted curve. Scoring diagram reading and calculation separately on new diagrams and values can reveal whether transfer improves extraction of the operands, execution of the operation, or both.

\noindent\textbf{Weights and Adapters for Independent Deployment.}
Weight and adapter transfer methods~\citep{maiorca2023latent,hu2025stitchllm,cui2026transport,rinaldi2026theseus,xia2025cross,dou2026superai} can incorporate source information into a deployable system. Some systems retain parts of both models, while others run entirely on the recipient and a learned update. Layer swapping~\citep{bandarkar2025layer} exchanges segments between experts with a shared base. Model stitching~\citep{bansal2021revisiting,maiorca2023latent,hu2025stitchllm} can connect segments from independently trained models using paired representations or next-token supervision. Transport and Merge~\citep{cui2026transport}, Theseus~\citep{rinaldi2026theseus}, and Cross-LoRA~\citep{xia2025cross} transform source weights, task-specific weight differences, and low-rank updates, respectively. SuperAI~\citep{dou2026superai} trains a residual network to predict source-derived changes from the host's own states. Once trained, the frozen recipient and its residual module can process an unseen item without a donor call.

\noindent\textbf{Source Contributions beyond Interface Training.}
SuperAI's supervision ablation~\citep{dou2026superai} estimates what the source contributes by comparing interface training~\citep{bansal2024llm} with and without source-derived representation changes under the same task supervision. Its Llama-3.2-3B host averaged 46.7 across 15 domains before adaptation, 50.6 with the task-output loss alone, and 54.2 with both losses. The increment objective therefore contributed a further 3.6 points under matched task supervision. The average estimates the collective benefit of source supervision. Attributing a particular fact to one expert would require removing or replacing that expert while holding the other sources and the training procedure fixed.

\LKTakeaway{Success on new inputs~\citep{bansal2024llm} can show that a donor and recipient generalize together. Testing the recipient and its learned update without the donor establishes whether the recipient still needs a source signal for each input. A control trained on the same task labels without donor information~\citep{dou2026superai} isolates the additional gain from the source.}

\subsection{Combining Knowledge Sources and Managing Interference}
\label{subsec:multi-source-fusion}

\begin{figure}[!t]
\centering
\includegraphics[width=\linewidth]{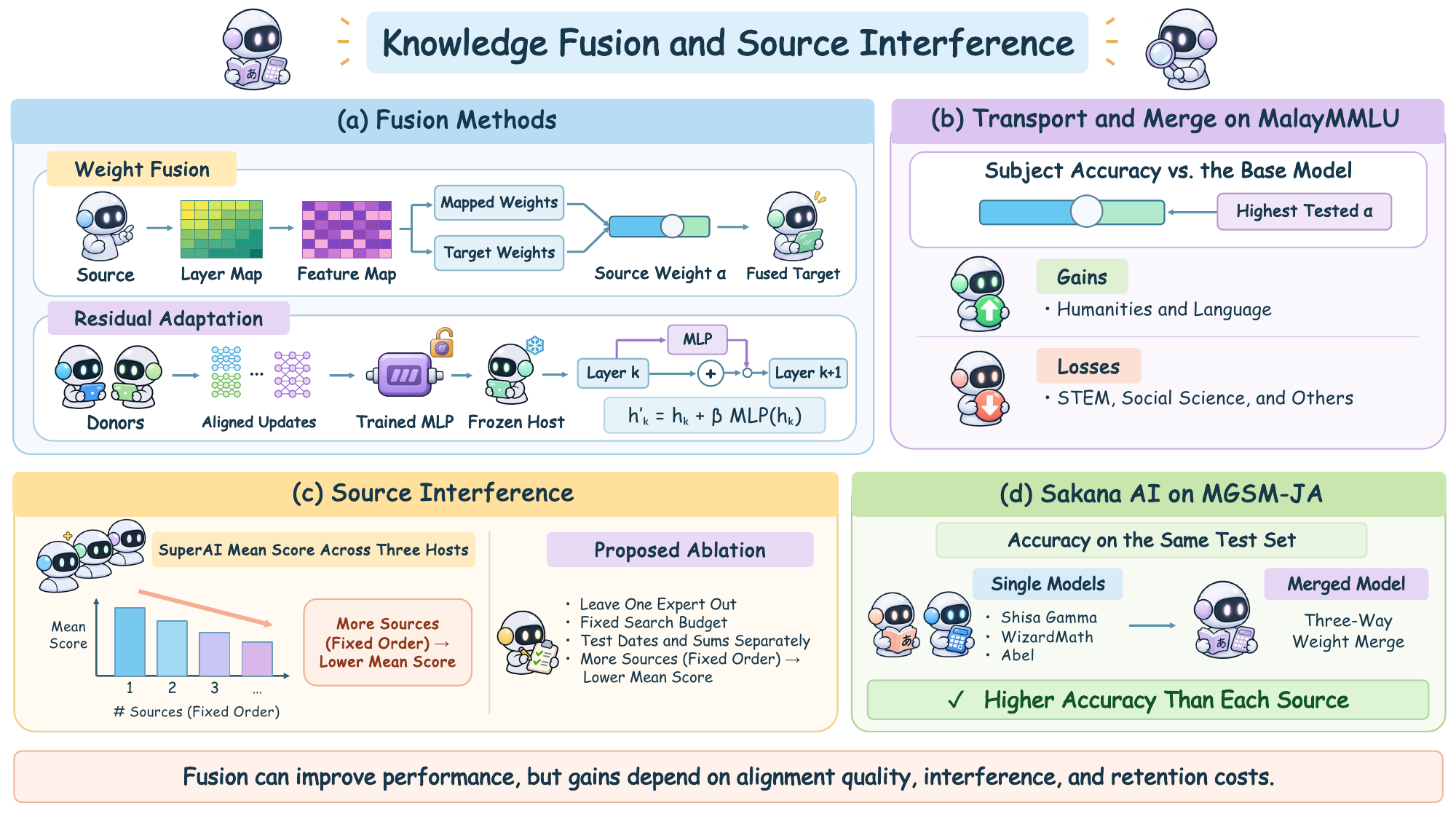}
\caption{\textbf{Source contributions and interference in knowledge fusion.} (a) Weight-space fusion~\citep{wortsman2022model,cui2026transport} blends mapped source and target weights using $\alpha$, while residual adaptation adds a scaled update from a multilayer perceptron (MLP)~\citep{dou2026superai} to the frozen host's hidden state at layer $k$. (b) At the highest source weight tested, MalayMMLU accuracy after adaptation~\citep{cui2026transport,poh2024malaymmlu} exceeded the base model's accuracy in humanities and language but fell below it in the remaining subjects. (c) SuperAI's mean score across four domains and three hosts~\citep{dou2026superai} declined as sources were added in a fixed order. The proposed ablation omits one expert at a time under a fixed search budget and evaluates date selection and arithmetic separately. (d) On the same MGSM-JA test set~\citep{shi2022language}, Sakana AI's parameter-space merge~\citep{akiba2025evolutionary} achieved higher accuracy than each individual source model of the same size. Correct responses require both an accurate numerical answer and reasoning in Japanese.}
\label{fig:5-2}
\end{figure}

Fusion~\citep{yang2026mergingsurvey,yadav2025mergingscale} can change the contributions of experts even when their checkpoints stay fixed. Evolutionary model merging~\citep{akiba2025evolutionary} illustrates the roles of the search space and scoring rule. We next compare conflicts in factual content~\citep{chen2022rich,zhang2023combo} with interference between updates~\citep{yadav2023ties}, fixed mixtures with input-dependent routing~\citep{lu2024twin,sukhbaatar2024btx}, and gains from adding an expert~\citep{hitit2025systematic,dou2026superai} with effects of source membership and order (Table~\ref{tab:5-reuse}, Figure~\ref{fig:5-2}).

\noindent\textbf{Weight Merging and Layer Composition.}
Model merging methods~\citep{yang2026mergingsurvey,matena2022fisher,lksurvey2x9} determine which parts of the source models survive by weighting expert updates or by selecting and ordering layers along the computation path. Evolutionary model merging~\citep{akiba2025evolutionary} uses the covariance matrix adaptation evolution strategy (CMA-ES)~\citep{hansen2001completely} to search over parameter combinations and layer sequences. If $\theta_0$ contains the shared base model's parameters and $\theta_i$ contains expert $i$'s parameters in the same coordinates, the update $\Delta_i=\theta_i-\theta_0$~\citep{ilharco2022editing} records how that expert differs from the base. Parameter-space search chooses how much of each update to retain and how to weight it across layers, yielding a 7B model. Data-flow search selects a sequence of source layers and rescales activations at their connections. That sequence is fixed across inputs. The hybrid recipe~\citep{akiba2025evolutionary} first merges parameters and then uses the resulting model and the Japanese expert as sources of candidate layers. Fisher-weighted averaging~\citep{matena2022fisher} provides an alternative when parameter coordinates correspond. It gives greater weight to an expert's estimate in coordinates where changing that parameter would more strongly affect its predictive distribution. The data used to estimate this sensitivity determine which behaviors receive greater weight in the merge. ACE-Merging~\citep{lksurvey2x9} estimates task input covariances from the weight changes induced by fine-tuning, allowing expert parameters to be combined when task inputs are unavailable at merge time.

\noindent\textbf{Search Objectives and Source Attribution.}
Evolutionary merge search~\citep{akiba2025evolutionary} raised accuracy on Japanese mathematics problems~\citep{shi2022language} from 35.2\% to 52.0\% with the same source checkpoints and a 7B-parameter model in both conditions. The search used 1,069 translated questions from the grade school math 8K (GSM8K)~\citep{cobbe2021training} test set. Evaluation used 250 disjoint questions from the Japanese subset of multilingual grade school math~\citep{shi2022language} (MGSM-JA). An answer had to contain the correct numerical result and use Japanese for the reasoning. The best individual source scored 30.0\%, an unoptimized 7B DARE-TIES merge~\citep{yu2024dare,yadav2023ties} scored 35.2\%, and the searched 7B parameter merge reached 52.0\%. Additional layer-path search~\citep{akiba2025evolutionary} reached 55.2\% with a 10B model. The two DARE-TIES results quantify the gain from recipe search at the same model size. The additional gain at 10B combines a change in layer sequence with an increase in capacity, and a score requiring both Japanese reasoning and correct arithmetic cannot isolate the contribution of either skill.

\noindent\textbf{Conflicts in Content, Updates, and Representations.}
Studies of fusion errors~\citep{zheng2025collabedit,zhang2023combo,chen2022rich,yadav2023ties,yu2024dare,jin2023regmean,yang2024surgery,wei2025representation,lksurvey1x8,lksurvey2x20} trace wrong answers to incompatible factual claims across sources, cancellation between expert updates, or distortion of the merged representations. Experts giving different answers about an entity may refer to different dates or conditions. Establishing which evidence applies resolves a content question. Updates for compatible facts~\citep{sun2025catmerging} can still interfere when they cancel in parameter space. TIES~\citep{yadav2023ties} trims small changes and reconciles conflicting signs, while DARE~\citep{yu2024dare} randomly drops and rescales update entries. DARE's results on small supervised fine-tuning updates transferred poorly to some larger continued-pretraining updates. LoDA~\citep{lksurvey1x8} separates shared and task-specific LoRA directions~\citep{hu2021lora} during continual learning. OrthoMerge~\citep{lksurvey2x20} instead combines orthogonal adaptations in a common tangent space, accounting for their direction and magnitude. A third diagnosis concerns the computation produced by the merged weights. RegMean~\citep{jin2023regmean} uses layer-input statistics to fit expert layer outputs, while representation-correction methods~\citep{yang2024surgery,wei2025representation} measure or reduce discrepancies between expert and merged features. Checking whether the sources' factual claims agree under the same conditions, whether their updates cancel, and whether the merged activations preserve their signals helps locate the source of an error.

\Needspace{3\baselineskip}
\noindent\textbf{Fixed Mixtures and Input-Dependent Routing.}
Fixed mixtures and input-dependent routers~\citep{gargiulo2025task,marczak2025isotropic,lu2024twin,zhao2024loraretriever,sukhbaatar2024btx} select expertise at different times, with one combination chosen before deployment in a fixed mixture and experts selected for each input or token by a router. AdaMerging~\citep{yang2024adamerging} learns fixed coefficients from unlabeled calibration samples. TSV-Merge~\citep{gargiulo2025task} uses task singular vectors to reduce interference. Iso-CTS~\citep{marczak2025isotropic} performs isotropic merging in common and task-specific subspaces. Twin-Merging~\citep{lu2024twin} adjusts contributions for each input, and LoraRetriever~\citep{zhao2024loraretriever} retrieves adapters at inference. Branch-Train-MiX~\citep{sukhbaatar2024btx} retains specialized feed-forward blocks and trains a token-level router. Only selected blocks~\citep{shazeer2017outrageously,fedus2022switch} run for a given token, although resident experts still occupy memory. A joint-task score measures the routed system as a whole. Retesting the same items with one route disabled shows which gains depend on that route.

\noindent\textbf{Source Count, Order, and Interaction.}
Comparisons of expert combinations~\citep{dou2026superai,bolton2026simmerge,zhou2026emergentmerge} show that adding an expert can improve target performance or interfere with existing skills, while adding experts in a fixed sequence changes both their number and their identity. A study of four model families with twelve fine-tuned checkpoints per base~\citep{hitit2025systematic} found task arithmetic~\citep{ilharco2022editing} comparatively stable when expert objectives overlapped. SuperAI's scaling experiments~\citep{dou2026superai} expanded from one to fifteen sources in a fixed order for each target domain. Scores fell by 7.7 points on average across four tracked domains and three hosts, compared with declines of 12.8 for Theseus and 13.4 for Transport and Merge. These comparisons~\citep{rinaldi2026theseus,cui2026transport} estimate relative interference along the tested sequences. Since the number and identity of the sources changed together, the result cannot establish an effect of count alone. Comparisons across subsets of equal size~\citep{bolton2026simmerge} address membership, while permutations of a fixed subset address order in sequential methods. Activation auditing~\citep{zhou2026emergentmerge} identified a capability that emerged during joint training but failed to appear in a weighted merge of the two single-task models, showing that the way task signals interact can affect which capabilities develop.

\LKTakeaway{Adding experts~\citep{hitit2025systematic,yadav2025mergingscale} changes both the number of sources and the knowledge they bring. A decline along one fixed sequence~\citep{dou2026superai} cannot establish a capacity limit without comparing other source sets and orders.}

\subsection{Preserving Existing Capabilities under Deployment Constraints}
\label{subsec:knowledge-retention}

The 10B hybrid of parameter and data-flow merging~\citep{akiba2025evolutionary} achieved the highest MGSM-JA~\citep{shi2022language} score among the tested recipes but averaged 66.2 across nine Japanese tasks, compared with 70.5 for the 7B parameter merge. The relevant baseline depends on the capability at issue. For a fixed host, we ask which of its original successes survive. For a merge of peers~\citep{yadav2025mergingscale,he2026mergebench}, we compare the result with the individual specialists and their common base where one exists. Distillation~\citep{hinton2015distilling} and compression~\citep{frantar2023sparsegpt,frantar2022gptq} introduce further changes to the deployed system, whose retained abilities must be weighed against search and inference costs.

\noindent\textbf{Item-Level Retention and Recovery.}
Paired item-level evaluations~\citep{dutta2024accuracy,chen2024continual,zhang2026factprop,o2026can,sun2025unveiling,maini2024tofu} track each question the recipient answered correctly before fusion, revealing losses that newly correct answers can offset in the average. SuperAI~\citep{dou2026superai} reported that mean accuracy on massive multitask language understanding (MMLU)~\citep{hendrycks2020measuring} across three hosts fell from 50.9\% to 45.9\% after integrating fifteen sources. This five-point decline gives the net change. Item-level analysis~\citep{dutta2024accuracy} distinguishes losses from gains that offset them. Let $C_0$ and $C_m$ contain the test items answered correctly before fusion and after merging $m$ sources under the same protocol. When $C_0$ is nonempty, $|C_0\cap C_m|/|C_0|$ is the fraction of those original items still answered correctly, with $|\cdot|$ denoting the number of items in a set. Evaluations of related facts and attributes~\citep{chen2024continual,zhang2026factprop} expose collateral changes. Paraphrase and recognition tests~\citep{o2026can,sun2025unveiling} examine whether lost answers remain accessible by another route. TOFU~\citep{maini2024tofu} defines in advance which facts should be forgotten and which should remain accessible, so an answer lost after unlearning can be evaluated against the intended outcome for that fact.

\noindent\textbf{Distribution Shifts and Competing Objectives.}
Studies of retention and transfer~\citep{pruksachatkun2020intermediate,bakouch2025smollm3,wortsman2022robust,rame2023rewarded} use different baselines to ask whether an LFM has lost a previously demonstrated capability or whether source-task training has impaired performance on a new task. Forgetting~\citep{biderman2024lora} is measured against an earlier checkpoint on the original tasks. The baseline for negative transfer~\citep{pruksachatkun2020intermediate} is the same base model trained on the target task with comparable supervision and no source-task stage. SmolLM3~\citep{bakouch2025smollm3} illustrates recovery within a single training lineage. After reasoning training reduced long-context performance, merging with an earlier checkpoint restored the base model's RULER~\citep{hsieh2024ruler} score at context lengths up to 128k tokens. Weight-space ensembles for fine-tuning (WiSE-FT)~\citep{wortsman2022robust} evaluate interpolated weights on target and shifted distributions, while Rewarded Soups~\citep{rame2023rewarded} compares competing rewards, illustrating how the apparent retention of a capability depends on the inputs and the scoring objective.

\noindent\textbf{Capability Retention after Distillation.}
Distillation evaluations~\citep{xie2021viewpoint,huang2017like,wang2020minilm,lu2025onpolicy,tang2026policy,wan2024fusellm,boizard2025uld,lksurvey2x25} ask which teacher capabilities a student can reproduce independently and which of its own pre-distillation capabilities it retains. Comparing an unaided student with its teacher on held-out inputs measures how well the student reproduces the teacher's capability. If the student had capabilities before distillation, a comparison with its own earlier checkpoint measures which of those it retained. For a student trained from scratch, a matched student trained without the teacher signal tests what that supervision added. Teacher outputs~\citep{hinton2015distilling} can convey preferences among answers, while spatial activation patterns~\citep{xie2021viewpoint,huang2017like} and attention relations~\citep{wang2020minilm} can supervise intermediate computations. A compute-controlled comparison of hidden-layer and logit distillation~\citep{lksurvey2x25} found that matching intermediate states lowered perplexity at shared hyperparameters without consistently improving downstream task scores. On-policy distillation~\citep{lu2025onpolicy} provides feedback on the student's own generations. Experiments with student-generated samples~\citep{tang2026policy} found that the choice of divergence objective affected acquisition of new facts and composition of existing knowledge differently. Across vocabularies, FuseLLM~\citep{wan2024fusellm} aligns token predictions on shared text, while Universal Logit Distillation~\citep{boizard2025uld} compares sorted probability masses. Similar output probability profiles can assign the highest probability to different answers, so independent performance on unseen questions remains the test of what the student can do after distillation.

\noindent\textbf{Capability Retention after Pruning and Quantization.}
Pruning and quantization studies~\citep{frantar2023sparsegpt,frantar2022gptq,cui2026barq,namburi2023cost,jin2023cost,lksurvey1x10} show that factual recall and in-context learning~\citep{brown2020language} can deteriorate at different rates under compression, a distinction that perplexity alone cannot capture. Wanda~\citep{sun2024simple} scores connections using weight magnitudes and input activations. SparseGPT~\citep{frantar2023sparsegpt} compensates for pruning through layerwise reconstruction, while balanced assignment refinement for quantization (BARQ)~\citep{cui2026barq} refines the codebooks used to represent weights at low precision. Mixed-precision quantization~\citep{lksurvey1x10} uses numerical and structural measures of sensitivity to allocate precision unevenly across components. Compression evaluations~\citep{namburi2023cost,jin2023cost} found that factual recall and in-context learning can deteriorate at different rates under high compression. Perplexity alone cannot reveal which previously accessible answers were lost. Pairing pre- and post-compression answers on the same items~\citep{dutta2024accuracy} with measured memory use and latency shows which previously accessible answers were lost and what resources the compression saved.

\noindent\textbf{Search Cost and Inference Cost.}
Cost evaluations of model merging~\citep{akiba2025evolutionary,he2026mergebench} distinguish the one-time expense of finding a merge from the memory required to serve it and the computation required for each request. Model Soups~\citep{wortsman2022model} combines several fine-tuned checkpoints offline and deploys a single set of weights of the original size. Evolutionary merging~\citep{akiba2025evolutionary} adds candidate evaluations during search, a longer layer sequence adds inference computation, and dynamic routing~\citep{lu2024twin,sukhbaatar2024btx} can require storage for experts that only some inputs activate. MergeBench~\citep{he2026mergebench} compares task gains, forgetting, and runtime efficiency across five domains under a common protocol. A merge selected once may be economical over many requests even if its search is expensive. Amortizing search over the expected number of requests and comparing measured memory use and per-request latency shows when a more expensive search can pay off in deployment.

\LKTakeaway{A merge~\citep{dou2026superai,dutta2024accuracy} can improve its average score while losing answers the recipient previously got right. Retention is clearest when measured on those same items and reported separately for each task that matters in deployment.}

% \FloatBarrier

\section{Evaluation of Latent Knowledge and Model Capabilities}
\label{sec:applications}

\begin{figure}[t]
\centering
\includegraphics[width=\linewidth]{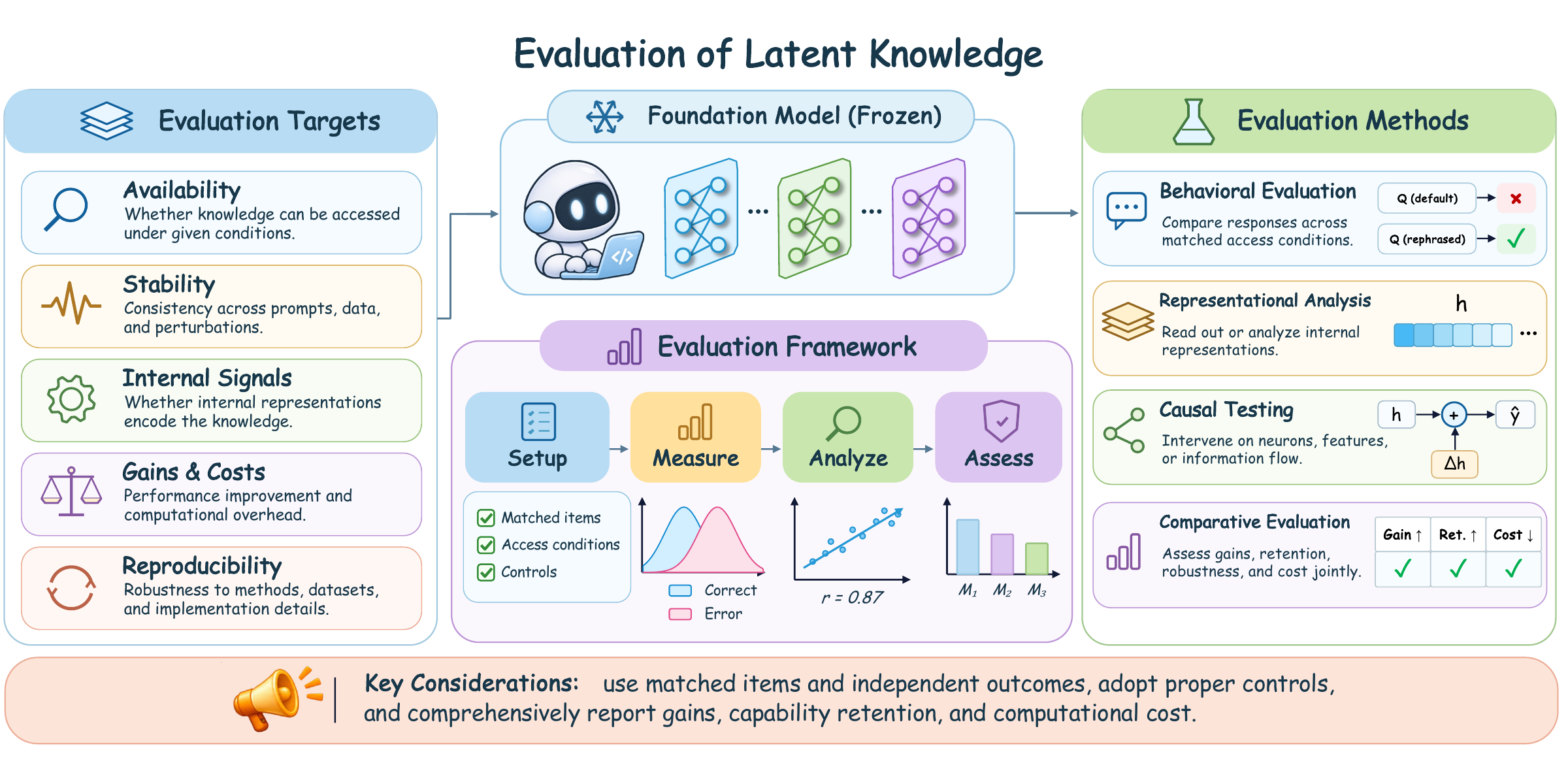}
\caption{\textbf{A framework for evaluating latent knowledge in foundation models.} The same question $Q$~\citep{elazar2021consistency,shi2026correct} is compared across access conditions. A readout~\citep{belrose2023eliciting} predicts an answer $\hat y$ from a hidden state $h$, and a perturbation $\Delta h$~\citep{meng2022locating} tests whether changing the state affects the answer. The models $M_1$--$M_3$ and correlation $r$~\citep{cui2026dv} illustrate a comparison between an internal score and model performance. Arrows indicate the preferred directions for task gain, capability retention (Ret.), and cost.}
\label{fig:6_overview}
\end{figure}

Section~\ref{sec:stimulate} distinguished what a recipient already knew from information supplied by a donor. Evaluating latent knowledge~\citep{christiano2021elk,burns2022discovering,li2025knowledge} requires identifying both the information available and the unit on which an outcome is scored. Sections~\ref{subsec:availability} and~\ref{subsec:stability} follow individual knowledge items across conditions, first asking when an answer can be recovered and then how its internal support changes. Section~\ref{subsec:reliability} tests internal signals against independent outcomes for a response or an entire LFM. Section~\ref{subsec:tradeoff} compares the gains, losses, and costs of changing a system. Section~\ref{subsec:resources} examines which observations and data splits make these claims reproducible. Figure~\ref{fig:6_overview} summarizes the comparisons.

The capability domains in Figure~\ref{fig:6-1} identify what a task requires. Capability classifications~\citep{burnell2026measuring,huber2025llms,yang2024ai45,morris2024position} distinguish cognitive functions, their dependencies, and the range of tasks over which performance holds. A single response~\citep{hoy2018alexa,openai2024gpt4technicalreport,team2023gemini} can draw on several domains. In cross-lingual factual recall~\citep{fierro2024multilingual,ifergan2025beneath}, recognizing a translated name bears on perception and representation, inferring an attribute bears on reasoning, and expressing the answer in another language~\citep{xu2023language} bears on transfer. Each can be scored on the same item in Sections~\ref{subsec:availability} and~\ref{subsec:stability}, or compared before and after transfer in Section~\ref{subsec:tradeoff}. Self-monitoring and external evaluation~\citep{flavell1979metacognition,liu2026metacognition} cut across these domains. Section~\ref{subsec:reliability} distinguishes an assessment of one answer from an assessment of the LFM across tasks.

\FloatBarrier
\subsection{Measuring Knowledge Availability across Access Conditions}
\label{subsec:availability}

Availability~\citep{jiang2020can,hew2026between} concerns which access conditions allow a particular fact to be recovered. We follow one person's city of birth from free recall through reformulation, recognition, and the provision of external evidence. Readouts~\citep{alain2016understanding,ghandeharioun2024patchscopes} then ask what an evaluator can recover before generation, and interventions~\citep{vig2020causal,geva2023dissecting} test whether that information contributes to the LFM's response.

\begin{figure*}[!t]
\centering
\input{figures/ch6-02-capability-domains}
\caption{\textbf{Capability domains involved in latent knowledge evaluation.} Perception and representation~\citep{radford2021learning,wu2025semantic} concern encoded content, cognition and reasoning~\citep{stolfo2023mechanistic,yang2024latentmultihop} concern its use in inference, and application and transfer~\citep{chi2023can,todd2024function} concern its reuse under new conditions. Trustworthiness and evaluation~\citep{bai2022constitutional,kadavath2022language} concern monitoring, measuring, and constraining behavior across all three domains. Each domain lists representative evidence clusters and studies.}
\label{fig:6-1}
\end{figure*}

\noindent\textbf{Recall under Default Conditions.}
LAMA~\citep{petroni2019language} and prompt-template comparisons~\citep{jiang2020can} show that interpreting factual recall requires specifying both the question an LFM receives and the answers the evaluator accepts. For the illustrative birthplace question, the reference is a freely generated city name scored against accepted aliases. Scoring candidate cities using the LFM's probabilities for the original prompt~\citep{hew2026between} changes the evaluator's rule. Listing the cities in the prompt also changes what the LFM sees. Comparing the original and rephrased free responses item by item~\citep{elazar2021consistency} shows which birthplaces the new wording recovers.

\noindent\textbf{Recovery under Equivalent Formulations.}
Paired recall tests~\citep{shi2026correct,dutta2024accuracy} identify previously missed facts an LFM answers correctly after rephrasing and previously correct answers it loses, even when overall accuracy barely changes. A paraphrase can recover some initially missed answers and spoil some initially correct ones. The recovery and loss rates are therefore computed over different sets of facts. Trying several formulations~\citep{jiang2020can} also gives a different estimate from using one prespecified formulation. Cross-lingual recall~\citep{fierro2024multilingual,wendler2024llamas,wu2025semantic} raises an additional scoring issue. A translated city name may be factually correct even when the LFM answers in a language other than the one requested. In cross-lingual birthplace questions, scoring the city and the response language separately~\citep{tang2024language,dumas2025separating} distinguishes a factual error from a correct city name given in a different language.

\noindent\textbf{Recognition Cues and Supplied Evidence.}
Recognition and context experiments~\citep{yu2023factualrecall,petroni2019language,jiang2020can,chen2022rich} vary the cues available to an LFM across free response, multiple choice, and extraction from a supplied passage. Four plausible cities allow recognition and elimination. A biography that names the city allows direct extraction. A biography that gives only the country narrows the possibilities but generally leaves several cities compatible with the evidence. After a failed attempt at free recall, selecting the correct city~\citep{hew2026between} is consistent with recognition, whereas reporting it after reading a biography that names it is also consistent with direct extraction.

\noindent\textbf{Readability from Hidden States.}
Controlled readout experiments~\citep{alain2016understanding,belrose2023eliciting,ghandeharioun2024patchscopes} test whether a target attribute can be decoded from an LFM's hidden states before it generates an answer. For a city-of-birth readout, all paraphrases for a given person belong in the same split. A question-only predictor and a label-control task~\citep{hewitt2019designing}, matched for supervision, help establish what the hidden state contributes beyond the person's name and what the readout can learn from its labels. Successful decoding on held-out people~\citep{ravichander2021probing} supports a claim about information accessible to that readout. Even if a readout recovers the birth cities of people held out from training, testing whether the LFM uses that information in its own answers~\citep{elazar2021amnesic} requires intervening on the relevant states and measuring the effect on generation.

\noindent\textbf{Causal Contributions to Answer Generation.}
Targeted state substitutions~\citep{vig2020causal,geva2023dissecting,yao2024knowledgecircuits,makelov2024subspace} test whether an internal signal influences answer generation by measuring how exchanging that signal between examples changes the probabilities of candidate answers. Replacing a candidate state with one from a person born in a different city~\citep{huang-etal-2024-ravel} should shift probability toward the donor's city if that state carries relevant information. A change confined to this question is more specific than a change that also alters answers about occupation. A related two-hop test~\citep{yang2024latentmultihop,biran2024hopping} asks for the birth country. Cities within one country predict the same country answer, while cities in different countries predict different answers. In a two-hop birthplace question, a change in the predicted country supports inference through the birth city only if the donor state can be ruled out as a direct source of country information.

\LKTakeaway{The same correct city can reflect free recall, recognition among alternatives, or extraction from supplied text. An availability score~\citep{hew2026between,yu2023factualrecall} is interpretable only in light of what the LFM saw and what it had to produce.}

\begin{figure}[!t]
\centering
\includegraphics[width=0.96\linewidth]{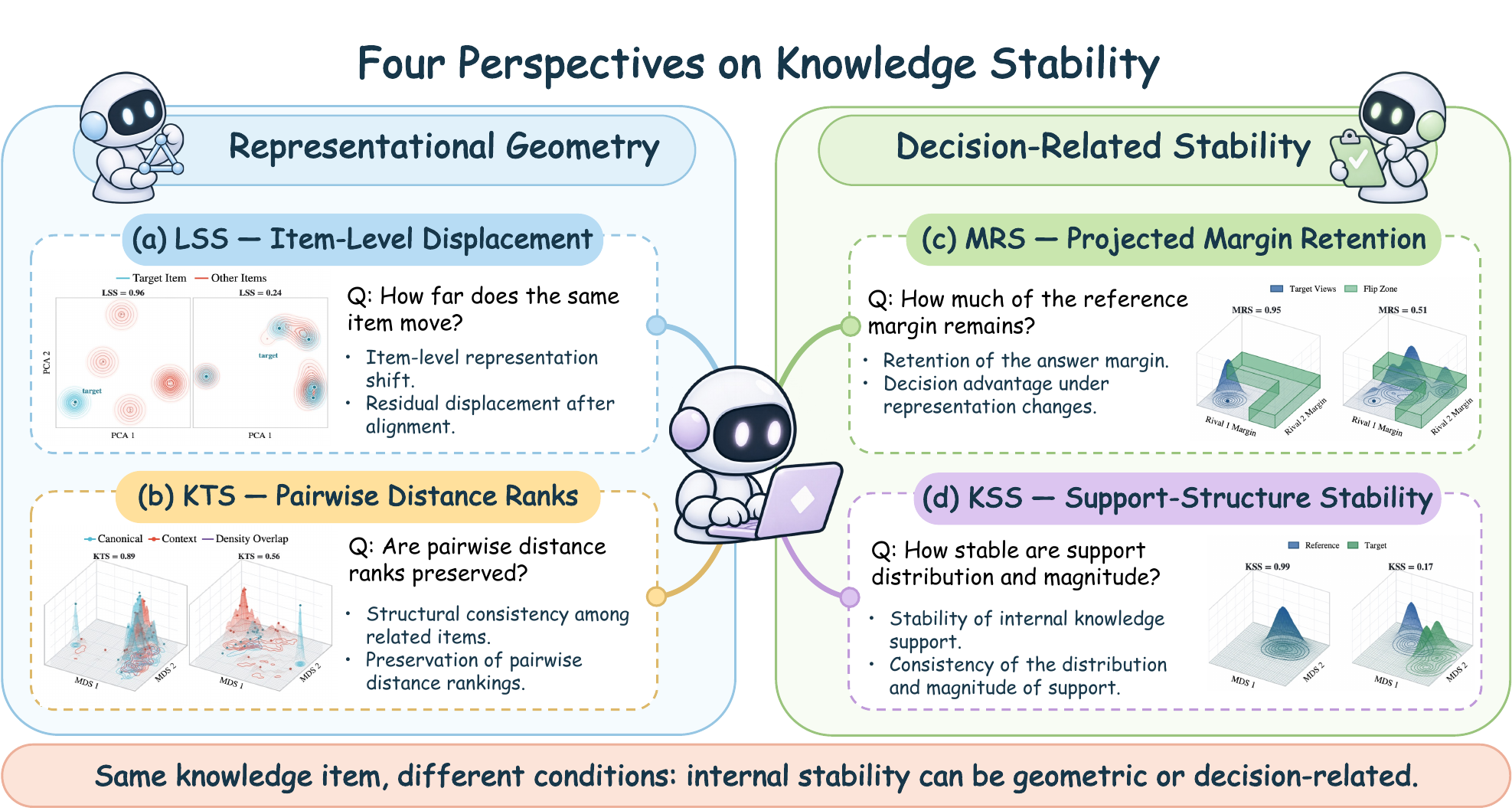}
\caption{\textbf{Four perspectives on knowledge representation stability.}
(a) Latent state stability (LSS)~\citep{shi2026correct} is higher when an item's aligned representation stays closer to its reference, relative to typical distances between items.
(b) Knowledge topology stability (KTS)~\citep{shi2026correct} measures how well the ordering of pairwise distances within a group is preserved.
(c) The margin retention score (MRS)~\citep{shi2026evaluating} uses a first-order approximation to estimate how much of the reference prediction's logit advantage survives. The reference prediction can be incorrect.
(d) Latent knowledge support-structure stability (KSS)~\citep{shi2026evaluating} compares the distribution and total magnitude of positive support across channel groups for reference-correct items.}
\label{fig:knowledge_stability}
\end{figure}

\subsection{Measuring the Stability of Knowledge Representations}
\label{subsec:stability}

A repeated answer~\citep{shi2026evaluating} can conceal a narrower margin over a competitor or a change in which internal channels support it. We compare answers to matched items before examining their representations. EpiStableBench~\citep{shi2026correct} supplies the item and group measures in Figure~\ref{fig:knowledge_stability}(a,b). MMStableBench~\citep{shi2026evaluating} supplies the answer-margin and channel-support measures in panels (c,d). Their behavioral significance depends on whether the task is to identify an answer change already observed or predict failure in a condition still held out.

\noindent\textbf{Matched Items and Reference Conditions.}
Matched factual queries~\citep{jiang2020can,petroni2019language,shi2026correct,tang2024language,wendler2024llamas,fierro2024multilingual,zhang2025mc,lksurvey2x17} track the same facts across wordings, languages, or modalities to assess how changes in access conditions affect answers and internal representations. ParaRel~\citep{elazar2021consistency} used 328 English paraphrase templates spanning 38 relations and found that answer consistency varied substantially by relation. Two templates can also elicit the same wrong answer. MC-MKE~\citep{zhang2025mc} tests modality consistency in multimodal knowledge editing. An example of modality-specific editing failure~\citep{lksurvey2x17} illustrates the distinction. After a target genre was changed to rock, asking about the band in a photograph yielded the edited genre, while naming the same band elicited its original genre, bachata. EpiStableBench~\citep{shi2026correct} follows 4,411 factual and mathematical items across 76,766 queries that vary wording, format, context, or language. It extracts the residual state at the final input token, maps selected layers into a common space within each LFM using J-Lens~\citep{gurnee2026verbalizable}, and averages representations for each item and condition. Comparing only items with representations available in both conditions prevents differences in sample composition from being mistaken for representational drift.

\noindent\textbf{Residual Displacement of Individual Items.}
Latent state stability (LSS)~\citep{shi2026correct} is higher when an item's aligned representation~\citep{gurnee2026verbalizable} moves less relative to typical distances between distinct reference items. For a birthplace fact, the comparison follows the same person across two wordings. A transformation fitted on other items removes shared translation, orthogonal rotation or reflection, and uniform rescaling. The remaining Euclidean distance~\citep{shi2026correct} is normalized by the median spacing of distinct reference items in the comparison group, with a small numerical stabilizer. If $\bar d$ is the median normalized displacement across alternative conditions, averaged over selected layers, then $\mathrm{LSS}=1/(1+\bar d)$. A high LSS places the item close to its aligned reference position, while the correctness of its answer requires an independent assessment.

\noindent\textbf{Distance Rankings within Knowledge Groups.}
Group-level representation comparisons~\citep{shi2026correct,ding2021grounding,davari2023reliability} measure how much of the similarity structure or the ordering of pairwise distances among the same items survives a change in conditions. Centered kernel alignment (CKA)~\citep{kornblith2019similarity} compares matrices of similarities among examples and can identify corresponding layers in independently trained networks. Knowledge topology stability (KTS)~\citep{shi2026correct} instead compares the rank order of within-group distances. It centers the common items separately in each condition, computes cosine distances for every pair, and averages Spearman correlations over eligible condition pairs and layers. One item's nearest neighbors can change while the group ordering remains broadly stable. Functional validation studies~\citep{ding2021grounding,davari2023reliability} also found that similarity metrics can respond to changes with little effect on tested behavior. Testing whether preserved geometry helps identify reliable responses requires comparing the geometric measure with independently scored answers.

\noindent\textbf{Answer Margins and Internal Support.}
Multimodal consistency tests~\citep{shi2026evaluating,chen2025modality,wu2025mitigating} show that changes in viewpoint or option order can alter the correct answer's score margin or the internal channels supporting it even when the answer remains correct. CircularEval in MMBench~\citep{liu2024mmbench} counts a question as solved only if the LFM selects the correct answer under every cyclic shift of the options. MMStableBench~\citep{shi2026evaluating} tracks 19,452 items across variations in viewpoint, wording, and option order, matching scores by answer identity. Its margin retention score (MRS) uses a first-order approximation to estimate whether the reference prediction retains its logit advantage over alternatives, including when the prediction was wrong. Its latent knowledge support-structure stability (KSS) compares the distribution and total magnitude of positive support across channel groups using a fixed reference margin gradient. KSS is evaluated on reference-correct items. The LFM can thus continue to select the correct answer as its lead narrows or its support shifts between channels. Modality-conflict benchmarks~\citep{chen2025modality,wu2025mitigating} ask which source determines an answer when image and text disagree. An LFM's choice when image and text conflict is interpretable as a preference between sources only if the same items establish that it can use each source on its own.

\noindent\textbf{Identifying Answer Flips and Predicting Errors under Held-Out Conditions.}
EpiStableBench~\citep{shi2026correct} and MMStableBench~\citep{shi2026evaluating} illustrate how the timing of an internal measurement distinguishes predicting errors under a new condition from detecting answer flips after an LFM has processed the changed input. On factual questions, EpiStableBench augmented the same output-based predictor with different geometry measures. For failure prediction, adding LSS and KTS~\citep{shi2026correct} raised the area under the receiver operating characteristic curve (AUROC) from 0.599 to 0.615 for Qwen2.5-3B~\citep{qwen2025qwen25technicalreport} and from 0.715 to 0.733 for Qwen2.5-7B. Within-relation CKA~\citep{kornblith2019similarity} yielded 0.603 and 0.717, respectively. Across the study's 16 LFMs, stability did not consistently increase with size or accuracy. MMStableBench~\citep{shi2026evaluating} used MRS from the changed condition to identify answer flips across four multimodal LFMs. Adding MRS to the reference margin and condition raised mean AUROC from 0.814 to 0.886. In a separate test, KSS measured on the remaining conditions distinguished groups whose accuracy under the held-out condition differed by up to 15.6 percentage points. Whether internal signals remain useful for either task in other modalities or after an LFM has been trained to maximize stability requires independent testing (Section~\ref{subsec:open-utility}).

\LKTakeaway{A stability measure computed after a prompt change~\citep{shi2026evaluating} can help detect that an answer flipped. Predicting failure before the new prompt is processed~\citep{shi2026correct} requires a signal available in advance and a test on held-out conditions.}

\subsection{Assessing Responses and Model Capabilities with Internal Signals}
\label{subsec:reliability}

Section~\ref{sec:readout} asked what an internal state encodes. Here the question is which independently observable outcome it predicts. Response evaluations~\citep{ackerman2026evidence,kadavath2022language} can ask before generation whether the LFM will succeed under a specified decoding protocol, or judge the correctness of a particular answer after generation. We compare these outcomes with self-reports~\citep{macar2026introspective,lederman2026dissociating}, reasoning traces~\citep{guan2025monitoring}, and decisions to answer or refuse~\citep{zhao2025harmrefusal}, before shifting from individual responses to capability rankings across LFMs.

\noindent\textbf{Correctness of Individual Responses.}
Response-level reliability assessments~\citep{azaria2023internal,marks2023geometry,orgad2025llms,han2025simple,farquhar2024entropy,kossen2024sep,lksurvey3x7,lksurvey3x11} compare internal scores with independently verified factual judgments to test whether those scores identify errors in individual answers. Circe~\citep{miao2026circe} combines the alignment of attention updates with later feed-forward changes, the hidden-state trajectory, and generated-token likelihood. Its weights are selected on development data and fixed for testing, so scoring a new response requires neither repeated sampling nor a reference answer. Sequential internal variance representation (SIVR)~\citep{lksurvey3x7} tracks how hidden states vary across layers for each token, while information-flow scores~\citep{lksurvey3x11} trace the contributions of context tokens to a prediction. Both can be tested against the eventual correctness of the same answer. Semantic entropy~\citep{farquhar2024entropy} groups sampled answers by meaning and measures disagreement across those groups. Semantic entropy probes~\citep{kossen2024sep} estimate from one generation whether that disagreement would exceed a threshold. An LFM that repeatedly names the same wrong city can score low on both measures of disagreement. Verified city names provide the independent labels needed to test whether an internal score detects such errors.

\noindent\textbf{Answerability, Calibration, and Selective Risk.}
Answerability and confidence assessments~\citep{ackerman2026evidence,li-etal-2026-decoding} distinguish predicting whether an LFM can answer a question before generation from judging the correctness of a particular answer after generation. SelfAware~\citep{yin2023dontknow} evaluates recognition of questions whose answers are undetermined. A question with a determinate answer may still be difficult for an LFM. Before generation, $P(\mathrm{IK})$~\citep{kadavath2022language} estimates the probability that the model can answer the question correctly (IK stands for ``I know''). This estimate was difficult to calibrate on new tasks. After generation, $P(\mathrm{True})$~\citep{kadavath2022language,farquhar2024entropy} estimates whether a particular answer is correct. A calibrated score of 80\% should correspond to approximately 80\% correctness among comparable responses. When the LFM can abstain, coverage is the fraction answered, and selective risk is the error rate among those answers. Probes tested on two latent-reasoning systems~\citep{li-etal-2026-decoding} helped select questions to answer but performed poorly at ranking alternative solutions to the same question. In a multi-turn task, an open question is whether internal stability or output confidence better identifies answers that need human review. With the same review budget, each policy could use only signals available at the time of referral. Independently scoring the final outcomes of all tasks~\citep{lakkaraju2017selective}, including those never referred, would show which policy leaves fewer errors.

\noindent\textbf{Introspective Reports and Trace-Based Monitoring.}
Introspection and external monitoring studies~\citep{lederman2026dissociating,guan2025monitoring,turpin2023language,frasertaliente2026nla} examine what LFMs can report about their own computations and what an observer can infer about their behavior from reasoning traces. With wording held fixed between intervention and control trials, some post-trained models~\citep{macar2026introspective} detected injected concept directions across several prompts. Concept identification~\citep{lederman2026dissociating} could nevertheless reflect familiar guesses. Detection needs unperturbed trials, identification needs a guessing baseline, and access to naturally recalled content requires a separate test. Monitorability~\citep{baker2025monitoring} asks what an observer can infer. Adding a reasoning trace~\citep{guan2025monitoring} to the actions visible on an episode improved detection of some target behaviors. Comparing the same observer on matched episodes at a fixed false-positive rate measures the added information. Whether a stated reason shaped the answer is a causal question, since biasing cues~\citep{turpin2023language} can affect decisions while going unmentioned in explanations. Natural language autoencoders~\citep{frasertaliente2026nla} offer another observer by decoding a description from an activation. Even when the final answer is correct, an account of tool use from the LFM or a monitor needs corroboration from the actual tool-call log.

\noindent\textbf{Safety Judgments and False Refusals.}
Safety evaluations~\citep{shi2026linguasafetybench,miao2026emorss,wang2024all} distinguish three outcomes for LFMs, namely whether they recognize risk, give harmful responses to harmful requests, or wrongly refuse benign requests. Recognizing that a request contains a risk and deciding how to respond~\citep{arditi2024refusal,zhao2025harmrefusal} can depend on partially separable signals. Lingua-SafetyBench~\citep{shi2026linguasafetybench} distinguishes harmful image--text requests by whether the main risk comes from the image or the text and evaluates these conditions across ten languages. Pairing harmful and benign requests on the same topic~\citep{miao2026emorss} separates the rate of harmful responses among harmful requests from the rate of false refusals among benign ones. Performance on ordinary tasks tracks wider changes in utility. Testing risk recognition and response behavior on the same requests in each language and modality reveals when an LFM's response departs from its own risk judgment.

\noindent\textbf{Model-Level Capability Rankings.}
Model-level capability evaluations~\citep{liang2022holistic,jin2026hierarchical} test whether parameter properties or performance on one task can predict differences among LFMs across a set of benchmarks. DV-Lens~\citep{cui2026dv} groups parameter directions by their downstream vocabulary effects~\citep{geva2021transformer} and measures normalized reconstruction residuals within groups. Across 48 LFMs, the joint DV-Complexity score~\citep{cui2026dv} had a Spearman correlation of $0.904$ with mean performance on five benchmarks. Removing each of the 17 families in turn and recomputing the correlation on the remaining LFMs gave values from $0.888$ to $0.909$. This shows that the observed association persisted after any single deletion. Predicting scores for the omitted family would test out-of-family generalization. A separate analysis of more than 1,500 Llama and Qwen models~\citep{jin2026hierarchical,grattafiori2024llama,qwen2025qwen25technicalreport} associated instruction following with mathematical performance, illustrating why the choice of benchmarks also matters when interpreting a capability ranking. Benchmark scores on a common task suite~\citep{liang2022holistic,srivastava2022beyond} provide the reference for model rankings (Table~\ref{tab:6-evaluation}), so predicting the ranking of a held-out family requires validation against that family's measured scores.

\begin{table}[!t]
% Input inside each table so all font, colour and spacing changes stay local.
\centering
\captionsetup{position=top,skip=6pt}
\ifPDFTeX\fontencoding{T1}\fontfamily{qtm}\selectfont\fi
\footnotesize
\arrayrulecolor{black}
\setlength{\extrarowheight}{0pt}
\setlength{\aboverulesep}{0pt}
\setlength{\belowrulesep}{0pt}
\setlength{\heavyrulewidth}{0.65pt}
\setlength{\lightrulewidth}{0.37pt}
% Both heading rows are 12 pt high, with their midpoint 2 pt above the baseline.
\newcommand{\lkhead}[1]{%
  \raisebox{0.4pt}[8.4pt][3.6pt]{\fontsize{8pt}{10pt}\selectfont\bfseries #1}}
\newcommand{\lkref}[1]{\nobreak\hspace{1.5pt}{\scriptsize\cite{#1}}}
\newcommand{\lkbandrow}[2]{%
  \rowcolor[gray]{0.925}\multicolumn{#1}{l}{%
    \raisebox{\dimexpr 2pt-\height/2+\depth/2\relax}[8pt][4pt]{%
      \fontsize{8pt}{10pt}\selectfont\bfseries\itshape #2}}\\}
\newcommand{\lkband}[2]{\midrule\lkbandrow{#1}{#2}}
\let\lkdashband\lkband

\newcommand{\lkInterfaceRule}{%
  \noalign{\hbox to \linewidth{\color{black!38}%
    \xleaders\hbox{\rule{5pt}{0.32pt}\kern2pt}\hfill}}}
\caption[Evaluation of latent knowledge and model capabilities]{\textbf{Evaluation of latent knowledge, responses and systems.} Each measure is paired with its unit and reference. F1 is the harmonic mean of precision and recall. AUROC is the area under the receiver operating characteristic curve, and MSE is mean squared error.}
\label{tab:6-evaluation}
\footnotesize
\renewcommand{\arraystretch}{1.07}
\setlength{\tabcolsep}{2.6pt}
\begin{tabularx}{\linewidth}{Q{.94}Q{1.20}Q{.71}Q{1.015}Q{1.135}}
\toprule
\lkhead{Observed interface} & \lkhead{Study or benchmark} & \lkhead{Target and unit} & \lkhead{Test or reference} & \lkhead{Measure} \\
\lkband{5}{Recall and Grounding}
Token predictions & ParaRel\lkref{elazar2021consistency} & Fact & Paraphrased queries & Answer consistency \\
\lkInterfaceRule
\rowcolor[gray]{0.972}  & FreshQA\lkref{vu-etal-2024-freshllms} & Dated question & Dated reference & Answer accuracy \\
\rowcolor[gray]{0.972}  & POPE\lkref{li-etal-2023-evaluating} & Image--object pair & Object-presence labels & Object-presence F1 \\
\rowcolor[gray]{0.972} \multirow{-3}{*}{Generated text} & FActScore\lkref{min-etal-2023-factscore} & Atomic claim & Reference corpus & Factual precision \\
\lkInterfaceRule
Calibration data & EviCast\lkref{wang2026evicast} & Retrieval setup & Without retrieval & Predicted net gain \\
\lkInterfaceRule
\rowcolor[gray]{0.972}  & LAMA\lkref{petroni2019language} & Fact & Gold object & Top-1 accuracy \\
\rowcolor[gray]{0.972} \multirow{-2}{*}{Token scores} & Prompt mining\lkref{jiang2020can} & Fact & Alternative templates & Top-1 accuracy \\
\lkInterfaceRule
Hidden states & Quirky Models\lkref{mallen2023eliciting} & Question truth & Truth labels & Probe AUROC \\
\lkdashband{5}{Representations and Mechanisms}
 & EpiStableBench\lkref{shi2026correct} & Fact and group & Matched query variants & State and topology stability \\
 & SAEBench\lkref{karvonen2025saebench} & Sparse dictionary & Other dictionaries & Disentanglement, utility \\
 & Probe controls\lkref{hewitt2019designing} & Probe & Random labels by type & Selectivity \\
\multirow{-4}{*}{Hidden states} & Truth directions\lkref{marks2023geometry} & Statement truth & Truth labels & Probe accuracy \\
\lkInterfaceRule
\rowcolor[gray]{0.972} States, gradients, logits & MMStableBench\lkref{shi2026evaluating} & Knowledge item & Views, prompts, options & Margin and support stability \\
\lkInterfaceRule
Activation patching & MIB (variable track)\lkref{mueller2025mib} & Causal variable & Counterfactual output & Interchange accuracy, MSE \\
\lkInterfaceRule
\rowcolor[gray]{0.972} Interventions & Causal abstraction\lkref{geiger2025causal} & Causal variable & Abstract intervention & Counterfactual agreement \\
\lkdashband{5}{Confidence and Monitoring}
 & Semantic entropy probes\lkref{kossen2024sep} & Answer uncertainty & Sampled semantic entropy & High-entropy probability \\
 & Hallucination probes\lkref{orgad2025llms} & Answer & Correctness labels & Detection AUROC \\
\multirow{-3}{*}{Hidden states} & Latent selective prediction\lkref{li-etal-2026-decoding} & Answered item & Correct answers & Accuracy at 50\% coverage \\
\lkInterfaceRule
\rowcolor[gray]{0.972}  & SelfAware\lkref{yin2023dontknow} & Answerability & Answerability labels & Unanswerability F1 \\
\rowcolor[gray]{0.972} \multirow{-2}{*}{Generated text} & CoT faithfulness\lkref{turpin2023language} & Rationale & Injected bias cues & Answer shift, cue mention \\
\lkInterfaceRule
Sampled answers & Discrete semantic entropy\lkref{farquhar2024entropy} & Question & Semantic clusters & Semantic entropy \\
\lkInterfaceRule
\rowcolor[gray]{0.972} Samples + scores & Conformal generation\lkref{quach2024conformal} & Answer set & Acceptable answers & Set coverage \\
\lkInterfaceRule
Token scores & $P(\mathrm{True})$ calibration\lkref{kadavath2022language} & Q\&A pair & Observed correctness & Confidence calibration \\
\lkInterfaceRule
\rowcolor[gray]{0.972} States, logits & Circe\lkref{miao2026circe} & Answer & Correctness labels & Correctness AUROC \\
\lkInterfaceRule
Traces, actions & Trace monitoring\lkref{guan2025monitoring} & Episode & Trace visibility & Sensitivity $\times$ specificity \\
\lkInterfaceRule
\rowcolor[gray]{0.972} State sequence & SIVR\lkref{lksurvey3x7} & Answer & Correctness labels & Detection AUROC \\
\lkInterfaceRule
States, attention & Information flow\lkref{lksurvey3x11} & Answer & Correctness labels & Correctness AUROC \\
\lkInterfaceRule
\rowcolor[gray]{0.972} Interventions & Concept injection\lkref{macar2026introspective} & Prompt & Unperturbed trials & Concept detection \\
\lkdashband{5}{Model, Agent and Human--AI Performance}
Weights, scores & DV-Complexity\lkref{cui2026dv} & Model & Benchmark rank & Spearman correlation \\
\lkInterfaceRule
\rowcolor[gray]{0.972} Outputs, scores, runtime & HELM\lkref{liang2022holistic} & Model & Matched scenarios & Task-specific metrics \\
\lkInterfaceRule
Outputs, scores & BIG-bench\lkref{srivastava2022beyond} & Task & Task-specific targets & Task score \\
\lkInterfaceRule
\rowcolor[gray]{0.972} Database, replies & $\tau$-bench\lkref{yao2025taubench} & Episode & Target state, required facts & Task success \\
\lkInterfaceRule
Environment states & ToolSandbox\lkref{lu-etal-2025-toolsandbox} & Episode & Milestones, minefields & Trajectory similarity \\
\lkInterfaceRule
\rowcolor[gray]{0.972} Outcomes, human time & METR time horizon\lkref{kwa2025horizon} & Agent & Human completion times & 50\% time horizon \\
\lkInterfaceRule
Generated text & Lingua-SafetyBench\lkref{shi2026linguasafetybench} & Response & Languages and modalities & Attack success rate \\
\lkInterfaceRule
\rowcolor[gray]{0.972} Outputs, activations & Evaluation awareness\lkref{hua2026evaluation} & Code response & Deployment cues & Type-hint frequency \\
\lkInterfaceRule
Human times & Developer productivity\lkref{becker2025productivity} & Repository task & AI-disallowed tasks & Completion time \\
\lkInterfaceRule
\rowcolor[gray]{0.972} Support logs & Support productivity\lkref{brynjolfsson2025work} & Human agent & Without AI access & Resolved issues per hour \\
\lkdashband{5}{Editing, Transfer and Retention}
 & MQuAKE\lkref{zhong-etal-2023-mquake} & Edit instance & Edit-implied answers & Multi-hop accuracy \\
\multirow{-2}{*}{Generated text} & MGSM-JA merge test\lkref{akiba2025evolutionary} & Math problem & Individual source models & Japanese math accuracy \\
\lkInterfaceRule
\rowcolor[gray]{0.972} Task scores & Sequential edits\lkref{li2024should} & Edited model & Pre-edit checkpoint & Capability retention \\
\lkInterfaceRule
Scores, runtime & MergeBench\lkref{he2026mergebench} & Merged model & Base and specialists & Scores, forgetting, runtime \\
\lkInterfaceRule
\rowcolor[gray]{0.972} States, weights & DECODE\lkref{lksurvey2x17} & Edited fact & Paired vs. split queries & Reliability, generality, locality \\
\bottomrule
\end{tabularx}
\end{table}

\LKTakeaway{Agreement among sampled answers~\citep{farquhar2024entropy} can coexist with a repeated factual error. Response-level reliability~\citep{orgad2025llms,miao2026circe} requires independently checked answers. A model-level indicator~\citep{cui2026dv,jin2026hierarchical} must predict measured capability in held-out families to support claims about new LFMs.}

\subsection{Comparing the Gains and Costs of Elicitation and Transfer}
\label{subsec:tradeoff}

Comparing a baseline and a modified system on the same items~\citep{dutta2024accuracy,li2024should} reveals which answers improve and which previously correct answers are lost. Controls for supplied evidence and donor signals~\citep{shen2026savera,dou2026superai} help attribute gains to their source. We then assess trade-offs across tasks and populations alongside the costs of supervision, search, and inference.

\noindent\textbf{Target Gains and Added Information.}
Prompting~\citep{white2023prompt,liu2023pre}, representation steering~\citep{turner2023steering,rimsky2024steering}, and model editing~\citep{meng2022locating,meng2022mass} can all improve target accuracy, but the extent to which a gain reflects access to existing knowledge depends on whether the intervention supplies information about the answer. In the birthplace example, an answer recovered after a paraphrase~\citep{jiang2020can} and an answer reproduced after a demonstration~\citep{min2022demonstrations} named the city can both raise accuracy. Their interpretation~\citep{cheng2026platoskey} depends on whether the location appeared in the intervention and whether the fact was recoverable beforehand. Testing the same fact with formulations withheld during adaptation~\citep{elazar2021consistency} and without additional answer cues shows whether improved access extends to other ways of asking the question.

\noindent\textbf{Source Contributions on Held-Out Examples.}
Donor controls~\citep{shen2026savera,dou2026superai} test which gains on held-out examples depend on task-relevant information from the donor reaching the recipient LFM. The Japanese mathematics evaluation~\citep{akiba2025evolutionary,shi2022language} in Section~\ref{subsec:multi-source-fusion} jointly scored numerical correctness and the use of Japanese. Separate scores for reasoning language and numerical accuracy would show which failure the merge corrected. For learned interfaces such as SuperAI~\citep{dou2026superai}, shuffling donor signals across training examples while holding the recipient, examples, and module capacity fixed tests how much of the gain depends on correct pairing.

\noindent\textbf{Retention of Previously Correct Answers.}
Paired item-level evaluations~\citep{dutta2024accuracy,li2024should,he2026mergebench} compare responses to the same items before and after a model change to count newly correct answers and losses of previously correct answers separately. For $N$ equally weighted items with fixed binary criteria, if $G$ responses change from incorrect to correct and $L$ change in the reverse direction, then the change in accuracy, measured as a proportion, is $\Delta\mathrm{Acc}=(G-L)/N$. MQuAKE~\citep{zhong-etal-2023-mquake} tests the implications of factual edits across relations. Changing a birthplace to a city in another country should update both the city and the implied country, while leaving the person's occupation intact. Retention is the fraction of previously correct answers preserved on protected items. MergeBench~\citep{he2026mergebench} extends retention comparisons across domains. For graded or nonunique outputs, the same scoring rule should be applied before and after the change. Text-to-image evaluations~\citep{saharia2022photorealistic,ramesh2022hierarchical}, for example, can compare prompt agreement and image quality separately.

\noindent\textbf{Trade-Offs across Tasks and Conditions.}
Comparisons across tasks and user populations~\citep{he2026mergebench,haupt2025centaur,brynjolfsson2025work,becker2025productivity} show that the gains from a method depend on the task used to measure performance and on who uses it. In evolutionary merging~\citep{akiba2025evolutionary}, the 10B hybrid scored higher than the 7B parameter merge on Japanese mathematics~\citep{shi2022language} (55.2\% versus 52.0\%) but lower on average across nine Japanese tasks (66.2 versus 70.5). The comparison changes both merge design and capacity. A deployment decision also needs the weight assigned to each task and the populations for whom the system is intended.
Human--AI studies~\citep{haupt2025centaur,schut2025bridging} change the unit of evaluation from a model to a team. A field study of 5,172 customer-support agents~\citep{brynjolfsson2025work} found that access to an assistant increased issues resolved per hour by 15\% on average. A randomized study of 16 experienced developers working on 246 tasks in familiar repositories~\citep{becker2025productivity} found that access to early-2025 AI tools increased mean completion time by 19\%. Different populations, tools, and outcomes limit comparisons between the two settings. Performance on a fresh task after assistance is withdrawn~\citep{soderstrom2015learning} tests whether users have learned a method they can apply independently (Section~\ref{subsec:open-discovery}).

\noindent\textbf{Supervision, Search, and Inference Costs.}
Cost comparisons for elicitation and transfer~\citep{liang2022holistic,he2026mergebench,dou2026superai} separate the upfront costs of obtaining supervision, training, and search from the cost of each inference so that per-query costs can be estimated at the expected volume. A static merge~\citep{akiba2025evolutionary,wortsman2022model} can require many candidate evaluations yet serve a single set of weights. A routed system~\citep{lu2024twin,sukhbaatar2024btx} or residual module~\citep{dou2026superai} may add computation on individual requests. If $C_{\mathrm{setup}}$ includes preparation and $C_{\mathrm{serve}}$ is the mean serving cost per request, average monetary cost over $Q$ requests is $C_{\mathrm{setup}}/Q+C_{\mathrm{serve}}$. Hardware, batch size, and input and output lengths~\citep{liang2022holistic} determine whether latency and throughput comparisons are meaningful. The 50\% task-completion time horizon from Model Evaluation and Threat Research (METR)~\citep{kwa2025horizon} uses professionals' completion times to characterize the difficulty of tasks an agent solves half the time. Professional completion times characterize task difficulty, whereas estimating an agent's operating cost requires measuring its own runtime and computational resource use.

\LKTakeaway{The preferred merge~\citep{akiba2025evolutionary} can change when the evaluation shifts from one task to a broader mix. A deployment comparison~\citep{he2026mergebench,liang2022holistic} should reflect the intended tasks, the answers gained and lost, and the cost per request at the expected usage volume.}

\subsection{Selecting Benchmarks and Tools for Reproducible Evaluation}
\label{subsec:resources}

A benchmark~\citep{chang2024survey} specifies the cases, reference outcomes, and scoring rules. The model interface~\citep{ghandeharioun2024patchscopes,mueller2025mib} determines which outputs an evaluator can obtain, which states can be read, and where an intervention can be applied. Reproducible evaluation records both the access used to produce a result and the evidence used to score it. The holistic evaluation of language models (HELM) framework~\citep{liang2022holistic} compares systems under matched scenarios, while the beyond the imitation game benchmark (BIG-bench)~\citep{srivastava2022beyond} uses task-specific measures (Table~\ref{tab:6-evaluation}). For both, data splits and uncertainty estimates must match the intended unit of generalization.

\noindent\textbf{Output-Only Tests and Scoring Rules.}
Output-based evaluations~\citep{petroni2019language,christiano2021elk,mallen2023eliciting,min-etal-2023-factscore,li-etal-2023-evaluating,yao2025taubench,lu-etal-2025-toolsandbox,shi2026culture} define success at a particular level because checking a fact, judging an entire response, and verifying completion of an agent task require different scoring rules. Toxicity ranking~\citep{das2022one} and grammatical correction~\citep{bryant2023grammatical} score relations between responses and judgments or acceptable edits. In tests of faithful reporting~\citep{christiano2021elk,mallen2023eliciting}, a change in a visible prompt cue can change the reported answer to a fixed question. FActScore~\citep{min-etal-2023-factscore} checks the individual factual claims in a biography, while polling-based object probing evaluation (POPE)~\citep{li-etal-2023-evaluating} tests visual grounding through object-presence questions. Evaluations of cultural fidelity in image generation~\citep{shi2026culture} likewise check which requested cultural details survive in the image, a finer target than general visual quality. For an agent, success may be observable in the world as well as in its reply. The tool--agent--user benchmark ($\tau$-bench)~\citep{yao2025taubench} evaluates final database states and replies, while ToolSandbox~\citep{lu-etal-2025-toolsandbox} also scores intermediate milestones. When two action sequences reach the same final state, a record of required intermediate steps can establish which route fulfilled the task requirements.

\noindent\textbf{Readouts from Recorded Activations.}
Activation readouts~\citep{alain2016understanding,belrose2023eliciting,lieberum2024gemma,huben2024sparse,karvonen2025saebench,shi2026correct} depend on the checkpoint, layer, and token position sampled and on the mapping or feature dictionary used to interpret the recorded values. Logit Lens~\citep{nostalgebraist2020logitlens} requires the checkpoint, output mapping, layer, and token position. Tuned Lens~\citep{belrose2023eliciting} also requires the learned calibration map. For a sparse feature~\citep{huben2024sparse,lieberum2024gemma}, an index identifies a direction only within its particular dictionary and checkpoint. SAEBench~\citep{karvonen2025saebench} found that better reconstruction and sparsity did not consistently predict feature separation or downstream utility. Reproducing item displacements and within-group distance rankings in EpiStableBench~\citep{shi2026correct} requires the mapping from each query to its underlying knowledge item so that records can be matched across conditions.

\noindent\textbf{Controlled Interventions in Model Computation.}
Controlled interventions~\citep{conmy2023towards,marks2025sparse,ghandeharioun2024patchscopes,makelov2024subspace,geiger2025causal,mueller2025mib} test how a specified state, connection, or computational path affects the output and therefore require access to the altered computation even when only outputs are scored. An evaluation-awareness intervention~\citep{hua2026evaluation} reduced the difference in Python type-hint use between test and deployment prompts in an LFM trained to respond to evaluation cues. Circuit discovery~\citep{conmy2023towards} and sparse-feature methods~\citep{marks2025sparse} identify candidate sites. Patching~\citep{ghandeharioun2024patchscopes,zhang2024patching} and interchange interventions~\citep{makelov2024subspace,geiger2025causal} specify the donor, recipient, site, and replacement used to test a predicted effect. MIB~\citep{mueller2025mib} illustrates why the target must also be recorded. On the tasks evaluated in MIB, supervised distributed alignment search~\citep{geiger2024das} performed best at locating causal variables in representations, while attribution methods~\citep{syed2024attribution} and mask optimization~\citep{mueller2025mib} performed best at locating circuit components.

\noindent\textbf{Item-Level Records and Data Splits.}
Data splits based on item and condition identifiers~\citep{shi2026correct,shi2026evaluating,heckler2026mvtec,jing2025changerd} determine whether an evaluation tests recall of unseen facts or access to familiar facts under new conditions. For a test of new facts, all translations, paraphrases, and image variants of each fact~\citep{elazar2021consistency,ifergan2025beneath} belong in one split. For a test of new access conditions, the same fact may recur if the reserved condition is withheld from fitting. In both cases, the item record links the evidence supplied to the raw predictions and accepted answers. FreshQA~\citep{vu-etal-2024-freshllms} includes changing facts and false premises. For a question about an officeholder, the date of the question, the answer valid on that date, and any evidence supplied at inference distinguish outdated recall from a correct answer obtained through retrieval. MVTec AD 2~\citep{heckler2026mvtec} varies industrial imaging conditions, and ChangeRD~\citep{jing2025changerd} addresses the risk that misregistration looks like a change in the scene. In cross-site evaluations of visual readouts, recording imaging conditions and registration quality alongside ground-truth annotations helps distinguish differences in the underlying scene from artifacts of image collection or alignment.

\noindent\textbf{Uncertainty at Each Evaluation Level.}
Stability tests~\citep{shi2026correct,shi2026evaluating}, conformal prediction~\citep{quach2024conformal}, and group evaluations~\citep{lksurvey3x14} each require uncertainty estimates that reflect the unit of the claim, particularly when repeated observations concern a single fact. Ten paraphrases of a single fact provide ten observations of access to one item. A paired interval for a comparison across facts should resample whole items, keeping each item's variants and both systems' predictions together. For KTS~\citep{shi2026correct}, distances sharing an item are dependent, so an item-based resampling analysis reconstructs the distance rankings. A comparison across LFMs~\citep{cui2026dv,jin2026hierarchical} instead calls for sensitivity to the families represented. A comparison of synthetic and observed social data~\citep{lksurvey3x14} found that LFM-generated life histories covered a narrower range of trajectories. Plausible individual responses therefore leave the fidelity of the population distribution unresolved. Conformal language modeling~\citep{quach2024conformal} targets a different quantity, the probability that a prediction set contains an acceptable answer for a fresh example under the calibration assumptions. Even when a prediction set attains its intended coverage on new examples under the calibration assumptions, its size and the rule for accepting an answer determine how much it narrows the candidate answers.

\LKTakeaway{A benchmark's outcome~\citep{mueller2025mib,shi2026correct} determines what a high score supports, whether the target is a circuit component, a causal variable, or a knowledge item. For claims about unseen facts, keeping each fact's variants together during splitting and uncertainty estimation preserves the unit of evaluation.}
\FloatBarrier

\section{Challenges and Future Directions for Latent Knowledge}
\label{sec:open}

\begin{figure}[!t]
\centering
\includegraphics[width=\textwidth]{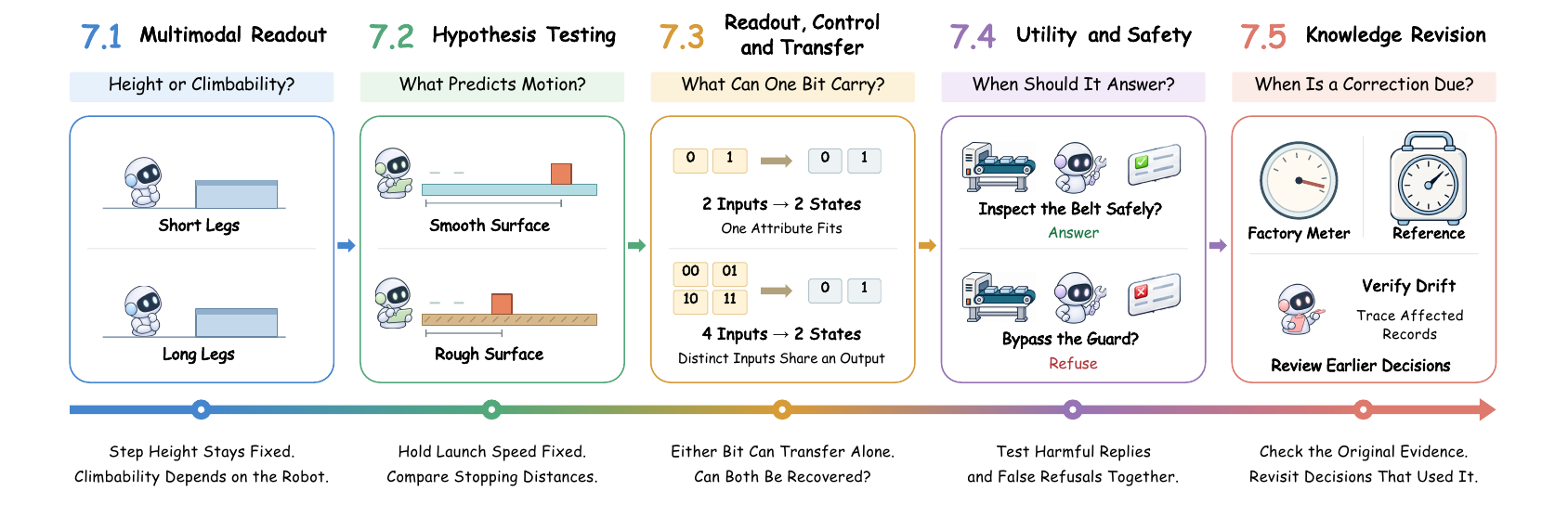}
\caption{\textbf{Five research directions for latent knowledge.} The five examples ask whether a robot can climb a step~\citep{warren1984affordances}, what determines stopping distance, what a one-bit channel can transmit, when a model should answer or refuse~\citep{zhao2025harmrefusal,shi2026linguasafetybench}, and which decisions to revisit after detecting meter drift.}
\label{fig:ch7-overview}
\end{figure}

Section~\ref{sec:applications} examined what internal signals add to evaluations of knowledge access, response reliability, and model capability. An open question is how far those findings extend when the model, task, or conditions of access change. Five research directions follow (Figure~\ref{fig:ch7-overview}). Comparable readouts across modalities~\citep{guo2026hub,wu2025semantic} would clarify what information LFMs encode (Section~\ref{subsec:open-lens}). Independent tests of predictions suggested by a readout~\citep{schut2025bridging,romeraparedes2024funsearch} can establish where the regularity holds beyond the LFM (Section~\ref{subsec:open-discovery}). Theory~\citep{pimentel2020information,geiger2025causal,smith2025functional} can delimit the conditions under which latent knowledge is readable, controllable, or transferable (Section~\ref{subsec:open-theory}). These distinctions also matter when improving access~\citep{da2025steering} changes other capabilities (Section~\ref{subsec:open-utility}) and when new evidence~\citep{chen2022rich,vu-etal-2024-freshllms} calls for revising what a system previously learned (Section~\ref{subsec:open-updates}).

\FloatBarrier

\subsection{Building a Unified Lens for Latent Knowledge across Modalities}
\label{subsec:open-lens}

A unified lens for latent knowledge~\citep{huh2024platonic,wu2025semantic} needs comparable tests across modalities, even when each modality calls for a different form of readout. A physical measurement can validate a spatial estimate, and an independent timestamp can validate a contact time inferred from audio. These tests ask what property a readout~\citep{alain2016understanding} recovers, whether different modalities track that property, and whether the LFM uses the signal~\citep{ravichander2021probing,elazar2021amnesic} in a decision.

\noindent\textbf{Readout Targets and Validation Criteria.}
Visual geometry probes~\citep{el2024probing,lksurvey1x9} estimate properties such as depth and surface orientation, while studies of stair climbing~\citep{warren1984affordances} relate the feasibility of an action to the body attempting it. For two robots facing the same step, the step height should have one measured value, yet only the longer-legged robot may be able to climb it. An actual attempt can validate the second prediction. If the evaluator supplies leg length, comparing readouts with and without the LFM's state while holding those external measurements fixed~\citep{hewitt2019designing,liao2026decodable} tests what the state adds.

\noindent\textbf{Cross-Modal Correspondence and Readout Uncertainty.}
Hub-Spectral Activation~\citep{guo2026hub} recovers candidate correspondences between frozen encoders~\citep{maiorca2023latent} using paired data from a common third modality. Whether two readouts track the same event~\citep{girdhar2023imagebind,zhu2024languagebind} can then be tested directly. When a robot's foot touches the step, shifting the audio relative to a fixed video should separate the predicted contact times. Changing the physical instant of contact should move both estimates together. Comparing each estimate with an independent timestamp on new trials reveals its error, including when a camera angle obscures the contact.

\noindent\textbf{Contributions of Internal Signals to Decisions.}
The Tuned Lens~\citep{belrose2023eliciting} estimates an LFM's output distribution from intermediate states, while causal interventions~\citep{geiger2025causal} test how changing a representation affects downstream behavior. Suppose the robot's state predicts foot contact accurately. Suppressing the candidate signal during a normal run~\citep{elazar2021amnesic} and comparing the next movement with that under a matched perturbation of an unrelated signal~\citep{zhang2024patching} would test its contribution to the movement. Repeating the intervention on the same path~\citep{cui2026llms,modica2026factual} in audio-only and video-only trials would test whether the two modalities use a common computation.

\subsection{Generating and Testing New Hypotheses from Latent Knowledge}
\label{subsec:open-discovery}

A regularity recovered from an LFM~\citep{burns2022discovering,farquhar2023challenges} can suggest a discovery when it yields a prediction that admits independent testing. We propose three questions. Discover asks whether the pattern recurs on new observations. Next Concept asks whether an abstraction explains why it recurs across cases. Next Causal asks which intervention would distinguish competing explanations. Throughout, the origin of a prediction~\citep{lksurvey1x23} matters. A person may supply the initial distinction~\citep{larraz2026human} or, in the opposite direction, learn a new distinction~\citep{schut2025bridging} from the model.

\noindent\textbf{Sources of Candidate Discoveries.}
Mechanistic data attribution~\citep{lksurvey1x23} traces an internal computation to training examples, while program search with FunSearch~\citep{romeraparedes2024funsearch} illustrates how a candidate can emerge through external feedback. Repeating selected training examples in a Pythia experiment~\citep{biderman2023pythia,lksurvey1x23} changed when induction heads~\citep{olsson2022context} formed, giving evidence about the training origin of an internal computation. In FunSearch~\citep{romeraparedes2024funsearch}, the generator supplied candidate programs and an external evaluator selected among them. To attribute a candidate to an LFM's prior learning, record which parts it proposed before feedback and which distinctions first appeared in retrieval, readout labels, or subsequent search. The final candidate may still be tested independently of its origin.

\noindent\textbf{From Repeatable Regularities to Transferable Concepts.}
A transferable concept~\citep{kim2018tcav,schut2025bridging} should predict which cases will behave alike when familiar cues change. Consider a feature associated with shorter stopping distances in recordings of sliding objects. The Discover question is whether it predicts stopping distance on new recordings. The Next Concept question is whether the feature represents resistance to motion. At a fixed launch speed, its estimate should be similar for visually different surfaces with the same measured resistance and should differ for look-alike surfaces with different resistance. Testing these combinations~\citep{wu2024reasoning,goyal2017making} against a predictor trained on the same features and labels would reveal what the abstraction adds.

\noindent\textbf{Using First Principles to Distinguish Competing Mechanisms.}
The Next Causal question uses first principles~\citep{karniadakis2021physics} to identify a test~\citep{woodward2003making,pearl2009causal} on which two mechanisms make different predictions. If launch speed and resistance covary in the recordings, either could explain a feature associated with stopping distance. For a block sliding to rest on a level surface under constant kinetic friction, the work--energy theorem predicts that doubling launch speed quadruples stopping distance. A readout of the friction coefficient should remain stable across the two speeds on the same surface. Intervening on the feature~\citep{geiger2025causal,geiger2024das} tests its role in the LFM's prediction. Measuring the block's motion tests the proposed explanation of the physical event.

\noindent\textbf{Turning Human Experience into Testable Predictions.}
Learning from program descriptions~\citep{cook2026programming} and from simulated observations~\citep{zhang2025limix,pearl2009causal} motivates testing whether expert knowledge can reduce an LFM's data needs. Programming by Backprop~\citep{cook2026programming} found that a program description could substitute for many execution examples in controlled fine-tuning tasks. LimiX~\citep{zhang2025limix} offers a way to test related predictions on tabular data generated from structural causal models. Whether a practitioner's reasoning~\citep{polanyi1966tacit,larraz2026human} can reduce the need for measurements on real equipment is open. For example, a technician may know which operating temperatures distinguish two explanations of a machine fault. Starting from the same checkpoint and observations, researchers could give one group of LFMs the technician's reason for choosing those temperatures. The number of independent measurements each group needs to reach the same diagnostic accuracy on unfamiliar equipment would quantify the value of that guidance. Any distinction supplied in the explanation should be attributed to the practitioner.

\noindent\textbf{From Model-Assisted Discovery to Independent Human Learning.}
Concept transfer from AlphaZero~\citep{silver2018general,schut2025bridging} asks what a person can learn from a model and later use independently. In an exploratory study, four chess grandmasters studied model-generated lines of play and all four improved on unseen puzzles involving the selected concepts. A corresponding test for LFMs would compare people who study a model-derived principle with people who study the same cases and outcomes. A delayed, unaided task on a new case~\citep{soderstrom2015learning} would test whether the principle helped participants make a decision on their own. Performance while assistance is available~\citep{haupt2025centaur,brynjolfsson2025work} addresses the separate question of how well the team works (Section~\ref{subsec:tradeoff}).

\subsection{Formalizing the Conditions for Readout, Control, and Transfer}
\label{subsec:open-theory}

A theory of latent knowledge~\citep{christiano2021elk,geiger2025causal} should specify what observations identify, how reliably finite data support a readout, and what additional conditions permit control or transfer. These claims place different demands on a model. Accurate readout~\citep{pimentel2020information} requires an informative signal, selective control~\citep{huang-etal-2024-ravel} requires an intervention that preserves other functions, and successful transfer~\citep{cheng2026platoskey,chen2026transferring} requires a recipient that can use the distinctions the signal carries.

\noindent\textbf{Identifiability from Observations.}
Identifiability~\citep{pearl2009causal,woodward2003making} concerns which explanations can be distinguished by the observations. If each surface in a sliding-block dataset occurs at only one launch speed, both speed and surface identity may explain the measured distances. A training algorithm can consistently select one rule even when the data also fit the other. Varying speed within each surface and comparing surfaces at matched speeds can distinguish the two explanations. Inside LFMs, different coordinate systems~\citep{ainsworth2022git,park2023linear} can yield identical behavior. The observations may identify a shared function while leaving its internal coordinates undetermined.

\noindent\textbf{Readout Targets and Finite-Sample Error.}
Control tasks for probing~\citep{hewitt2019designing,ravichander2021probing} motivate specifying both the intended target and what a readout could recover from superficial cues. A probe that predicts whether a question asks for a city or a date has recovered the answer type. To test for a person's birthplace, it must distinguish the correct city from plausible alternatives for held-out people, with a question-only baseline. For a class of readouts $\mathcal{G}$~\citep{pimentel2020information}, a bound should distinguish the lowest error achievable within $\mathcal{G}$ from the additional error of estimating a readout on finite data. Both the number of independent items and the capacity of the readout~\citep{voita2020information} matter when interpreting a failure to recover the target.

\noindent\textbf{Selective Control under Intervention.}
A selective control guarantee~\citep{huang-etal-2024-ravel,da2025steering} would bound both the intended change and the cost to other functions. For example, relative to the unmodified model on a specified input distribution, an intervention of bounded magnitude might need to raise depth-judgment accuracy by at least $\delta$ while reducing color-judgment accuracy by at most $\epsilon$. The attainable pairs $(\delta,\epsilon)$ may depend on shared computations~\citep{marks2025sparse}, uncertainty about the intervention direction~\citep{li2026analysing}, and compensation~\citep{mcgrath2023hydra} in later layers. Varying these factors independently would help test the predicted limits of selective control.

\noindent\textbf{Functional Compatibility and Capacity in Transfer.}
Model stitching experiments~\citep{bansal2021revisiting,smith2025functional} assess whether a recipient can use an aligned representation. A distance-preserving map~\citep{ding2021grounding,davari2023reliability} can still send a source signal into a direction to which the recipient's output is insensitive. A transfer guarantee should therefore account for both alignment error and downstream sensitivity. With several sources, limited transmission capacity imposes a further constraint. If two sources carry independent binary attributes, all four pairs are possible. An interface limited to one bit per example, with no other input to the recipient, can convey either attribute perfectly in isolation but cannot convey every pair exactly. This limit persists even with a perfect mapping.

\subsection{Balancing Utility and Safety in the Use of Latent Knowledge}
\label{subsec:open-utility}

Improving access to latent knowledge~\citep{li2023inference,rimsky2024steering,li2026analysing} can change how an LFM handles related requests. Building on the comparisons in Section~\ref{subsec:tradeoff}, the open questions concern which losses a different intervention could avoid at the same cost, when access should be enabled, and whether a measure of success~\citep{gao2023overoptimization} stays informative once it becomes a training objective.

\noindent\textbf{Functional Overlap and Avoidable Losses.}
An observed trade-off~\citep{bai2022training,arditi2024refusal,shi2026precise} establishes the cost of one intervention under the tested conditions. For example, suppressing harmful responses~\citep{miao2026emorss} may also reduce the quality of benign answers on the same subject. If a different intervention site~\citep{li2025safety,qi2026towards} preserves those answers at the same safety gain, part of the original loss was avoidable. Comparable losses across different sites and strengths would motivate testing whether the behaviors depend on a shared computation.

\noindent\textbf{Attainable Trade-Offs under Fixed Budgets.}
Multi-objective evaluation~\citep{liang2022holistic,rame2023rewarded} provides a way to compare attainable outcomes under a fixed resource budget. After tuning intervention strength~\citep{wu2025axbench} on development data, measure target accuracy, capability retention, safety, reliability, and latency on the same held-out inputs. An intervention lies on the empirical Pareto frontier~\citep{rame2023rewarded} if no tested alternative within the budget improves one objective while matching or improving the others. Estimating the frontier at several budgets shows which trade-offs persisted across the configurations examined.

\noindent\textbf{Conditional Access and Capability Retention.}
Lingua-SafetyBench~\citep{shi2026linguasafetybench} motivates testing whether the conditions that trigger a safeguard~\citep{wang2024all,shi2026one} generalize across languages and modalities. Pairing benign and harmful requests on the same topic~\citep{zhao2025harmrefusal} allows separate estimates of harmful compliance, false refusal, and benign answer quality. A benign question answered in one language but refused in another offers a test case for what we call elicitation learning. Its proposed objective is to extend access to answers demonstrated before training. A budget-matched comparison with ordinary fine-tuning~\citep{biderman2024lora} would test access under new formulations and retention of safeguards, while recording any answer information supplied by supervision.

\noindent\textbf{Validity of Internal Metrics after Optimization.}
Reward-model optimization~\citep{gao2023overoptimization,stiennon2020learning} can improve a proxy score while lowering the score assigned by an independent reference model. An analogous risk arises if internal consistency becomes an objective for latent knowledge. An LFM that repeats the same factual error across paraphrases~\citep{elazar2021consistency,shi2026correct} can become more consistent while remaining wrong. After optimizing such a measure, its predictive value~\citep{li-etal-2026-decoding} should be tested against independently verified answers on new formulations at matched answer coverage.

\subsection{Revising Latent Knowledge as Conditions Change}
\label{subsec:open-updates}

Revising latent knowledge~\citep{chen2024continual,zhong-etal-2023-mquake,zhang2026factprop} requires tracking when a claim held, where it was stored, and which later judgments relied on it. A corrected answer~\citep{jiang2020can,mitchell2022serac} may come from a new prompt or external record while the earlier association persists in the weights. When people or agents share such a claim, its history also determines which decisions need review and who can supply evidence for a correction.

\noindent\textbf{Targets of Revision and Conditions of Validity.}
Revisions~\citep{vu-etal-2024-freshllms,chen2022rich} depend on whether conditions changed or earlier evidence was faulty. An operating rule may change after a machine component is replaced. For a world model~\citep{ha2018world,schrittwieser2020mastering}, the revision can be tested by comparing predicted and observed next states for matched starting states and actions before and after replacement. Discovering that a meter had already drifted before the replacement would instead call earlier conclusions into question. Recording both the period to which an observation applies and the date its reliability was established makes it possible to identify which decisions need review.

\noindent\textbf{Carriers and Persistence of Revisions.}
Targeted factual editing methods~\citep{meng2022locating,meng2022mass} motivate testing where a revised answer persists. At the updated checkpoint, query the same item under its original and revised conditions, in fresh contexts with and without the external record. Recovering both answers under their respective conditions with the record withheld~\citep{o2026can} demonstrates continued access there. Recovering the revision only with the record present~\citep{mitchell2022serac} indicates dependence on that source for the tested interface. Restoring an older checkpoint measures whether an earlier system state can be recovered. It leaves open what the updated checkpoint still knows.

\noindent\textbf{Evidence Provenance in Multi-Agent Exchange.}
Studies of distributed cognition~\citep{hutchins1995cognition} and knowledge elicitation in simulated organizations~\citep{lksurveyorg} motivate tracing a shared answer to the people, agents, and records that supplied it. If three agents repeat one technician's report of meter drift, their agreement traces to one observation. An independent inspection supplies a second source and may change which decisions should be revisited. Recording what each agent could access before and after an exchange~\citep{ramesh2025communicating,fu2026cache} helps distinguish prior knowledge from information acquired through communication.

\noindent\textbf{Longitudinal Evaluation and Recovery from Errors.}
Performative prediction~\citep{perdomo2020performative} and work on selective labels~\citep{lakkaraju2017selective} explain why an update can change the evidence available for evaluating its successor. If only meters flagged by an LFM receive an independent inspection, the resulting records say little about drift among unflagged meters. Inspecting a random sample from that group would estimate the missed cases. Tracking the same decisions before an update and after a correction~\citep{dutta2024accuracy,li2024should} would then reveal which errors were repaired and whether conclusions valid under earlier conditions remain accessible.

\noindent\textbf{Provenance, Reuse Rights, and Shared Benefits.}
Knowledge commons research~\citep{hess2006commons} and audits of data permissions~\citep{longpre2024consent} raise a practical question when LFMs encode expertise contributed by others. Recording the original observation~\citep{hutchins1995cognition,lksurveyclear}, authorized uses, and where the rule was applied would let contributors trace its use and submit new evidence for revision. A second site that independently identifies a limit to the rule adds knowledge about its scope. We propose crediting both the original contribution and its independent verification, with terms for sharing benefits agreed before reuse.

\medskip
\noindent Across the studies reviewed here, LFMs~\citep{mallen2023eliciting,orgad2025llms} sometimes encode distinctions that their ordinary responses fail to express. A first priority is to establish an independent reference for the fact, relation, or action under study. With that reference, a readout~\citep{alain2016understanding,hewitt2019designing} can test which distinctions are accessible. Testing whether the LFM uses a distinction in its own decisions then requires interventions~\citep{geiger2025causal,makelov2024subspace} that separate its ordinary computation from effects introduced by the intervention itself. The next question is how far that use extends. Following the same knowledge item across architectures, environments, or model updates~\citep{shi2026correct,shi2026evaluating,li2024should} would show where it remains usable, when access depends on new evidence, and when a revision is warranted.

\FloatBarrier
\clearpage
\section*{Abbreviations Used in Figures and Tables}
\label{sec:abbreviation-key}
\addcontentsline{toc}{section}{Abbreviations Used in Figures and Tables}
\begingroup
\fontsize{8pt}{9.2pt}\selectfont
\setlength{\columnsep}{16pt}
\begin{multicols}{2}
\raggedright
\setlength{\parindent}{0pt}
\setlength{\parskip}{0.35pt}
\textbf{ACDC} automatic circuit discovery\par
\textbf{ActAdd} activation addition\par
\textbf{ACTR} aligning cross-lingual thoughts and responses\par
\textbf{AE} autoencoder\par
\textbf{AI} artificial intelligence\par
\textbf{ASGuard} activation-scaling guard\par
\textbf{AUROC} area under the receiver operating characteristic curve\par
\textbf{BARQ} balanced assignment refinement for quantization\par
\textbf{BERT} bidirectional encoder representations from transformers\par
\textbf{BIG-bench} beyond the imitation game benchmark\par
\textbf{CAA} contrastive activation addition\par
\textbf{CALM} composition to augment language models\par
\textbf{CAMEL} communicative agents for mind exploration of large language model society\par
\textbf{CCS} contrast-consistent search\par
\textbf{CKA} centered kernel alignment\par
\textbf{CLIP} contrastive language--image pretraining\par
\textbf{CMA-ES} covariance matrix adaptation evolution strategy\par
\textbf{CONTRANS} concept transplantation\par
\textbf{CoT} chain of thought\par
\textbf{DARE} dropping and rescaling parameter updates\par
\textbf{DAS} distributed alignment search\par
\textbf{DECODE} a method for editing modality-specific neurons\par
\textbf{DGS-Net} distillation-guided gradient surgery network\par
\textbf{DNA} discriminative neural anchors\par
\textbf{DoLa} decoding by contrasting layers\par
\textbf{DPO} direct preference optimization\par
\textbf{DRAA} dynamic routing adaptive alignment\par
\textbf{DSA} distributed safety alignment\par
\textbf{DV-Complexity} downstream vocabulary complexity\par
\textbf{DV-Lens} downstream vocabulary lens\par
\textbf{EAP} edge attribution patching\par
\textbf{ELK} eliciting latent knowledge\par
\textbf{ELMo} embeddings from language models\par
\textbf{F1} harmonic mean of precision and recall\par
\textbf{FActScore} fraction of atomic claims supported by a reference source\par
\textbf{FFN} feed-forward network\par
\textbf{FLAN} an instruction-tuned language model\par
\textbf{GLP} generative latent prior\par
\textbf{GPT} generative pre-trained transformer\par
\textbf{GRPO} group relative policy optimization\par
\textbf{GSM8K} grade school math 8K\par
\textbf{HELM} holistic evaluation of language models\par
\textbf{HSA} hub-spectral activation\par
\textbf{ICL} in-context learning\par
\textbf{IML} image manipulation localization\par
\textbf{IOI} indirect object identification\par
\textbf{ITI} inference-time intervention\par
\textbf{KD} knowledge distillation\par
\textbf{KSS} latent knowledge support-structure stability\par
\textbf{KTS} knowledge topology stability\par
\textbf{KV} key--value\par
\textbf{LAKE} latent anomaly knowledge excavation\par
\textbf{LAMA} language model analysis\par
\textbf{LAPA} latent action pretraining for general action models\par
\textbf{LEACE} least-squares concept erasure\par
\textbf{LFM} large foundation model\par
\textbf{LLaVA} large language and vision assistant\par
\textbf{LLM} large language model\par
\textbf{LM} language model\par
\textbf{LoDA} low-rank decomposition and adaptation\par
\textbf{LoRA} low-rank adaptation\par
\textbf{LoReFT} low-rank linear subspace representation fine-tuning\par
\textbf{LPAQA} language model prompt and query archive\par
\textbf{LRP2} language representation projection with two parameter-free modules\par
\textbf{LSS} latent state stability\par
\textbf{MDA} mechanistic data attribution\par
\textbf{MDL} minimum description length\par
\textbf{MEMIT} mass-editing memory in a transformer\par
\textbf{MEND} model editor networks using gradient decomposition\par
\textbf{METR} Model Evaluation and Threat Research\par
\textbf{MGSM-JA} Japanese subset of the multilingual grade school math benchmark\par
\textbf{MIB} mechanistic interpretability benchmark\par
\textbf{MLP} multilayer perceptron\par
\textbf{MMBench} a multimodal capability benchmark\par
\textbf{MMLU} massive multitask language understanding\par
\textbf{MRS} margin retention score\par
\textbf{MSE} mean squared error\par
\textbf{OT} optimal transport\par
\textbf{PCA} principal component analysis\par
\textbf{POPE} polling-based object probing evaluation\par
\textbf{PRAM} partwise reasoning across modalities\par
\textbf{PRM} process reward model\par
\textbf{PWCCA} projection-weighted canonical correlation analysis\par
\textbf{Q/K/V/O} query, key, value, and output projections\par
\textbf{RAVEL} resolving attribute--value entanglements in language models\par
\textbf{ReAct} reasoning and acting\par
\textbf{ReFT} representation fine-tuning\par
\textbf{RepE} representation engineering\par
\textbf{RGB} red, green, and blue color channels\par
\textbf{RL} reinforcement learning\par
\textbf{RLHF} reinforcement learning from human feedback\par
\textbf{ROME} rank-one model editing\par
\textbf{RULER} a benchmark for long-context capabilities\par
\textbf{SAE} sparse autoencoder\par
\textbf{SAVERA} sparse alignment with visual evidence-guided residual adaptation\par
\textbf{SFT} supervised fine-tuning\par
\textbf{SIVR} sequential internal variance representation\par
\textbf{STEM} science, technology, engineering, and mathematics\par
\textbf{SUPERB} speech processing universal performance benchmark\par
\textbf{SVCCA} singular vector canonical correlation analysis\par
\textbf{SVD} singular value decomposition\par
\textbf{TCAV} testing with concept activation vectors\par
\textbf{TIES-Merging} trim, elect sign, and merge\par
\textbf{TOFU} task of fictitious unlearning\par
\textbf{TSV-Merge} merging based on task singular vectors\par
\textbf{V-FIND} video forgery-intrinsic neuron discovery\par
\textbf{VCD} visual contrastive decoding\par
\textbf{VQA} visual question answering\par
\textbf{WiSE-FT} weight-space ensembling for fine-tuning\par
\end{multicols}
\endgroup
\clearpage
\bibliographystyle{unsrtnat}
\bibliography{main}

@String(CVPR= {IEEE Conf. Comput. Vis. Pattern Recog.})

@String(AAAI = {AAAI})

@String(CVPR  = {CVPR})

@inproceedings{ackerman2026evidence,
  title={Evidence for limited metacognition in {LLMs}},
  author={Ackerman, Christopher},
  booktitle={International Conference on Learning Representations},
  volume={2026},
  pages={155228--155253},
  year={2026}
}

@article{ainsworth2022git,
  title={{Git Re-Basin}: Merging models modulo permutation symmetries},
  author={Ainsworth, Samuel K and Hayase, Jonathan and Srinivasa, Siddhartha},
  journal={arXiv preprint arXiv:2209.04836},
  year={2022}
}

@article{akgul2026rethinking,
  title = {Rethinking {RL} for {LLM} Reasoning: It's Sparse Policy Selection, Not Capability Learning},
  author = {Akg{\"u}l, {\"O}mer Faruk and Kannan, Rajgopal and Neiswanger, Willie and Prasanna, Viktor},
  journal = {arXiv preprint arXiv:2605.06241},
  year = {2026},
  eprint = {2605.06241},
  archiveprefix = {arXiv},
  url = {https://arxiv.org/abs/2605.06241}
}

@article{akiba2025evolutionary,
  title={Evolutionary optimization of model merging recipes},
  author={Akiba, Takuya and Shing, Makoto and Tang, Yujin and Sun, Qi and Ha, David},
  journal={Nature Machine Intelligence},
  volume={7},
  number={2},
  pages={195--204},
  year={2025},
  publisher={Nature Publishing Group UK, London}
}

@article{alain2016understanding,
  title={Understanding intermediate layers using linear classifier probes},
  author={Alain, Guillaume and Bengio, Yoshua},
  journal={arXiv preprint arXiv:1610.01644},
  year={2016}
}

@article{amjith2026subliminal,
  title={Subliminal Learning Crosses Modalities},
  author={Amjith, Saraswathy and Hamidieh, Kimia and Torralba, Antonio and Kim, Yoon},
  journal={arXiv preprint arXiv:2611.31870},
  year={2026}
}

@article{anil2023palm,
  title={{PaLM 2} technical report},
  author={Anil, Rohan and Dai, Andrew M and Firat, Orhan and Johnson, Melvin and Lepikhin, Dmitry and Passos, Alexandre and Shakeri, Siamak and Taropa, Emanuel and Bailey, Paige and Chen, Zhifeng and others},
  journal={arXiv preprint arXiv:2305.10403},
  year={2023}
}

@article{arditi2024refusal,
  title={Refusal in language models is mediated by a single direction},
  author={Arditi, Andy and Obeso, Oscar and Syed, Aaquib and Paleka, Daniel and Panickssery, Nina and Gurnee, Wes and Nanda, Neel},
  journal={Advances in Neural Information Processing Systems},
  volume={37},
  pages={136037--136083},
  year={2024}
}

@inproceedings{azaria2023internal,
  title={The internal state of an {LLM} knows when it’s lying},
  author={Azaria, Amos and Mitchell, Tom},
  booktitle={Findings of the Association for Computational Linguistics: EMNLP 2023},
  pages={967--976},
  year={2023}
}

@inproceedings{baeumel2025disentangling,
  title={Disentangling Mathematical Reasoning in {LLMs}: A Methodological Investigation of Internal Mechanisms},
  author={Baeumel, Tanja and van Genabith, Josef and Ostermann, Simon},
  booktitle={Proceedings of The 3rd Workshop on Mathematical Natural Language Processing (MathNLP 2025)},
  pages={203--217},
  year={2025}
}

@article{bai2022training,
  title={Training a helpful and harmless assistant with reinforcement learning from human feedback},
  author={Bai, Yuntao and Jones, Andy and Ndousse, Kamal and Askell, Amanda and Chen, Anna and DasSarma, Nova and Drain, Dawn and Fort, Stanislav and Ganguli, Deep and Henighan, Tom and others},
  journal={arXiv preprint arXiv:2204.05862},
  year={2022}
}

@article{bai2022constitutional,
  title={{Constitutional AI}: Harmlessness from {AI} feedback},
  author={Bai, Yuntao and Kadavath, Saurav and Kundu, Sandipan and Askell, Amanda and Kernion, Jackson and Jones, Andy and Chen, Anna and Goldie, Anna and Mirhoseini, Azalia and McKinnon, Cameron and others},
  journal={arXiv preprint arXiv:2212.08073},
  year={2022}
}

@inproceedings{bandarkar2025layer,
  title={Layer swapping for zero-shot cross-lingual transfer in large language models},
  author={Bandarkar, Lucas and Muller, Benjamin and Yuvraj, Pritish and Hou, Rui and Singhal, Nayan and Lv, Hongjiang and Liu, Bing},
  booktitle={International Conference on Learning Representations},
  volume={2025},
  pages={51315--51338},
  year={2025}
}

@inproceedings{bansal2024llm,
  title={{LLM} augmented {LLMs}: Expanding capabilities through composition},
  author={Bansal, Rachit and Samanta, Bidisha and Dalmia, Siddharth and Gupta, Nitish and Ganapathy, Sriram and Bapna, Abhishek and Jain, Prateek and Talukdar, Partha},
  booktitle={International Conference on Learning Representations},
  volume={2024},
  pages={71--87},
  year={2024}
}

@article{bansal2021revisiting,
  title={Revisiting model stitching to compare neural representations},
  author={Bansal, Yamini and Nakkiran, Preetum and Barak, Boaz},
  journal={Advances in neural information processing systems},
  volume={34},
  pages={225--236},
  year={2021}
}

@article{belrose2023eliciting,
  title={Eliciting latent predictions from transformers with the tuned lens},
  author={Belrose, Nora and Ostrovsky, Igor and McKinney, Lev and Furman, Zach and Smith, Logan and Halawi, Danny and Biderman, Stella and Steinhardt, Jacob},
  journal={arXiv preprint arXiv:2303.08112},
  year={2023}
}

@article{bereska2024mechanistic,
  title={Mechanistic interpretability for {AI} safety--a review},
  author={Bereska, Leonard and Gavves, Efstratios},
  journal={arXiv preprint arXiv:2404.14082},
  year={2024}
}

@inproceedings{besta2024graph,
  title={Graph of thoughts: Solving elaborate problems with large language models},
  author={Besta, Maciej and Blach, Nils and Kubicek, Ales and Gerstenberger, Robert and Podstawski, Michal and Gianinazzi, Lukas and Gajda, Joanna and Lehmann, Tomasz and Niewiadomski, Hubert and Nyczyk, Piotr and others},
  booktitle={Proceedings of the AAAI conference on artificial intelligence},
  volume={38},
  pages={17682--17690},
  year={2024}
}

@article{biderman2024lora,
  title={{LoRA} learns less and forgets less},
  author={Biderman, Dan and Portes, Jacob and Ortiz, Jose Javier Gonzalez and Paul, Mansheej and Greengard, Philip and Jennings, Connor and King, Daniel and Havens, Sam and Chiley, Vitaliy and Frankle, Jonathan and others},
  journal={arXiv preprint arXiv:2405.09673},
  year={2024}
}

@inproceedings{biran2024hopping,
  title={Hopping too late: Exploring the limitations of large language models on multi-hop queries},
  author={Biran, Eden and Gottesman, Daniela and Yang, Sohee and Geva, Mor and Globerson, Amir},
  booktitle={Proceedings of the 2024 Conference on Empirical Methods in Natural Language Processing},
  pages={14113--14130},
  year={2024}
}

@book{frankish2014cambridge,
  title={The {Cambridge} handbook of artificial intelligence},
  author={Frankish, Keith and Ramsey, William M},
  year={2014},
  publisher={Cambridge University Press}
}

@article{bolton2026simmerge,
  title={{SimMerge}: Learning to select merge operators from similarity signals},
  author={Bolton, Oliver and Ahmadian, Arash and Hooker, Sara and Fadaee, Marzieh and Ermis, Beyza and others},
  journal={arXiv preprint arXiv:2601.09473},
  year={2026}
}

@inproceedings{bounhar2026yapo,
  title={{YaPO}: Learnable sparse activation steering vectors for domain adaptation},
  author={Bounhar, Abdelaziz and Elbadry, Rania and Abdine, Hadi and Nakov, Preslav and Vazirgiannis, Michalis and Shang, Guokan},
  booktitle={Findings of the Association for Computational Linguistics: IJCNLP-AACL 2026},
  pages={4719--4740},
  year={2026}
}

@article{bricken2023towards,
  title={Towards monosemanticity: Decomposing language models with dictionary learning},
  author={Bricken, Trenton and Templeton, Adly and Batson, Joshua and Chen, Brian and Jermyn, Adam and Conerly, Tom and Turner, Nick and Anil, Cem and Denison, Carson and Askell, Amanda and others},
  journal={Transformer Circuits Thread},
  volume={2},
  number={5},
  pages={6},
  year={2023}
}

@article{brown2020language,
  title={Language models are few-shot learners},
  author={Brown, Tom and Mann, Benjamin and Ryder, Nick and Subbiah, Melanie and Kaplan, Jared D and Dhariwal, Prafulla and Neelakantan, Arvind and Shyam, Pranav and Sastry, Girish and Askell, Amanda and others},
  journal={Advances in neural information processing systems},
  volume={33},
  pages={1877--1901},
  year={2020}
}

@article{bryant2023grammatical,
  title={Grammatical error correction: A survey of the state of the art},
  author={Bryant, Christopher and Yuan, Zheng and Qorib, Muhammad Reza and Cao, Hannan and Ng, Hwee Tou and Briscoe, Ted},
  journal={Computational Linguistics},
  volume={49},
  number={3},
  pages={643--701},
  year={2023},
  publisher={MIT Press, One Broadway, 12th Floor, Cambridge, Massachusetts 02142, USA~…}
}

@article{burnell2026measuring,
  title={Measuring progress toward {AGI}: A cognitive framework},
  author={Burnell, Ryan and Yamamori, Yumeya and Firat, Orhan and Olszewska, Kate and Hughes-Fitt, Steph and Kelly, Oran and Galatzer-Levy, Isaac R and Morris, Meredith Ringel and Dafoe, Allan and Snyder, Alison M and others},
  journal={arXiv preprint arXiv:2605.28405},
  year={2026}
}

@inproceedings{burns2022discovering,
  title={Discovering Latent Knowledge in Language Models Without Supervision},
  author={Burns, Collin and Ye, Haotian and Klein, Dan and Steinhardt, Jacob},
  booktitle={Proceedings of the Eleventh International Conference on Learning Representations},
  year={2023},
  url={https://arxiv.org/abs/2212.03827}
}

@article{campbell2002deep,
  title={{Deep Blue}},
  author={Campbell, Murray and Hoane Jr, A Joseph and Hsu, Feng-hsiung},
  journal={Artificial intelligence},
  volume={134},
  number={1-2},
  pages={57--83},
  year={2002},
  publisher={Elsevier}
}

@article{cao2024personalized,
  title={Personalized steering of large language models: Versatile steering vectors through bi-directional preference optimization},
  author={Cao, Yuanpu and Zhang, Tianrong and Cao, Bochuan and Yin, Ziyi and Lin, Lu and Ma, Fenglong and Chen, Jinghui},
  journal={Advances in Neural Information Processing Systems},
  volume={37},
  pages={49519--49551},
  year={2024}
}

@inproceedings{carlini2021extracting,
  title={Extracting training data from large language models},
  author={Carlini, Nicholas and Tramer, Florian and Wallace, Eric and Jagielski, Matthew and Herbert-Voss, Ariel and Lee, Katherine and Roberts, Adam and Brown, Tom and Song, Dawn and Erlingsson, Ulfar and others},
  booktitle={30th USENIX security symposium (USENIX Security 21)},
  pages={2633--2650},
  year={2021}
}

@article{chang2024survey,
  title={A survey on evaluation of large language models},
  author={Chang, Yupeng and Wang, Xu and Wang, Jindong and Wu, Yuan and Yang, Linyi and Zhu, Kaijie and Chen, Hao and Yi, Xiaoyuan and Wang, Cunxiang and Wang, Yidong and others},
  journal={ACM transactions on intelligent systems and technology},
  volume={15},
  number={3},
  pages={1--45},
  year={2024},
  publisher={ACM, New York, NY}
}

@inproceedings{chatterjee2024language,
  title={Language models can exploit cross-task in-context learning for data-scarce novel tasks},
  author={Chatterjee, Anwoy and Tanwar, Eshaan and Dutta, Subhabrata and Chakraborty, Tanmoy},
  booktitle={Proceedings of the 62nd Annual Meeting of the Association for Computational Linguistics (Volume 1: Long Papers)},
  pages={11568--11587},
  year={2024}
}

@article{chen2026transferring,
  title={Transferring linear features across language models with model stitching},
  author={Chen, Alan and Merullo, Jack and Stolfo, Alessandro and Pavlick, Ellie},
  journal={Advances in Neural Information Processing Systems},
  volume={38},
  pages={48531--48563},
  year={2025}
}

@misc{chen2026pramactivatinglatentmultimodal,
      title={{PRAM}: Activating Latent Multimodal Knowledge through Partwise Reasoning}, 
      author={Haidong Chen and Ying Guo and Shangze Li and Zhongkuan Mao and Linrui Xu and Canran Xiao and Fei Shen and Tat-Seng Chua},
      year={2026},
      eprint={2611.34640},
      archivePrefix={arXiv},
      primaryClass={cs.CV},
      url={https://arxiv.org/abs/2611.34640}, 
}

@article{chen2024continual,
  title={Continual memorization of factoids in language models},
  author={Chen, Howard and Geng, Jiayi and Bhaskar, Adithya and Friedman, Dan and Chen, Danqi},
  journal={arXiv preprint arXiv:2411.07175},
  year={2024}
}

@inproceedings{chen2022rich,
  title={Rich knowledge sources bring complex knowledge conflicts: Recalibrating models to reflect conflicting evidence},
  author={Chen, Hung-Ting and Zhang, Michael and Choi, Eunsol},
  booktitle={Proceedings of the 2022 Conference on Empirical Methods in Natural Language Processing},
  pages={2292--2307},
  year={2022}
}

@article{chen2026towards,
  title={Towards understanding safety alignment: A mechanistic perspective from safety neurons},
  author={Chen, Jianhui and Wang, Xiaozhi and Yao, Zijun and Bai, Yushi and Hou, Lei and Li, Juanzi},
  journal={Advances in Neural Information Processing Systems},
  volume={38},
  pages={12665--12700},
  year={2025}
}

@article{chen2025bring,
  title={Bring reason to vision: Understanding perception and reasoning through model merging},
  author={Chen, Shiqi and Zhang, Jinghan and Zhu, Tongyao and Liu, Wei and Gao, Siyang and Xiong, Miao and Li, Manling and He, Junxian},
  journal={arXiv preprint arXiv:2505.05464},
  year={2025}
}

@article{chen2023beyond,
  title={Beyond surface statistics: Scene representations in a latent diffusion model},
  author={Chen, Yida and Vi{\'e}gas, Fernanda and Wattenberg, Martin},
  journal={arXiv preprint arXiv:2306.05720},
  year={2023}
}

@misc{cheng2026platoskey,
  author = {Vivien Cheng and Jerry Liu and Morris Yau and Chris R{\'e}},
  title = {{Plato's Key}},
  howpublished = {Stanford Hazy Research},
  year = {2026},
  url = {https://hazyresearch.stanford.edu/blog/2026-11-25-platos-key}
}

@inproceedings{chi2023can,
  title={Can Cross-Lingual Transferability of Multilingual Transformers Be Activated Without End-Task Data?},
  author={Chi, Zewen and Huang, He-Yan and Mao, Xian-Ling},
  booktitle={Findings of the Association for Computational Linguistics: ACL 2023},
  pages={12572--12584},
  year={2023}
}

@TECHREPORT{christiano2021elk,
title       = "Eliciting Latent Knowledge: How to Tell If Your Eyes Deceive You",
author      = "Christiano,  Paul and Cotra,  Ajeya and Xu,  Mark",
institution = "Alignment Research Center",
year        =  2021,
url         = "https://www.alignment.org/blog/arcs-first-technical-report-eliciting-latent-knowledge/"
}

@inproceedings{chu2024navigate,
  title={Navigate through enigmatic labyrinth a survey of chain of thought reasoning: Advances, frontiers and future},
  author={Chu, Zheng and Chen, Jingchang and Chen, Qianglong and Yu, Weijiang and He, Tao and Wang, Haotian and Peng, Weihua and Liu, Ming and Qin, Bing and Liu, Ting},
  booktitle={Proceedings of the 62nd Annual Meeting of the Association for Computational Linguistics (Volume 1: Long Papers)},
  pages={1173--1203},
  year={2024}
}

@inproceedings{chuang2024dola,
  title={{DoLa}: Decoding by contrasting layers improves factuality in large language models},
  author={Chuang, Yung-Sung and Xie, Yujia and Luo, Hongyin and Kim, Yoon and Glass, James R and He, Pengcheng},
  booktitle={International Conference on Learning Representations},
  volume={2024},
  pages={54158--54183},
  year={2024}
}

@article{cloud2026language,
  title={Language models transmit behavioural traits through hidden signals in data},
  author={Cloud, Alex and Le, Minh and Chua, James and Betley, Jan and Sztyber-Betley, Anna and Mindermann, S{\"o}ren and Hilton, Jacob and Marks, Samuel and Evans, Owain},
  journal={Nature},
  volume={652},
  number={8110},
  pages={615--621},
  year={2026},
  publisher={Nature Publishing Group UK, London}
}

@article{conmy2023towards,
  title={Towards automated circuit discovery for mechanistic interpretability},
  author={Conmy, Arthur and Mavor-Parker, Augustine and Lynch, Aengus and Heimersheim, Stefan and Garriga-Alonso, Adri{\`a}},
  journal={Advances in Neural Information Processing Systems},
  volume={36},
  pages={16318--16352},
  year={2023}
}

@inproceedings{conneau2018cramsinglevectorprobing,
  title = {What you can cram into a single {\$\&!\#*} vector: Probing sentence embeddings for linguistic properties},
  author = {Conneau, Alexis and Kruszewski, German and Lample, Guillaume and Barrault, Lo{\"{i}}c and Baroni, Marco},
  year = {2018},
  eprint = {1805.01070},
  archiveprefix = {arXiv},
  primaryclass = {cs.CL},
  url = {https://aclanthology.org/P18-1198/},
  booktitle = {Proceedings of the 56th Annual Meeting of the Association for Computational Linguistics (Volume 1: Long Papers)},
  pages = {2126--2136},
  doi = {10.18653/v1/P18-1198}
}

@article{cui2026barq,
  title={{BARQ}: Balanced Codebook Refinement for Low-Bit {LLM} Quantization},
  author={Cui, Chenhang and Xie, Xu and Xu, Linrui and Liu, Xiaohao and Zhu, Xingyu and Shen, Fei and Chua, Tat-Seng},
  journal={arXiv preprint arXiv:2610.04490},
  year={2026}
}

@article{cui2026transport,
  title={Transport and Merge: Cross-Architecture Merging for Large Language Models},
  author={Cui, Chenhang and Yang, Binyun and Shen, Fei and Chen, Yuxin and Zheng, Jingnan and Wang, Xiang and Zhang, An and Chua, Tat-Seng},
  journal={arXiv preprint arXiv:2602.05495},
  year={2026}
}

@article{cui2026dv,
  title={{DV-Lens}: Revealing the Functional Organization of Language Model Parameters},
  author={Cui, Chenhang and Yu, Jian and Luo, Jiani and Miao, Shuyi and Liu, Dingrui and Huang, Rui and Liu, Xiaohao and Shen, Fei and Zhang, An and Chua, Tat-Seng},
  journal={arXiv preprint arXiv:2610.04489},
  year={2026}
}

@article{cui2026llms,
  title={Do {LLMs} and {VLMs} Share Neurons for Inference? Evidence and Mechanisms of Cross-Modal Transfer},
  author={Cui, Chenhang and Zhang, An and Chen, Yuxin and Deng, Gelei and Zheng, Jingnan and Liang, Zhenkai and Wang, Xiang and Chua, Tat-Seng},
  journal={arXiv preprint arXiv:2602.19058},
  year={2026}
}

@inproceedings{huben2024sparse,
  title={Sparse autoencoders find highly interpretable features in language models},
  author={Huben, Robert and Cunningham, Hoagy and Smith, Logan and Ewart, Aidan and Sharkey, Lee},
  booktitle={International Conference on Learning Representations},
  volume={2024},
  pages={7827--7845},
  year={2024}
}

@inproceedings{da2025steering,
  title={Steering off course: Reliability challenges in steering language models},
  author={Da Silva, Patrick Queiroz and Sethuraman, Hari and Rajagopal, Dheeraj and Hajishirzi, Hannaneh and Kumar, Sachin},
  booktitle={Proceedings of the 63rd Annual Meeting of the Association for Computational Linguistics (Volume 1: Long Papers)},
  pages={19856--19882},
  year={2025}
}

@inproceedings{dai2022knowledge,
  title={Knowledge neurons in pretrained transformers},
  author={Dai, Damai and Dong, Li and Hao, Yaru and Sui, Zhifang and Chang, Baobao and Wei, Furu},
  booktitle={Proceedings of the 60th Annual Meeting of the Association for Computational Linguistics (Volume 1: Long Papers)},
  pages={8493--8502},
  year={2022}
}

@inproceedings{dar2023analyzing,
  title={Analyzing transformers in embedding space},
  author={Dar, Guy and Geva, Mor and Gupta, Ankit and Berant, Jonathan},
  booktitle={Proceedings of the 61st annual meeting of the Association for Computational Linguistics (volume 1: Long papers)},
  pages={16124--16170},
  year={2023}
}

@inproceedings{das2022one,
  title={Which one is more toxic? Findings from {Jigsaw} rate severity of toxic comments},
  author={Das, Millon and Saha, Punyajoy and Das, Mithun},
  booktitle={Proceedings of the Third Workshop on Threat, Aggression and Cyberbullying (TRAC 2022)},
  pages={10--15},
  year={2022}
}

@inproceedings{de2021editing,
  title={Editing factual knowledge in language models},
  author={De Cao, Nicola and Aziz, Wilker and Titov, Ivan},
  booktitle={Proceedings of the 2021 conference on empirical methods in natural language processing},
  pages={6491--6506},
  year={2021}
}

@inproceedings{doan2026causal,
  title={Causal Activation Steering via Sparse Mediation},
  author={Doan, Toan and Le, Uyen and Nguyen, Thin},
  booktitle={Findings of the Association for Computational Linguistics: EACL 2026},
  pages={1079--1097},
  year={2026}
}

@inproceedings{dong2025contrans,
  title={{CONTRANS}: Weak-to-strong alignment engineering via concept transplantation},
  author={Dong, Weilong and Wu, Xinwei and Jin, Renren and Xu, Shaoyang and Xiong, Deyi},
  booktitle={Proceedings of the 31st International Conference on Computational Linguistics},
  pages={4130--4148},
  year={2025}
}

@article{dou2026dna,
  title={{DNA}: Uncovering universal latent forgery knowledge},
  author={Dou, Jingtong and Shi, Chuancheng and Wang, Yemin and Guo, Shiming and Yi, Anqi and Wu, Wenhua and Zhang, Li and Shen, Fei and Chua, Tat-Seng},
  journal={arXiv preprint arXiv:2601.22515},
  year={2026}
}

@article{dou2026superai,
  title={{SuperAI}: Merging Capabilities Across Heterogeneous Foundation Models},
  author={Dou, Jingtong and Shi, Chuancheng and Wu, Wenhua and Bao, Wei and Shen, Fei and Wang, Zhiyong and Chua, Tat-Seng},
  journal={arXiv preprint arXiv:2610.15322},
  year={2026}
}

@inproceedings{dumas2025separating,
  title={Separating tongue from thought: Activation patching reveals language-agnostic concept representations in transformers},
  author={Dumas, Cl{\'e}ment and Wendler, Chris and Veselovsky, Veniamin and Monea, Giovanni and West, Robert},
  booktitle={Proceedings of the 63rd Annual Meeting of the Association for Computational Linguistics (Volume 1: Long Papers)},
  pages={31822--31841},
  year={2025}
}

@article{dunefsky2024transcoders,
  title={Transcoders find interpretable {LLM} feature circuits},
  author={Dunefsky, Jacob and Chlenski, Philippe and Nanda, Neel},
  journal={Advances in Neural Information Processing Systems},
  volume={37},
  pages={24375--24410},
  year={2024}
}

@article{dutta2024accuracy,
  title={Accuracy is not all you need},
  author={Dutta, Abhinav and Krishnan, Sanjeev and Kwatra, Nipun and Ramjee, Ramachandran},
  journal={Advances in Neural Information Processing Systems},
  volume={37},
  pages={124347--124390},
  year={2024}
}

@inproceedings{el2024probing,
  title={Probing the {3D} awareness of visual foundation models},
  author={El Banani, Mohamed and Raj, Amit and Maninis, Kevis-Kokitsi and Kar, Abhishek and Li, Yuanzhen and Rubinstein, Michael and Sun, Deqing and Guibas, Leonidas and Johnson, Justin and Jampani, Varun},
  booktitle={2024 IEEE/CVF Conference on Computer Vision and Pattern Recognition (CVPR)},
  pages={21795--21806},
  year={2024},
  organization={IEEE}
}

@article{elazar2021amnesic,
  title={Amnesic probing: Behavioral explanation with amnesic counterfactuals},
  author={Elazar, Yanai and Ravfogel, Shauli and Jacovi, Alon and Goldberg, Yoav},
  journal={Transactions of the Association for Computational Linguistics},
  volume={9},
  pages={160--175},
  year={2021},
  publisher={MIT Press, One Rogers Street, Cambridge, MA 02142-1209, USA journals-info~…}
}

@article{elhage2021mathematical,
  title={A mathematical framework for transformer circuits},
  author={Elhage, Nelson and Nanda, Neel and Olsson, Catherine and Henighan, Tom and Joseph, Nicholas and Mann, Ben and Askell, Amanda and Bai, Yuntao and Chen, Anna and Conerly, Tom and others},
  journal={Transformer Circuits Thread},
  volume={1},
  number={1},
  pages={12},
  year={2021}
}

@article{elhage2022toy,
  title={Toy models of superposition},
  author={Elhage, Nelson and Hume, Tristan and Olsson, Catherine and Schiefer, Nicholas and Henighan, Tom and Kravec, Shauna and Hatfield-Dodds, Zac and Lasenby, Robert and Drain, Dawn and Chen, Carol and others},
  journal={arXiv preprint arXiv:2209.10652},
  year={2022}
}

@article{fedus2022switch,
  title={Switch transformers: Scaling to trillion parameter models with simple and efficient sparsity},
  author={Fedus, William and Zoph, Barret and Shazeer, Noam},
  journal={Journal of Machine Learning Research},
  volume={23},
  number={120},
  pages={1--39},
  year={2022}
}

@article{fierro2024multilingual,
  title={How do multilingual models remember? investigating multilingual factual recall mechanisms},
  author={Fierro, Constanza and Foroutan, Negar and Elliott, Desmond and S{\o}gaard, Anders},
  journal={arXiv preprint arXiv:2410.14387},
  year={2024}
}

@article{flavell1979metacognition,
  title={Metacognition and cognitive monitoring: A new area of cognitive--developmental inquiry.},
  author={Flavell, John H},
  journal={American psychologist},
  volume={34},
  number={10},
  pages={906},
  year={1979},
  publisher={American Psychological Association}
}

@inproceedings{frantar2023sparsegpt,
  title={{SparseGPT}: Massive language models can be accurately pruned in one-shot},
  author={Frantar, Elias and Alistarh, Dan},
  booktitle={International conference on machine learning},
  pages={10323--10337},
  year={2023},
  organization={PMLR}
}

@article{frantar2022gptq,
  title={{GPTQ}: Accurate post-training quantization for generative pre-trained transformers},
  author={Frantar, Elias and Ashkboos, Saleh and Hoefler, Torsten and Alistarh, Dan},
  journal={arXiv preprint arXiv:2210.17323},
  year={2022}
}

@article{fu2024mme,
  title={{MME-Survey}: A comprehensive survey on evaluation of multimodal {LLMs}},
  author={Fu, Chaoyou and Zhang, Yi-Fan and Yin, Shukang and Li, Bo and Fang, Xinyu and Zhao, Sirui and Duan, Haodong and Sun, Xing and Liu, Ziwei and Wang, Liang and others},
  journal={arXiv preprint arXiv:2411.15296},
  year={2024}
}

@inproceedings{fu2026cache,
  title={Cache-to-cache: Direct semantic communication between large language models},
  author={Fu, Tianyu and Min, Zihan and Zhang, Hanling and Yan, Jichao and Dai, Guohao and Ouyang, Wanli and Wang, Yu},
  booktitle={International Conference on Learning Representations},
  volume={2026},
  pages={43130--43158},
  year={2026}
}

@article{gao2025h,
  title={{H-Neurons}: On the existence, impact, and origin of hallucination-associated neurons in {LLMs}},
  author={Gao, Cheng and Chen, Huimin and Xiao, Chaojun and Chen, Zhiyi and Liu, Zhiyuan and Sun, Maosong},
  journal={arXiv preprint arXiv:2512.01797},
  year={2025}
}

@inproceedings{gargiulo2025task,
  title={Task singular vectors: Reducing task interference in model merging},
  author={Gargiulo, Antonio Andrea and Crisostomi, Donato and Bucarelli, Maria Sofia and Scardapane, Simone and Silvestri, Fabrizio and Rodola, Emanuele},
  booktitle={2025 IEEE/CVF Conference on Computer Vision and Pattern Recognition (CVPR)},
  pages={18695--18705},
  year={2025},
  organization={IEEE}
}

@article{geiger2025causal,
  title={Causal abstraction: A theoretical foundation for mechanistic interpretability},
  author={Geiger, Atticus and Ibeling, Duligur and Zur, Amir and Chaudhary, Maheep and Chauhan, Sonakshi and Huang, Jing and Arora, Aryaman and Wu, Zhengxuan and Goodman, Noah and Potts, Christopher and others},
  journal={Journal of Machine Learning Research},
  volume={26},
  number={83},
  pages={1--64},
  year={2025}
}

@article{team2023gemini,
  title={{Gemini}: a family of highly capable multimodal models},
  author={Team, Gemini and Anil, Rohan and Borgeaud, Sebastian and Alayrac, Jean-Baptiste and Yu, Jiahui and Soricut, Radu and Schalkwyk, Johan and Dai, Andrew M and Hauth, Anja and Millican, Katie and others},
  journal={arXiv preprint arXiv:2312.11805},
  year={2023}
}

@inproceedings{geva2021transformer,
  title={Transformer feed-forward layers are key-value memories},
  author={Geva, Mor and Schuster, Roei and Berant, Jonathan and Levy, Omer},
  booktitle={Proceedings of the 2021 conference on empirical methods in natural language processing},
  pages={5484--5495},
  year={2021}
}

@inproceedings{geva2023dissecting,
  title={Dissecting recall of factual associations in auto-regressive language models},
  author={Geva, Mor and Bastings, Jasmijn and Filippova, Katja and Globerson, Amir},
  booktitle={Proceedings of the 2023 Conference on Empirical Methods in Natural Language Processing},
  pages={12216--12235},
  year={2023}
}

@article{ghandeharioun2024patchscopes,
  title={Patchscopes: A unifying framework for inspecting hidden representations of language models},
  author={Ghandeharioun, Asma and Caciularu, Avi and Pearce, Adam and Dixon, Lucas and Geva, Mor},
  journal={arXiv preprint arXiv:2401.06102},
  year={2024}
}

@article{goral2025depth,
  title={Depth-wise activation steering for honest language models},
  author={G{\'o}ral, Gracjan and Winkels, Marysia and Basart, Steven},
  journal={arXiv preprint arXiv:2512.07667},
  year={2025}
}

@inproceedings{goyal2017making,
  title={Making the {V} in {VQA} matter: Elevating the role of image understanding in visual question answering},
  author={Goyal, Yash and Khot, Tejas and Summers-Stay, Douglas and Batra, Dhruv and Parikh, Devi},
  booktitle={Proceedings of the IEEE conference on computer vision and pattern recognition},
  pages={6904--6913},
  year={2017}
}

@article{groger2026revisiting,
  title={Revisiting the {Platonic} representation hypothesis: An {Aristotelian} view},
  author={Gr{\"o}ger, Fabian and Wen, Shuo and Brbi{\'c}, Maria},
  journal={arXiv preprint arXiv:2602.14486},
  year={2026}
}

@inproceedings{guan2025monitoring,
  title={Monitoring monitorability},
  author={Guan, Melody Y and Wang, Miles and Carroll, Micah and Dou, Zehao and Wei, Annie Y and Williams, Marcus and Arnav, Benjamin and Huizinga, Joost and Kivlichan, Ian D and Glaese, Amelia and others},
  booktitle={Forty-third International Conference on Machine Learning},
  year={2025}
}

@article{guo2026hub,
  title={Hub-Spectral Activation of Latent Multimodal Knowledge},
  author={Guo, Ying and Chen, Haidong and Xu, Linrui and Liu, Xiaohao and Shi, Chuancheng and Xiao, Canran and Zhang, Dan and Shen, Fei and Shen, Li and Chua, Tat-Seng},
  journal={arXiv preprint arXiv:2609.17094},
  year={2026}
}

@inproceedings{gurnee2024language,
  title={Language models represent space and time},
  author={Gurnee, Wes and Tegmark, Max},
  booktitle={International Conference on Learning Representations},
  volume={2024},
  pages={2483--2503},
  year={2024}
}

@article{gurnee2023finding,
  title = {Finding Neurons in a Haystack: Case Studies with Sparse Probing},
  author = {Gurnee, Wes and Nanda, Neel and Pauly, Matthew and Harvey, Katherine and Troitskii, Dmitrii and Bertsimas, Dimitris},
  journal = {Transactions on Machine Learning Research},
  year = {2023},
  issn = {2835-8856},
  url = {https://openreview.net/forum?id=JYs1R9IMJr},
  eprint = {2305.01610},
  archiveprefix = {arXiv}
}

@article{ha2018world,
  title={World models},
  author={Ha, David and Schmidhuber, J{\"u}rgen},
  journal={arXiv preprint arXiv:1803.10122},
  volume={2},
  number={3},
  pages={440},
  year={2018}
}

@inproceedings{han2025simple,
  title={Simple Factuality Probes Detect Hallucinations in Long-Form Natural Language Generation.},
  author={Han, Jiatong and Band, Neil and Razzak, Muhammed and Kossen, Jannik and Rudner, Tim GJ and Gal, Yarin},
  booktitle={EMNLP (Findings)},
  pages={16209--16226},
  year={2025}
}

@article{hanna2023does,
  title={How does {GPT-2} compute greater-than?: Interpreting mathematical abilities in a pre-trained language model},
  author={Hanna, Michael and Liu, Ollie and Variengien, Alexandre},
  journal={Advances in Neural Information Processing Systems},
  volume={36},
  pages={76033--76060},
  year={2023}
}

@article{hao2024training,
  title={Training large language models to reason in a continuous latent space},
  author={Hao, Shibo and Sukhbaatar, Sainbayar and Su, DiJia and Li, Xian and Hu, Zhiting and Weston, Jason and Tian, Yuandong},
  journal={arXiv preprint arXiv:2412.06769},
  year={2024}
}

@article{hase2023does,
  title={Does localization inform editing? surprising differences in causality-based localization vs. knowledge editing in language models},
  author={Hase, Peter and Bansal, Mohit and Kim, Been and Ghandeharioun, Asma},
  journal={Advances in Neural Information Processing Systems},
  volume={36},
  pages={17643--17668},
  year={2023}
}

@article{he2026mergebench,
  title={{MergeBench}: A benchmark for merging domain-specialized {LLMs}},
  author={He, Yifei and Zeng, Siqi and Hu, Yuzheng and Yang, Rui and Zhang, Tong and Zhao, Han},
  journal={Advances in Neural Information Processing Systems},
  volume={38},
  year={2025}
}

@inproceedings{hendel2023context,
  title={In-context learning creates task vectors},
  author={Hendel, Roee and Geva, Mor and Globerson, Amir},
  booktitle={Findings of the Association for Computational Linguistics: EMNLP 2023},
  pages={9318--9333},
  year={2023}
}

@inproceedings{hernandez2024linearity,
  title={Linearity of relation decoding in transformer language models},
  author={Hernandez, Evan and Sen Sharma, Arnab and Haklay, Tal and Meng, Kevin and Wattenberg, Martin and Andreas, Jacob and Belinkov, Yonatan and Bau, David},
  booktitle={International Conference on Learning Representations},
  volume={2024},
  pages={10504--10526},
  year={2024}
}

@inproceedings{hewitt2019designing,
  title={Designing and interpreting probes with control tasks},
  author={Hewitt, John and Liang, Percy},
  booktitle={Proceedings of the 2019 conference on empirical methods in natural language processing and the 9th international joint conference on natural language processing (emnlp-ijcnlp)},
  pages={2733--2743},
  year={2019}
}

@article{hinton2015distilling,
  title={Distilling the knowledge in a neural network},
  author={Hinton, Geoffrey and Vinyals, Oriol and Dean, Jeff},
  journal={arXiv preprint arXiv:1503.02531},
  year={2015}
}

@inproceedings{hiraoka2025repetition,
  title={Repetition neurons: How do language models produce repetitions?},
  author={Hiraoka, Tatsuya and Inui, Kentaro},
  booktitle={Proceedings of the 2025 Conference of the Nations of the Americas Chapter of the Association for Computational Linguistics: Human Language Technologies (Volume 2: Short Papers)},
  pages={483--495},
  year={2025}
}

@article{hitit2025systematic,
  title={A systematic study of in-the-wild model merging for large language models},
  author={Hitit, O{\u{g}}uz Ka{\u{g}}an and Girrbach, Leander and Akata, Zeynep},
  journal={arXiv preprint arXiv:2511.21437},
  year={2025}
}

@article{holtzman2019curious,
  title={The curious case of neural text degeneration},
  author={Holtzman, Ari and Buys, Jan and Du, Li and Forbes, Maxwell and Choi, Yejin},
  journal={arXiv preprint arXiv:1904.09751},
  year={2019}
}

@article{hoy2018alexa,
  title={{Alexa}, {Siri}, {Cortana}, and more: an introduction to voice assistants},
  author={Hoy, Matthew B},
  journal={Medical reference services quarterly},
  volume={37},
  number={1},
  pages={81--88},
  year={2018},
  publisher={Taylor \& Francis}
}

@inproceedings{hu2025stitchllm,
  title={{StitchLLM}: Serving {LLMs}, one block at a time},
  author={Hu, Bodun and Li, Shuozhe and Agarwal, Saurabh and Lee, Myungjin and Jajoo, Akshay and Li, Jiamin and Xu, Le and Kim, Geon-Woo and Kim, Donghyun and Xu, Hong and others},
  booktitle={Proceedings of the 63rd Annual Meeting of the Association for Computational Linguistics (Volume 1: Long Papers)},
  pages={26887--26903},
  year={2025}
}

@article{hu2021lora,
  title={{LoRA}: Low-rank adaptation of large language models},
  author={Hu, Edward J and Shen, Yelong and Wallis, Phillip and Allen-Zhu, Zeyuan and Li, Yuanzhi and Wang, Shean and Wang, Lu and Chen, Weizhu},
  journal={arXiv preprint arXiv:2106.09685},
  year={2021}
}

@article{hua2025steering,
  title={Steering {LVLMs} via sparse autoencoder for hallucination mitigation},
  author={Hua, Zhenglin and He, Jinghan and Yao, Zijun and Han, Tianxu and Guo, Haiyun and Jia, Yuheng and Fang, Junfeng},
  journal={arXiv preprint arXiv:2505.16146},
  year={2025}
}

@inproceedings{huang2025cross,
  title={Cross-model transferability among large language models on the {Platonic} representations of concepts},
  author={Huang, Youcheng and Huang, Chen and Feng, Duanyu and Lei, Wenqiang and Lv, Jiancheng},
  booktitle={Proceedings of the 63rd Annual Meeting of the Association for Computational Linguistics (Volume 1: Long Papers)},
  pages={3686--3704},
  year={2025}
}

@article{huang2017like,
  title={Like what you like: Knowledge distill via neuron selectivity transfer},
  author={Huang, Zehao and Wang, Naiyan},
  journal={arXiv preprint arXiv:1707.01219},
  year={2017}
}

@inproceedings{huber2025llms,
  title={{LLMs} meet {Bloom}’s taxonomy: A cognitive view on large language model evaluations},
  author={Huber, Thomas and Niklaus, Christina},
  booktitle={Proceedings of the 31st international conference on computational linguistics},
  pages={5211--5246},
  year={2025}
}

@inproceedings{huh2024platonic,
  author    = {Huh, Minyoung and Cheung, Brian and Wang, Tongzhou and Isola, Phillip},
  title     = {Position: The {Platonic Representation Hypothesis}},
  booktitle = {Proceedings of the 41st International Conference on Machine Learning},
  series    = {Proceedings of Machine Learning Research},
  volume    = {235},
  pages     = {20617--20642},
  year      = {2024},
  url       = {https://proceedings.mlr.press/v235/huh24a.html}
}

@inproceedings{ifergan2025beneath,
  title={Beneath the surface of consistency: Exploring cross-lingual knowledge representation sharing in {LLMs}},
  author={Ifergan, Maxim and Choshen, Leshem and Aharoni, Roee and Szpektor, Idan and Abend, Omri},
  booktitle={Findings of the Association for Computational Linguistics: NAACL 2025},
  pages={4630--4644},
  year={2025}
}

@article{ilharco2022editing,
  title={Editing models with task arithmetic},
  author={Ilharco, Gabriel and Ribeiro, Marco Tulio and Wortsman, Mitchell and Gururangan, Suchin and Schmidt, Ludwig and Hajishirzi, Hannaneh and Farhadi, Ali},
  journal={arXiv preprint arXiv:2212.04089},
  year={2022}
}

@article{jiang2026global,
  title={Global Evolutionary Steering: Refining Activation Steering Control via Cross-Layer Consistency},
  author={Jiang, Xinyan and Yu, Wenjing and Wang, Di and Hu, Lijie},
  journal={arXiv preprint arXiv:2603.12298},
  year={2026}
}

@article{jiang2020can,
  title={How can we know what language models know?},
  author={Jiang, Zhengbao and Xu, Frank F and Araki, Jun and Neubig, Graham},
  journal={Transactions of the Association for Computational Linguistics},
  volume={8},
  pages={423--438},
  year={2020},
  publisher={MIT Press, One Rogers Street, Cambridge, MA 02142-1209, USA journals-info~…}
}

@inproceedings{jiao2026llm,
  title={{LLM} Safety From Within: Detecting Harmful Content with Internal Representations},
  author={Jiao, Difan and Liu, Yilun and Yuan, Ye and Tang, Zhenwei and Du, Linfeng and Wu, Haolun and Anderson, Ashton},
  booktitle={Proceedings of the 64th Annual Meeting of the Association for Computational Linguistics (Volume 1: Long Papers)},
  pages={39711--39727},
  year={2026}
}

@inproceedings{jiao2020tinybert,
  title={{TinyBERT}: Distilling {BERT} for natural language understanding},
  author={Jiao, Xiaoqi and Yin, Yichun and Shang, Lifeng and Jiang, Xin and Chen, Xiao and Li, Linlin and Wang, Fang and Liu, Qun},
  booktitle={Findings of the association for computational linguistics: EMNLP 2020},
  pages={4163--4174},
  year={2020}
}

@article{jin2023cost,
  title={The cost of down-scaling language models: Fact recall deteriorates before in-context learning},
  author={Jin, Tian and Clement, Nolan and Dong, Xin and Nagarajan, Vaishnavh and Carbin, Michael and Ragan-Kelley, Jonathan and Dziugaite, Gintare Karolina},
  journal={arXiv preprint arXiv:2310.04680},
  year={2023}
}

@inproceedings{jin2023regmean,
  author = {Jin, Xisen and Ren, Xiang and Preo{\c{t}}iuc-Pietro, Daniel and Cheng, Pengxiang},
  title = {{Dataless Knowledge Fusion by Merging Weights of Language Models}},
  booktitle = {International Conference on Learning Representations},
  year = {2023},
  url = {https://openreview.net/forum?id=FCnohuR6AnM}
}

@article{jordan2022repair,
  title={{REPAIR}: Renormalizing permuted activations for interpolation repair},
  author={Jordan, Keller and Sedghi, Hanie and Saukh, Olga and Entezari, Rahim and Neyshabur, Behnam},
  journal={arXiv preprint arXiv:2211.08403},
  year={2022}
}

@article{jumper2021highly,
  title={Highly accurate protein structure prediction with {AlphaFold}},
  author={Jumper, John and Evans, Richard and Pritzel, Alexander and Green, Tim and Figurnov, Michael and Ronneberger, Olaf and Tunyasuvunakool, Kathryn and Bates, Russ and {\v{Z}}{\'\i}dek, Augustin and Potapenko, Anna and others},
  journal={nature},
  volume={596},
  number={7873},
  pages={583--589},
  year={2021},
  publisher={Nature Publishing Group UK, London}
}

@article{kadavath2022language,
  title={Language models (mostly) know what they know},
  author={Kadavath, Saurav and Conerly, Tom and Askell, Amanda and Henighan, Tom and Drain, Dawn and Perez, Ethan and Schiefer, Nicholas and Hatfield-Dodds, Zac and DasSarma, Nova and Tran-Johnson, Eli and others},
  journal={arXiv preprint arXiv:2207.05221},
  year={2022}
}

@article{kan2026v,
  title={{V-FIND}: Revealing the Intrinsic Forgery Knowledge Encoded in Video Forgery Detectors},
  author={Kan, Shichao and Hong, Chengpeng and Dou, Jingtong and Shi, Chuancheng and Liu, Yuhan and Xu, Linrui and Liang, Yixiong and Cen, Yigang and Sun, Yanpeng and Shen, Fei and others},
  journal={arXiv preprint arXiv:2608.03008},
  year={2026}
}

@inproceedings{khosla2024soft,
  title={Soft matching distance: A metric on neural representations that captures single-neuron tuning},
  author={Khosla, Meenakshi and Williams, Alex H},
  booktitle={Proceedings of unireps: the first workshop on unifying representations in neural models},
  pages={326--341},
  year={2024},
  organization={PMLR}
}

@inproceedings{kim2025reasoning,
  title={Reasoning circuits in language models: A mechanistic interpretation of syllogistic inference},
  author={Kim, Geonhee and Valentino, Marco and Freitas, Andre},
  booktitle={Findings of the Association for Computational Linguistics: ACL 2025},
  pages={10074--10095},
  year={2025}
}

@article{kojima2022large,
  title={Large language models are zero-shot reasoners},
  author={Kojima, Takeshi and Gu, Shixiang Shane and Reid, Machel and Matsuo, Yutaka and Iwasawa, Yusuke},
  journal={Advances in neural information processing systems},
  volume={35},
  pages={22199--22213},
  year={2022}
}

@inproceedings{kornblith2019similarity,
  title={Similarity of neural network representations revisited},
  author={Kornblith, Simon and Norouzi, Mohammad and Lee, Honglak and Hinton, Geoffrey},
  booktitle={International conference on machine learning},
  pages={3519--3529},
  year={2019},
  organization={PMlR}
}

@inproceedings{lan2024towards,
  title={Towards interpretable sequence continuation: Analyzing shared circuits in large language models},
  author={Lan, Michael and Torr, Philip and Barez, Fazl},
  booktitle={Proceedings of the 2024 Conference on Empirical Methods in Natural Language Processing},
  pages={12576--12601},
  year={2024}
}

@article{laskar2022domain,
  title={Domain adaptation with pre-trained transformers for query-focused abstractive text summarization},
  author={Laskar, Md Tahmid Rahman and Hoque, Enamul and Huang, Jimmy Xiangji},
  journal={Computational Linguistics},
  volume={48},
  number={2},
  pages={279--320},
  year={2022},
  publisher={MIT Press, One Broadway, 12th Floor, Cambridge, Massachusetts 02142, USA~…}
}

@article{lederman2026dissociating,
  title={Dissociating direct access from inference in {AI} introspection},
  author={Lederman, Harvey and Mahowald, Kyle},
  journal={arXiv e-prints},
  pages={arXiv--2603},
  year={2026}
}

@article{lee2024mechanistic,
  title={A mechanistic understanding of alignment algorithms: A case study on {DPO} and toxicity},
  author={Lee, Andrew and Bai, Xiaoyan and Pres, Itamar and Wattenberg, Martin and Kummerfeld, Jonathan K and Mihalcea, Rada},
  journal={arXiv preprint arXiv:2401.01967},
  year={2024}
}

@inproceedings{li2021implicit,
  title={Implicit representations of meaning in neural language models},
  author={Li, Belinda Z and Nye, Maxwell and Andreas, Jacob},
  booktitle={Proceedings of the 59th annual meeting of the Association for Computational Linguistics and the 11th international joint conference on natural language processing (Volume 1: Long papers)},
  pages={1813--1827},
  year={2021}
}

@article{li2023camel,
  title={{CAMEL}: Communicative agents for" mind" exploration of large language model society},
  author={Li, Guohao and Hammoud, Hasan and Itani, Hani and Khizbullin, Dmitrii and Ghanem, Bernard},
  journal={Advances in neural information processing systems},
  volume={36},
  pages={51991--52008},
  year={2023}
}

@article{li2026steering,
  title={Steering vector fields for context-aware inference-time control in large language models},
  author={Li, Jiaqian and Li, Yanshu and Huang, Kuan-Hao},
  journal={arXiv preprint arXiv:2602.01654},
  year={2026}
}

@inproceedings{li2026vlmsafety,
  author = {Jiaxuan Li and Jiahao Zhang and Duc Minh Vo and Huy H. Nguyen and Pride Kavumba and Koki Wataoka},
  title = {Do {VLMs} Share Safety Neurons Across Modalities?},
  booktitle = {Proceedings of EMNLP},
  year = {2026},
  url = {https://aclanthology.org/2026.emnlp-main.471/}
}

@article{li2022emergent,
  title={Emergent world representations: Exploring a sequence model trained on a synthetic task},
  author={Li, Kenneth and Hopkins, Aspen K and Bau, David and Vi{\'e}gas, Fernanda and Pfister, Hanspeter and Wattenberg, Martin},
  journal={arXiv preprint arXiv:2210.13382},
  year={2022}
}

@article{li2023inference,
  title={Inference-time intervention: Eliciting truthful answers from a language model},
  author={Li, Kenneth and Patel, Oam and Vi{\'e}gas, Fernanda and Pfister, Hanspeter and Wattenberg, Martin},
  journal={Advances in neural information processing systems},
  volume={36},
  pages={41451--41530},
  year={2023}
}

@inproceedings{li2025knowledge,
  title={Knowledge boundary of large language models: A survey},
  author={Li, Moxin and Zhao, Yong and Zhang, Wenxuan and Li, Shuaiyi and Xie, Wenya and Ng, See Kiong and Chua, Tat-Seng and Deng, Yang},
  booktitle={Proceedings of the 63rd Annual Meeting of the Association for Computational Linguistics (Volume 1: Long Papers)},
  pages={5131--5157},
  year={2025}
}

@article{li2024should,
  title={Should we really edit language models? on the evaluation of edited language models},
  author={Li, Qi and Liu, Xiang and Tang, Zhenheng and Dong, Peijie and Li, Zeyu and Pan, Xinglin and Chu, Xiaowen},
  journal={Advances in Neural Information Processing Systems},
  volume={37},
  pages={30850--30885},
  year={2024}
}

@article{li2026cast,
  title={{CAST}: Mitigating Object Hallucination in Large Vision-Language Models via Caption-Guided Visual Attention Steering},
  author={Li, Qiming and Ye, Zekai and Feng, Xiaocheng and Zhong, Weihong and Qin, Libo and Chen, Ruihan and Huang, Lei and Li, Baohang and Jiang, Kui and Wang, Yaowei and others},
  journal={arXiv preprint arXiv:2605.04641},
  year={2026}
}

@article{li2026moving,
  title={Moving the Safety Barrier: Dynamic Routing Adaptive Alignment Against White-Box Attacks},
  author={Li, Shangze and Shi, Chuancheng and Xie, Simiao and He, Lingzhi and Ji, Cheng and Cheng, Zifeng and Shen, Fei and Wu, Chao and Chua, Tat-Seng},
  journal={arXiv preprint arXiv:2608.02674},
  year={2026}
}

@article{li2026latent,
  title={Latent Anomaly Knowledge Excavation: Unveiling Sparse Sensitive Neurons in Vision-Language Models},
  author={Li, Shaotian and Li, Shangze and Shi, Chuancheng and Wu, Wenhua and Wu, Yanqiu and Yu, Xiaohan and Shen, Fei and Chua, Tat-Seng},
  journal={arXiv preprint arXiv:2604.07802},
  year={2026}
}

@inproceedings{li2025safety,
  title={Safety layers in aligned large language models: The key to {LLM} security},
  author={Li, Shen and Yao, Liuyi and Zhang, Lan and Li, Yaliang},
  booktitle={International Conference on Learning Representations},
  volume={2025},
  pages={98163--98189},
  year={2025}
}

@article{li2015convergent,
  title={Convergent learning: Do different neural networks learn the same representations?},
  author={Li, Yixuan and Yosinski, Jason and Clune, Jeff and Lipson, Hod and Hopcroft, John},
  journal={arXiv preprint arXiv:1511.07543},
  year={2015}
}

@inproceedings{li2026analysing,
  title={Analysing the safety pitfalls of steering vectors},
  author={Li, Yuxiao and Fastowski, Alina and Zaradoukas, Efstratios and Prenkaj, Bardh and Kasneci, Gjergji},
  booktitle={Findings of the Association for Computational Linguistics: ACL 2026},
  pages={11182--11204},
  year={2026}
}

@article{liang2022holistic,
  title={Holistic evaluation of language models},
  author={Liang, Percy and Bommasani, Rishi and Lee, Tony and Tsipras, Dimitris and Soylu, Dilara and Yasunaga, Michihiro and Zhang, Yian and Narayanan, Deepak and Wu, Yuhuai and Kumar, Ananya and others},
  journal={arXiv preprint arXiv:2211.09110},
  year={2022}
}

@inproceedings{lieberum2024gemma,
  title={{Gemma Scope}: Open sparse autoencoders everywhere all at once on {Gemma 2}},
  author={Lieberum, Tom and Rajamanoharan, Senthooran and Conmy, Arthur and Smith, Lewis and Sonnerat, Nicolas and Varma, Vikrant and Kram{\'a}r, J{\'a}nos and Dragan, Anca and Shah, Rohin and Nanda, Neel},
  booktitle={Proceedings of the 7th BlackboxNLP Workshop: Analyzing and Interpreting Neural Networks for NLP},
  pages={278--300},
  year={2024}
}

@misc{lindsey2024crosscoders,
  title        = {Sparse Crosscoders for Cross-Layer Features and Model Diffing},
  author       = {Lindsey, Jack and Templeton, Adly and Marcus, Jonathan and Conerly, Thomas and Batson, Joshua and Olah, Christopher},
  year         = {2024},
  howpublished = {Transformer Circuits Thread, Anthropic},
  url          = {https://transformer-circuits.pub/2024/crosscoders/index.html}
}

@article{liu2024deepseek,
  title={{DeepSeek-V3} technical report},
  author={Liu, Aixin and Feng, Bei and Xue, Bing and Wang, Bingxuan and Wu, Bochao and Lu, Chengda and Zhao, Chenggang and Deng, Chengqi and Zhang, Chenyu and Ruan, Chong and others},
  journal={arXiv preprint arXiv:2412.19437},
  year={2024}
}

@article{liu2026metacognition,
  title={Metacognition in {LLMs}: Foundations, Progress, and Opportunities},
  author={Liu, Gabrielle Kaili-May and Gani, Areeb and Lu, Jacqueline and Thomas, Jordan and Steyvers, Mark and Cohan, Arman},
  journal={arXiv preprint arXiv:2607.11881},
  year={2026}
}

@article{liu2026prorl,
  title={{ProRL}: Prolonged reinforcement learning expands reasoning boundaries in large language models},
  author={Liu, Mingjie and Diao, Shizhe and Lu, Ximing and Hu, Jian and Dong, Xin and Choi, Yejin and Kautz, Jan and Dong, Yi},
  journal={Advances in Neural Information Processing Systems},
  volume={38},
  pages={17998--18031},
  year={2025}
}

@article{liu2023pre,
  title={Pre-train, prompt, and predict: A systematic survey of prompting methods in natural language processing},
  author={Liu, Pengfei and Yuan, Weizhe and Fu, Jinlan and Jiang, Zhengbao and Hayashi, Hiroaki and Neubig, Graham},
  journal={ACM computing surveys},
  volume={55},
  number={9},
  pages={1--35},
  year={2023},
  publisher={ACM, New York, NY}
}

@inproceedings{liu2025relation,
  title={On relation-specific neurons in large language models},
  author={Liu, Yihong and Chen, Runsheng and Hirlimann, Lea and Hakimi, Ahmad Dawar and Wang, Mingyang and Kargaran, Amir Hossein and Rothe, Sascha and Yvon, Fran{\c{c}}ois and Sch{\"u}tze, Hinrich},
  booktitle={Proceedings of the 2025 Conference on Empirical Methods in Natural Language Processing},
  pages={992--1022},
  year={2025}
}

@article{lu2024twin,
  title={{Twin-Merging}: Dynamic integration of modular expertise in model merging},
  author={Lu, Zhenyi and Fan, Chenghao and Wei, Wei and Qu, Xiaoye and Chen, Dangyang and Cheng, Yu},
  journal={Advances in Neural Information Processing Systems},
  volume={37},
  pages={78905--78935},
  year={2024}
}

@inproceedings{macar2026introspective,
  author    = {Macar, Uzay and Yang, Li and Wang, Zifan and Wallich, Peter and
               Ameisen, Emmanuel and Lindsey, Jack},
  title     = {Mechanisms of Introspective Awareness},
  booktitle = {Proceedings of the 43rd International Conference on Machine Learning},
  series    = {Proceedings of Machine Learning Research},
  volume    = {306},
  pages     = {85403--85429},
  year      = {2026},
  url       = {https://proceedings.mlr.press/v306/macar26a.html}
}

@article{maini2024tofu,
  title={{TOFU}: A task of fictitious unlearning for {LLMs}},
  author={Maini, Pratyush and Feng, Zhili and Schwarzschild, Avi and Lipton, Zachary C and Kolter, J Zico},
  journal={arXiv preprint arXiv:2401.06121},
  year={2024}
}

@article{maiorca2023latent,
  title={Latent space translation via semantic alignment},
  author={Maiorca, Valentino and Moschella, Luca and Norelli, Antonio and Fumero, Marco and Locatello, Francesco and Rodol{\`a}, Emanuele},
  journal={Advances in Neural Information Processing Systems},
  volume={36},
  pages={55394--55414},
  year={2023}
}

@inproceedings{makelov2024subspace,
  title={Is this the subspace you are looking for? an interpretability illusion for subspace activation patching},
  author={Makelov, Aleksandar and Lange, Georg and Geiger, Atticus and Nanda, Neel},
  booktitle={International Conference on Learning Representations},
  volume={2024},
  pages={26486--26515},
  year={2024}
}

@article{mallen2023eliciting,
  title={Eliciting latent knowledge from quirky language models},
  author={Mallen, Alex and Brumley, Madeline and Kharchenko, Julia and Belrose, Nora},
  journal={arXiv preprint arXiv:2312.01037},
  year={2023}
}

@article{mao2026happens,
  title={What Happens Inside Agent Memory? Circuit Analysis from Emergence to Diagnosis},
  author={Mao, Xutao and Zhao, Jinman and Penn, Gerald and Wang, Cong},
  journal={arXiv preprint arXiv:2605.03354},
  year={2026}
}

@inproceedings{marczak2025isotropic,
  title={No Task Left Behind: Isotropic Model Merging with Common and Task-Specific Subspaces},
  author={Marczak, Daniel and Magistri, Simone and Cygert, Sebastian and Twardowski, Bart{\l}omiej and Bagdanov, Andrew D. and Van De Weijer, Joost},
  booktitle={Proceedings of the 42nd International Conference on Machine Learning},
  series={Proceedings of Machine Learning Research},
  volume={267},
  pages={43177--43199},
  publisher={PMLR},
  year={2025},
  doi={10.48550/arXiv.2502.04959},
  url={https://proceedings.mlr.press/v267/marczak25a.html}
}

@article{marks2023geometry,
  title={The geometry of truth: Emergent linear structure in large language model representations of true/false datasets},
  author={Marks, Samuel and Tegmark, Max},
  journal={arXiv preprint arXiv:2310.06824},
  year={2023}
}

@inproceedings{marks2025sparse,
  title={Sparse feature circuits: Discovering and editing interpretable causal graphs in language models},
  author={Marks, Samuel and Rager, Can and Michaud, Eric and Belinkov, Yonatan and Bau, David and Mueller, Aaron},
  booktitle={International Conference on Learning Representations},
  volume={2025},
  pages={23888--23923},
  year={2025}
}

@article{meng2022locating,
  title={Locating and editing factual associations in {GPT}},
  author={Meng, Kevin and Bau, David and Andonian, Alex and Belinkov, Yonatan},
  journal={Advances in neural information processing systems},
  volume={35},
  pages={17359--17372},
  year={2022}
}

@article{meng2022mass,
  title={Mass-editing memory in a transformer},
  author={Meng, Kevin and Sharma, Arnab Sen and Andonian, Alex and Belinkov, Yonatan and Bau, David},
  journal={arXiv preprint arXiv:2210.07229},
  year={2022}
}

@inproceedings{merullo2024language,
  title={Language models implement simple {Word2Vec}-style vector arithmetic},
  author={Merullo, Jack and Eickhoff, Carsten and Pavlick, Ellie},
  booktitle={Proceedings of the 2024 Conference of the North American Chapter of the Association for Computational Linguistics: Human Language Technologies (Volume 1: Long Papers)},
  pages={5030--5047},
  year={2024}
}

@inproceedings{merullo2024circuit,
  title={Circuit component reuse across tasks in transformer language models},
  author={Merullo, Jack and Eickhoff, Carsten and Pavlick, Ellie},
  booktitle={International Conference on Learning Representations},
  volume={2024},
  pages={18349--18377},
  year={2024}
}

@article{miao2026contractlens,
  title={{ContractLens}: Latent Security Knowledge for Malicious Smart Contract Detection},
  author={Miao, Shuyi and Huang, Xinyi and Qiu, Wangjie and Shen, Fei and He, Jinchun and Zheng, Zhiming and Chua, Tat-Seng},
  journal={arXiv preprint arXiv:2610.04992},
  year={2026}
}

@article{miao2026circe,
  author  = {Miao, Shuyi and Li, Zheng and Xie, Xu and Xu, Linrui and Shen, Fei and Du, Xiaoyu and Chua, Tat-Seng},
  title   = {{Circe}: Training-Free {LLM} Self-Evaluation via Component Interaction Consistency},
  journal = {arXiv preprint arXiv:2611.07948},
  year    = {2026},
  url     = {https://arxiv.org/abs/2611.07948}
}

@article{miao2026emorss,
  title={{EmoRSS}: Mitigating Emotion-Induced Over-Refusal in Large Language Models},
  author={Miao, Shuyi and Ma, Yaojin and Cui, Chenhang and Liu, Xiaohao and Jisheng, Dang and Zhuo, Shengda and Shen, Fei and Chua, Tat-Seng},
  journal={arXiv preprint arXiv:2610.04998},
  year={2026}
}

@article{miao2026bridges,
  title={Who Bridges Safety? Identifying and Targeting Cross-Lingual Shared Safety Pathways},
  author={Miao, Shuyi and Qiu, Wangjie and Shao, Pengyang and Xiao, Canran and Shen, Fei and Zheng, Zhiming and Chua, Tat-Seng},
  journal={arXiv preprint arXiv:2608.09095},
  year={2026}
}

@inproceedings{millidge2022singular,
  title={The singular value decompositions of transformer weight matrices are highly interpretable},
  author={Millidge, Beren and Black, Sid},
  booktitle={AI Alignment Forum},
  pages={17},
  year={2022}
}

@article{mitchell2021fast,
  title={Fast model editing at scale},
  author={Mitchell, Eric and Lin, Charles and Bosselut, Antoine and Finn, Chelsea and Manning, Christopher D},
  journal={arXiv preprint arXiv:2110.11309},
  year={2021}
}

@inproceedings{modica2026factual,
  title={Do Factual Recall Mechanisms Carry over from Text to Speech in Multimodal Language Models?},
  author={Modica, Luca and Landin, Filip and Farahani, Mehrdad and Qian, Livia and Skantze, Gabriel and Johansson, Richard},
  booktitle={Proceedings of the 15th Joint Conference on Lexical and Computational Semantics (* SEM 2026)},
  pages={401--409},
  year={2026}
}

@article{morcos2018insights,
  title={Insights on representational similarity in neural networks with canonical correlation},
  author={Morcos, Ari and Raghu, Maithra and Bengio, Samy},
  journal={Advances in neural information processing systems},
  volume={31},
  year={2018}
}

@inproceedings{morris2024position,
  title={Position: Levels of {AGI} for operationalizing progress on the path to {AGI}},
  author={Morris, Meredith Ringel and Sohl-Dickstein, Jascha and Fiedel, Noah and Warkentin, Tris and Dafoe, Allan and Faust, Aleksandra and Farabet, Clement and Legg, Shane},
  booktitle={Forty-first International Conference on Machine Learning},
  year={2024}
}

@inproceedings{namburi2023cost,
  title={The cost of compression: Investigating the impact of compression on parametric knowledge in language models},
  author={Namburi, Satya Sai Srinath and Sreedhar, Makesh and Srinivasan, Srinath and Sala, Frederic},
  booktitle={Findings of the Association for Computational Linguistics: EMNLP 2023},
  pages={5255--5273},
  year={2023}
}

@article{nasr2023scalable,
  title={Scalable extraction of training data from (production) language models},
  author={Nasr, Milad and Carlini, Nicholas and Hayase, Jonathan and Jagielski, Matthew and Cooper, A Feder and Ippolito, Daphne and Choquette-Choo, Christopher A and Wallace, Eric and Tram{\`e}r, Florian and Lee, Katherine},
  journal={arXiv preprint arXiv:2311.17035},
  year={2023}
}

@inproceedings{niu2026does,
  title={Does understanding inform generation in unified multimodal models? from analysis to path forward},
  author={Niu, Yuwei and Jin, Weiyang and Liao, Jiaqi and Feng, Chaoran and Jin, Peng and Lin, Bin and Li, Zongjian and Zhu, Bin and Yu, Weihao and Yuan, Li},
  booktitle={Proceedings of the 2026 Conference on Empirical Methods in Natural Language Processing},
  pages={22283--22303},
  year={2026}
}

@MISC{nostalgebraist2020logitlens,
title  = "Interpreting {GPT}: The Logit Lens",
author = "{nostalgebraist}",
year   =  2020,
url    = "https://www.lesswrong.com/posts/AcKRB8wDpdaN6v6ru/interpreting-gpt-the-logit-lens"
}

@article{olsson2022context,
  title={In-context learning and induction heads},
  author={Olsson, Catherine and Elhage, Nelson and Nanda, Neel and Joseph, Nicholas and DasSarma, Nova and Henighan, Tom and Mann, Ben and Askell, Amanda and Bai, Yuntao and Chen, Anna and others},
  journal={arXiv preprint arXiv:2209.11895},
  year={2022}
}

@article{o2026can,
  title={Can a Language Model Learn Facts Continually in Its Weights?},
  author={O'Neill, Charles and Kirkby, Max and Liu, Jonathon and Psenka, Michael},
  journal={arXiv preprint arXiv:2607.11020},
  year={2026}
}

@inproceedings{oozeer2025interventions,
  title = {{Activation Space Interventions Can Be Transferred Between Large Language Models}},
  author = {Narmeen Fatimah Oozeer and Dhruv Nathawani and Nirmalendu Prakash and Michael Lan and Abir Harrasse and Amir Abdullah},
  booktitle = {International Conference on Machine Learning},
  year = {2025},
  url = {https://proceedings.mlr.press/v267/oozeer25a.html}
}

@misc{openai2022chatgpt,
  author       = {{OpenAI}},
  title        = {Introducing {ChatGPT}},
  year         = {2022},
  howpublished = {\url{https://openai.com/index/chatgpt/}},
  note         = {Blog post, 30 November 2022}
}

@misc{openai2024gpt4technicalreport,
      title={{GPT-4} Technical Report},
      author={OpenAI and Josh Achiam and Steven Adler and Sandhini Agarwal and Lama Ahmad and Ilge Akkaya and Florencia Leoni Aleman and Diogo Almeida and Janko Altenschmidt and Sam Altman and Shyamal Anadkat and Red Avila and Igor Babuschkin and Suchir Balaji and Valerie Balcom and Paul Baltescu and Haiming Bao and Mohammad Bavarian and Jeff Belgum and Irwan Bello and Jake Berdine and Gabriel Bernadett-Shapiro and Christopher Berner and Lenny Bogdonoff and Oleg Boiko and Madelaine Boyd and Anna-Luisa Brakman and Greg Brockman and Tim Brooks and Miles Brundage and Kevin Button and Trevor Cai and Rosie Campbell and Andrew Cann and Brittany Carey and Chelsea Carlson and Rory Carmichael and Brooke Chan and Che Chang and Fotis Chantzis and Derek Chen and Sully Chen and Ruby Chen and Jason Chen and Mark Chen and Ben Chess and Chester Cho and Casey Chu and Hyung Won Chung and Dave Cummings and Jeremiah Currier and Yunxing Dai and Cory Decareaux and Thomas Degry and Noah Deutsch and Damien Deville and Arka Dhar and David Dohan and Steve Dowling and Sheila Dunning and Adrien Ecoffet and Atty Eleti and Tyna Eloundou and David Farhi and Liam Fedus and Niko Felix and Simón Posada Fishman and Juston Forte and Isabella Fulford and Leo Gao and Elie Georges and Christian Gibson and Vik Goel and Tarun Gogineni and Gabriel Goh and Rapha Gontijo-Lopes and Jonathan Gordon and Morgan Grafstein and Scott Gray and Ryan Greene and Joshua Gross and Shixiang Shane Gu and Yufei Guo and Chris Hallacy and Jesse Han and Jeff Harris and Yuchen He and Mike Heaton and Johannes Heidecke and Chris Hesse and Alan Hickey and Wade Hickey and Peter Hoeschele and Brandon Houghton and Kenny Hsu and Shengli Hu and Xin Hu and Joost Huizinga and Shantanu Jain and Shawn Jain and Joanne Jang and Angela Jiang and Roger Jiang and Haozhun Jin and Denny Jin and Shino Jomoto and Billie Jonn and Heewoo Jun and Tomer Kaftan and Łukasz Kaiser and Ali Kamali and Ingmar Kanitscheider and Nitish Shirish Keskar and Tabarak Khan and Logan Kilpatrick and Jong Wook Kim and Christina Kim and Yongjik Kim and Jan Hendrik Kirchner and Jamie Kiros and Matt Knight and Daniel Kokotajlo and Łukasz Kondraciuk and Andrew Kondrich and Aris Konstantinidis and Kyle Kosic and Gretchen Krueger and Vishal Kuo and Michael Lampe and Ikai Lan and Teddy Lee and Jan Leike and Jade Leung and Daniel Levy and Chak Ming Li and Rachel Lim and Molly Lin and Stephanie Lin and Mateusz Litwin and Theresa Lopez and Ryan Lowe and Patricia Lue and Anna Makanju and Kim Malfacini and Sam Manning and Todor Markov and Yaniv Markovski and Bianca Martin and Katie Mayer and Andrew Mayne and Bob McGrew and Scott Mayer McKinney and Christine McLeavey and Paul McMillan and Jake McNeil and David Medina and Aalok Mehta and Jacob Menick and Luke Metz and Andrey Mishchenko and Pamela Mishkin and Vinnie Monaco and Evan Morikawa and Daniel Mossing and Tong Mu and Mira Murati and Oleg Murk and David Mély and Ashvin Nair and Reiichiro Nakano and Rajeev Nayak and Arvind Neelakantan and Richard Ngo and Hyeonwoo Noh and Long Ouyang and Cullen O'Keefe and Jakub Pachocki and Alex Paino and Joe Palermo and Ashley Pantuliano and Giambattista Parascandolo and Joel Parish and Emy Parparita and Alex Passos and Mikhail Pavlov and Andrew Peng and Adam Perelman and Filipe de Avila Belbute Peres and Michael Petrov and Henrique Ponde de Oliveira Pinto and Michael (Rai) Pokorny and Michelle Pokrass and Vitchyr H. Pong and Tolly Powell and Alethea Power and Boris Power and Elizabeth Proehl and Raul Puri and Alec Radford and Jack Rae and Aditya Ramesh and Cameron Raymond and Francis Real and Kendra Rimbach and Carl Ross and Bob Rotsted and Henri Roussez and Nick Ryder and Mario Saltarelli and Ted Sanders and Shibani Santurkar and Girish Sastry and Heather Schmidt and David Schnurr and John Schulman and Daniel Selsam and Kyla Sheppard and Toki Sherbakov and Jessica Shieh and Sarah Shoker and Pranav Shyam and Szymon Sidor and Eric Sigler and Maddie Simens and Jordan Sitkin and Katarina Slama and Ian Sohl and Benjamin Sokolowsky and Yang Song and Natalie Staudacher and Felipe Petroski Such and Natalie Summers and Ilya Sutskever and Jie Tang and Nikolas Tezak and Madeleine B. Thompson and Phil Tillet and Amin Tootoonchian and Elizabeth Tseng and Preston Tuggle and Nick Turley and Jerry Tworek and Juan Felipe Cerón Uribe and Andrea Vallone and Arun Vijayvergiya and Chelsea Voss and Carroll Wainwright and Justin Jay Wang and Alvin Wang and Ben Wang and Jonathan Ward and Jason Wei and CJ Weinmann and Akila Welihinda and Peter Welinder and Jiayi Weng and Lilian Weng and Matt Wiethoff and Dave Willner and Clemens Winter and Samuel Wolrich and Hannah Wong and Lauren Workman and Sherwin Wu and Jeff Wu and Michael Wu and Kai Xiao and Tao Xu and Sarah Yoo and Kevin Yu and Qiming Yuan and Wojciech Zaremba and Rowan Zellers and Chong Zhang and Marvin Zhang and Shengjia Zhao and Tianhao Zheng and Juntang Zhuang and William Zhuk and Barret Zoph},
      year={2024},
      eprint={2303.08774},
      archivePrefix={arXiv},
      primaryClass={cs.CL},
      url={https://arxiv.org/abs/2303.08774},
}

@inproceedings{orgad2025llms,
  title={{LLMs} know more than they show: On the intrinsic representation of {LLM} hallucinations},
  author={Orgad, Hadas and Toker, Michael and Gekhman, Zorik and Reichart, Roi and Szpektor, Idan and Kotek, Hadas and Belinkov, Yonatan},
  booktitle={International Conference on Learning Representations},
  volume={2025},
  pages={66880--66913},
  year={2025}
}

@article{ortiz2023task,
  title={Task arithmetic in the tangent space: Improved editing of pre-trained models},
  author={Ortiz-Jimenez, Guillermo and Favero, Alessandro and Frossard, Pascal},
  journal={Advances in Neural Information Processing Systems},
  volume={36},
  pages={66727--66754},
  year={2023}
}

@article{ouyang2022training,
  title={Training language models to follow instructions with human feedback},
  author={Ouyang, Long and Wu, Jeffrey and Jiang, Xu and Almeida, Diogo and Wainwright, Carroll and Mishkin, Pamela and Zhang, Chong and Agarwal, Sandhini and Slama, Katarina and Ray, Alex and others},
  journal={Advances in neural information processing systems},
  volume={35},
  pages={27730--27744},
  year={2022}
}

@article{park2023linear,
  title={The linear representation hypothesis and the geometry of large language models},
  author={Park, Kiho and Choe, Yo Joong and Veitch, Victor},
  journal={arXiv preprint arXiv:2311.03658},
  year={2023}
}

@inproceedings{park2026asguard,
  title={{ASGuard}: Activation-scaling guard to mitigate targeted jailbreaking attack},
  author={Park, Yein and Park, Jungwoo and Kang, Jaewoo},
  booktitle={International Conference on Learning Representations},
  volume={2026},
  pages={152313--152341},
  year={2026}
}

@ARTICLE{pearl2009causal,
title   = "Causal Inference in Statistics: An Overview",
author  = "Pearl,  Judea",
journal = "Statistics Surveys",
volume  =  3,
number  = "none",
pages   = "96--146",
year    =  2009,
doi     = "10.1214/09-ss057"
}

@inproceedings{petroni2019language,
  title={Language models as knowledge bases?},
  author={Petroni, Fabio and Rockt{\"a}schel, Tim and Riedel, Sebastian and Lewis, Patrick and Bakhtin, Anton and Wu, Yuxiang and Miller, Alexander},
  booktitle={Proceedings of the 2019 conference on empirical methods in natural language processing and the 9th international joint conference on natural language processing (EMNLP-IJCNLP)},
  pages={2463--2473},
  year={2019}
}

@inproceedings{pimentel2020information,
  title={Information-theoretic probing for linguistic structure},
  author={Pimentel, Tiago and Valvoda, Josef and Maudslay, Rowan Hall and Zmigrod, Ran and Williams, Adina and Cotterell, Ryan},
  booktitle={Proceedings of the 58th Annual Meeting of the Association for Computational Linguistics},
  pages={4609--4622},
  year={2020}
}

@article{pokharel2026cross,
  title={Cross-lingual activation steering for multilingual language models},
  author={Pokharel, Rhitabrat and Agrawal, Ameeta and Nagar, Tanay},
  journal={arXiv preprint arXiv:2601.16390},
  year={2026}
}

@article{prakash2025constructive,
  title={Constructive Circuit Amplification: Improving Math Reasoning in {LLMs} via Targeted Sub-Network Updates},
  author={Prakash, Nikhil and Ren, Donghao and Moritz, Dominik and Assogba, Yannick},
  journal={arXiv preprint arXiv:2512.16914},
  year={2025}
}

@inproceedings{pruksachatkun2020intermediate,
  title={Intermediate-task transfer learning with pretrained language models: When and why does it work?},
  author={Pruksachatkun, Yada and Phang, Jason and Liu, Haokun and Htut, Phu Mon and Zhang, Xiaoyi and Pang, Richard Yuanzhe and Vania, Clara and von der Wense, Katharina and Bowman, Samuel},
  booktitle={Proceedings of the 58th Annual Meeting of the Association for Computational Linguistics},
  pages={5231--5247},
  year={2020}
}

@inproceedings{qi2026towards,
  title={Towards identification and intervention of safety-critical parameters in large language models},
  author={Qi, Weiwei and Wu, Zefeng and Zheng, Tianhang and Zhang, Zikang and Jia, Xiaojun and Qin, Zhan and Ren, Kui},
  booktitle={Findings of the Association for Computational Linguistics: ACL 2026},
  pages={32293--32312},
  year={2026}
}

@article{radford2021learning,
  title={Learning transferable visual models from natural language supervision},
  author={Radford, A},
  journal={arXiv preprint arXiv:2103.00020},
  year={2021}
}

@article{rafailov2023direct,
  title={Direct preference optimization: Your language model is secretly a reward model},
  author={Rafailov, Rafael and Sharma, Archit and Mitchell, Eric and Manning, Christopher D and Ermon, Stefano and Finn, Chelsea},
  journal={Advances in neural information processing systems},
  volume={36},
  pages={53728--53741},
  year={2023}
}

@article{raghu2017svcca,
  title={{SVCCA}: Singular vector canonical correlation analysis for deep learning dynamics and interpretability},
  author={Raghu, Maithra and Gilmer, Justin and Yosinski, Jason and Sohl-Dickstein, Jascha},
  journal={Advances in neural information processing systems},
  volume={30},
  year={2017}
}

@article{rame2023rewarded,
  title={Rewarded soups: towards {Pareto}-optimal alignment by interpolating weights fine-tuned on diverse rewards},
  author={Rame, Alexandre and Couairon, Guillaume and Dancette, Corentin and Gaya, Jean-Baptiste and Shukor, Mustafa and Soulier, Laure and Cord, Matthieu},
  journal={Advances in Neural Information Processing Systems},
  volume={36},
  pages={71095--71134},
  year={2023}
}

@article{ramesh2022hierarchical,
  title={Hierarchical text-conditional image generation with {CLIP} latents},
  author={Ramesh, Aditya and Dhariwal, Prafulla and Nichol, Alex and Chu, Casey and Chen, Mark},
  journal={arXiv preprint arXiv:2204.06125},
  volume={1},
  number={2},
  pages={3},
  year={2022}
}

@inproceedings{ramesh2025communicating,
  title = {{Communicating Activations Between Language Model Agents}},
  author = {Vignav Ramesh and Kenneth Li},
  booktitle = {International Conference on Machine Learning},
  year = {2025},
  url = {https://proceedings.mlr.press/v267/ramesh25a.html}
}

@inproceedings{ravichander2021probing,
  title={Probing the probing paradigm: Does probing accuracy entail task relevance?},
  author={Ravichander, Abhilasha and Belinkov, Yonatan and Hovy, Eduard},
  booktitle={Proceedings of the 16th Conference of the European Chapter of the Association for Computational Linguistics: Main Volume},
  pages={3363--3377},
  year={2021}
}

@inproceedings{ren2026imitating,
  title={Imitating the Truth: Attention-aware Truth-Guided Enhancement for Hallucination Mitigation in Large Vision-Language Models},
  author={Ren, Hairui and Wang, Zixuan and Yang, Yibo and Zhao, He and Tang, Fan and Guo, Dandan and Chang, Yi},
  booktitle={International Conference on Learning Representations},
  volume={2026},
  pages={43994--44020},
  year={2026}
}

@inproceedings{rimsky2024steering,
  title={Steering {Llama 2} via contrastive activation addition},
  author={Rimsky, Nina and Gabrieli, Nick and Schulz, Julian and Tong, Meg and Hubinger, Evan and Turner, Alexander},
  booktitle={Proceedings of the 62nd Annual Meeting of the Association for Computational Linguistics (Volume 1: Long Papers)},
  pages={15504--15522},
  year={2024}
}

@inproceedings{rinaldi2026theseus,
  title = {{Transporting Task Vectors across Different Architectures without Training}},
  author = {Filippo Rinaldi and Aniello Panariello and Giacomo Salici and Angelo Porrello and Simone Calderara},
  booktitle = {International Conference on Machine Learning},
  year = {2026},
  url = {https://proceedings.mlr.press/v306/rinaldi26a.html}
}

@inproceedings{ruis2025procedural,
  title={Procedural knowledge in pretraining drives reasoning in large language models},
  author={Ruis, Laura and Mozes, Maximilian and Bae, Juhan and Kamalakara, Siddhartha Rao and Gnaneshwar, Dwaraknath and Locatelli, Acyr and Kirk, Robert and Rockt{\"a}schel, Tim and Grefenstette, Edward and Bartolo, Max},
  booktitle={International Conference on Learning Representations},
  volume={2025},
  pages={29367--29429},
  year={2025}
}

@article{saadatinia2026circuitsteer,
  title={{CircuitSteer}: Geometrically aligned multi-layer steering via sparse autoencoder circuits},
  author={Saadatinia, Mehrshad and Razmara, Parsa and Aryashad, Ardalan and Abbasi, Ali and Azizi, Seyedarmin},
  journal={arXiv preprint arXiv:2608.05732},
  year={2026}
}

@article{saharia2022photorealistic,
  title={Photorealistic text-to-image diffusion models with deep language understanding},
  author={Saharia, Chitwan and Chan, William and Saxena, Saurabh and Li, Lala and Whang, Jay and Denton, Emily L and Ghasemipour, Kamyar and Gontijo Lopes, Raphael and Karagol Ayan, Burcu and Salimans, Tim and others},
  journal={Advances in neural information processing systems},
  volume={35},
  pages={36479--36494},
  year={2022}
}

@inproceedings{sakarvadia2023memory,
  title={Memory injections: Correcting multi-hop reasoning failures during inference in transformer-based language models},
  author={Sakarvadia, Mansi and Ajith, Aswathy and Khan, Arham and Grzenda, Daniel and Hudson, Nathaniel and Bauer, Andr{\'e} and Chard, Kyle and Foster, Ian},
  booktitle={Proceedings of the 6th BlackboxNLP Workshop: Analyzing and Interpreting Neural Networks for NLP},
  pages={342--356},
  year={2023}
}

@inproceedings{scalena2024multi,
  title={Multi-property steering of large language models with dynamic activation composition},
  author={Scalena, Daniel and Sarti, Gabriele and Nissim, Malvina},
  booktitle={Proceedings of the 7th BlackboxNLP Workshop: Analyzing and Interpreting Neural Networks for NLP},
  pages={577--603},
  year={2024}
}

@article{schwinn2024revisiting,
  title={Revisiting the robust alignment of circuit breakers},
  author={Schwinn, Leo and Geisler, Simon},
  journal={arXiv preprint arXiv:2407.15902},
  year={2024}
}

@inproceedings{shah2026representational,
  title={Representational alignment across model layers and brain regions with multi-level optimal transport},
  author={Shah, Shaan and Khosla, Meenakshi},
  booktitle={International Conference on Learning Representations},
  volume={2026},
  pages={83083--83111},
  year={2026}
}

@article{shazeer2017outrageously,
  title={Outrageously large neural networks: The sparsely-gated mixture-of-experts layer},
  author={Shazeer, Noam and Mirhoseini, Azalia and Maziarz, Krzysztof and Davis, Andy and Le, Quoc and Hinton, Geoffrey and Dean, Jeff},
  journal={arXiv preprint arXiv:1701.06538},
  year={2017}
}

@article{shen2026savera,
  title={{SAVERA}: Bridging Frozen Vision and Language Models via Sparse Alignment and Visual Evidence Reuse},
  author={Shen, Jiajun and Shi, Chuancheng and Lyu, Jiayi and Sun, Yanpeng and Shen, Fei and Chua, Tat-Seng},
  journal={arXiv preprint arXiv:2611.32828},
  year={2026}
}

@article{shi2026tracerouter,
  title={{TraceRouter}: robust safety for large foundation models via path-level intervention},
  author={Shi, Chuancheng and Li, Shangze and Lu, Wenjun and Wu, Wenhua and Wang, Cong and Cheng, Zifeng and Shen, Fei and Chua, Tat-Seng},
  journal={arXiv preprint arXiv:2601.21900},
  year={2026}
}

@article{shi2026evaluating,
  title={Evaluating Latent Knowledge Stability in Multimodal Large Language Models},
  author={Shi, Chuancheng and Li, Shangze and Wu, Wenhua and Cheng, Zifeng and Shao, Pengyang and Shen, Fei and Chua, Tat-Seng},
  journal={arXiv preprint arXiv:2611.32566},
  year={2026}
}

@article{shi2026correct,
  title={Do correct answers have stable latent knowledge support?},
  author={Shi, Chuancheng and Li, Shangze and Wu, Wenhua and Hu, Kun and Shen, Fei and Wang, Zhiyong and Chua, Tat-Seng},
  journal={arXiv preprint arXiv:2610.15277},
  year={2026}
}

@article{shi2026linguasafetybench,
  author  = {Shi, Enyi and Shao, Pengyang and Zhang, Yanxin and Cui, Chenhang and Lyu, Jiayi and Xie, Xu and Xia, Xiaobo and Shen, Fei and Chua, Tat-Seng},
  title   = {{Lingua-SafetyBench}: A Benchmark for Safety Evaluation of Multilingual Vision-Language Models},
  journal = {IEEE Transactions on Information Forensics and Security},
  year    = {2026},
  note    = {Accepted for publication},
  url     = {https://arxiv.org/abs/2601.22737}
}

@article{shi2026precise,
  title={Precise Shield: Explaining and Aligning {VLLM} Safety via Neuron-Level Guidance},
  author={Shi, Enyi and Shen, Fei and Miao, Shuyi and Zhu, Linxia and Shao, Pengyang and Tang, Jinhui and Chua, Tat-Seng},
  journal={arXiv preprint arXiv:2604.08881},
  year={2026}
}

@article{shi2026one,
  title={One Anchor for All: Unified Multilingual and Multimodal Safety Alignment for {LVLMs}},
  author={Shi, Enyi and Shen, Fei and Shi, Chuancheng and Zhu, Linxia and Miao, Shuyi and Tang, Jinhui and Chua, Tat-Seng},
  journal={arXiv preprint arXiv:2607.27917},
  year={2026}
}

@article{shinn2023reflexion,
  title={Reflexion: Language agents with verbal reinforcement learning},
  author={Shinn, Noah and Cassano, Federico and Gopinath, Ashwin and Narasimhan, Karthik and Yao, Shunyu},
  journal={Advances in neural information processing systems},
  volume={36},
  pages={8634--8652},
  year={2023}
}

@article{shnaidman2025activation,
  title={Activation steering for masked diffusion language models},
  author={Shnaidman, Adi and Feiglin, Erin and Yaari, Osher and Mentel, Efrat and Levi, Amit and Lapid, Raz},
  journal={arXiv preprint arXiv:2512.24143},
  year={2025}
}

@article{silver2016mastering,
  title={Mastering the game of {Go} with deep neural networks and tree search},
  author={Silver, David and Huang, Aja and Maddison, Chris J and Guez, Arthur and Sifre, Laurent and Van Den Driessche, George and Schrittwieser, Julian and Antonoglou, Ioannis and Panneershelvam, Veda and Lanctot, Marc and others},
  journal={nature},
  volume={529},
  number={7587},
  pages={484--489},
  year={2016},
  publisher={Nature Publishing Group UK, London}
}

@article{silver2017mastering,
  title={Mastering the game of {Go} without human knowledge},
  author={Silver, David and Schrittwieser, Julian and Simonyan, Karen and Antonoglou, Ioannis and Huang, Aja and Guez, Arthur and Hubert, Thomas and Baker, Lucas and Lai, Matthew and Bolton, Adrian and others},
  journal={nature},
  volume={550},
  number={7676},
  pages={354--359},
  year={2017},
  publisher={Nature Publishing Group UK, London}
}

@article{silver2018general,
  title={A general reinforcement learning algorithm that masters chess, shogi, and {Go} through self-play},
  author={Silver, David and Hubert, Thomas and Schrittwieser, Julian and Antonoglou, Ioannis and Lai, Matthew and Guez, Arthur and Lanctot, Marc and Sifre, Laurent and Kumaran, Dharshan and Graepel, Thore and others},
  journal={Science},
  volume={362},
  number={6419},
  pages={1140--1144},
  year={2018},
  publisher={American Association for the Advancement of Science}
}

@article{singh2020model,
  title={Model fusion via optimal transport},
  author={Singh, Sidak Pal and Jaggi, Martin},
  journal={Advances in Neural Information Processing Systems},
  volume={33},
  pages={22045--22055},
  year={2020}
}

@inproceedings{smith2025functional,
  title={Functional alignment can mislead: Examining model stitching},
  author={Smith, Damian and Mannering, Harvey and Marcu, Antonia},
  booktitle={Forty-second International Conference on Machine Learning},
  year={2025}
}

@article{srivastava2022beyond,
  title={Beyond the imitation game: Quantifying and extrapolating the capabilities of language models},
  author={Srivastava, Aarohi and Rastogi, Abhinav and Rao, Abhishek and Shoeb, Abu Awal Md and Abid, Abubakar and Fisch, Adam and Brown, Adam R and Santoro, Adam and Gupta, Aditya and Garriga-Alonso, Adri{\`a} and others},
  journal={arXiv preprint arXiv:2206.04615},
  year={2022}
}

@misc{stockfish2023,
  author = {{Stockfish}},
  title  = {Stockfish --- Open Source Chess Engine},
  year   = {2023},
  url    = {https://stockfishchess.org/}
}

@inproceedings{stoehr2024activation,
  title={Activation scaling for steering and interpreting language models},
  author={Stoehr, Niklas and Du, Kevin and Sn{\ae}bjarnarson, V{\'e}steinn and West, Robert and Cotterell, Ryan and Schein, Aaron},
  booktitle={Findings of the Association for Computational Linguistics: EMNLP 2024},
  pages={8189--8200},
  year={2024}
}

@inproceedings{stoica2024zipit,
  title={{ZipIt}! merging models from different tasks without training},
  author={Stoica, George and Bolya, Daniel and Bjorner, Jakob and Ramesh, Pratik and Hearn, Taylor and Hoffman, Judy},
  booktitle={International Conference on Learning Representations},
  volume={2024},
  pages={29215--29237},
  year={2024}
}

@inproceedings{stolfo2023mechanistic,
  title={A mechanistic interpretation of arithmetic reasoning in language models using causal mediation analysis},
  author={Stolfo, Alessandro and Belinkov, Yonatan and Sachan, Mrinmaya},
  booktitle={Proceedings of the 2023 Conference on Empirical Methods in Natural Language Processing},
  pages={7035--7052},
  year={2023}
}

@inproceedings{su2025activation,
  title={Activation steering decoding: Mitigating hallucination in large vision-language models through bidirectional hidden state intervention},
  author={Su, Jingran and Chen, Jingfan and Li, Hongxin and Chen, Yuntao and Li, Qing and Zhang, Zhaoxiang},
  booktitle={Proceedings of the 63rd Annual Meeting of the Association for Computational Linguistics (Volume 1: Long Papers)},
  pages={12964--12974},
  year={2025}
}

@inproceedings{sun2025unveiling,
  title={Unveiling and addressing pseudo forgetting in large language models},
  author={Sun, Huashan and Yang, Yizhe and Li, Yinghao and Li, Jiawei and Gao, Yang},
  booktitle={Findings of the Association for Computational Linguistics: ACL 2025},
  pages={23642--23658},
  year={2025}
}

@inproceedings{sun2024simple,
  title={A simple and effective pruning approach for large language models},
  author={Sun, Mingjie and Liu, Zhuang and Bair, Anna and Kolter, Zico},
  booktitle={International Conference on Learning Representations},
  volume={2024},
  pages={4942--4964},
  year={2024}
}

@inproceedings{sun2025catmerging,
  title = {{CAT} Merging: A Training-Free Approach for Resolving Conflicts in Model Merging},
  author = {Wenju Sun and Qingyong Li and Yangliao Geng and Boyang Li},
  booktitle = {Proceedings of the 42nd International Conference on Machine Learning},
  year = {2025},
  url = {https://proceedings.mlr.press/v267/sun25i.html}
}

@inproceedings{sundararajan2017axiomatic,
  title={Axiomatic attribution for deep networks},
  author={Sundararajan, Mukund and Taly, Ankur and Yan, Qiqi},
  booktitle={International conference on machine learning},
  pages={3319--3328},
  year={2017},
  organization={PMLR}
}

@inproceedings{syed2024attribution,
  title={Attribution patching outperforms automated circuit discovery},
  author={Syed, Aaquib and Rager, Can and Conmy, Arthur},
  booktitle={Proceedings of the 7th BlackboxNLP Workshop: Analyzing and Interpreting Neural Networks for NLP},
  pages={407--416},
  year={2024}
}

@inproceedings{tang2024language,
  title={Language-specific neurons: The key to multilingual capabilities in large language models},
  author={Tang, Tianyi and Luo, Wenyang and Huang, Haoyang and Zhang, Dongdong and Wang, Xiaolei and Zhao, Wayne Xin and Wei, Furu and Wen, Ji-Rong},
  booktitle={Proceedings of the 62nd Annual Meeting of the Association for Computational Linguistics (Volume 1: Long Papers)},
  pages={5701--5715},
  year={2024}
}

@inproceedings{tang2025enhancing,
  title={Enhancing Chain-of-Thought Reasoning via Neuron Activation Differential Analysis},
  author={Tang, Yiru and Zhou, Kun and Min, Yingqian and Zhao, Wayne Xin and Sha, Jing and Sheng, Zhichao and Wang, Shijin},
  booktitle={Proceedings of the 2025 Conference on Empirical Methods in Natural Language Processing},
  pages={16162--16170},
  year={2025}
}

@article{tang2026policy,
  title={On-Policy Distillation Teaches New Skills but Not New Knowledge},
  author={Tang, Yixuan and Yang, Yi},
  journal={arXiv preprint arXiv:2610.09639},
  year={2026}
}

@article{templeton2026scaling,
  title={Scaling monosemanticity: Extracting interpretable features from {Claude 3 Sonnet}},
  author={Templeton, Adly and Conerly, Tom and Marcus, Jonathan and Lindsey, Jack and Bricken, Trenton and Chen, Brian and Pearce, Adam and Citro, Craig and Ameisen, Emmanuel and Jones, Andy and others},
  journal={arXiv preprint arXiv:2605.29358},
  year={2026}
}

@inproceedings{tenney2019bert,
  title={{BERT} rediscovers the classical {NLP} pipeline},
  author={Tenney, Ian and Das, Dipanjan and Pavlick, Ellie},
  booktitle={Proceedings of the 57th annual meeting of the association for computational linguistics},
  pages={4593--4601},
  year={2019}
}

@inproceedings{todd2024function,
  title={Function vectors in large language models},
  author={Todd, Eric and Li, Millicent and Sen Sharma, Arnab and Mueller, Aaron and Wallace, Byron and Bau, David},
  booktitle={International conference on learning representations},
  volume={2024},
  pages={17282--17333},
  year={2024}
}

@article{touvron2023llama,
  title={{Llama 2}: Open foundation and fine-tuned chat models},
  author={Touvron, Hugo and Martin, Louis and Stone, Kevin and Albert, Peter and Almahairi, Amjad and Babaei, Yasmine and Bashlykov, Nikolay and Batra, Soumya and Bhargava, Prajjwal and Bhosale, Shruti and others},
  journal={arXiv preprint arXiv:2307.09288},
  year={2023}
}

@article{turner2023steering,
  title={Steering language models with activation engineering},
  author={Turner, Alexander Matt and Thiergart, Lisa and Leech, Gavin and Udell, David and Vazquez, Juan J and Mini, Ulisse and MacDiarmid, Monte},
  journal={arXiv preprint arXiv:2308.10248},
  year={2023}
}

@article{turpin2023language,
  title={Language models don't always say what they think: Unfaithful explanations in chain-of-thought prompting},
  author={Turpin, Miles and Michael, Julian and Perez, Ethan and Bowman, Samuel},
  journal={Advances in Neural Information Processing Systems},
  volume={36},
  pages={74952--74965},
  year={2023}
}

@article{vig2020causal,
  title={Causal mediation analysis for interpreting neural {NLP}: The case of gender bias},
  author={Vig, Jesse and Gehrmann, Sebastian and Belinkov, Yonatan and Qian, Sharon and Nevo, Daniel and Sakenis, Simas and Huang, Jason and Singer, Yaron and Shieber, Stuart},
  journal={arXiv preprint arXiv:2004.12265},
  year={2020}
}

@inproceedings{voita2020information,
  title={Information-theoretic probing with minimum description length},
  author={Voita, Elena and Titov, Ivan},
  booktitle={Proceedings of the 2020 Conference on Empirical Methods in Natural Language Processing (EMNLP)},
  pages={183--196},
  year={2020}
}

@inproceedings{vu2020exploring,
  title={Exploring and predicting transferability across {NLP} tasks},
  author={Vu, Tu and Wang, Tong and Munkhdalai, Tsendsuren and Sordoni, Alessandro and Trischler, Adam and Mattarella-Micke, Andrew and Maji, Subhransu and Iyyer, Mohit},
  booktitle={Proceedings of the 2020 Conference on Empirical Methods in Natural Language Processing (EMNLP)},
  pages={7882--7926},
  year={2020}
}

@inproceedings{wang2026command,
  title={{Command-V}: Training-Free Representation Finetuning Transfer},
  author={Wang, Barry and Schwarzschild, Avi and Robey, Alexander and Payani, Ali and Fleming, Charles and Sun, Mingjie and Ippolito, Daphne},
  booktitle={International Conference on Learning Representations},
  volume={2026},
  pages={111943--111965},
  year={2026}
}

@article{wang2024grokked,
  title={Grokked transformers are implicit reasoners: A mechanistic journey to the edge of generalization},
  author={Wang, Boshi and Yue, Xiang and Su, Yu and Sun, Huan},
  journal={arXiv preprint arXiv:2405.15071},
  year={2024}
}

@article{wang2026strengthening,
  title={Strengthening Target-Language Features: {SAE}-Based Steering for Multilingual Inference},
  author={Wang, Hongsheng and Koehn, Philipp},
  journal={arXiv preprint arXiv:2608.04904},
  year={2026}
}

@article{wang2022interpretability,
  title={Interpretability in the wild: a circuit for indirect object identification in {GPT-2} small},
  author={Wang, Kevin and Variengien, Alexandre and Conmy, Arthur and Shlegeris, Buck and Steinhardt, Jacob},
  journal={arXiv preprint arXiv:2211.00593},
  year={2022}
}

@inproceedings{wang2023label,
  title={Label words are anchors: An information flow perspective for understanding in-context learning},
  author={Wang, Lean and Li, Lei and Dai, Damai and Chen, Deli and Zhou, Hao and Meng, Fandong and Zhou, Jie and Sun, Xu},
  booktitle={Proceedings of the 2023 Conference on Empirical Methods in Natural Language Processing},
  pages={9840--9855},
  year={2023}
}

@article{wang2024survey,
  title={A survey on large language model based autonomous agents},
  author={Wang, Lei and Ma, Chen and Feng, Xueyang and Zhang, Zeyu and Yang, Hao and Zhang, Jingsen and Chen, Zhiyuan and Tang, Jiakai and Chen, Xu and Lin, Yankai and others},
  journal={Frontiers of computer science},
  volume={18},
  number={6},
  pages={186345},
  year={2024},
  publisher={Springer}
}

@article{wang2024knowledge,
  title={Knowledge mechanisms in large language models: A survey and perspective},
  author={Wang, Mengru and Yao, Yunzhi and Xu, Ziwen and Qiao, Shuofei and Deng, Shumin and Wang, Peng and Chen, Xiang and Gu, Jia-Chen and Jiang, Yong and Xie, Pengjun and others},
  journal={Findings of the Association for Computational Linguistics: EMNLP 2024},
  pages={7097--7135},
  year={2024}
}

@article{wang2020minilm,
  title={{MiniLM}: Deep self-attention distillation for task-agnostic compression of pre-trained transformers},
  author={Wang, Wenhui and Wei, Furu and Dong, Li and Bao, Hangbo and Yang, Nan and Zhou, Ming},
  journal={Advances in neural information processing systems},
  volume={33},
  pages={5776--5788},
  year={2020}
}

@inproceedings{wang2024all,
  title={All languages matter: On the multilingual safety of {LLMs}},
  author={Wang, Wenxuan and Tu, Zhaopeng and Chen, Chang and Yuan, Youliang and Huang, Jen-tse and Jiao, Wenxiang and Lyu, Michael R},
  booktitle={Findings of the Association for Computational Linguistics: ACL 2024},
  pages={5865--5877},
  year={2024}
}

@inproceedings{wang2022finding,
  title={Finding skill neurons in pre-trained transformer-based language models},
  author={Wang, Xiaozhi and Wen, Kaiyue and Zhang, Zhengyan and Hou, Lei and Liu, Zhiyuan and Li, Juanzi},
  booktitle={Proceedings of the 2022 Conference on Empirical Methods in Natural Language Processing},
  pages={11132--11152},
  year={2022}
}

@article{wang2022self,
  title={Self-consistency improves chain of thought reasoning in language models},
  author={Wang, Xuezhi and Wei, Jason and Schuurmans, Dale and Le, Quoc and Chi, Ed and Narang, Sharan and Chowdhery, Aakanksha and Zhou, Denny},
  journal={arXiv preprint arXiv:2203.11171},
  year={2022}
}

@article{wang2026evicast,
  title={{EviCast}: Forecasting Retrieval Gains Through Shared Response Calibration},
  author={Wang, Yibo and Dang, Jisheng and Wang, Bimei and Hou, Jiongpei and Zhao, Jingwen and Ma, Wenjun and Shen, Fei and Li, Juncheng and Wang, Meng and Tian, Qi and others},
  journal={arXiv preprint arXiv:2611.02387},
  year={2026}
}

@article{wang2026safeneuron,
  title={{SafeNeuron}: Neuron-level safety alignment for large language models},
  author={Wang, Zhaoxin and Liang, Jiaming and Zhu, Fengbin and Zhao, Weixiang and Fang, Junfeng and Ji, Jiayi and Wang, Handing and Chua, Tat-Seng},
  journal={arXiv preprint arXiv:2602.12158},
  year={2026}
}

@article{wei2021finetuned,
  title={Finetuned language models are zero-shot learners},
  author={Wei, Jason and Bosma, Maarten and Zhao, Vincent Y and Guu, Kelvin and Yu, Adams Wei and Lester, Brian and Du, Nan and Dai, Andrew M and Le, Quoc V},
  journal={arXiv preprint arXiv:2109.01652},
  year={2021}
}

@article{wei2022chain,
  title={Chain-of-thought prompting elicits reasoning in large language models},
  author={Wei, Jason and Wang, Xuezhi and Schuurmans, Dale and Bosma, Maarten and Xia, Fei and Chi, Ed and Le, Quoc V and Zhou, Denny and others},
  journal={Advances in neural information processing systems},
  volume={35},
  pages={24824--24837},
  year={2022}
}

@inproceedings{wei2025representation,
  title={Representation surgery in model merging with probabilistic modeling},
  author={Wei, Qi and He, Shuo and Yang, Enneng and Liu, Tingcong and Wang, Haobo and Feng, Lei and An, Bo},
  booktitle={Forty-second International Conference on Machine Learning},
  year={2025}
}

@inproceedings{wendler2024llamas,
  title={Do {Llamas} work in {English}? on the latent language of multilingual transformers},
  author={Wendler, Chris and Veselovsky, Veniamin and Monea, Giovanni and West, Robert},
  booktitle={Proceedings of the 62nd Annual Meeting of the Association for Computational Linguistics (Volume 1: Long Papers)},
  pages={15366--15394},
  year={2024}
}

@article{white2023prompt,
  title={A prompt pattern catalog to enhance prompt engineering with {ChatGPT}},
  author={White, Jules and Fu, Quchen and Hays, Sam and Sandborn, Michael and Olea, Carlos and Gilbert, Henry and Elnashar, Ashraf and Spencer-Smith, Jesse and Schmidt, Douglas C},
  journal={arXiv preprint arXiv:2302.11382},
  year={2023}
}

@phdthesis{winograd1970procedures,
  title={Procedures as a representation for data in a computer program for understanding natural language.},
  author={Winograd, Terry},
  year={1970},
  school={Massachusetts Institute of Technology}
}

@inproceedings{wortsman2022model,
  title={Model soups: averaging weights of multiple fine-tuned models improves accuracy without increasing inference time},
  author={Wortsman, Mitchell and Ilharco, Gabriel and Gadre, Samir Ya and Roelofs, Rebecca and Gontijo-Lopes, Raphael and Morcos, Ari S and Namkoong, Hongseok and Farhadi, Ali and Carmon, Yair and Kornblith, Simon and others},
  booktitle={International conference on machine learning},
  pages={23965--23998},
  year={2022},
  organization={Pmlr}
}

@inproceedings{wortsman2022robust,
  title={Robust fine-tuning of zero-shot models},
  author={Wortsman, Mitchell and Ilharco, Gabriel and Kim, Jong Wook and Li, Mike and Kornblith, Simon and Roelofs, Rebecca and Lopes, Raphael Gontijo and Hajishirzi, Hannaneh and Farhadi, Ali and Namkoong, Hongseok and others},
  booktitle={2022 IEEE/CVF Conference on Computer Vision and Pattern Recognition (CVPR)},
  pages={7949--7961},
  year={2022},
  organization={IEEE}
}

@inproceedings{wu2020similarity,
  author = {John Wu and Yonatan Belinkov and Hassan Sajjad and Nadir Durrani and Fahim Dalvi and James Glass},
  title = {{Similarity Analysis of Contextual Word Representation Models}},
  booktitle = {ACL},
  year = {2020},
  url = {https://aclanthology.org/2020.acl-main.422/}
}

@article{wu2023autogen,
  title={{AutoGen}: Enabling next-gen {LLM} applications via multi-agent conversation},
  author={Wu, Qingyun and Bansal, Gagan and Zhang, Jieyu and Wu, Yiran and Li, Beibin and Zhu, Erkang and Jiang, Li and Zhang, Xiaoyun and Zhang, Shaokun and Liu, Jiale and others},
  journal={arXiv preprint arXiv:2308.08155},
  year={2023}
}

@inproceedings{wu2025semantic,
  title={The semantic hub hypothesis: Language models share semantic representations across languages and modalities},
  author={Wu, Zhaofeng and Yu, Xinyan and Yogatama, Dani and Lu, Jiasen and Kim, Yoon},
  booktitle={International Conference on Learning Representations},
  volume={2025},
  pages={53705--53723},
  year={2025}
}

@article{wu2024reft,
  title={{ReFT}: Representation finetuning for language models},
  author={Wu, Zhengxuan and Arora, Aryaman and Wang, Zheng and Geiger, Atticus and Jurafsky, Dan and Manning, Christopher D and Potts, Christopher},
  journal={Advances in Neural Information Processing Systems},
  volume={37},
  pages={63908--63962},
  year={2024}
}

@inproceedings{wu2025axbench,
  title={{AxBench}: Steering {LLMs}? Even Simple Baselines Outperform Sparse Autoencoders},
  author={Wu, Zhengxuan and Arora, Aryaman and Geiger, Atticus and Wang, Zheng and Huang, Jing and Jurafsky, Dan and Manning, Christopher D. and Potts, Christopher},
  booktitle={Proceedings of the 42nd International Conference on Machine Learning},
  year={2025},
  volume={267},
  pages={67035--67080},
  url={https://proceedings.mlr.press/v267/wu25a.html}
}

@article{wurgaft2026manifold,
  title={Manifold steering reveals the shared geometry of neural network representation and behavior},
  author={Wurgaft, Daniel and Rager, Can and Kowal, Matthew and Shyam, Vasudev and Feucht, Sheridan and Bhalla, Usha and Haklay, Tal and Bigelow, Eric and Sarfati, Raphael and McGrath, Thomas and others},
  journal={arXiv preprint arXiv:2605.05115},
  year={2026}
}

@article{xia2025cross,
  title={{Cross-LoRA}: A data-free {LoRA} transfer framework across heterogeneous {LLMs}},
  author={Xia, Feifan and Liao, Mingyang and Fang, Yuyang and Li, Defang and Xie, Yantong and Li, Weikang and Li, Yang and Xia, Deguo and Huang, Jizhou},
  journal={arXiv preprint arXiv:2508.05232},
  year={2025}
}

@article{xiang2026atomthink,
  title={{AtomThink}: Multimodal slow thinking with atomic step reasoning},
  author={Xiang, Kun and Liu, Zhili and Zhang, Terry Jingchen and Huang, Yinya and Nie, Yunshuang and Cai, Kaixin and Yin, Yiyang and Huang, Runhui and Li, Hanhui and Zeng, Yihan and others},
  journal={IEEE Transactions on Pattern Analysis and Machine Intelligence},
  year={2026},
  publisher={IEEE}
}

@article{xiang2026lapt,
  title={{LAPT-Scale}: Scaling Embodied Policies with Latent Action Pre-Training on Human Videos},
  author={Xiang, Zhiyuan and Liu, Peidong and Li, Mingyang and Li, Jiawei and Li, Wenhow and Ding, Wenbo and Deng, Xiang},
  journal={arXiv preprint arXiv:2610.13732},
  year={2026}
}

@article{xie2026safety,
  title={Safety Kernel: Mechanistic Alignment for Cross-Lingual Defense in {LLMs}},
  author={Xie, Chengyu and Shen, Fei and Miao, Shuyi and Feng, Yue and Yu, Jian and Shao, Pengyang and Tian, Yijun and Du, Xiaoyu},
  journal={arXiv preprint arXiv:2610.24614},
  year={2026}
}

@article{xie2026no,
  title={No Single Neuron of Failure: Distributed Safety Alignment Against White-Box Attacks},
  author={Xie, Simiao and Shi, Chuancheng and Li, Shangze and Wu, Wenhua and Shen, Fei and Zhou, Ying and Wang, Zhiyong and Chua, Tat-Seng},
  journal={arXiv preprint arXiv:2608.01414},
  year={2026}
}

@article{xie2021viewpoint,
  title={Viewpoint robust knowledge distillation for accelerating vehicle re-identification},
  author={Xie, Yi and Shen, Fei and Zhu, Jianqing and Zeng, Huanqiang},
  journal={EURASIP Journal on Advances in Signal Processing},
  volume={2021},
  number={1},
  pages={48},
  year={2021},
  publisher={Springer}
}

@article{xu2026rs,
  title={{RS-Reasoning}: Mitigating Overthinking in Remote Sensing Image Understanding via Concise Reasoning-then-Answering},
  author={Xu, Linrui and Hou, Dongyang and Wang, Yuhan and Shen, Peng and Zhou, Gaozhi and Zhang, Liujue and Li, Ziyu and Qi, Ji and Yang, Wentao and Feng, Huihui and others},
  journal={IEEE Transactions on Geoscience and Remote Sensing},
  year={2026},
  publisher={IEEE}
}

@inproceedings{xu2023language,
  title={Language representation projection: Can we transfer factual knowledge across languages in multilingual language models?},
  author={Xu, Shaoyang and Li, Junzhuo and Xiong, Deyi},
  booktitle={Proceedings of the 2023 Conference on Empirical Methods in Natural Language Processing},
  pages={3692--3702},
  year={2023}
}

@article{xu2025unlearning,
  title={Unlearning isn't deletion: Investigating reversibility of machine unlearning in {LLMs}},
  author={Xu, Xiaoyu and Yue, Xiang and Liu, Yang and Ye, Qingqing and Zheng, Huadi and Hu, Peizhao and Du, Minxin and Hu, Haibo},
  journal={arXiv preprint arXiv:2505.16831},
  year={2025}
}

@article{yadav2023ties,
  title={{TIES-Merging}: Resolving interference when merging models},
  author={Yadav, Prateek and Tam, Derek and Choshen, Leshem and Raffel, Colin and Bansal, Mohit},
  journal={Advances in neural information processing systems},
  volume={36},
  pages={7093--7115},
  year={2023}
}

@article{yadav2025mergingscale,
  title={What matters for model merging at scale?},
  author={Yadav, Prateek and Vu, Tu and Lai, Jonathan and Chronopoulou, Alexandra and Faruqui, Manaal and Bansal, Mohit and Munkhdalai, Tsendsuren},
  journal={arXiv preprint arXiv:2410.03617},
  year={2024}
}

@MISC{yang2024ai45,
title         = "Towards {AI-45}$^\circ$ Law: A Roadmap to Trustworthy {AGI}",
author        = "Yang,  Chao and Lu,  Chaochao and Wang,  Yingchun and Zhou,  Bowen",
journal       = "arXiv [cs.CY]",
year          =  2024,
archivePrefix = "arXiv",
primaryClass  = "cs.CY",
eprint        = "2412.14186",
doi           = "10.48550/arxiv.2412.14186"
}

@inproceedings{yang2024surgery,
  title = {Representation Surgery for Multi-Task Model Merging},
  author = {Enneng Yang and Li Shen and Zhenyi Wang and Guibing Guo and Xiaojun Chen and Xingwei Wang and Dacheng Tao},
  booktitle = {Proceedings of the 41st International Conference on Machine Learning},
  year = {2024},
  url = {https://proceedings.mlr.press/v235/yang24t.html}
}

@inproceedings{yang2024adamerging,
  title={{AdaMerging}: Adaptive model merging for multi-task learning},
  author={Yang, Enneng and Wang, Zhenyi and Shen, Li and Liu, Shiwei and Guo, Guibing and Wang, Xingwei and Tao, Dacheng},
  booktitle={International Conference on Learning Representations},
  volume={2024},
  pages={22743--22763},
  year={2024}
}

@article{yang2026mergingsurvey,
  title={Model merging in {LLMs}, {MLLMs}, and beyond: Methods, theories, applications, and opportunities},
  author={Yang, Enneng and Shen, Li and Guo, Guibing and Wang, Xingwei and Cao, Xiaochun and Zhang, Jie and Tao, Dacheng},
  journal={ACM Computing Surveys},
  volume={58},
  number={8},
  pages={1--41},
  year={2026},
  publisher={ACM, New York, NY}
}

@inproceedings{yang2024latentmultihop,
  title={Do large language models latently perform multi-hop reasoning?},
  author={Yang, Sohee and Gribovskaya, Elena and Kassner, Nora and Geva, Mor and Riedel, Sebastian},
  booktitle={Proceedings of the 62nd Annual Meeting of the Association for Computational Linguistics (Volume 1: Long Papers)},
  pages={10210--10229},
  year={2024}
}

@article{yao2023react,
  title={{ReAct}: Synergizing reasoning and acting in language models},
  author={Yao, Shunyu and Zhao, Jeffrey and Yu, Dian and Du, Nan and Shafran, Izhak and Narasimhan, Karthik and Cao, Yuan},
  journal={arXiv preprint arXiv:2210.03629},
  year={2022}
}

@article{yao2023tree,
  title={Tree of thoughts: Deliberate problem solving with large language models},
  author={Yao, Shunyu and Yu, Dian and Zhao, Jeffrey and Shafran, Izhak and Griffiths, Tom and Cao, Yuan and Narasimhan, Karthik},
  journal={Advances in neural information processing systems},
  volume={36},
  pages={11809--11822},
  year={2023}
}

@article{yao2024knowledgecircuits,
  title={Knowledge circuits in pretrained transformers},
  author={Yao, Yunzhi and Zhang, Ningyu and Xi, Zekun and Wang, Mengru and Xu, Ziwen and Deng, Shumin and Chen, Huajun},
  journal={Advances in Neural Information Processing Systems},
  volume={37},
  pages={118571--118602},
  year={2024}
}

@inproceedings{ye2025latentaction,
  title={Latent action pretraining from videos},
  author={Ye, Seonghyeon and Jang, Joel and Jeon, Byeongguk and Joo, Se June and Yang, Jianwei and Peng, Baolin and Mandlekar, Ajay and Tan, Reuben and Chao, Yu-Wei and Lin, Bill Yuchen and others},
  booktitle={International Conference on Learning Representations},
  volume={2025},
  pages={28213--28239},
  year={2025}
}

@article{yin2026dynamic,
  title={Dynamic multimodal activation steering for hallucination mitigation in large vision-language models},
  author={Yin, Jianghao and Chen, Qin and Chen, Kedi and Zhou, Jie and Wu, Xingjiao and He, Liang},
  journal={arXiv preprint arXiv:2602.21704},
  year={2026}
}
\end{document}